\pdfoutput=1
\documentclass{article}

\PassOptionsToPackage{table}{xcolor}
\usepackage[T1]{fontenc}
\usepackage[utf8]{inputenc}
\usepackage{microtype}
\usepackage{graphicx}
\usepackage{booktabs,array,tabularx,multirow}
\usepackage{amsmath,amssymb,amsthm,mathtools,bm}
\usepackage{enumitem}
\usepackage[most]{tcolorbox}
\usepackage{aliascnt}
\usepackage{needspace,placeins,flafter,dblfloatfix}

\usepackage{xurl}
\usepackage{hyperref}
\newcommand{\theHalgorithm}{\arabic{algorithm}}
\usepackage[preprint]{icml2026}
\hypersetup{pdfsubject={Preprint}}
\makeatletter
\def\bottomtitlebar{\vskip .20in \hrule height1pt \vskip .15in}
\renewcommand{\printAffiliationsAndNotice}[1]{\global\icml@noticeprintedtrue%
  {\let\thefootnote\relax\footnotetext{\hspace*{-\footnotesep}\textit{Preprint.}}}%
}
\makeatother
\usepackage[capitalize,noabbrev]{cleveref}

\allowdisplaybreaks[3]
\setlist[itemize]{leftmargin=1.25em,itemsep=0.1em,topsep=0.18em,parsep=0pt}
\setlist[enumerate]{leftmargin=1.45em,itemsep=0.1em,topsep=0.18em,parsep=0pt}

\definecolor{linkblue}{HTML}{174EA6}
\definecolor{accentblue}{HTML}{1565C0}
\definecolor{accentred}{HTML}{C62828}
\definecolor{accentgreen}{HTML}{1E7A56}
\definecolor{accentamber}{HTML}{D97706}
\definecolor{accentpurple}{HTML}{6D28D9}
\definecolor{softblue}{HTML}{EDF4FC}
\definecolor{softred}{HTML}{FDF0F0}
\definecolor{softgreen}{HTML}{EEF7F2}
\definecolor{softamber}{HTML}{FFF8EB}
\definecolor{softpurple}{HTML}{F3EEFD}
\definecolor{softgray}{HTML}{F5F7FA}
\definecolor{midgray}{HTML}{64748B}
\definecolor{spinegray}{HTML}{334155}
\definecolor{gridgray}{HTML}{CBD5E1}
\definecolor{ink}{HTML}{1E293B}

\newtcolorbox{intuitionbox}[1][Note]{
  breakable,enhanced,colback=softblue,colframe=accentblue!35,
  borderline west={2.6pt}{0pt}{accentblue},boxrule=0.4pt,arc=1.2mm,
  left=3.0mm,right=3.0mm,top=2.0mm,bottom=2.0mm,
  before skip=0.6em,after skip=0.6em,
  fonttitle=\bfseries\small\color{accentblue!90!black},
  title={#1},attach title to upper={\quad},coltext=ink
}
\newtcolorbox{takeawaybox}[1][Practical Guidelines]{
  breakable,enhanced,colback=softgreen,colframe=accentgreen!35,
  borderline west={2.6pt}{0pt}{accentgreen},boxrule=0.4pt,arc=1.2mm,
  left=3.0mm,right=3.0mm,top=2.0mm,bottom=2.0mm,
  before skip=0.6em,after skip=0.6em,
  fonttitle=\bfseries\small\color{accentgreen!90!black},
  title={#1},attach title to upper={\quad},coltext=ink
}
\newtcolorbox{cautionbox}[1][Prerequisite]{
  breakable,enhanced,colback=softred,colframe=accentred!35,
  borderline west={2.6pt}{0pt}{accentred},boxrule=0.4pt,arc=1.2mm,
  left=3.0mm,right=3.0mm,top=2.0mm,bottom=2.0mm,
  before skip=0.6em,after skip=0.6em,
  fonttitle=\bfseries\small\color{accentred!90!black},
  title={#1},attach title to upper={\quad},coltext=ink
}

\newcommand{\AlgoEN}{Inference Scaling}

\numberwithin{equation}{section}

\theoremstyle{plain}
\newtheorem{theorem}{Theorem}[section]
\newaliascnt{lemma}{theorem}
\newtheorem{lemma}[lemma]{Lemma}
\aliascntresetthe{lemma}
\newaliascnt{proposition}{theorem}
\newtheorem{proposition}[proposition]{Proposition}
\aliascntresetthe{proposition}
\newaliascnt{corollary}{theorem}

\aliascntresetthe{corollary}
\theoremstyle{definition}
\newaliascnt{definition}{theorem}

\aliascntresetthe{definition}
\newaliascnt{assumption}{theorem}

\aliascntresetthe{assumption}
\theoremstyle{remark}
\newaliascnt{remark}{theorem}

\aliascntresetthe{remark}
\newaliascnt{example}{theorem}
\newtheorem{example}[example]{Example}
\aliascntresetthe{example}

\newcommand{\keyeq}[1]{{\setlength{\fboxsep}{3.0pt}\boxed{#1}}}

\DeclareMathOperator{\KL}{D_{\mathrm{KL}}}
\DeclareMathOperator{\TV}{D_{\mathrm{TV}}}
\DeclareMathOperator{\ESS}{ESS}
\DeclareMathOperator{\Var}{Var}
\DeclareMathOperator{\Cov}{Cov}
\newcommand{\E}{\mathbb E}
\newcommand{\Pp}{\mathbb P}
\newcommand{\R}{\mathbb R}
\newcommand{\ind}{\mathbf 1}
\newcommand{\dd}{\,\mathrm d}
\newcommand{\pbase}{\pi_0}
\newcommand{\target}{\pi_\lambda}
\newcommand{\CondWeight}{\mathcal W}
\newcommand{\proofref}[2]{%
  \par\vspace{1.0pt}\noindent
  {\footnotesize\color{midgray}\hyperref[#1]{$\triangleright$~#2 (p.~\pageref*{#1})}}%
  \par\vspace{1.5pt}%
}

\icmltitlerunning{\AlgoEN{}}

\begin{document}

\twocolumn[
  \icmltitle{\AlgoEN{}}

  \begin{icmlauthorlist}
    \icmlauthor{Xiangyu Chang}{}\quad
    \icmlauthor{Min Zhao}{}\quad
    \icmlauthor{Zichun Ye}{}\quad
    \icmlauthor{Zili Wang}{}\quad
    \icmlauthor{Jianhai Luan}{}\\
    \icmlauthor{Yanzhi Yi}{}\quad
    \icmlauthor{Jinye Du}{}\quad
    \icmlauthor{Zuohe Zheng}{}\quad
    \icmlauthor{Renwei Zhang}{}\quad
    \icmlauthor{Xinwei Hu}{}
  \end{icmlauthorlist}

  \vspace{2pt}
  {\centering\fontfamily{lmtt}\fontsize{7.1}{9}\selectfont\{changxiangyu1, zhaomin88, zichun.ye, wangzili14, luanjianhai, yiyanzhi, dujinye1, zhengzuohe, zhangrenwei1, huxinwei\}@huawei.com\par}
  \vspace{2pt}
  {\centering\small System Software Institute, 2012 Laboratories, Huawei\par}

  \icmlkeywords{Test-Time Scaling, Inference Scaling, Staged Conditional Resampling, Large Language Models}
  \vskip 0.14in
]

\printAffiliationsAndNotice{}

\begin{abstract}
Test-time scaling allocates extra compute at inference to improve complex-task performance. Yet naively scaling parallel samples or response length does not guarantee better outputs: feedback often arrives only after a full response finishes, whereas key decisions occur early in generation. Effective scaling must therefore pair compute allocation with efficient search and sampling: search directs where compute goes, sampling filters candidates via reward signals, and verification granularity matches search structure. Inspired by how reinforcement learning (RL) shapes preferences from multi-sample rewards, we propose \textbf{\AlgoEN{}}, a training-free algorithm applying multi-sample feedback directly to the current problem with frozen weights, approximating the RL target without value networks. It organizes generation into stages: each stage explores candidate prefixes in parallel, scores prefixes via base completions to prune weak branches mid-way, and retains one scored complete response, avoiding rediscovering strong continuations from scratch. Relying solely on whole-response scores, it works uniformly with verifiers, reward models, and internal signals. Theoretically, retaining a complete response prevents multi-stage drift, yielding a stage-independent finite-sample guarantee and clarifying how width and staging affect error. In practice, shared prefixes enable parallel execution and adaptive early stopping for long responses. Across multiple open models (1.5B--35B) and seven math, coding, and science benchmarks, \AlgoEN{} outperforms test-time scaling baselines such as Best-of-$N$, Beam Search, and Suffix MH in accuracy and compute efficiency, matches or exceeds same-start RL models without weight updates, gains up to 18.3 percentage points on competition math via internal signals alone, and shortens long reasoning chains without length penalties.
\end{abstract}

\section{Introduction}
\label{sec:intro}

On complex math, coding, and science QA tasks, single-sample accuracy ($\mathrm{pass@1}$) often trails multi-sample coverage ($\mathrm{pass@}k$)~\cite{chen2021evaluating,brown2024monkeys,karan2025reasoning}. Even with relevant knowledge, an early mistake steers autoregressive decoding off course without reliable self-correction absent external feedback~\cite{wei2022cot,huang2024selfcorrect,lightman2024verify}. Reinforcement learning with verifiable rewards (RLVR), including GRPO and DeepSeek-R1, T\"ulu~3, and DeepScaleR, greatly raises $\mathrm{pass@1}$~\cite{shao2024deepseekmath,deepseek2025r1,lambert2024tulu3,luo2025deepscaler}. Yet in several settings at larger $k$, base models without RL approach or exceed RL models in $\mathrm{pass@}k$~\cite{yue2025limit,zhao2025echo,wu2025leash,karan2025reasoning}, indicating valid base solutions remain underutilized. This raises our central question: \textbf{RL improves future outputs using multi-rollout feedback; can that feedback directly solve the current problem with frozen weights?}

\begin{figure*}[t]
  \centering
  \includegraphics[width=\textwidth]{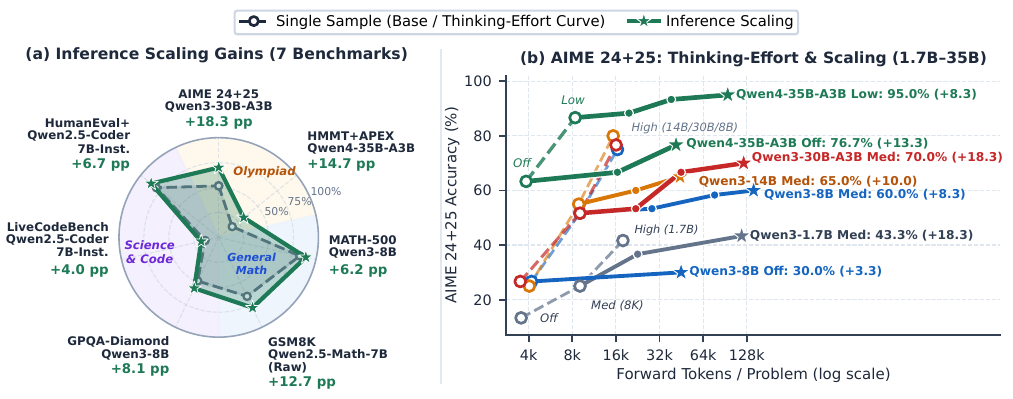}
  \caption{Performance of \AlgoEN{} across tasks and multiple open models (1.7B--35B). (a) Verifier-free accuracy gains over each model's base single sample, showing the best tested setting per benchmark. (b) Accuracy vs.\ forward tokens on AIME 2024+2025; dashed curves show single-sample thinking-effort levels, and solid branches show adding \AlgoEN{}.}
  \label{fig:exp-multidomain-radar}
\end{figure*}

Compute amortization clarifies how RL works. During training, the model draws multiple responses to a problem, a reward distinguishes better responses from worse ones, policy-gradient updates store that signal in the weights, and future queries obtain stronger single-sample answers. Under a binary correctness reward, expected reward equals $\mathrm{pass@1}$ (gradient expressions in Appendix~\ref{app:rl-amortization}). RL thus amortizes sampling and scoring cost across future queries~\cite{sessa2024bond,yang2025faster,chow2025inference}.

Different workloads favor different allocations. Stationary, high-frequency tasks reward upfront training. When only a fraction of hard queries needs extra compute, per-problem inference sampling is attractive; when evaluation criteria vary across queries, swapping rewards at inference time is convenient~\cite{snell2025scaling,wu2024rebase}. Moreover, RL-trained models still benefit from inference-time search. Figure~\ref{fig:exp-multidomain-radar} summarizes both dimensions of this gain: panel~(a) reports verifier-free accuracy improvements over each model's base single sample across multiple open models (1.7B--35B) and seven math, coding, and science benchmarks, while panel~(b) compares allocating compute to longer single-sample thinking effort (dashed curves) versus adding candidate search (solid branches) on AIME 2024+2025. Solid branches consistently rise above dashed baselines at matched compute, lifting even strong single-sample models such as Qwen4-35B-A3B.

Repeated inference sampling still faces a central obstacle: \textbf{many rewards arrive only after an answer finishes, yet crucial choices happen early.} Standard Best-of-$N$~\cite{cobbe2021verifiers,brown2024monkeys,beirami2024bon} waits for every candidate to finish before making a single final selection, discarding intermediate structure without pruning weak prefixes early. Single-path budget controls such as budget forcing~\cite{muennighoff2025s1} lack cross-candidate comparison and can lengthen routine answers~\cite{chen2025overthinking}. Process reward models (PRMs) and learned value networks~\cite{lightman2024verify,wu2024rebase,snell2025scaling,zhao2024twisted} prune mid-generation, but require training auxiliary scorers (and often process supervision), incurring transfer cost under task or reward shifts~\cite{zhang2025prm}.

Tasks such as code synthesis and mathematical derivation exhibit this structure directly: distinct early strategies (e.g., alternative algorithmic formulations or proof setups) can each lead to valid solutions, yet unit tests or final-answer verifiers evaluate only complete outputs. Estimating prefix quality from terminal feedback therefore relies on rolling out each candidate prefix to completion under the base model. Crucially, this lookahead evaluation already produces scored complete responses; discarding them after committing a prefix forces the next stage to rediscover strong continuations from scratch. Retaining one scored complete response as a reference trajectory keeps it in contention while fresh suffixes explore alternatives and reuse the shared prefix.

We formalize this approach as \textbf{\AlgoEN{}}. Like reinforcement learning, it targets the KL-regularized tilted distribution, approximating it with frozen weights via staged conditional resampling. Each stage scores parallel candidate prefixes with base completions and carries one scored response forward, avoiding discarding prior strong continuations while supporting external verifiers, reward models, and internal scores (power sampling, Self-Certainty, Consilience, and Majority Vote~\cite{karan2025reasoning,kang2025selfcertainty,kong2026consilience,wang2023selfconsistency}). Around this algorithm, we establish unified finite-sample convergence theory, output-consistent streaming execution, and cross-scale empirical evaluation across diverse open models. Our main contributions are fourfold:
\begin{enumerate}[itemsep=1pt, topsep=2pt]
  \item \textbf{Staged selection from terminal rewards (Section~\ref{sec:unified-target}).} We design \AlgoEN{}, combining lookahead completions with reference retention to prune prefixes mid-generation without value networks or process scorers.
  \item \textbf{Stage-independent finite-sample bound (Section~\ref{sec:staged-sir}).} We prove a uniform $O(1/M)$ total-variation bound across all stages independent of $S$, clarifying the distinct roles of width $M$, rollouts $K$, and reference retention.
  \item \textbf{Streaming inference with prefix reuse (Section~\ref{sec:parallel-exec}).} We establish conditions for output-consistent shared-prefix KV reuse and quantify the latency gains and filtering trade-offs of early stopping and soft capping.
  \item \textbf{Cross-model and same-checkpoint evaluation (Section~\ref{sec:experiments}).} Across multiple open models (1.5B--35B) and seven benchmarks, we verify broad effectiveness across architectures and scales, covering compute efficiency, matched-checkpoint RL, reasoning budgets, and reward choices (Figure~\ref{fig:exp-multidomain-radar}).
\end{enumerate}

\section{Related Work}
\label{sec:related-work}

We group related methods into four lines (Appendix~\ref{sec:related-comparison}).

\textbf{Selection over complete responses.} Best-of-$N$~\cite{cobbe2021verifiers,brown2024monkeys,beirami2024bon,yang2024asymptotics} and Majority Vote~\cite{wang2023selfconsistency} sample full responses and select once, using Self-Certainty~\cite{kang2025selfcertainty} or Consilience~\cite{kong2026consilience} without verifiers. Terminal selection cannot prune weak prefixes and saturates under noisy scores~\cite{gao2023overopt,stroebl2024flaws}; budget forcing~\cite{muennighoff2025s1} adjusts one trace without cross-branch selection and can overthink routine inputs~\cite{chen2025overthinking}.

\textbf{Mid-generation guidance.} Token-level methods include training-free Contrastive Decoding~\cite{li2023contrastive} and auxiliary-model guided FUDGE~\cite{yang2021fudge}, DExperts~\cite{liu2021dexperts}, ARGS~\cite{khanov2024args}, and Controlled Decoding~\cite{mudgal2024cd}. Block-level search uses PRMs~\cite{lightman2024verify}, REBASE~\cite{wu2024rebase,snell2025scaling}, or Twisted SMC~\cite{zhao2024twisted}; learned scorers prune mid-generation but require auxiliary training (Appendices~\ref{sec:related-comparison}, \ref{sec:sampler-comparison}).

\textbf{Particle and suffix resampling.} Training-free sequential samplers include constrained/potential SMC~\cite{lew2023smc,loula2025smc}, Feynman--Kac steering~\cite{singhal2025general}, Particle Gibbs~\cite{dang2025inference}, Rollout Roulette~\cite{puri2025rollout} (PRM-guided main method; Particle Gibbs variant retains a reference), serial Suffix MH~\cite{faria2024quest,karan2025reasoning}, and ETS~\cite{li2026ets} (parallel lookahead block weights without reference retention, giving an $S$-growing bound). Within ETS's lookahead structure~\cite{li2026ets}, combining SNIS~\cite{agapiou2017importance,cardoso2022br} and iterated conditional SMC~\cite{andrieu2018iterated}, we retain one scored response across stages for a stage-independent bound (Appendices~\ref{sec:sampler-comparison}, \ref{sec:alt-sampler-proofs}).

\textbf{Training amortization and serving.} Bayesian and energy views link KL-regularized RL to exponential tilting~\cite{korbak2022bayesian,dai2026ebm} and compositional energies~\cite{du2024compositional,oarga2025generalizable}. Post-training and distillation (DPO~\cite{rafailov2023dpo}, GRPO~\cite{shao2024deepseekmath,deepseek2025r1}, STaR/RFT~\cite{zelikman2022star,yuan2023scaling}, BoNBoN, BOND, Faster WIND, inference-aware fine-tuning~\cite{gui2024bonbon,sessa2024bond,yang2025faster,chow2025inference}) amortize search into weights (\citet{chow2025inference} optimizes multi-sample inference), while Test-Time Training/RL~\cite{akyurek2024ttt,zuo2025ttrl} adapt weights on test inputs or unlabeled test sets. We freeze weights and address prefix reuse, continuous batching, counter-based RNG~\cite{salmon2011parallel}, and streaming controls in Section~\ref{sec:parallel-exec}.

\section{Staged Conditional Resampling}
\label{sec:unified-target}

Given prompt $y$, a frozen base model draws a complete response $X \sim \pbase(\cdot \mid y)$ with terminal reward $r(X) \in \R$. We omit $y$ below, using uppercase for random variables and lowercase for realizations. Let $D$ be correct responses ($D^c$ its complement), $Q(D)$ the pass rate of $Q$, and standard $\KL, \TV$ (Appendix Table~\ref{tab:notation}).

\begin{figure*}[t]
\centering
\includegraphics[width=\textwidth]{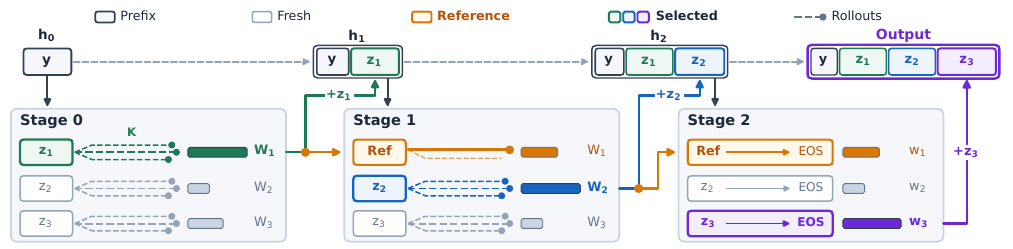}
\caption{Three-stage example of \AlgoEN{} ($S=M=3$). The top strip tracks prompt $y$ (empty response prefix $h_0=\varnothing$), committed prefixes $h_1, h_2$, and Output. Left boxes are candidate blocks, dashed tracks are lookahead rollouts (solid amber for the retained suffix), and bars show group mean weights $W_m$ (terminal weights $w_m=w(X_{m1})$ in Stage~2). Stage~0 selects the green branch ($+z_1$, committed into $h_1$) and retains its full response (amber arrow); Stage~1 keeps the reference alongside 2 fresh blocks, selects blue ($+z_2$, into $h_2$), and updates the reference; Stage~2 completes suffixes to EOS and selects purple ($+z_3$) as Output ($K>1$ adds $K-1$ rollouts to an unfinished reference group).}
\label{ex:sir-walkthrough}
\end{figure*}

\subsection{Target Distribution}
\label{sec:kl-target}
\label{sec:reward-design}

Maximizing expected reward alone over a finite space collapses onto one output and amplifies score noise. With KL regularization coefficient $\lambda > 0$, the regularized objective is:
\begin{equation}
  \max_{P\ll\pbase}\ \Bigl\{\E_P[r(X)] - \lambda\KL(P\Vert\pbase)\Bigr\}.
  \label{eq:kl-objective}
\end{equation}
For finite-support $\pbase$ and real-valued $r$, \eqref{eq:kl-objective} has unique maximizer $\target$~\cite{rafailov2023dpo} (Appendix~\ref{app:target-rl}):
\begin{equation}
  \target(x)
  = \frac{\pbase(x)\,e^{r(x)/\lambda}}{\E_{\pbase}\bigl[e^{r(X)/\lambda}\bigr]}
  = \frac{\pbase(x)\,w(x)}{\E_{\pbase}[w]},
  \label{eq:kl-closed-form}
\end{equation}
where $w(x) := e^{r(x)/\lambda} > 0$ is the terminal weight (written $w$). Equation~\eqref{eq:kl-closed-form} preserves base likelihood while shifting probability toward higher-reward responses, with smaller $\lambda$ sharpening concentration; RL updates parameters to approach $\target$, whereas inference sampling approaches the same target with frozen weights.

For binary verifier $r(x)=\ind_D(x)$ ($p=\pbase(D)$), \eqref{eq:kl-closed-form} gives
\begin{equation}
  \target(D) = \frac{e^{1/\lambda}p}{1-p+e^{1/\lambda}p},
  \label{eq:verifier-pass}
\end{equation}
pushing $\target(D)\!\to\! 1$ as $\lambda\!\to\! 0$ whenever $p>0$. For a general reward $r$ ($0<\pbase(D)<1$), $\target$ improves accuracy over the base model \textbf{if and only if correct responses have strictly higher mean terminal weight than incorrect ones within the same problem}, $\E_{\pbase}[w\mid D] > \E_{\pbase}[w\mid D^c]$ (Appendix~\ref{app:target-rl}, Eq.~\eqref{eq:pass-rate-criterion}).

Rewards come from external verifiers, reward models (Appendix Table~\ref{tab:exp-models}), or \textbf{model-internal scores} (Appendix~\ref{app:reward-logits}):
\begin{itemize}[itemsep=0pt, topsep=1pt]
  \item \textbf{Self-Certainty~\cite{kang2025selfcertainty}:} mean token-level prediction concentration computed directly from decoding logits at negligible extra cost.
  \item \textbf{Consilience~\cite{kong2026consilience}:} certainty shift between closing and opening windows without an external scorer, useful on long chains.
  \item \textbf{Majority Vote~\cite{wang2023selfconsistency}:} final-answer agreement across base samples when answers are extractable.
  \item \textbf{Power distribution:} $r(x)=\log\pbase(x)$ yields $\target(x)\propto\pbase(x)^\alpha$ ($\alpha=1+1/\lambda$), subsuming power sampling~\cite{karan2025reasoning} (Appendix~\ref{sec:power-four-answers}).
\end{itemize}

\subsection{Block Selection}
\label{sec:blockwise-weighting}

Single-stage importance resampling (Global SIR) draws $M$ complete responses and samples proportionally to $w(X_m)$, but cannot prune weak prefixes early. To select prefixes from terminal scores, write $x = (h, z, c)$ with committed prefix $h$ ($\varnothing$ initially), candidate block $z$, and post-block completion $c$. Applying Proposition~2 of \citet{li2026ets} blockwise gives the next-block target under $\target$:
\begin{theorem}[Conditional Target of Candidate Blocks]
\label{thm:conditional-block}
Suppose $\E_{\pbase}[w] < \infty$. Fix committed prefix $h$ in the support of $\pbase$, and let $z$ follow a prefix stopping rule (termination depends only on generated tokens). With base continuation $C \sim \pbase(\cdot \mid h, z)$ ($C = \varnothing$ if $z$ ends with EOS), define the \textbf{exact conditional weight}
\begin{equation}
  \CondWeight(h,z) := \E_{C\sim\pbase(\cdot\mid h,z)}\bigl[w(h,z,C)\bigr].
  \label{eq:conditional-weight}
\end{equation}
Then under $\target$, the exact next-block probability given $h$ is
\begin{equation}
  \keyeq{
    \target(z\mid h)
    = \frac{\pbase(z\mid h)\,\CondWeight(h,z)}
           {\sum_{z'}\pbase(z'\mid h)\,\CondWeight(h,z')}.
  }
  \label{eq:target-transition}
\end{equation}
\end{theorem}
\proofref{proof:conditional-block}{Proof in Appendix~\ref*{app:sir-proofs}}

By Theorem~\ref{thm:conditional-block}, terminal scores directly determine prefix weights: \textbf{a candidate block's ideal weight is the mean terminal weight of base-model completions extending it.} In code synthesis or mathematical derivation, rolling out distinct early prefixes to completion and scoring the full outputs directly compares their expected terminal quality without training a value model.

\begin{algorithm}[t]
\caption{\AlgoEN{}}
\label{alg:naive-sir}
\footnotesize
\begin{algorithmic}[1]
  \REQUIRE Base policy $\pbase$, weight $w(x)=e^{r(x)/\lambda}$, stages $S\ge 1$, candidates $M\ge 1$, rollouts $K\ge 1$
  \STATE Initialize $h\leftarrow\varnothing$, reference trajectory $x_{\mathrm{ref}}\leftarrow\varnothing$.
  \FOR{$s=0,\ldots,S-1$}
    \STATE Set block boundary (final stage generates to EOS).
    \STATE If $x_{\mathrm{ref}}\neq\varnothing$, split its suffix after $h$ into $(Z_1, C_{11})$ (if already terminated or final stage, $C_{11}=\varnothing$).
    \STATE Draw $Z_2,\ldots,Z_M\stackrel{\text{i.i.d.}}{\sim}\pbase(\cdot\mid h)$ (all $M$ blocks at $s=0$).
    \STATE Complete each unfinished $Z_m$ to $K$ rollouts under $\pbase(\cdot\mid h, Z_m)$ ($K-1$ new for $m=1$ if $x_{\mathrm{ref}}\neq\varnothing$); use an empty completion if terminated, forming $X_{mk}$.
    \STATE Sample group $m^\star \propto W_m$ via \eqref{eq:mc-weight-est}, then $k^\star \propto w(X_{m^\star k})$.
    \STATE Update $x_{\mathrm{ref}}\leftarrow X_{m^\star k^\star}$ and $h\leftarrow (h, Z_{m^\star})$.
    \IF{$h$ has terminated}
      \RETURN $h$
    \ENDIF
  \ENDFOR
  \RETURN $h$
\end{algorithmic}
\end{algorithm}

\textbf{Reference trajectory retention.} Evaluating candidate prefixes already produces scored complete responses; discarding them after committing a prefix often requires many retries to recover similar continuation quality. Keeping one complete response from the chosen group as $x_{\mathrm{ref}}$ allows the next stage to explore fresh suffixes while keeping that already-verified solution in contention.

In Figure~\ref{ex:sir-walkthrough}, Stage~0 scores 3 fresh blocks via lookahead rollouts, commits green $z_1$ into $h_1$, and carries its full response forward (amber). Stage~1 pairs that reference with 2 fresh blocks, commits blue $z_2$ into $h_2$, and updates the reference; Stage~2 completes suffixes to EOS and selects purple $z_3$.

\begin{table*}[t]
\centering
\caption{Inference-time samplers for $\target$ ($w_{\max}:=\sup w$; proposals $M_{\mathrm{rej}}$, MH steps $T_{\mathrm{MH}}$, scorer log-error $\delta_{\mathrm{val}}$; bounds follow from the cited propositions, for fixed-target base MH and uncorrected value guidance; full rates in App.~Table~\ref{tab:sampler-full-rates}; proofs in App.~\ref{sec:alt-sampler-proofs}).}
\label{tab:sampler-theory-compare}
\renewcommand{\arraystretch}{1.04}
\setlength{\tabcolsep}{3.0pt}
\scriptsize
\begin{tabularx}{\textwidth}{@{}
  >{\raggedright\arraybackslash}p{4.45cm}
  >{\centering\arraybackslash}p{0.82cm}
  >{\centering\arraybackslash}p{1.15cm}
  >{\centering\arraybackslash}p{1.26cm}
  >{\centering\arraybackslash}p{1.82cm}
  >{\centering\arraybackslash}p{1.28cm}
  >{\raggedright\arraybackslash}X@{}}
\toprule
\textbf{Method (Source; App.~Prop.)} & \textbf{Train} & \textbf{Needs $w_{\max}$} & \textbf{Multi-Stage} & \textbf{Within-Stage Parallelism} & \textbf{Reuses Answer} & \textbf{TV Bound} \\
\midrule
Global SIR~\cite{rubin1987sir,agapiou2017importance} (App.~Prop.~\ref{prop:alt-gsir}) & No & No & No & Yes & No & $O(1/M)$ \\
Rejection sampling (App.~Prop.~\ref{prop:alt-rej}) & No & \textbf{Yes} & No & Yes & No & $e^{-\Omega(M_{\mathrm{rej}})}$ \\
Suffix MH~\cite{faria2024quest,karan2025reasoning} (App.~Prop.~\ref{prop:alt-mh}) & No & No & Yes & \textbf{No} & Yes & $e^{-\Omega(T_{\mathrm{MH}})}$ \\
Uncorrected value-guided (App.~Prop.~\ref{prop:alt-val}) & \textbf{Yes} & No & Yes & Yes & No & $(S-1)\tanh(\delta_{\mathrm{val}}/2)+O(S/M)$ \\
Reference-free ETS~\cite{li2026ets} (App.~Prop.~\ref{prop:alt-noref}) & No & No & Yes & Yes & No & $O\bigl(\tfrac{1}{M}\sqrt{1+(S-1)/K}\bigr)$ \\
\rowcolor{softgreen}
\textbf{\AlgoEN{} (Ours, Thm.~\ref{thm:csir-main})} & \textbf{No} & \textbf{No} & \textbf{Yes} & \textbf{Yes} & \textbf{Yes} & \textbf{$O(1/M)$ ($\forall S$, $\le$ Global SIR)} \\
\bottomrule
\end{tabularx}
\end{table*}

Algorithm~\ref{alg:naive-sir} uses width $M$, max stages $S$, and $K$ rollouts per unfinished block, forming $X_{mk}=(h,Z_m,C_{mk})$ with mean weight
\begin{equation}
  W_m \!:=\! \tfrac{1}{k_m}\!\sum_{k=1}^{k_m}\! w(X_{mk}),\;
  k_m \!=\! \begin{cases}
    K, & \text{\scriptsize $Z_m$ unfinished},\\[-2pt]
    1, & \text{\scriptsize $Z_m$ terminated}.
  \end{cases}
  \label{eq:mc-weight-est}
\end{equation}
Each stage samples group $m^\star \propto W_m$ and then a reference trajectory $k^\star \propto w(X_{m^\star k})$ within it (equivalently sampling across the pool proportionally to $w(X_{mk})/k_m$), returning once $h$ terminates or $S$ stages complete.

\section{Convergence Analysis}
\label{sec:staged-sir}

We now analyze the finite-sample error of Algorithm~\ref{alg:naive-sir} and compare it with alternative samplers for $\target$ (Table~\ref{tab:sampler-theory-compare}).

\subsection{Finite-Sample Guarantees}
\label{sec:sir-uniform}

\begin{theorem}[Unified Finite-Sample Error Bound]
\label{thm:csir-main}
Let $Q_s$ be the law of $x_{\mathrm{ref}}$ after stage~$s$ of Algorithm~\ref{alg:naive-sir} (terminated paths stay fixed). Fix $S\ge 1$, $\lambda>0$, and reward $r$ with $\Delta_r:=\sup r-\inf r<\infty$ on $\operatorname{supp}(\pbase)$, $w_{\min}:=e^{\inf r/\lambda}$, $u:=e^{\Delta_r/\lambda}$. Stage~$0$ draws $M\ge 2$ blocks ($Z^{(0)}\sim\pbase(\cdot\mid\varnothing)$) with $K\ge 1$ rollouts per unfinished block under (i) schedules using committed prefixes and unselected-group symmetric summaries, (ii) prefix-determined block boundaries, and (iii) a common completion rule:
\begin{equation}
  {\setlength{\fboxsep}{1.2pt}\boxed{
    \begin{aligned}
      &\max_{0\le s<S}\TV(Q_s,\target)
      \le \tfrac{1}{2M}\sqrt{\tfrac{u}{w_{\min}\E_{\pbase}[w]}}\\
      &\;\times\Bigl(\Var_{\pbase}(\CondWeight(\varnothing,Z^{(0)}))\\[-2pt]
      &\qquad+\tfrac{1}{K}\E_{\pbase}[\Var_{\pbase}(w\mid Z^{(0)})]\Bigr)^{\!1/2}
      \le \tfrac{u-\sqrt u}{2M}.
    \end{aligned}
  }}
  \label{eq:csir-main-bound}
\end{equation}
\end{theorem}
\proofref{proof:csir-main}{Proof and binary-verifier bound in Appendix~\ref*{app:sir-proofs}}

\subsection{The Role of the Reference Trajectory}
\label{sec:sir-mechanism}

\textbf{Reference retention preserves the conditional target.} If the current response follows $\target$, resampling suffixes after the committed prefix while keeping it in the pool preserves $\target$ (Appendix Proposition~\ref{prop:csir-refresh}), preventing bias accumulation and making error non-increasing across stages under prefix-determined schedules. Compared with single-shot Global SIR (Table~\ref{tab:sampler-theory-compare}), \AlgoEN{} shrinks the suffix-variance term in \eqref{eq:csir-main-bound} by $1/K$ and refines suffixes with prefix KV reuse; other baselines require $w_{\max}$, serial chains, training, or incur $S$-growing error (Appendices~\ref{sec:sampler-comparison}, \ref{sec:alt-sampler-proofs}).

\textbf{Budget parameters.} Larger $M$ shrinks $O(1/M)$; larger $K$ refines block weights; larger $S$ revises later segments. Since completions dominate cost, wider $M$ is more effective (Appendix~\ref{sec:sir-general-propagation}), so main runs set $K=1$.

\section{Streaming Inference}
\label{sec:parallel-exec}

\subsection{Prefix Reuse}
\label{sec:exec-equiv}

As prefixes grow across stages, candidates share an increasingly long common prefix. Engines such as vLLM and SGLang reuse its KV cache~\cite{kwon2023pagedattention,zheng2024sglang}, avoiding redundant prefix passes while using continuous batching~\cite{yu2022orca} and incremental suffix scoring (Appendix Eq.~\eqref{eq:incremental-scoring}).

Two rules keep parallel execution output-consistent with serial runs: bind each candidate to an independent counter-based RNG stream~\cite{salmon2011parallel} by logical ID, and reduce weights in fixed logical index order, yielding identical outputs up to floating-point rounding (Appendix~\ref{sec:exec-equiv-proof}, Eq.~\eqref{eq:exec-equiv}). In controlled serving benchmarks (Qwen3-1.7B, MATH-500; Appendix~\ref{sec:sys-metrics}), reusing a 2,048-token prefix ($M=8$) gives a $4.29\times$ single-request speedup, while batching, prefix reuse, and pipelining yield a $3.31\times$ end-to-end speedup (68.5\% fewer prefill tokens) with identical outputs; wall-clock gains depend on inference memory bandwidth.

\begin{table*}[t]
\centering
\caption{Accuracy/pass rate (\%) and forward-token cost on Qwen3-1.7B/8B (off mode, thinking off; 5 benchmarks, 2,281 problems).}
\label{tab:main-exp1}
\renewcommand{\arraystretch}{0.98}
\setlength{\tabcolsep}{2.4pt}
\scriptsize
\begin{tabularx}{\textwidth}{@{}
  >{\raggedright\arraybackslash}p{4.65cm}
  *{5}{>{\centering\arraybackslash}X}
  >{\centering\arraybackslash}p{0.86cm}
  >{\centering\arraybackslash}p{0.90cm}
  >{\centering\arraybackslash}p{0.96cm}
  >{\centering\arraybackslash}p{0.84cm}@{}}
\toprule
\textbf{Method and Proxy Reward} & \shortstack{\textbf{Human}\\\textbf{Eval+}} & \shortstack{\textbf{LiveCode}\\\textbf{Bench}} & \shortstack{\textbf{GPQA-}\\\textbf{Diamond}} & \shortstack{\textbf{MATH-}\\\textbf{500}} & \textbf{GSM8K} & \shortstack{\textbf{5-Bench}\\\textbf{Avg}} & \shortstack{\textbf{Total}\\\textbf{Solved}} & \shortstack{\textbf{Fwd Tok.}\\\textbf{/ Prob.}} & \shortstack{\textbf{Fwd}\\\textbf{Mult.}} \\
\midrule
\multicolumn{10}{@{}l}{\textbf{(a) Qwen3-1.7B (off mode, 2,281 problems)}} \\
Base single sample & 51.22 & 13.00 & 32.32 & 74.60 & 80.44 & 50.32 & 1,595 & 649 & \(1.00\times\) \\
Beam Search (width=4) & \textbf{57.93} & 13.00 & 20.20 & 71.20 & 73.46 & 47.16 & 1,473 & 2,719 & \(4.19\times\) \\
Suffix MH (\(\alpha=4\)) & 53.05 & 14.00 & 25.25 & 72.80 & 80.44 & 49.11 & 1,576 & 10,746 & \(16.57\times\) \\
Best-of-8 (Self-Certainty) & 54.27 & 14.00 & 34.34 & 76.00 & 83.09 & 52.34 & 1,647 & 4,489 & \(6.92\times\) \\
\AlgoEN{} ($M=4, S=2$, Self-Cert.) & 54.27 & 12.00 & \textbf{35.86} & 76.00 & 82.79 & 52.18 & 1,644 & 2,544 & \(3.92\times\) \\
\rowcolor{softgreen}
\AlgoEN{} ($M=8, S=4$, Self-Cert.) & 54.88 & \textbf{15.00} & \textbf{35.86} & \textbf{77.20} & \textbf{83.40} & \textbf{53.27} & \textbf{1,662} & 5,215 & \(8.04\times\) \\
\midrule
\multicolumn{10}{@{}l}{\textbf{(b) Qwen3-8B (off mode, 2,281 problems)}} \\
Base single sample & \textbf{79.88} & \textbf{30.00} & 51.52 & 83.40 & 93.63 & 67.68 & 1,915 & 666 & \(1.00\times\) \\
Beam Search (width=4) & 68.29 & 27.00 & 46.46 & 84.60 & 84.38 & 62.15 & 1,767 & 2,657 & \(3.99\times\) \\
Suffix MH (\(\alpha=4\)) & 78.66 & 29.00 & 46.97 & 84.00 & 94.24 & 66.57 & 1,914 & 11,422 & \(17.15\times\) \\
Best-of-8 (Self-Certainty) & 78.05 & \textbf{30.00} & \textbf{53.03} & 86.60 & 94.09 & \textbf{68.35} & 1,937 & 4,690 & \(7.04\times\) \\
\AlgoEN{} ($M=4, S=2$, Self-Cert.) & \textbf{79.88} & 27.00 & \textbf{53.03} & 87.40 & 93.93 & 68.25 & 1,939 & 2,645 & \(3.97\times\) \\
\rowcolor{softgreen}
\AlgoEN{} ($M=8, S=4$, Self-Cert.) & 77.44 & 25.00 & 52.53 & \textbf{89.60} & \textbf{94.39} & 67.79 & \textbf{1,949} & 5,457 & \(8.19\times\) \\
\bottomrule
\end{tabularx}
\end{table*}

\begin{figure*}[t]
  \centering
  \includegraphics[width=\textwidth]{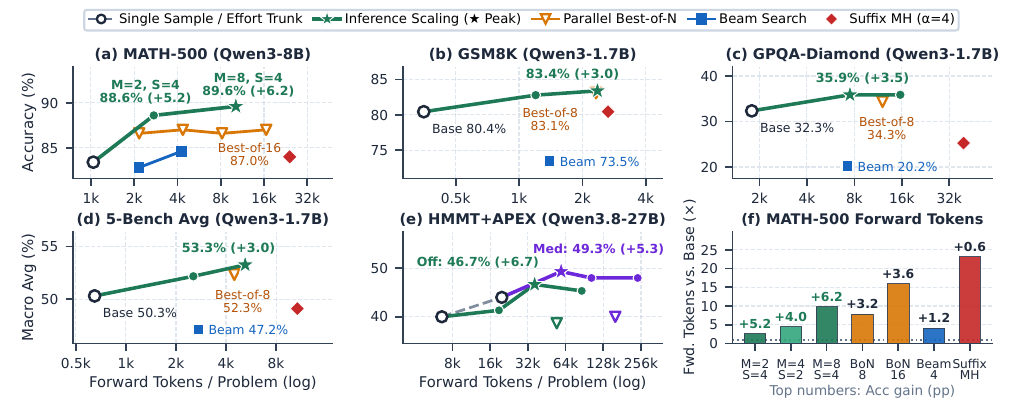}
  \caption{Accuracy vs.\ compute budget across methods. (a)--(d) Accuracy vs.\ forward tokens per problem on MATH-500, GSM8K, GPQA-Diamond, and 5-benchmark average. (e) Combining thinking effort with \AlgoEN{} on Qwen3.8-27B (HMMT+APEX). (f) Forward-token multiplier vs.\ base and accuracy gain on MATH-500 (Qwen3-8B).}
  \label{fig:exp-pareto-overhead}
\end{figure*}

\subsection{Early Stopping and Soft Capping}
\label{sec:prod-streaming}

In parallel generation, a few stragglers can force the whole stage to wait, while hard arrival-order cutoff biases toward short answers. Under default $K=1$, streaming deployment uses two controls (Appendix~\ref{sec:prod-params-exp}): (1)~\textbf{inter-stage early stopping} returns when scores are nearly uniform or the editable suffix is short; (2)~\textbf{intra-stage soft capping} waits for enough natural completions, aborts abnormally long stragglers, and prefers naturally finished ones.

The single-pool filtering shift equals the selection probability of aborted stragglers (Appendix~\ref{sec:deployment-proof}, Eqs.~\eqref{eq:softcap-tv}, \eqref{eq:deployment-tv}). On MATH-500 offline replay (Qwen3-8B, $M=8$), default soft capping cuts P95 pool critical-path length by $31.5\%$ with only $2.3\%$ filtered probability (mean TV shift $0.023$); in online HMMT+APEX serving runs (Qwen4-35B-A3B, low effort, $M=8$), both controls deliver a $1.78\times$ batch speedup while preserving accuracy, and relaxing the cap accommodates ultra-long derivations (Appendix Table~\ref{tab:softcap-full-exp}).

\section{Experiments}
\label{sec:experiments}

We evaluate open models (1.5B--35B; Qwen2.5/3/3.8/4, DeepSeek-R1-Distill, Llama-3.1-Tulu-3, dense and MoE) in vLLM on 7 benchmarks (HumanEval+, LiveCodeBench, \mbox{GPQA-Diamond}, \mbox{MATH-500}, GSM8K, AIME 2024+2025, HMMT+APEX 2025+2026; HLE-Verified base reference) with $K=1$ and $\mathrm{pass@1}$. Because wall-clock latency depends on memory bandwidth, we report mean forward tokens relative to $1\times$ base decoding plus external scorer runtimes (Appendix~\ref{app:extra-exp}).

\subsection{Computational Efficiency}
\label{sec:exp-setup}

\begin{figure*}[t]
  \centering
  \includegraphics[width=\textwidth]{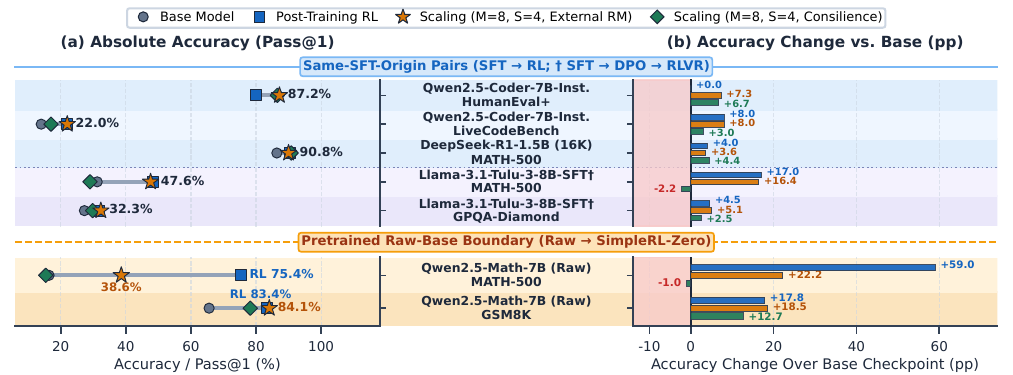}
  \caption{Comparisons from matched checkpoints. (a) Base, RL, and \AlgoEN{} accuracy (top: direct SFT$\to$RL and SFT$\to$DPO$\to$RLVR ($\dagger$); bottom: direct Raw$\to$SimpleRL-Zero). (b) Gain over base for RL, external RM \AlgoEN{}, and Consilience \AlgoEN{}.}
  \label{fig:exp-rl-comparison}
\end{figure*}

Table~\ref{tab:main-exp1} and Figure~\ref{fig:exp-pareto-overhead} compare Qwen3-1.7B and Qwen3-8B (off mode) on five benchmarks (Appendix~\ref{sec:exp-five-bench}):
\begin{itemize}[itemsep=0pt, topsep=1pt]
  \item \textbf{Early pruning lowers forward-token cost (Figure~\ref{fig:exp-pareto-overhead}):} On \mbox{MATH-500} (Qwen3-8B), $M=2, S=4$ reaches \textbf{88.60\%} at $2.63\times$ vs.\ \mbox{Best-of-16} (87.00\% at $15.92\times$). Early pruning focuses rollouts behind promising prefixes; \mbox{Best-of-$N$} samples from scratch, Suffix MH edits serially ($23.19\times$), and Beam Search collapses onto low-diversity continuations, trailing base on the 5-benchmark average (Table~\ref{tab:main-exp1}; Appendix Table~\ref{tab:exp5-pareto}).
  \item \textbf{Matching the internal signal to task structure improves code pass rates:} On Qwen3-8B coding tasks, boilerplate syntax inflates token-level confidence across both passing and failing programs, whereas switching to Consilience tracks closing-vs.-opening confidence shifts and lifts HumanEval+ to \textbf{81.10\%} (Appendix Table~\ref{tab:exp1-five-bench}; Section~\ref{sec:exp-reward-main}).
  \item \textbf{Consistent total-solved gains across model scales (Table~\ref{tab:main-exp1}):} On Qwen3-1.7B, $M=8, S=4$ leads both five-benchmark average and total solved (1,662 vs.\ 1,595 base); on Qwen3-8B it solves the most problems overall (1,949 vs.\ 1,937 for \mbox{Best-of-8}), while macro-average reflects equal weighting across unequal benchmark sizes.
\end{itemize}

\subsection{Comparisons Using the Same Initial Checkpoint}
\label{sec:exp-same-ckpt}

Starting from matched checkpoints, one can train with RL or freeze weights and resample per query. Figure~\ref{fig:exp-rl-comparison} compares two direct SFT$\to$RL pairs, one SFT$\to$DPO$\to$RLVR pair (T\"ulu~3), and one direct Raw$\to$SimpleRL-Zero pair (Appendix~\ref{sec:exp-vs-rl}):
\begin{enumerate}[itemsep=0.5pt, topsep=1.5pt]
  \item \textbf{Reweighting matches RL under ample SFT coverage:} On DeepSeek-R1-Distill-Qwen-1.5B (\mbox{MATH-500}), frozen-weight Consilience resampling solves \textbf{454} problems (90.80\%), matching GRPO-trained DeepScaleR-1.5B-Preview (452) at roughly $+20$ problems over the shared base (432); Qwen2.5-Coder-7B-Instruct with an external RM similarly matches or exceeds both AceCoder models (Appendix Table~\ref{tab:exp-models}). Strong SFT checkpoints already place substantial probability mass on valid trajectories, so inference reweighting directly recovers nearly the same gain RL amortizes into weights; on short coding outputs with an external RM, \mbox{Best-of-8} nears multi-stage search because short traces offer fewer sequential branch points.
\begin{figure*}[t]
  \centering
  \includegraphics[width=\textwidth]{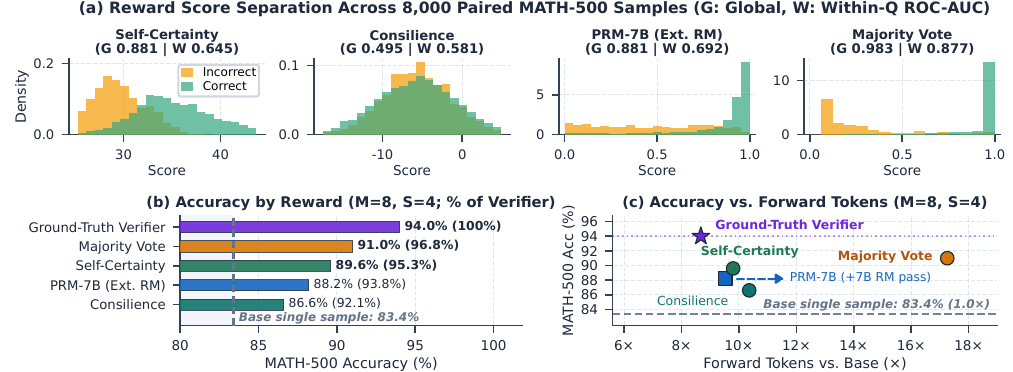}
  \caption{Discrimination, accuracy, and forward-token cost across rewards on \mbox{MATH-500} (Qwen3-8B). (a) Score distributions over 8,000 trajectories with global (G) and within-problem (W) ROC-AUC. (b) Accuracy by reward ($M=8,S=4$) vs.\ ground-truth verifier. (c) Accuracy vs.\ forward-token multiplier over $1\times$ base (Qwen2.5-Math-PRM-7B [PRM-7B] adds a 7B pass).}
  \label{fig:exp-reward-ceiling}
\end{figure*}
  \item \textbf{External scorers recover gains under weak internal calibration:} On Llama-3.1-Tulu-3-8B-SFT, internal scores yield little gain; switching to Skywork-Reward-V2-Qwen3-8B restores a positive weight gap, lifting \mbox{MATH-500} (47.60\%) close to the DPO+RLVR checkpoint (48.20\%) and \mbox{GPQA-Diamond} (32.32\%) above it (31.82\%), confirming Section~\ref{sec:kl-target}'s criterion directly.
  \item \textbf{Complementarity with RL across base coverage regimes:} On raw pretrained Qwen2.5-Math-7B (Raw), external-RM resampling matches direct SimpleRL-Zero on GSM8K (84.08\% vs.\ 83.40\% from 65.58\% base) and more than doubles \mbox{MATH-500} accuracy without weight updates (16.40\% to 38.60\%, $+22.20$~pp), while direct RL reshapes sparse initial support to 75.40\%. Resampling amplifies existing support without training, complementing weight updates under sparse coverage.
\end{enumerate}

\subsection{Results Across Reasoning Budgets}
\label{sec:exp-budgets}

On competition math (AIME 2024+2025, HMMT+APEX 2025+2026) and \mbox{GPQA-Diamond}, scale, thinking effort, and decoding sampling temperature $T$ show three clear patterns (Figure~\ref{fig:exp-multidomain-radar}(b); Appendix~\ref{sec:exp-frontier}, Table~\ref{tab:exp78-temp-len}):
\begin{enumerate}[itemsep=0.5pt, topsep=1pt]
  \item \textbf{Cross-scale gains track base coverage headroom:} On AIME (medium (8K), 1.7B--30B), gains reflect the headroom between single-sample accuracy and multi-sample coverage across both small dense models (Qwen3-1.7B) and strong MoE bases (Qwen3-30B-A3B reaching \textbf{70.00\%}). Under verifier-free proxies, moderate staging ($M=4, S=2$) balances exploration and proxy variance, leading on Qwen3-14B (\textbf{65.00\%}).
  \item \textbf{Thinking effort and staged search combine productively (Figure~\ref{fig:exp-multidomain-radar}(b)):} Higher thinking effort deepens single-trace derivations, while staged search prunes early wrong turns before spending the full budget, lifting Qwen4-35B-A3B to \textbf{95.00\%} on low-effort AIME; on ultra-long high-effort HMMT+APEX, moderate staging ($M=4, S=2$) achieves the peak accuracy (\textbf{46.67\%}) at lower compute.
  \item \textbf{Higher sampling temperature broadens pool diversity:} Raising $T$ from $0.70$ to $1.20$ on \mbox{GPQA-Diamond} (Qwen3-8B) adds token noise and lowers base accuracy (51.52\% to 48.48\%), yet broadens proposal diversity so rare valid paths enter the candidate pool, lifting \AlgoEN{} from 52.53\% to \textbf{56.57\%}.
\end{enumerate}

\subsection{Choice of Reward Signal}
\label{sec:exp-reward-main}

Without verifiers, Figure~\ref{fig:exp-reward-ceiling} shows three reward properties on \mbox{MATH-500} (Qwen3-8B, $M=8, S=4$; Appendix~\ref{sec:exp-reward-ceiling}):
\begin{itemize}[itemsep=0.5pt, topsep=1pt]
  \item \textbf{Within-prompt normalization makes within-problem AUC decisive (Figure~\ref{fig:exp-reward-ceiling}(a)):} Consilience has global ROC-AUC 0.495 yet lifts accuracy from 83.40\% to 86.60\%. Because weights normalize within each prompt, cross-problem offsets cancel; only within-problem separation (ROC-AUC 0.581) governs selection.
  \item \textbf{Exponential reweighting depends on score margins as well as rank (Figure~\ref{fig:exp-reward-ceiling}(b)):} PRM-7B leads Self-Certainty in within-problem ROC-AUC (0.692 vs.\ 0.645) yet solves 7 fewer problems (441 vs.\ \textbf{448}). ROC-AUC captures rank order only, whereas exponential resampling also depends on score margins between correct and wrong candidates.
  \item \textbf{Logit reuse eliminates external scorer overhead (Figure~\ref{fig:exp-reward-ceiling}(c)):} Reusing decoding logits avoids an extra scorer pass, cutting matched 500-problem batch runtime from 120.2~min (PRM-7B) to 68.6~min (Self-Certainty). Majority Vote reaches 91.00\% but needs extra consensus rollouts ($1.76\times$ tokens) and extractable answers.
\end{itemize}

\textbf{Dynamic early stopping focuses multi-stage compute on harder prompts.} Only \textbf{107/500} \mbox{MATH-500} problems enter stages past Stage~0, yet they yield \textbf{9 of 10} net extra solved problems over $M=8, S=1$ (Appendix Figure~\ref{fig:exp-causal-subjects}). Routine prompts reach low score dispersion in Stage~0 and exit immediately, focusing multi-stage rollouts on harder, divergent prompts where mid-generation revision helps most.

\textbf{Consilience filters repetitive backtracking and shortens long chains.} On DeepSeek-R1-Distill-Qwen-1.5B (16K-token limit), Consilience raises \mbox{MATH-500} accuracy (86.40\% to 90.80\%) while lowering mean final length (Appendix~\ref{sec:exp-deep-analysis}). Stalled traces often loop through repetitive backtracking, whereas Consilience favors cleanly converging closing confidence without length penalties. Practically, Self-Certainty fits routine tasks, Consilience suits long chains, and Majority Vote suits offline runs.

\section{Conclusion}
\label{sec:conclusion}

Both RL and inference-time sampling leverage multi-sample feedback: RL amortizes sampling cost into weights for frequent workloads, whereas \AlgoEN{} keeps weights frozen and applies that feedback directly to the current problem, enabling per-query compute and reward switching.

Even with terminal-only rewards, base-model lookahead completions enable mid-generation prefix selection. Retaining one scored reference trajectory reuses prior solutions and yields a uniform $O(1/M)$ total-variation bound independent of stage count. Combined with shared-prefix KV reuse and soft capping, the method delivers clear accuracy gains at moderate compute across tasks, model families, and scales, matching post-training RL from matched SFT checkpoints without weight updates.

\textbf{Scope and future work.} As a frozen-weight resampling framework, \AlgoEN{} naturally complements post-training: it excels whenever the base model assigns non-negligible support to valid solutions and the reward aligns with task quality, and pairs with parameter updates when initial coverage is sparse. Extending staged conditional resampling to open-ended generation, multi-turn tool use, and adaptive multi-criteria rewards offers promising directions for future work.

\section*{Impact Statement}
This paper advances the theoretical analysis and algorithmic design of test-time compute allocation for large language models. By improving complex reasoning accuracy without parameter updates or auxiliary value-model training, the proposed framework lowers post-training resource barriers and improves inference compute efficiency. Beyond standard considerations associated with improving general language-model reasoning, we do not identify specific additional societal or ethical risks requiring special discussion.

\bibliography{references}

@article{chen2021evaluating,
  author = {M. Chen and J. Tworek and H. Jun and others},
  title = {{Evaluating Large Language Models Trained on Code}},
  journal = {arXiv preprint arXiv:2107.03374},
  year = {2021},
  url = {https://arxiv.org/abs/2107.03374},
}

@article{williams1992reinforce,
  author = {R. J. Williams},
  title = {{Simple statistical gradient-following algorithms for connectionist reinforcement learning}},
  journal = {Machine Learning},
  volume = {8},
  pages = {229--256},
  year = {1992},
  url = {https://doi.org/10.1007/BF00992696},
}

@inproceedings{snell2025scaling,
  author = {C. Snell and J. Lee and K. Xu and A. Kumar},
  title = {{Scaling LLM Test-Time Compute Optimally Can Be More Effective Than Scaling Parameters for Reasoning}},
  booktitle = {International Conference on Learning Representations (ICLR)},
  year = {2025},
  url = {https://proceedings.iclr.cc/paper_files/paper/2025/hash/1b623663fd9b874366f3ce019fdfdd44-Abstract-Conference.html},
}

@inproceedings{rafailov2023dpo,
  author = {R. Rafailov and A. Sharma and E. Mitchell and S. Ermon and C. D. Manning and C. Finn},
  title = {{Direct Preference Optimization: Your Language Model is Secretly a Reward Model}},
  booktitle = {Advances in Neural Information Processing Systems (NeurIPS), 36},
  year = {2023},
  url = {https://arxiv.org/abs/2305.18290},
}

@article{cobbe2021verifiers,
  author = {K. Cobbe and V. Kosaraju and M. Bavarian and others},
  title = {{Training Verifiers to Solve Math Word Problems}},
  journal = {arXiv preprint arXiv:2110.14168},
  year = {2021},
  url = {https://arxiv.org/abs/2110.14168},
}

@inproceedings{kang2025selfcertainty,
  author = {Z. Kang and X. Zhao and D. Song},
  title = {{Scalable Best-of-N Selection for Large Language Models via Self-Certainty}},
  booktitle = {Advances in Neural Information Processing Systems (NeurIPS), 38},
  year = {2025},
  url = {https://arxiv.org/abs/2502.18581},
}

@article{kong2026consilience,
  author = {L. Kong and L. Hui and H. Mao and J. Huan},
  title = {{Consilience for Verifier-Free Test-Time Scaling}},
  journal = {arXiv preprint arXiv:2608.09898},
  year = {2026},
  url = {https://arxiv.org/abs/2608.09898},
}

@article{karan2025reasoning,
  author = {A. Karan and Y. Du},
  title = {{Reasoning with Sampling: Your Base Model is Smarter Than You Think}},
  journal = {arXiv preprint arXiv:2510.14901},
  year = {2025},
  url = {https://arxiv.org/abs/2510.14901},
}

@article{bengio2003language,
  author = {Y. Bengio and R. Ducharme and P. Vincent and C. Jauvin},
  title = {{A Neural Probabilistic Language Model}},
  journal = {Journal of Machine Learning Research},
  volume = {3},
  pages = {1137--1155},
  year = {2003},
  url = {https://www.jmlr.org/papers/v3/bengio03a.html},
}

@inproceedings{zhao2024twisted,
  author = {S. Zhao and R. Brekelmans and A. Makhzani and R. B. Grosse},
  title = {{Probabilistic Inference in Language Models via Twisted Sequential Monte Carlo}},
  booktitle = {Proceedings of the 41st International Conference on Machine Learning (ICML), PMLR 235},
  pages = {60704--60748},
  year = {2024},
  url = {https://proceedings.mlr.press/v235/zhao24c.html},
}

@article{rubin1987sir,
  author = {D. B. Rubin},
  title = {{Comment on \emph{The Calculation of Posterior Distributions by Data Augmentation}}},
  journal = {Journal of the American Statistical Association},
  volume = {82},
  number = {398},
  pages = {543--546},
  year = {1987},
  url = {https://doi.org/10.1080/01621459.1987.10478461},
}

@article{agapiou2017importance,
  author = {S. Agapiou and O. Papaspiliopoulos and D. Sanz-Alonso and A. M. Stuart},
  title = {{Importance Sampling: Intrinsic Dimension and Computational Cost}},
  journal = {Statistical Science},
  volume = {32},
  number = {3},
  pages = {405--431},
  year = {2017},
  url = {https://doi.org/10.1214/17-STS611},
}

@article{andrieu2018iterated,
  author = {C. Andrieu and A. Lee and M. Vihola},
  title = {{Uniform ergodicity of the iterated conditional SMC and geometric ergodicity of particle Gibbs samplers}},
  journal = {Bernoulli},
  volume = {24},
  number = {2},
  pages = {842--872},
  year = {2018},
  url = {https://doi.org/10.3150/15-BEJ785},
}

@article{fedotov2003pinsker,
  author = {A. A. Fedotov and P. Harremo\"es and F. {Tops{\o}e}},
  title = {{Refinements of Pinsker's inequality}},
  journal = {IEEE Transactions on Information Theory},
  volume = {49},
  pages = {1491--1498},
  year = {2003},
  url = {https://doi.org/10.1109/TIT.2003.811927},
}

@article{seneta1979coefficients,
  author = {E. Seneta},
  title = {{Coefficients of ergodicity: structure and applications}},
  journal = {Advances in Applied Probability},
  volume = {11},
  pages = {576--590},
  year = {1979},
  url = {https://doi.org/10.2307/1426955},
}

@inproceedings{salmon2011parallel,
  author = {J. K. Salmon and M. A. Moraes and R. O. Dror and D. E. Shaw},
  title = {{Parallel random numbers: as easy as 1, 2, 3}},
  booktitle = {Proceedings of the International Conference for High Performance Computing, Networking, Storage and Analysis},
  year = {2011},
  url = {https://doi.org/10.1145/2063384.2063405},
}

@inproceedings{kwon2023pagedattention,
  author = {W. Kwon and Z. Li and S. Zhuang and others},
  title = {{Efficient Memory Management for Large Language Model Serving with PagedAttention}},
  booktitle = {Proceedings of the 29th Symposium on Operating Systems Principles},
  year = {2023},
  url = {https://doi.org/10.1145/3600006.3613165},
}

@inproceedings{zheng2024sglang,
  author = {L. Zheng and L. Yin and Z. Xie and others},
  title = {{SGLang: Efficient Execution of Structured Language Model Programs}},
  booktitle = {Advances in Neural Information Processing Systems (NeurIPS), 37},
  year = {2024},
  url = {https://doi.org/10.52202/079017-2000},
}

@inproceedings{yu2022orca,
  author = {G.-I. Yu and J. S. Jeong and G.-W. Kim and S. Kim and B.-G. Chun},
  title = {{Orca: A Distributed Serving System for Transformer-Based Generative Models}},
  booktitle = {16th USENIX Symposium on Operating Systems Design and Implementation (OSDI 22)},
  pages = {521--538},
  year = {2022},
  url = {https://www.usenix.org/conference/osdi22/presentation/yu},
}

@article{greensmith2004variance,
  author = {E. Greensmith and P. L. Bartlett and J. Baxter},
  title = {{Variance reduction techniques for gradient estimates in reinforcement learning}},
  journal = {Journal of Machine Learning Research},
  volume = {5},
  pages = {1471--1530},
  year = {2004},
  url = {https://jmlr.org/papers/v5/greensmith04a.html},
}

@article{dai2026ebm,
  author = {B. Dai and Y. Du},
  title = {{An Energy-Based Perspective on Machine Learning}},
  journal = {arXiv preprint arXiv:2611.14383},
  year = {2026},
  url = {https://arxiv.org/abs/2611.14383},
}

@inproceedings{du2024compositional,
  author = {Y. Du and L. P. Kaelbling},
  title = {{Position: Compositional Generative Modeling: A Single Model Is Not All You Need}},
  booktitle = {Proceedings of the 41st International Conference on Machine Learning (ICML)},
  pages = {11721--11732},
  year = {2024},
  url = {https://proceedings.mlr.press/v235/du24d.html},
}

@inproceedings{oarga2025generalizable,
  author = {A. Oarga and Y. Du},
  title = {{Generalizable Reasoning through Compositional Energy Minimization}},
  booktitle = {Advances in Neural Information Processing Systems (NeurIPS)},
  year = {2025},
  url = {https://proceedings.neurips.cc/paper_files/paper/2025/hash/7b22ed7325629fd4c041d47139410fd9-Abstract-Conference.html},
}

@inproceedings{zelikman2022star,
  author = {E. Zelikman and Y. Wu and J. Mu and N. D. Goodman},
  title = {{STaR: Bootstrapping Reasoning With Reasoning}},
  booktitle = {Advances in Neural Information Processing Systems (NeurIPS), 35},
  year = {2022},
  url = {https://arxiv.org/abs/2203.14465},
}

@article{yuan2023scaling,
  author = {Z. Yuan and H. Yuan and C. Li and G. Dong and K. Lu and C. Tan and C. Zhou and J. Zhou},
  title = {{Scaling Relationship on Learning Mathematical Reasoning with Large Language Models}},
  journal = {arXiv preprint arXiv:2308.01825},
  year = {2023},
  url = {https://arxiv.org/abs/2308.01825},
}

@inproceedings{sessa2024bond,
  author = {P. G. Sessa and R. Dadashi and L. Hussenot and J. Ferret and N. Vieillard and A. Ram\'e and B. Shahriari and S. Perrin and A. L. Friesen and G. Cideron and others},
  title = {{BOND: Aligning LLMs with Best-of-N Distillation}},
  booktitle = {International Conference on Learning Representations (ICLR)},
  year = {2025},
  url = {https://proceedings.iclr.cc/paper_files/paper/2025/file/947f37882a394140f7add476bb99d1d3-Paper-Conference.pdf},
}

@article{yang2025faster,
  author = {T. Yang and J. Mei and H. Dai and Z. Wen and S. Cen and D. Schuurmans and Y. Chi and B. Dai},
  title = {{Faster WIND: Accelerating Iterative Best-of-N Distillation for LLM Alignment}},
  journal = {arXiv preprint arXiv:2410.20727},
  year = {2024},
  url = {https://arxiv.org/abs/2410.20727},
}

@inproceedings{chow2025inference,
  author = {Y. Chow and G. Tennenholtz and I. Gur and V. Zhuang and B. Dai and S. Thiagarajan and C. Boutilier and R. Agarwal and A. Kumar and A. Faust},
  title = {{Inference-Aware Fine-Tuning for Best-of-N Sampling in Large Language Models}},
  booktitle = {International Conference on Learning Representations (ICLR), arXiv:2412.15287},
  year = {2025},
  url = {https://arxiv.org/abs/2412.15287},
}

@inproceedings{gui2024bonbon,
  author = {L. Gui and C. G\^arbacea and V. Veitch},
  title = {{BoNBoN Alignment for Large Language Models and the Sweetness of Best-of-n Sampling}},
  booktitle = {Advances in Neural Information Processing Systems (NeurIPS), 37},
  year = {2024},
  url = {https://arxiv.org/abs/2406.00832},
}

@inproceedings{yang2021fudge,
  author = {K. Yang and D. Klein},
  title = {{FUDGE: Controlled Text Generation With Future Discriminators}},
  booktitle = {Proceedings of the 2021 Conference of the North American Chapter of the Association for Computational Linguistics (NAACL)},
  year = {2021},
  url = {https://arxiv.org/abs/2104.05218},
}

@inproceedings{liu2021dexperts,
  author = {A. Liu and M. Sap and X. Lu and S. Swayamdipta and C. Bhagavatula and N. A. Smith and Y. Choi},
  title = {{DExperts: Decoding-Time Controlled Text Generation with Experts and Anti-Experts}},
  booktitle = {Proceedings of the 59th Annual Meeting of the Association for Computational Linguistics (ACL)},
  year = {2021},
  url = {https://arxiv.org/abs/2105.03023},
}

@inproceedings{li2023contrastive,
  author = {X. L. Li and A. Holtzman and D. Fried and P. Liang and J. Eisner and T. Hashimoto and L. Zettlemoyer and M. Lewis},
  title = {{Contrastive Decoding: Open-ended Text Generation as Optimization}},
  booktitle = {Proceedings of the 61st Annual Meeting of the Association for Computational Linguistics (ACL)},
  year = {2023},
  url = {https://arxiv.org/abs/2210.15097},
}

@inproceedings{li2026ets,
  author = {X. Li and J. Zhang and M. Yi and Y. Li and L. Wang and Y. Wang and J. Fan},
  title = {{ETS: Energy-Guided Test-Time Scaling for Training-Free RL Alignment}},
  booktitle = {Proceedings of the 43rd International Conference on Machine Learning (ICML), PMLR 306},
  year = {2026},
  url = {https://proceedings.mlr.press/v306/li26jm.html},
}

@article{beirami2024bon,
  author = {A. Beirami and A. Agarwal and J. Berant and A. D'Amour and J. Eisenstein and C. Nagpal and A. T. Suresh},
  title = {{Theoretical Guarantees on the Best-of-N Alignment Policy}},
  journal = {arXiv preprint arXiv:2401.01879},
  year = {2024},
  url = {https://arxiv.org/abs/2401.01879},
}

@article{yang2024asymptotics,
  author = {J. Q. Yang and S. Salamatian and Z. Sun and A. T. Suresh and A. Beirami},
  title = {{Asymptotics of Language Model Alignment}},
  journal = {arXiv preprint arXiv:2404.01730},
  year = {2024},
  url = {https://arxiv.org/abs/2404.01730},
}

@article{brown2024monkeys,
  author = {B. Brown and J. Juravsky and R. Ehrlich and R. Clark and Q. V. Le and C. R\'e and A. Mirhoseini},
  title = {{Large Language Monkeys: Scaling Inference Compute with Repeated Sampling}},
  journal = {arXiv preprint arXiv:2407.21787},
  year = {2024},
  url = {https://arxiv.org/abs/2407.21787},
}

@inproceedings{lightman2024verify,
  author = {H. Lightman and V. Kosaraju and Y. Burda and H. Edwards and B. Baker and T. Lee and J. Leike and J. Schulman and I. Sutskever and K. Cobbe},
  title = {{Let's Verify Step by Step}},
  booktitle = {International Conference on Learning Representations (ICLR), arXiv:2305.20050},
  year = {2024},
  url = {https://arxiv.org/abs/2305.20050},
}

@article{wu2024rebase,
  author = {Y. Wu and Z. Sun and S. Li and S. Welleck and Y. Yang},
  title = {{Inference Scaling Laws: An Empirical Analysis of Compute-Optimal Inference for Problem-Solving with Language Models}},
  journal = {arXiv preprint arXiv:2408.00724},
  year = {2024},
  url = {https://arxiv.org/abs/2408.00724},
}

@inproceedings{wang2023selfconsistency,
  author = {X. Wang and J. Wei and D. Schuurmans and Q. Le and E. Chi and S. Narang and A. Chowdhery and D. Zhou},
  title = {{Self-Consistency Improves Chain of Thought Reasoning in Language Models}},
  booktitle = {International Conference on Learning Representations (ICLR), arXiv:2203.11171},
  year = {2023},
  url = {https://arxiv.org/abs/2203.11171},
}

@inproceedings{khanov2024args,
  author = {M. Khanov and J. Burapacheep and Y. Li},
  title = {{ARGS: Alignment as Reward-Guided Search}},
  booktitle = {International Conference on Learning Representations (ICLR), arXiv:2402.01694},
  year = {2024},
  url = {https://arxiv.org/abs/2402.01694},
}

@inproceedings{mudgal2024cd,
  author = {S. Mudgal and J. Lee and H. Ganapathy and Y. Li and T. Wang and Y. Huang and Z. Chen and H.-T. Cheng and M. Collins and T. Strohman and J. Chen and A. Beutel and A. Beirami},
  title = {{Controlled Decoding from Language Models}},
  booktitle = {Proceedings of the 41st International Conference on Machine Learning (ICML), arXiv:2310.17022},
  year = {2024},
  url = {https://arxiv.org/abs/2310.17022},
}

@article{lew2023smc,
  author = {A. K. Lew and T. Zhi-Xuan and G. Grand and V. K. Mansinghka},
  title = {{Sequential Monte Carlo Steering of Large Language Models using Probabilistic Programs}},
  journal = {arXiv preprint arXiv:2306.03081},
  year = {2023},
  url = {https://arxiv.org/abs/2306.03081},
}

@inproceedings{loula2025smc,
  author = {J. Loula and B. LeBrun and L. Du and B. Lipkin and C. Pasti and G. Grand and T. Liu and Y. Emara and M. Freedman and J. Eisner and R. Cotterell and V. Mansinghka and A. K. Lew and T. Vieira and T. J. O'Donnell},
  title = {{Syntactic and Semantic Control of Large Language Models via Sequential Monte Carlo}},
  booktitle = {International Conference on Learning Representations (ICLR), arXiv:2504.13139},
  year = {2025},
  url = {https://arxiv.org/abs/2504.13139},
}

@article{puri2025rollout,
  author = {I. Puri and S. Sudalairaj and G. Xu and K. Xu and A. Srivastava},
  title = {{Rollout Roulette: A Probabilistic Inference Approach to Inference-Time Scaling of LLMs using Particle-Based Monte Carlo Methods}},
  journal = {arXiv preprint arXiv:2502.01618},
  year = {2025},
  url = {https://arxiv.org/abs/2502.01618},
}

@article{singhal2025general,
  author = {R. Singhal and Z. Horvitz and R. Teehan and M. Ren and Z. Yu and K. McKeown and R. Ranganath},
  title = {{A General Framework for Inference-Time Scaling and Steering of Diffusion Models}},
  journal = {arXiv preprint arXiv:2501.06848},
  year = {2025},
  url = {https://arxiv.org/abs/2501.06848},
}

@article{dang2025inference,
  author = {M. Dang and J. Han and M. Xu and K. Xu and A. Srivastava and S. Ermon},
  title = {{Inference-Time Scaling of Diffusion Language Models with Particle Gibbs Sampling}},
  journal = {arXiv preprint arXiv:2507.08390v1},
  year = {2025},
  url = {https://arxiv.org/abs/2507.08390v1},
}

@inproceedings{faria2024quest,
  author = {G. Faria and S. Agrawal and A. Farinhas and R. Rei and J. G. C. de Souza and A. F. T. Martins},
  title = {{QUEST: Quality-Aware Metropolis-Hastings Sampling for Machine Translation}},
  booktitle = {Advances in Neural Information Processing Systems (NeurIPS), 37},
  year = {2024},
  url = {https://arxiv.org/abs/2406.00049},
}

@inproceedings{cardoso2022br,
  author = {G. Cardoso and S. Samsonov and A. Thin and E. Moulines and J. Olsson},
  title = {{BR-SNIS: Bias Reduced Self-Normalized Importance Sampling}},
  booktitle = {Advances in Neural Information Processing Systems (NeurIPS), 35},
  year = {2022},
  url = {https://arxiv.org/abs/2207.06364},
}

@article{fu2025areal,
  author = {W. Fu and J. Gao and X. Shen and C. Zhu and Z. Mei and C. He and S. Xu and G. Wei and J. Mei and J. Wang and others},
  title = {{AReaL: A Large-Scale Asynchronous Reinforcement Learning System for Language Reasoning}},
  journal = {arXiv preprint arXiv:2505.24298},
  year = {2025},
  url = {https://arxiv.org/abs/2505.24298},
}

@article{muennighoff2025s1,
  author = {N. Muennighoff and Z. Yang and W. Shi and X. L. Li and L. Fei-Fei and H. Hajishirzi and L. Zettlemoyer and P. Liang and E. Cand\`es and T. Hashimoto},
  title = {{s1: Simple Test-Time Scaling}},
  journal = {arXiv preprint arXiv:2501.19393},
  year = {2025},
  url = {https://arxiv.org/abs/2501.19393},
}

@article{shao2024deepseekmath,
  author = {Z. Shao and P. Wang and Q. Zhu and R. Xu and J. Song and X. Bi and H. Zhang and M. Zhang and Y. K. Li and Y. Wu and D. Guo},
  title = {{DeepSeekMath: Pushing the Limits of Mathematical Reasoning in Open Language Models}},
  journal = {arXiv preprint arXiv:2402.03300},
  year = {2024},
  url = {https://arxiv.org/abs/2402.03300},
}

@article{deepseek2025r1,
  author = {{DeepSeek-AI}},
  title = {{DeepSeek-R1: Incentivizing Reasoning Capability in LLMs via Reinforcement Learning}},
  journal = {arXiv preprint arXiv:2501.12948},
  year = {2025},
  url = {https://arxiv.org/abs/2501.12948},
}

@article{akyurek2024ttt,
  author = {E. Aky\"urek and M. Damani and L. Qiu and H. Guo and Y. Kim and J. Andreas},
  title = {{The Surprising Effectiveness of Test-Time Training for Abstract Reasoning}},
  journal = {arXiv preprint arXiv:2411.07279v1},
  year = {2024},
  url = {https://arxiv.org/abs/2411.07279v1},
}

@inproceedings{zuo2025ttrl,
  author = {Y. Zuo and K. Zhang and L. Sheng and S. Qu and G. Cui and X. Zhu and H. Li and Y. Zhang and X. Long and E. Hua and B. Qi and Y. Sun and Z. Ma and L. Yuan and N. Ding and B. Zhou},
  title = {{TTRL: Test-Time Reinforcement Learning}},
  booktitle = {Advances in Neural Information Processing Systems (NeurIPS), arXiv:2504.16084},
  year = {2025},
  url = {https://arxiv.org/abs/2504.16084},
}

@article{juravsky2024hydragen,
  author = {J. Juravsky and B. Brown and R. Ehrlich and D. Y. Fu and C. R\'e and A. Mirhoseini},
  title = {{Hydragen: High-Throughput LLM Inference with Shared Prefixes}},
  journal = {arXiv preprint arXiv:2402.05099},
  year = {2024},
  url = {https://arxiv.org/abs/2402.05099},
}

@inproceedings{lin2024parrot,
  author = {C. Lin and Z. Han and C. Zhang and Y. Yang and F. Yang and C. Chen and L. Qiu},
  title = {{Parrot: Efficient Serving of LLM-based Applications with Semantic Variable}},
  booktitle = {18th USENIX Symposium on Operating Systems Design and Implementation (OSDI 24), arXiv:2405.19888},
  year = {2024},
  url = {https://arxiv.org/abs/2405.19888},
}

@article{qwen2024qwen25,
  author = {{Qwen Team}},
  title = {{Qwen2.5 Technical Report}},
  journal = {arXiv preprint arXiv:2412.15115},
  year = {2024},
  url = {https://arxiv.org/abs/2412.15115},
}

@article{yang2024qwen25math,
  author = {A. Yang and B. Zhang and B. Hui and B. Gao and B. Yu and C. Li and D. Liu and J. Tu and J. Zhou and J. Lin and others},
  title = {{Qwen2.5-Math Technical Report: Toward Mathematical Expert Model via Self-Improvement}},
  journal = {arXiv preprint arXiv:2409.12122},
  year = {2024},
  url = {https://arxiv.org/abs/2409.12122},
}

@article{hui2024qwen25coder,
  author = {B. Hui and J. Yang and Z. Cui and J. Yang and D. Liu and L. Zhang and T. Liu and J. Zhang and B. Yu and K. Lu and others},
  title = {{Qwen2.5-Coder Technical Report}},
  journal = {arXiv preprint arXiv:2409.12186},
  year = {2024},
  url = {https://arxiv.org/abs/2409.12186},
}

@article{qwen2025qwen3,
  author = {{Qwen Team}},
  title = {{Qwen3 Technical Report}},
  journal = {arXiv preprint arXiv:2505.09388},
  year = {2025},
  url = {https://arxiv.org/abs/2505.09388},
}

@article{qwen2026qwen38,
  author = {{Qwen Team}},
  title = {{Qwen3.8-27B Open-Weight Model Release}},
  journal = {Hugging Face Model Card},
  year = {2026},
  url = {https://huggingface.co/Qwen/Qwen3.8-27B},
}

@article{qwen2026qwen4,
  author = {{Qwen Team}},
  title = {{Qwen4-35B-A3B-FP8 Open-Weight Model Release}},
  journal = {Hugging Face Model Card},
  year = {2026},
  url = {https://huggingface.co/Qwen/Qwen4-35B-A3B-FP8},
}

@article{grattafiori2024llama3,
  author = {A. Grattafiori and A. Dubey and A. Jauhri and A. Pandey and A. Kadian and A. Al-Dahle and others},
  title = {{The Llama 3 Herd of Models}},
  journal = {arXiv preprint arXiv:2407.21783},
  year = {2024},
  url = {https://arxiv.org/abs/2407.21783},
}

@article{lambert2024tulu3,
  author = {N. Lambert and J. Morrison and V. Pyatkin and S. Huang and H. Ivison and F. Brahman and L. J. V. Miranda and A. Liu and N. Dziri and S. Lyu and others},
  title = {{T\"ulu 3: Pushing Frontiers in Open Language Model Post-Training}},
  journal = {arXiv preprint arXiv:2411.15124},
  year = {2024},
  url = {https://arxiv.org/abs/2411.15124},
}

@article{zeng2025acecoder,
  author = {H. Zeng and D. Jiang and H. Wang and P. Nie and X. Chen and W. Chen},
  title = {{AceCoder: Acing Coder RL via Automated Test-Case Synthesis}},
  journal = {arXiv preprint arXiv:2502.01718},
  year = {2025},
  url = {https://arxiv.org/abs/2502.01718},
}

@article{zeng2025simplerl,
  author = {W. Zeng and Y. Huang and Q. Liu and W. Liu and K. He and Z. Ma and J. He},
  title = {{SimpleRL-Zoo: Investigating and Taming Zero Reinforcement Learning for Open Base Models in the Wild}},
  journal = {arXiv preprint arXiv:2503.18892},
  year = {2025},
  url = {https://arxiv.org/abs/2503.18892},
}

@article{cui2025prime,
  author = {G. Cui and L. Yuan and Z. Wang and H. Wang and W. Li and B. He and others},
  title = {{Process Reinforcement through Implicit Rewards}},
  journal = {arXiv preprint arXiv:2502.01456v1},
  year = {2025},
  url = {https://arxiv.org/abs/2502.01456v1},
}

@article{luo2025deepscaler,
  author = {M. Luo and S. Tan and J. Wong and X. Shi and W. Y. Tang and M. Roongta and C. Cai and J. Luo and L. E. Li and R. A. Popa and I. Stoica},
  title = {{DeepScaleR: Surpassing O1-Preview with a 1.5B Model by Scaling RL}},
  journal = {Agentica Project, UC Berkeley},
  year = {2025},
  url = {https://huggingface.co/agentica-org/DeepScaleR-1.5B-Preview},
}

@article{ma2025generalreasoner,
  author = {X. Ma and Q. Liu and D. Jiang and G. Zhang and Z. Ma and W. Chen},
  title = {{General-Reasoner: Advancing LLM Reasoning Across All Domains}},
  journal = {arXiv preprint arXiv:2505.14652},
  year = {2025},
  url = {https://arxiv.org/abs/2505.14652},
}

@article{zhang2025prm,
  author = {Z. Zhang and C. Zheng and Y. Wu and B. Zhang and R. Lin and B. Yu and D. Liu and J. Zhou and J. Lin},
  title = {{The Lessons of Developing Process Reward Models in Mathematical Reasoning}},
  journal = {arXiv preprint arXiv:2501.07301},
  year = {2025},
  url = {https://arxiv.org/abs/2501.07301},
}

@article{liu2025skyworkv2,
  author = {C. Y. Liu and L. Zeng and Y. Xiao and J. He and J. Liu and C. Wang and R. Yan and W. Shen and F. Zhang and J. Xu and Y. Liu and Y. Zhou},
  title = {{Skywork-Reward-V2: Scaling Preference Data Curation via Human-AI Synergy}},
  journal = {arXiv preprint arXiv:2507.01352},
  year = {2025},
  url = {https://arxiv.org/abs/2507.01352},
}

@inproceedings{wei2022cot,
  author = {J. Wei and X. Wang and D. Schuurmans and M. Bosma and B. Ichter and F. Xia and E. H. Chi and Q. V. Le and D. Zhou},
  title = {{Chain-of-Thought Prompting Elicits Reasoning in Large Language Models}},
  booktitle = {Advances in Neural Information Processing Systems (NeurIPS), 35, arXiv:2201.11903},
  year = {2022},
  url = {https://arxiv.org/abs/2201.11903},
}

@inproceedings{huang2024selfcorrect,
  author = {J. Huang and X. Chen and S. Mishra and H. S. Zheng and A. W. Yu and X. Song and D. Zhou},
  title = {{Large Language Models Cannot Self-Correct Reasoning Yet}},
  booktitle = {International Conference on Learning Representations (ICLR), arXiv:2310.01798},
  year = {2024},
  url = {https://arxiv.org/abs/2310.01798},
}

@inproceedings{yue2025limit,
  author = {Y. Yue and Z. Chen and R. Lu and A. Zhao and Z. Wang and Y. Yue and S. Song and G. Huang},
  title = {{Does Reinforcement Learning Really Incentivize Reasoning Capacity in LLMs Beyond the Base Model?}},
  booktitle = {Advances in Neural Information Processing Systems (NeurIPS), arXiv:2504.13837},
  year = {2025},
  url = {https://arxiv.org/abs/2504.13837},
}

@article{zhao2025echo,
  author = {R. Zhao and A. Meterez and S. Kakade and C. Pehlevan and S. Jelassi and E. Malach},
  title = {{Echo Chamber: RL Post-training Amplifies Behaviors Learned in Pretraining}},
  journal = {arXiv preprint arXiv:2504.07912},
  year = {2025},
  url = {https://arxiv.org/abs/2504.07912},
}

@article{wu2025leash,
  author = {F. Wu and W. Xuan and D. Xing and X. Lu and M. Liu and Y. Dong and Z. Harchaoui and Y. Choi},
  title = {{The Invisible Leash: Why RLVR May or May Not Escape Its Origin}},
  journal = {arXiv preprint arXiv:2507.14843},
  year = {2025},
  url = {https://arxiv.org/abs/2507.14843},
}

@inproceedings{korbak2022bayesian,
  author = {T. Korbak and E. Perez and C. L. Buckley},
  title = {{RL with KL penalties is better viewed as Bayesian inference}},
  booktitle = {Findings of the Association for Computational Linguistics: EMNLP 2022, arXiv:2205.11275},
  year = {2022},
  url = {https://arxiv.org/abs/2205.11275},
}

@inproceedings{gao2023overopt,
  author = {L. Gao and J. Schulman and J. Hilton},
  title = {{Scaling Laws for Reward Model Overoptimization}},
  booktitle = {Proceedings of the 40th International Conference on Machine Learning (ICML), arXiv:2210.10760},
  year = {2023},
  url = {https://arxiv.org/abs/2210.10760},
}

@article{stroebl2024flaws,
  author = {B. Stroebl and S. Kapoor and A. Narayanan},
  title = {{Inference Scaling fLaws: The Limits of LLM Resampling with Imperfect Verifiers}},
  journal = {arXiv preprint arXiv:2411.17501v1},
  year = {2024},
  url = {https://arxiv.org/abs/2411.17501v1},
}

@inproceedings{chen2025overthinking,
  author = {X. Chen and J. Xu and T. Liang and Z. He and J. Pang and D. Yu and L. Song and Q. Liu and M. Zhou and Z. Zhang and R. Wang and Z. Tu and H. Mi and D. Yu},
  title = {{Do NOT Think That Much for 2+3=? On the Overthinking of Long Reasoning Models}},
  booktitle = {Proceedings of the 42nd International Conference on Machine Learning (ICML), PMLR 267},
  year = {2025},
  url = {https://proceedings.mlr.press/v267/chen25bx.html},
}

@inproceedings{liu2023evalplus,
  author = {J. Liu and C. S. Xia and Y. Wang and L. Zhang},
  title = {{Is Your Code Generated by ChatGPT Really Correct? Rigorous Evaluation of Large Language Models for Code Generation}},
  booktitle = {Advances in Neural Information Processing Systems (NeurIPS), 36},
  year = {2023},
  url = {https://arxiv.org/abs/2305.01210},
}

@inproceedings{jain2025livecodebench,
  author = {N. Jain and K. Han and A. Gu and W.-D. Li and F. Yan and T. Zhang and S. Wang and A. Solar-Lezama and K. Sen and I. Stoica},
  title = {{LiveCodeBench: Holistic and Contamination Free Evaluation of Large Language Models for Code}},
  booktitle = {International Conference on Learning Representations (ICLR)},
  year = {2025},
  url = {https://arxiv.org/abs/2403.07974},
}

@inproceedings{rein2024gpqa,
  author = {D. Rein and B. L. Hou and A. C. Stickland and J. Petty and R. Y. Pang and J. Dirani and J. Michael and S. R. Bowman},
  title = {{GPQA: A Graduate-Level Google-Proof Q\&A Benchmark}},
  booktitle = {First Conference on Language Modeling (COLM)},
  year = {2024},
  url = {https://arxiv.org/abs/2311.12022},
}
\bibliographystyle{icml2026}

\appendix
\onecolumn
\raggedbottom
\counterwithin{figure}{section}
\counterwithin{table}{section}
\counterwithin{algorithm}{section}
\renewcommand{\thefigure}{\thesection.\arabic{figure}}
\renewcommand{\thetable}{\thesection.\arabic{table}}
\renewcommand{\thealgorithm}{\thesection.\arabic{algorithm}}
\renewcommand{\theHfigure}{app.\thesection.\arabic{figure}}
\renewcommand{\theHtable}{app.\thesection.\arabic{table}}
\renewcommand{\theHalgorithm}{app.\thesection.\arabic{algorithm}}
\renewcommand{\topfraction}{0.88}
\renewcommand{\bottomfraction}{0.85}
\renewcommand{\textfraction}{0.08}
\renewcommand{\floatpagefraction}{0.80}
\section*{Appendix Contents}
\addcontentsline{toc}{section}{Appendix Contents}

\noindent{\color{midgray!50}\rule{\linewidth}{0.5pt}}\par\vspace{2pt}

\begingroup
\setlength{\parskip}{0pt}
\newcommand{\apptocsec}[3]{%
  \par\addvspace{6pt}\noindent
  {\small\bfseries\hyperref[#1]{Appendix~\ref*{#1}\quad #2}}%
  \nobreak\hspace{4pt}\leaders\hbox to 0.55em{\hss.\hss}\hfill\hspace{4pt}\nobreak
  {\small\bfseries\hyperref[#1]{\pageref*{#1}}}\par
  \nopagebreak\vspace{1.2pt}\noindent
  \hspace*{1.4em}{\footnotesize\color{midgray}#3}\par
  \nopagebreak\vspace{1.5pt}%
}
\newcommand{\apptocsub}[2]{%
  \par\noindent\hspace*{1.4em}%
  {\footnotesize\hyperref[#1]{\ref*{#1}\quad #2}}%
  \nobreak\hspace{4pt}\leaders\hbox to 0.55em{\hss.\hss}\hfill\hspace{4pt}\nobreak
  {\footnotesize\hyperref[#1]{\pageref*{#1}}}\par
}

\apptocsec{app:notation-overview}{Notation and Method Comparison}{Unifies the mathematical notation used throughout the paper and summarizes comparisons with related work and algorithmic variants.}
\apptocsub{sec:notation}{Summary of Core Mathematical Notation (Appendix Table~\ref*{tab:notation})}
\apptocsub{sec:related-comparison}{Comparison with Related Work and Algorithmic Variants (Appendix Tables~\ref*{tab:method-comparison}--\ref*{tab:related-work})}

\apptocsec{app:extra-theory}{Supplementary Core Theory, Non-Uniform Scheduling, and Sampler Comparison}{Continues Sections~\ref*{sec:unified-target}--\ref*{sec:staged-sir} of the main text with pass-rate updates, sequence power distributions, policy gradients, non-uniform quotas, multi-step error propagation, contraction of the update kernel, and comparisons across sampling schemes.}
\apptocsub{sec:rl-gradient}{How Reinforcement Learning Increases Single-Try Pass Rate}
\apptocsub{sec:power-four-answers}{Characterization of Sequence Power Distributions}
\apptocsub{sec:policy-grad-surrogate}{Trajectory Policy Gradients and Off-Policy Approximation Error}
\apptocsub{sec:sir-adaptive}{Non-Uniform Completion Scheduling and Adaptive Quota Allocation}
\apptocsub{sec:sir-general-propagation}{Single-Stage Error Under General Rewards and Multi-Stage Error Propagation}
\apptocsub{sec:csir}{Contraction Properties of the \AlgoEN{} Update Kernel}
\apptocsub{sec:sampler-comparison}{Convergence Bounds and Theoretical Comparison of Target-Distribution Samplers (Table~\ref*{tab:sampler-theory-compare} of the Main Text)}

\apptocsec{app:sys-details}{Inference System Implementation Details and Deployment Measurements}{Continues Section~\ref*{sec:parallel-exec} of the main text with batched and streaming interfaces, concurrency equivalence verification, streaming deployment scheduling rules, and ablation results.}
\apptocsub{sec:sys-batch-stream}{Chunked Batched Scoring and Streaming Execution Interface}
\apptocsub{sec:sys-metrics}{Concurrent-Execution Equivalence Verification, Distribution-Preserving Conditions, and System Metrics}
\apptocsub{sec:prod-params-exp}{Scheduling Rules and Ablation Experiments for Streaming Deployment}

\apptocsec{app:extra-exp}{Full Experimental Setup and Additional Results}{Continues Section~\ref*{sec:experiments} of the main text with benchmark and model configurations, complete comparison tables, and extended scaling curves.}
\apptocsub{sec:exp-five-bench}{Five-Benchmark Results: Full Comparison on Qwen3-1.7B and Qwen3-8B}
\apptocsub{sec:exp-vs-rl}{Full Comparison with Reinforcement Learning Models}
\apptocsub{sec:exp-pareto-ablation}{Pareto Frontier and Hyperparameter Sensitivity}
\apptocsub{sec:exp-reward-ceiling}{Discriminability of Different Reward Signals}
\apptocsub{sec:exp-deep-analysis}{Multi-Stage Resampling, System Latency, Output-Length Compression, and Paired Per-Problem Statistics}
\apptocsub{sec:exp-frontier}{Cross-Scale, Thinking-Effort, and Proxy-Reward Comparisons}

\apptocsec{app:core-proofs}{Complete Mathematical Proofs of All Theorems and System Properties}{Provides complete mathematical proofs for all theorems, concurrency equivalence results, and deployment error bounds from Sections~\ref*{sec:unified-target}--\ref*{sec:parallel-exec} and Appendices~\ref*{app:extra-theory} and~\ref*{app:sys-details}.}
\apptocsub{app:target-rl}{Complete Derivations of the Target Distribution, Reward Forms, and Policy Gradients}
\apptocsub{app:sir-proofs}{Complete Proofs of \AlgoEN{} Convergence Bounds, Optimal Completion Quota, and Multi-Step Error Propagation}
\apptocsub{sec:csir-proof}{Complete Proof of Reversibility and Contraction Bounds for the \AlgoEN{} Update Kernel}
\apptocsub{sec:alt-sampler-proofs}{Complete Proofs of Convergence Bounds for Alternative Samplers}
\apptocsub{sec:exec-equiv-proof}{Proofs of Concurrent Execution Equivalence and Chunked Incremental Scoring}
\apptocsub{sec:deployment-proof}{Distribution Error of the Deployment Strategy}
\endgroup

\clearpage

\begingroup
\setlength{\intextsep}{5pt plus 1pt minus 1pt}
\setlength{\floatsep}{5pt plus 1pt minus 1pt}
\setlength{\textfloatsep}{5pt plus 1pt minus 1pt}
\section{Notation and Method Comparison}
\label{app:notation-overview}

\subsection{Summary of Core Mathematical Notation}
\label{sec:notation}

Table~\ref{tab:notation} summarizes the core mathematical notation used uniformly throughout the main text and appendices.

\begin{table}[!htp]
\centering
\caption{Summary of mathematical notation}
\label{tab:notation}
\setlength{\aboverulesep}{0.16ex}
\setlength{\belowrulesep}{0.16ex}
\renewcommand{\arraystretch}{0.86}
\scriptsize
\begin{tabularx}{\linewidth}{@{}lX@{}}
\toprule
\textbf{Symbol} & \textbf{Description} \\
\midrule
\(y,\ x,\ L(x),\ L_{\max}\) & Input problem \(y\), complete response sequence \(x=(x_1,\ldots,x_{L(x)})\) (prefix denoted \(x_{<t}\) or \(x_{1:t}\), slice denoted \(x_{i:j}\); uppercase denotes random variables and lowercase denotes realizations, except retained state \(x_{\mathrm{ref}}\); thinking/answer segments \(x_{\mathrm{th}}, x_{\mathrm{ans}}\)) with token count \(L(x)\), and maximum trajectory length \(L_{\max}\) (in tokens). \\
\(h,\ H_s,\ z,\ c,\ X_{mk},\ x_{\mathrm{ref}}\) & Committed response prefix \(h\) (empty prefix denoted \(\varnothing\); committed prefix \(H_s\) upon entering stage \(s\), with \(H_0=\varnothing\) and complete response \(H_S=X\) after stage \(S-1\)), candidate block \(z\), post-block completion \(c\), the \(k\)-th trajectory of group \(m\) given by \(X_{mk}=(h,Z_m,C_{mk})\) (with \(k_m=1\) for a terminated block), and the retained reference trajectory \(x_{\mathrm{ref}}\); for fixed \(h\), the post-prefix continuation \((z,c)\) is identified with \((h,z,c)\). \\
\(\pbase,\ p_\theta,\ b\) & Deployed base decoding distribution \(\pbase(\cdot)\) (including decoding sampling temperature \(T\), top-\(k\)/top-\(p\) truncation, and stopping rules), parameterized training policy \(p_\theta(\cdot)\), and off-policy behavior distribution \(b(\cdot)\). \\
\(r(x),\ \Delta_r\) & Terminal reward function \(r(x)\in\R\) of a complete response, and its range on the support of \(\pbase\), \(\Delta_r=\sup r-\inf r\). \\
\(\lambda,\ T,\ \tau_{\mathrm{score}}\) & KL regularization coefficient \(\lambda>0\), decoding sampling temperature \(T\) (Appendix~\ref{app:extra-exp}), and pre-top-\(k\)/top-\(p\)-truncation scoring temperature \(\tau_{\mathrm{score}}>0\) (Appendix~\ref{app:reward-logits}). \\
\(w(x),\ w_{\min},\ w_{\max},\ u\) & Unnormalized terminal weight \(w(x)=e^{r(x)/\lambda}>0\), lower bound \(w_{\min}=e^{\inf r/\lambda}\), upper bound \(w_{\max}=\sup w\), and weight-ratio upper bound \(u=e^{\Delta_r/\lambda}\). \\
\(\target,\ \pi_h,\ \pbase^\alpha\) & Optimal target distribution \(\target(x)\propto\pbase(x)w(x)\), conditional target distribution \(\pi_h\) over complete continuations given prefix \(h\) (with the conditional next-block target denoted \(\target(\cdot\mid h)\)), and sequence power distribution with exponent \(\alpha\) (unnormalized form written \(\pbase^\alpha\), i.e., proportional to \(\pbase(x)^\alpha\)). \\
\(\CondWeight(h,z),\ W_m,\ G_h,\ G_\varnothing\) & Exact conditional weight \(\CondWeight(h,z)=\E_{C\sim\pbase(\cdot\mid h,z)}[w(h,z,C)]\), mean weight of group \(m\) given by \(W_m=\frac{1}{k_m}\sum_{k=1}^{k_m}w(X_{mk})\), and prefix mean weight \(G_h=\E_{\pbase}[w\mid h]\) (with \(G_\varnothing=\E_{\pbase}[w]\)). \\
\(Q,\ Q_s,\ \widehat Q_s,\ P_h^{\mathrm{IS}},\ \vartheta\) & Algorithm output distribution \(Q\), retained trajectory distribution \(Q_s\) after stage \(s\) (denoted \(\widehat Q_s\) under streaming deployment controls with filtering and dynamic scheduling), \AlgoEN{} update kernel \(P_h^{\mathrm{IS}}\) for a fixed prefix \(h\), and single-step Doeblin minorization coefficient \(\vartheta\) (giving contraction factor \(1-\vartheta\); Appendix~\ref{sec:csir}). \\
\(D,\ D^c,\ p,\ E\) & Set of correct responses \(D\) and its complement (incorrect responses) \(D^c\), base pass rate \(p=\pbase(D)\), and a general event \(E\). \\
\(S,\ M,\ K,\ k_m,\ \Gamma_h\) & Maximum number of stages \(S\), candidate count \(M\) (per stage in fixed-width schemes, or Stage-0 count in adaptive schedules), initial completion quota (rollouts per unfinished block) \(K\), actual completion count \(k_m\) of block \(m\) (\(K\) for unterminated blocks under uniform quotas and \(1\) for terminated blocks), and base distribution \(\Gamma_h\) of a single candidate group given prefix \(h\). \\
Basic operators and metrics & Indicator function \(\ind_A\), complement \(A^c\), support inclusion \(P\ll Q\), identity \(\equiv\), product measure \(\otimes/^{\otimes M}\), unified discrete point-mass notation \(P(\dd x)\), kernel action \((\mu\mathcal K)(E)\) and \(t\)-step composition \(\mathcal K^t\); KL divergence \(\KL(P\Vert Q):=\sum_x P(x)\log(P(x)/Q(x))\) (\(P\ll Q\)), total variation distance \(\TV(P,Q):=\frac{1}{2}\sum_x|P(x)-Q(x)|=\sup_A|P(A)-Q(A)|\), and effective sample size \(\ESS:=(\sum_m W_m)^2/\sum_m W_m^2\) (summed over eligible groups). \\
\bottomrule
\end{tabularx}
\end{table}

\subsection{Comparison with Related Work and Algorithmic Variants}
\label{sec:related-comparison}
Table~\ref{tab:method-comparison} compares the mechanisms and applicable regimes of \AlgoEN{} variants against training-time reinforcement learning, and Table~\ref{tab:related-work} summarizes the main differences among representative works on test-time scaling and sequential probabilistic sampling.

\begin{table}[!htp]
\centering
\caption{Comparison of \AlgoEN{} variants and reinforcement learning training}
\label{tab:method-comparison}
\setlength{\aboverulesep}{0.18ex}
\setlength{\belowrulesep}{0.18ex}
\renewcommand{\arraystretch}{0.86}
\scriptsize
\setlength{\tabcolsep}{3.2pt}
\begin{tabularx}{\linewidth}{@{}
  >{\raggedright\arraybackslash}p{2.55cm}
  >{\raggedright\arraybackslash}p{2.05cm}
  >{\raggedright\arraybackslash}p{2.85cm}
  >{\raggedright\arraybackslash}p{3.40cm}
  >{\raggedright\arraybackslash}X@{}}
\toprule
\textbf{Method} & \textbf{Applicable Rewards} & \textbf{Mechanism and Main Hyperparameters} & \textbf{Main Error / Convergence Rate} & \textbf{Limitations and Applicable Regimes} \\
\midrule
Reinforcement learning (RL) & Arbitrary terminal rewards & Policy gradient updates parameters \(\theta\); 1 rollout per problem at inference & Approximates \(\min_\theta\KL(p_\theta\Vert\target)\) & High training cost and off-policy approximation error; suited to fixed task distributions queried repeatedly. \\
\addlinespace[0.4pt]
\AlgoEN{} (default reference-trajectory version, Section~\ref{sec:sir-uniform}) & Bounded terminal rewards, fixed KL coefficient \(\lambda\) & Draws \(M\) fresh blocks in Stage~0; later stages retain one reference trajectory and draw fresh candidate continuations & \(\max_{0\le s<S}\TV(Q_s,\target)=O_{\Delta_r/\lambda}(1/M)\), with fixed-prefix single-step contraction factor \(1-\vartheta\) (Appendix~\ref{sec:csir}) & Suited to frozen-weight per-query scaling across external verifiers, RMs, and internal proxies; schedules may use committed prefixes and permutation-invariant statistics of unselected groups, and deployment filtering/early-stopping errors follow~\eqref{eq:deployment-tv} (Appendix~\ref{sec:deployment-proof}). \\
\addlinespace[0.4pt]
Reference-free ETS (uniform-quota baseline, Appendix~\ref{sec:sampler-comparison}, Proposition~\ref{prop:alt-noref}) & Bounded terminal rewards & Independently draws \(M\) new candidate blocks per stage, each unfinished block with \(K\) completions & \(\TV(Q,\target)=O_{\Delta_r/\lambda}\bigl(M^{-1}\cdot\) \(\sqrt{1+(S-1)/K}\bigr)\) & Retains only the committed prefix across stages. The bound sums stagewise conditional KL divergences, with hidden constants depending only on \(\Delta_r/\lambda\). \\
\addlinespace[0.4pt]
Non-uniform quota baseline (Appendix~\ref{sec:sir-adaptive}) & Bounded terminal rewards & Allocates larger completion quotas to a selected subset of blocks (e.g., ranked by prefix score) using only generated blocks before rollouts & Explicit \(\TV(Q,\target)\) bound contains \(S/M\) and \(\min\{S-1,(2^{S-1}-1)/K\}/M\) terms & Quotas must be fixed before sampling completions; suited to settings such as binary verifiers where conditional variances differ substantially across candidate blocks. \\
\addlinespace[0.4pt]
Suffix MH~\cite{karan2025reasoning} (power-distribution suffix MH) & Sequence power distribution \(\pbase^\alpha\) & Randomly selects a split point, resamples the suffix, and updates via the MH acceptance rate & Admits the corresponding power distribution as its stationary distribution within each stage with a fixed generation-length cap & Suffix proposals depend on the preceding state; in our experiments this baseline targets the sequence power distribution. \\
\bottomrule
\end{tabularx}
\end{table}

\begin{table}[!htp]
\centering
\caption{Overview of representative work on test-time scaling and sequential probabilistic sampling}
\label{tab:related-work}
\setlength{\aboverulesep}{0.18ex}
\setlength{\belowrulesep}{0.18ex}
\renewcommand{\arraystretch}{0.86}
\scriptsize
\setlength{\tabcolsep}{3.2pt}
\begin{tabularx}{\linewidth}{@{}
  >{\raggedright\arraybackslash}p{2.55cm}
  >{\raggedright\arraybackslash}p{2.25cm}
  >{\raggedright\arraybackslash}p{1.55cm}
  >{\raggedright\arraybackslash}p{3.45cm}
  >{\raggedright\arraybackslash}X@{}}
\toprule
\textbf{Research Direction} & \textbf{Core Object / Target} & \textbf{Training-Free} & \textbf{Representative Methods or Analysis Tools} & \textbf{Relation to This Work} \\
\midrule
Unified EBM perspective and compositional reasoning~\cite{dai2026ebm,du2024compositional,oarga2025generalizable} & Residual and compositional energy-based models \(\target\propto\pbase e^{r/\lambda}\) & Depends on sampler & Three-component framework of energy functions, inference-time sampling, and parametric training & Provides a unified probabilistic perspective; this paper establishes non-asymptotic finite-budget theory for discrete sequence samplers. \\
\addlinespace[0.4pt]
Parametric training and inference-aware fine-tuning~\cite{zelikman2022star,sessa2024bond,yang2025faster,chow2025inference,shao2024deepseekmath,deepseek2025r1} & Matching \(p_\theta\) to \(\target\) or Best-of-\(N\) distributions via distillation or RL & Updates weights & GRPO, forward/reverse KL, Jeffreys distillation, and inference-aware fine-tuning & Dual to inference-time sampling; our method freezes base weights and matches or surpasses RL baselines initialized from the identical SFT/instruction-tuned checkpoint across multiple benchmarks. \\
\addlinespace[0.4pt]
TTT and TTRL~\cite{akyurek2024ttt,zuo2025ttrl} & Online weight updates for test instances or unlabeled test sets & Test-time weight updates & Task-adaptive fine-tuning (TTT) and online GRPO with majority-vote pseudo-rewards (TTRL) & Can exceed the initial model's majority vote on unlabeled test sets, but requires backpropagation and optimizer state at inference; our method freezes weights and samples \(\target\) directly. \\
\addlinespace[0.4pt]
Best-of-\(N\), proxy scoring, and budget forcing~\cite{cobbe2021verifiers,brown2024monkeys,beirami2024bon,gui2024bonbon,muennighoff2025s1} & Best-of-\(N\) distributions, proxy rewards, or sequential chain-of-thought extension & Yes & Order-statistic densities, win-rate and KL divergence bounds, budget forcing & Corresponds to single-stage parallel or single-path sequential scaling; this paper generalizes to arbitrary finite KL coefficient \(\lambda>0\) and staged cross-branch resampling. \\
\addlinespace[0.4pt]
Value- / potential-guided decoding~\cite{yang2021fudge,lightman2024verify,mudgal2024cd,wu2024rebase,zhao2024twisted} & Approximating sequential conditional weights \(\CondWeight(h,z)\) & Trains auxiliary model & Prefix scoring networks, PRM tree search (REBASE), and Twisted SMC & Prefix scoring reduces online completions. Our method generates independent completions for new candidate blocks without training a value network. \\
\addlinespace[0.4pt]
Training-free particle / diffusion guidance and ETS~\cite{lew2023smc,loula2025smc,puri2025rollout,singhal2025general,dang2025inference,li2026ets} & Sequential constrained / residual-EBM samplers & Yes & Constrained SMC, Feynman--Kac steering, Particle Gibbs (incl.\ Rollout Roulette's PG variant), and reference-free lookahead resampling (ETS) & Shares sequential particle / residual-EBM structure; within ETS's lookahead blockwise framework, retaining a reference trajectory and applying the data-processing inequality yield a uniform \(O(1/M)\) bound independent of \(S\). \\
\addlinespace[0.4pt]
Sequence-level MCMC sampling~\cite{karan2025reasoning,faria2024quest} & Sequence power distribution \(\pbase^\alpha\) / reward targets & Yes & Random-suffix Metropolis--Hastings & In particular, \citet{karan2025reasoning} target the sequence power distribution, and we include it as a training-free sequence-level sampling baseline in our experiments. \\
\addlinespace[0.4pt]
Inference systems and prefix-sharing scheduling~\cite{yu2022orca,kwon2023pagedattention,zheng2024sglang,juravsky2024hydragen,lin2024parrot,fu2025areal} & High-throughput multi-branch inference and asynchronous rollout systems & Yes (system layer) & Continuous batching, PagedAttention, RadixAttention, shared-prefix attention, and asynchronous execution & Focuses on throughput and memory efficiency; our method combines request-level random seeds with fixed logical-index reduction to preserve exact distributional equivalence to serial baseline execution under concurrent optimizations. \\
\addlinespace[0.4pt]
\textbf{Our framework (\AlgoEN{})} & \textbf{KL-regularized optimum \(\target\) (including \(\pbase^\alpha\) as a special case)} & \textbf{Yes} & \textbf{Single-pool KL bound and reference-trajectory comparison process, fixed-prefix contraction analysis, DAG equivalence, and streaming soft capping} & \textbf{Establishes a uniform error bound independent of stage count \(S\) and separates concurrency optimizations from control rules that alter the sampling distribution.} \\
\bottomrule
\end{tabularx}
\end{table}
\FloatBarrier
\endgroup

\vspace{6pt}
\Needspace{5\baselineskip}
\begingroup
\linespread{0.97}\selectfont
\setlength{\abovedisplayskip}{2.0pt plus 0.6pt minus 0.6pt}
\setlength{\belowdisplayskip}{2.0pt plus 0.6pt minus 0.6pt}
\section{Supplementary Core Theory, Non-Uniform Scheduling, and Sampler Comparison}
\label{app:extra-theory}

Continuing Sections~\ref{sec:unified-target}--\ref{sec:staged-sir} of the main text, this appendix expands the theoretical analysis along six topics: pass-rate updates in reinforcement learning, sequence power distributions, off-policy error in trajectory policy gradients, non-uniform quota scheduling, multi-step error propagation, and contraction of the \AlgoEN{} update kernel. It then establishes unified convergence bounds comparing the target-distribution samplers listed in Section~\ref{sec:staged-sir} (Table~\ref{tab:sampler-theory-compare}).

\subsection{How Reinforcement Learning Increases Single-Try Pass Rate}
\label{sec:rl-gradient}

In verifiable tasks such as code generation and mathematical problem solving, \citet{chen2021evaluating} use \(\mathrm{pass@1}\) to measure the probability that a single generation passes the test. For a fixed problem, this metric equals the probability \(p_\theta(D)\) of the set of correct responses \(D\) under the current policy, that is, the expectation of the binary indicator reward \(r(X)=\ind_D(X)\).

More generally, suppose the parameterized policy \(p_\theta\) is strictly positive on the finite support of the base distribution \(\pbase\) and twice continuously differentiable with respect to the real-valued parameter vector \(\theta\). For any fixed terminal scoring function \(r\), the likelihood-ratio policy gradient identity (REINFORCE) of \citet{williams1992reinforce} shows that subtracting any constant baseline independent of the current sample \(X\) from the reward leaves the expected gradient unchanged. Taking the baseline to be the current policy's mean score \(\E_{p_\theta}[r(X)]\) yields
\begin{equation}
  \nabla_\theta \E_{p_\theta}[r(X)]
  = \E_{p_\theta}\!\Bigl[
      \bigl(r(X)-\E_{p_\theta}[r(X)]\bigr)\nabla_\theta\log p_\theta(X)
    \Bigr].
  \label{eq:rollout-score-gradient}
\end{equation}
The gradient contribution of a single rollout is its log-probability gradient multiplied by the difference between its reward and the mean reward. Under shared parameters, the gradients across trajectories jointly determine the updated probability of every response.

For the binary pass indicator \(r=\ind_D\), a single gradient-ascent step of size \(\eta>0\) along the exact gradient produces a nonnegative first-order increase \(\eta\|\nabla_\theta p_\theta(D)\|^2\) in the single-try pass rate \(p_\theta(D)\). Even when practical training uses a batch of rollouts to form an unbiased stochastic gradient, this nonnegative first-order increment still holds in conditional expectation given the current parameters. The detailed derivation is provided in \hyperref[app:rl-amortization]{Appendix~\ref*{app:rl-amortization}}, and a control-variate variance analysis is given by \citet{greensmith2004variance}. Whenever the pass-rate gradient is nonzero and the step size is sufficiently small, updating along this exact gradient strictly increases the single-try pass rate. Training amortizes the computation of multiple rollouts into the model parameters, so deployment still generates only one response per problem. In contrast, inference-time sampling keeps the parameters \(\theta\) fixed and allocates rollout computation directly to multi-candidate generation and reweighting for the current problem. In mathematical reasoning experiments, \citet{snell2025scaling} show that under a fixed test-time compute budget, the relative effectiveness of verifier-guided search and iterative revision varies with problem difficulty. Throughout this paper, the target distribution is defined relative to the deployed base distribution \(\pbase\), and ideal sampling uses the same decoding and stopping rules for candidate generation and subsequent completions.

\subsection{Characterization of Sequence Power Distributions}
\label{sec:power-four-answers}
If scoring uses only the actual decoding probabilities of the sampled tokens under \(\pbase\), the autoregressive factorization directly gives \(\sum_{t=1}^{L(x)} \log \pbase(x_t\mid x_{<t})\allowbreak=\log\pbase(x)\) (including the generated EOS token). Substituting \(r(x)=\log\pbase(x)\) into \eqref{eq:kl-closed-form} yields the base \textbf{sequence power distribution} \(\target(x)\propto\pbase(x)^{1+1/\lambda}\). From the target-distribution viewpoint, the verifier-free power target approximated via random-suffix Metropolis--Hastings in \citet{karan2025reasoning} is therefore a special case of our unified framework under log-probability rewards. Here \(x\) denotes the searched segment. If, in thinking mode, search is restricted to the thinking segment \(x_{\mathrm{th}}\) under a power target and then generates the final answer \(x_{\mathrm{ans}}\) via \(\mathcal{K}_{\mathrm{ans}}(x_{\mathrm{ans}}\mid x_{\mathrm{th}})\), the full-text target is proportional to \(\pbase(x_{\mathrm{th}})^\alpha \mathcal{K}_{\mathrm{ans}}(x_{\mathrm{ans}}\mid x_{\mathrm{th}})\), and a \(T_{\mathrm{MH}}\)-step MH sampler with thinking-segment output distribution \(Q_{\mathrm{MH}}^{(T_{\mathrm{MH}})}\) outputs \(Q_{\mathrm{MH}}^{(T_{\mathrm{MH}})}(x_{\mathrm{th}})\mathcal{K}_{\mathrm{ans}}(x_{\mathrm{ans}}\mid x_{\mathrm{th}})\). By contrast, applying the power target to the complete response \((x_{\mathrm{th}},x_{\mathrm{ans}})\) yields \(\pbase(x_{\mathrm{th}},x_{\mathrm{ans}})^\alpha\). The following proposition shows that only affine transformations of the sequence log-probability induce a power distribution exactly over the space of complete sequences.

\begin{proposition}[Reward Characterization of Sequence Power Distributions]
\label{prop:power-reward}
Let \(\alpha\in\R\). On the finite support of the base distribution \(\pbase\), the ideal target distribution \(\target\) defined in \eqref{eq:kl-closed-form} coincides identically with the normalized sequence power distribution \(\pbase^\alpha / \sum_{x':\pbase(x')>0} \pbase(x')^\alpha\) if and only if, on \(\operatorname{supp}(\pbase)\), the reward function takes the form
\[
  r(x) = \lambda(\alpha-1)\log\pbase(x) + c_0,
\]
where \(c_0\) is a constant independent of the response \(x\).
\end{proposition}
\proofref{proof:reward-power}{Proof of Proposition~\ref*{prop:power-reward} in Appendix~\ref*{app:target-rl}}

\textbf{Global sequence-level renormalization differs structurally from per-token temperature sampling.} Per-token temperature sampling raises vocabulary probabilities to a power and renormalizes locally at each prefix. In contrast, the sequence power distribution raises complete-sequence probabilities to a power and renormalizes globally over the full response space. Because future local partition functions vary across prefixes, the two procedures induce different trajectory distributions.

Considering further the generation length \(L(x)\ge 1\), the perplexity of response \(x\) is defined as \(\mathrm{PPL}_{\pbase}(x)=\pbase(x)^{-1/L(x)}\), and its natural logarithm (log perplexity) equals the average negative log-probability per token~\cite{bengio2003language}. When lower perplexity is preferred, setting \(r(x)=-\log\mathrm{PPL}_{\pbase}(x)\) yields
\begin{equation}
  r(x) = \frac{\log\pbase(x)}{L(x)},
  \qquad
  \target(x) \propto \pbase(x)^{\,1+1/(\lambda L(x))}.
  \label{eq:length-power}
\end{equation}
When response length varies, scoring by log perplexity makes the effective power exponent depend on \(L(x)\): shorter responses receive a larger effective exponent \(1+1/(\lambda L(x))\), which produces stronger probability concentration among shorter equal-length responses than among longer equal-length responses. In contrast, scoring by the total log-probability \(r(x)=\log\pbase(x)=-L(x)\log\mathrm{PPL}_{\pbase}(x)\) applies a uniform exponent \(1+1/\lambda\) to all responses. Moreover, if scoring uses the sum of raw logits, the terminal weight also includes the product of the Softmax partition functions across prefixes. If scoring uses log-probabilities taken before top-\(k\)/top-\(p\) truncation, the base factor in \eqref{eq:kl-closed-form} remains the actual decoding probability \(\pbase(x)\) (see \hyperref[app:reward-logits]{Appendix~\ref*{app:reward-logits}}).

\begin{intuitionbox}[Alignment Condition for Sequence Power Targets]
Sequence log-probability (the power distribution) concentrates the base model's existing likelihood distribution. By \eqref{eq:pass-rate-criterion}, power-distribution reweighting increases the pass rate whenever the base distribution assigns a higher conditional mean weight \(\E_{\pbase}[\pbase(X)^{\alpha-1}\mid D]\) to correct responses than to incorrect ones. When high-probability modes coincide with common errors, reweighting with a stronger reward signal (such as Self-Certainty, Consilience, or an external scorer) provides better alignment than raw sequence log-probability (see the Suffix MH comparison in Section~\ref{sec:exp-setup} and Appendix Table~\ref{tab:exp1-five-bench}).
\end{intuitionbox}

\paragraph{Suffix MH for Power Targets}
Within each Suffix MH stage under a fixed generation limit of \(L_{\mathrm{cap}}\) tokens, let \(\pi_{0,L_{\mathrm{cap}}}\) denote the base trajectory distribution, with target proportional to \(\pi_{0,L_{\mathrm{cap}}}^{\alpha}\). The initial trajectory is generated from a per-token temperature proposal \(q_{L_{\mathrm{cap}}}\) whose support covers that of the base distribution. When the cap increases, only unterminated trajectories are continued. At each update, a cut position \(t\) is drawn uniformly from \(\{0,\ldots,L_{\mathrm{cap}}-1\}\). If \(t\ge L(x)\), the current state is kept; otherwise, the prefix \(h=x_{1:t}\) is retained and a new suffix \(c'\) is proposed from \(q_{L_{\mathrm{cap}}}(\cdot\mid h)\) to replace the original suffix \(c\). Because the forward and reverse probabilities of drawing this cut position are identical, the acceptance probability is
\[
  \min\!\left\{1,\,
   \frac{\pi_{0,L_{\mathrm{cap}}}(c'\mid h)^\alpha\,q_{L_{\mathrm{cap}}}(c\mid h)}
        {\pi_{0,L_{\mathrm{cap}}}(c\mid h)^\alpha\,q_{L_{\mathrm{cap}}}(c'\mid h)}
  \right\}.
\]
Our experimental configuration for exponent \(\alpha=4\) uses one quarter of the base decoding sampling temperature (\(T/4\)) as the proposal temperature, disables top-\(k\) and top-\(p\) truncation, increases the generation cap by 1,024 tokens per stage and attempts three MH updates at each stage (distinct from QUEST's original cut schedule~\cite{faria2024quest} and the fixed block-size setting in~\citet{karan2025reasoning}). Proposition~\ref{prop:alt-mh} analyzes the base conditional suffix proposal \(\pbase(\cdot\mid h)\) under a fixed target; the length ratio appearing there arises only when the cut position is drawn uniformly over the actual trajectory length.

\subsection{Trajectory Policy Gradients and Off-Policy Approximation Error}
\label{sec:policy-grad-surrogate}

Although the main text focuses on inference-time sampling, making explicit its correspondence with the reinforcement learning training objective helps clarify the approximation error of off-policy reinforcement learning on long sequences. Consider a parameterized policy \(p_\theta\) that is strictly positive on the finite support of \(\pbase\) and differentiable with respect to \(\theta\). Let the maximum trajectory length be \(L_{\max}\) (with end-of-sequence padding tokens emitted with probability \(1\) after early termination), and denote the objective by \(\mathcal J(\theta)=\E_{p_\theta}[r(X)]-\lambda\KL(p_\theta\Vert\pbase)\). Using the chain-rule factorization of the log-probability and the zero-mean identity \(\E_{p_\theta}[\nabla_\theta\log p_\theta(X)]=0\), the trajectory-level policy gradient follows directly (see \hyperref[app:seq-policy-grad]{Appendix~\ref*{app:rl-amortization}}):
\begin{equation}
  \nabla_\theta\mathcal J(\theta)
  = \E_{p_\theta}\!\left[
      \left(r(X)-\lambda\log\frac{p_\theta(X)}{\pbase(X)}\right)
      \sum_{t=1}^{L_{\max}} \nabla_\theta\log p_\theta(X_t\mid X_{<t})
    \right].
  \label{eq:kl-policy-grad}
\end{equation}
When \(p_\theta=\target\), the expression inside the parentheses reduces to the constant \(\lambda\log\E_{\pbase}[e^{r/\lambda}]\), and the gradient vanishes.

Suppose training trajectories are drawn from a behavior distribution \(b\) rather than \(p_\theta\), where \(b\) is independent of \(\theta\) and its finite support covers that of \(p_\theta\). Then the sequence importance ratio rewrites the expectation of any trajectory function \(g(X)\) as
\begin{equation}
  \E_{p_\theta}[g(X)] = \E_b\!\left[g(X)\frac{p_\theta(X)}{b(X)}\right],
  \qquad
  \frac{p_\theta(x)}{b(x)} = \prod_{t=1}^{L_{\max}} \frac{p_\theta(x_t\mid x_{<t})}{b(x_t\mid x_{<t})}.
  \label{eq:seq-ratio}
\end{equation}
Practical RL algorithms often approximate the sequence product \(\prod_{t=1}^{L_{\max}} \rho_t\) (where \(\rho_t:=p_\theta(x_t\mid x_{<t})/b(x_t\mid x_{<t})\)) by the per-token first-order sum \(1+\sum_{t=1}^{L_{\max}} (\rho_t-1)\). Suppose that on the support of \(b\), the per-step deviations satisfy \(|\rho_t-1|\le\varepsilon\) uniformly and the gradients satisfy \(\|\nabla_\theta \rho_t\|\le B_\nabla\). Then the first-order approximation error of the sequence probability ratio satisfies
\begin{equation}
  \left|\prod_{t=1}^{L_{\max}} \rho_t - 1 - \sum_{t=1}^{L_{\max}} (\rho_t-1)\right|
  \le (1+\varepsilon)^{L_{\max}} - 1 - L_{\max}\varepsilon.
  \label{eq:surrogate-error}
\end{equation}
Furthermore, let \(g\) be any bounded trajectory function independent of \(\theta\). Replacing the exact objective \(\E_b\bigl[g(X)\prod_{t=1}^{L_{\max}} \rho_t\bigr]\) with the first-order surrogate \(\E_b\bigl[g(X)(1+\sum_{t=1}^{L_{\max}} (\rho_t-1))\bigr]\) incurs a gradient error norm of at most
\begin{equation}
  \max_{x\in\operatorname{supp}(b)} |g(x)|\, L_{\max} B_\nabla \bigl[(1+\varepsilon)^{L_{\max}-1}-1\bigr]
  \label{eq:surrogate-grad-error}
\end{equation}
(see \hyperref[app:seq-policy-grad]{Appendix~\ref*{app:rl-amortization}} for the derivation). For fixed \(\varepsilon>0\), this pathwise upper bound grows exponentially with maximum sequence length \(L_{\max}\) (in tokens), reflecting the higher-order cross terms omitted by the per-token first-order approximation.

\subsection{Non-Uniform Completion Scheduling and Adaptive Quota Allocation}
\label{sec:sir-adaptive}

When candidate blocks exhibit heterogeneous conditional variances under tight compute budgets, non-uniform completion quotas can further focus rollout compute on higher-uncertainty candidates. Once the current stage generates \(M\) candidate blocks, a common strategy allocates more completions to the top half of unterminated candidates ranked by estimated expected weight (e.g., via a prefix score) and assigns a single completion to each remaining unterminated candidate. It is then necessary to verify whether the estimation variance of the low-quota candidates impairs overall convergence through the normalization denominator.

Consider the two-stage binary model in Figure~\ref{fig:budget-two-blocks} below (\(\pbase(Z^{(1)}=1\mid Z^{(0)}=1)=2/3,\;r=Z^{(1)},\;e^{1/\lambda}=3\)). If only \(1\) completion is assigned to a candidate with Stage-0 block \(Z^{(0)}=1\), its weight estimate fluctuates between \(1\) and \(3\) (whereas the true conditional expectation is \(7/3\)). Even if all other candidates use exact weights, this fluctuation still affects the selection probabilities of the entire candidate pool through the normalization denominator. The following proposition shows that as long as the quota allocation is determined before sampling the completions used to estimate weights (and does not depend on the realized outcomes of those evaluation completions), the output distribution still converges.

\begin{proposition}[Finite-Sample Error Bound Under Non-Uniform Per-Candidate Completion Allocation]
\label{prop:sir-adaptive}
Suppose the terminal reward has finite range \(\Delta_r<\infty\) on the support of \(\pbase\) and the KL coefficient \(\lambda>0\) is fixed (with \(u:=e^{\Delta_r/\lambda}\)). Consider reference-free staged resampling with at most \(S\ge 1\) stages, where each intermediate stage \(s\in\{0,\ldots,S-2\}\) independently draws \(M\ge 1\) new candidate blocks and the final stage \(s=S-1\) draws \(M\) independent continuations directly to termination (see Appendix~\ref{sec:sampler-comparison}, Proposition~\ref{prop:alt-noref} for the uniform-quota baseline). Suppose that in every intermediate stage \(s=0,\ldots,S-2\), the completion quota of each candidate block depends only on the stage index \(s\), the committed prefix \(h\), the candidate blocks already generated in that stage, and independent auxiliary randomness, and is fixed before sampling the completions used to estimate weights. Let \(m_{\mathrm{unf}}\) denote the number of unterminated candidates in that stage. If at least \(\lceil m_{\mathrm{unf}}/2\rceil\) of them each receive \(\lceil K/2^s\rceil\) independent completions (\(K\ge 1\)) and the rest each receive \(1\) completion, then the output distribution \(Q\) over complete responses satisfies
\begin{equation}
  \TV(Q,\target)
  \le \min\!\left\{
    1,\;
    \frac{S(u-1)}{M+u-1}
    + \frac{(u-1)^2}{8M}
      \left[S-1+\min\!\left\{S-1,\frac{2^{S-1}-1}{K}\right\}\right]
  \right\}.
  \label{eq:sir-adaptive-explicit}
\end{equation}
\end{proposition}
\proofref{proof:sir-adaptive}{Proof of Proposition~\ref*{prop:sir-adaptive} in Appendix~\ref*{app:sir-proofs}}

This result has three notable consequences:
\begin{enumerate}
  \item The \(S/M\) term in \eqref{eq:sir-adaptive-explicit} accounts for both the finite-candidate self-normalization error across stages and the estimation error of single-completion candidates, while the term involving \(K\) captures the estimation error of high-quota candidates. For fixed \(\Delta_r\) and \(\lambda\), \textbf{\(S/M\to 0\) suffices to guarantee convergence of the output distribution to \(\target\)} (for binary verifiers, \(\Delta_r\le 1\) holds as well).
  \item Under a binary verifier, if candidate block \(z_i\) has conditional pass rate \(p_i=\pbase(D\mid h,z_i)\), then the conditional variance of its single-completion weight equals \((e^{1/\lambda}-1)^2 p_i(1-p_i)\) exactly. Consequently, \textbf{candidate blocks whose conditional pass rate is close to \(0\) or \(1\) have conditional variance approaching zero even with a single completion}; larger completion quotas are primarily needed in the intermediate region (\(p_i\approx 1/2\)) where pass/fail uncertainty and conditional variance are largest.
  \item If a scheduling rule mixes \(m_{\mathrm{old}}\) previously cached or correlated candidate groups with \(m_{\mathrm{new}}>0\) independently drawn fresh groups at the same prefix, the single-step TV error relative to fresh-only resampling increases by at most \(m_{\mathrm{old}} u/(m_{\mathrm{old}} u+m_{\mathrm{new}})\). If it returns early whenever an already-sampled candidate terminates early, the additional TV error relative to execution without early return is at most the trigger probability of that rule (see Appendix~\ref{app:sir-proofs}). By contrast, for a fixed prefix and KL coefficient \(\lambda\), retaining one reference trajectory and sampling the remaining candidates as in \AlgoEN{} (Algorithm~\ref{alg:naive-sir}) preserves the conditional target distribution (see Proposition~\ref{prop:csir-refresh} in Appendix~\ref{sec:csir} below).
\end{enumerate}

\subsection{Single-Stage Error Under General Rewards and Multi-Stage Error Propagation}
\label{sec:sir-general-propagation}

When the reward is unbounded, the single-stage error can still be controlled via the second moment of the weights.

\begin{theorem}[Single-Stage Error and Candidate Effective Sample Size Under General Rewards]
\label{thm:general-single-pool}
Given a prefix \(h\), suppose \(w>0\) and \(\E_{\pbase}[w^2\mid h]<\infty\), with \(M\ge 1\) and \(K\ge 1\). Draw \(M\) candidate blocks independently from \(\pbase(\cdot\mid h)\) (let \(Z\sim\pbase(\cdot\mid h)\) denote a single random block), sample \(K\) independent completions for each unterminated block, and assign a single empty completion to each terminated block. Select a group with probability proportional to its mean weight \(W_m\), and then draw a completion within that group proportional to its terminal weight. Let \(Q_{M,K}\) denote the resulting distribution of the full continuation or of its first block, and let \(\pi_{\mathrm{out}}\) be the corresponding target distribution (\(\pi_{\mathrm{out}}=\pi_h\) for full continuations, and \(\pi_{\mathrm{out}}=\target(\cdot\mid h)\) when returning only the first block). Then
\begin{equation}
  \begin{aligned}
    \TV(Q_{M,K},\pi_{\mathrm{out}})
    &\le \min\!\left\{1,\; \frac{\E[W_1^2\mid h]}{M(\E[W_1\mid h])^2}\right\},\\
    \E[W_1^2\mid h]
    &= \E_{\pbase}\bigl[\CondWeight(h,Z)^2\mid h\bigr]
       + \frac{\E_{\pbase}[\Var_{\pbase}(w\mid h,Z)\mid h]}{K}.
  \end{aligned}
  \label{eq:general-single-pool}
\end{equation}
Moreover, for fixed \(K\) as \(M\to\infty\), the empirical effective sample size ratio of the candidate pool converges in probability:
\begin{equation}
  \frac{\ESS}{M}
  := \frac{\bigl(\sum_{m=1}^M W_m\bigr)^2}{M\sum_{m=1}^M W_m^2}
  \xrightarrow{\ \Pp\ }
  \frac{(\E[W_1\mid h])^2}{\E[W_1^2\mid h]}.
  \label{eq:random-ess}
\end{equation}
\end{theorem}
\proofref{proof:general-single-pool}{Proof of Theorem~\ref*{thm:general-single-pool} in Appendix~\ref*{app:sir-proofs}; see Example~\ref*{ex:sir-lower-bound} for a two-point-support \(1/M\) lower bound}

The coefficient of \(1/M\) in \eqref{eq:general-single-pool} is the reciprocal of the limiting effective sample size ratio in \eqref{eq:random-ess}, so a smaller finite-pool \(\ESS\) directly reflects stronger weight concentration.

Let \(c_{\mathrm{blk}},c_{\mathrm{suf}}>0\) denote the costs of generating a single block and a single completion, respectively, with cost accounted for by reserving \(K\) completions per block. Under a feasible single-stage budget \(\mathcal C=M(c_{\mathrm{blk}}+Kc_{\mathrm{suf}})\ge c_{\mathrm{blk}}+c_{\mathrm{suf}}\), relaxing \(M,K\ge 1\) to real numbers shows that the second-moment bound in \eqref{eq:general-single-pool} is minimized at the quota (\hyperref[proof:optimal-k]{Appendix~\ref*{app:sir-proofs}})
\begin{equation}
  K^\star = \min\!\left\{\frac{\mathcal C-c_{\mathrm{blk}}}{c_{\mathrm{suf}}},\;\max\!\left\{
    1,\;
    \sqrt{\frac{c_{\mathrm{blk}}\,\E_{\pbase}[\Var_{\pbase}(w\mid h,Z)\mid h]}
               {c_{\mathrm{suf}}\,\E_{\pbase}[\CondWeight(h,Z)^2\mid h]}}
  \right\}\right\}.
  \label{eq:optimal-k-star}
\end{equation}
When completion cost is high and within-block variance is small, Equation~\eqref{eq:optimal-k-star} selects \(K^\star=1\). Figure~\ref{fig:budget-two-blocks} evaluates Algorithm~\ref{alg:naive-sir} (with reference-trajectory retention) by exact enumeration on a two-stage binary model. Stage~0 draws \(M\) candidate blocks with \(K\) completions each and commits the selected first block \(Z^{(0)}\); Stage~1 holds \(Z^{(0)}\) fixed, retains the reference suffix, and resamples it alongside \(M-1\) fresh completions. Under a fixed Stage-0 rollout budget \(B=MK\), increasing \(M\) reduces the final-output error \(\TV(Q_1,\target)\) far more than increasing \(K\) (at \(B=16\), \((M,K)=(16,1)\) achieves a \(\TV(Q_1,\target)\) error \(7.7\times\) smaller than that of \((M,K)=(2,8)\)). At fixed \(M\in\{4,8,16,32\}\), moving from \(K=1\) to exact conditional weights (\(K=\infty\)) reduces \(\TV(Q_1,\target)\) by only \(9.0\%\)--\(12.5\%\) (\(22.8\%\) at \(M=2\)).

\begin{figure}[!htp]
  \centering
  \includegraphics[width=\linewidth]{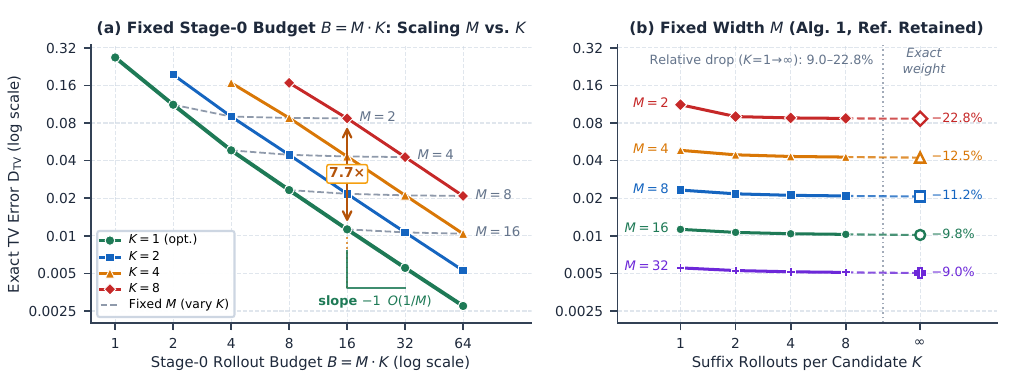}
  \vspace{-4pt}
  \caption{Exact-enumeration comparison of final-output error \(\TV(Q_1,\target)\) for Algorithm~\ref{alg:naive-sir} (with reference trajectory retention) on the two-stage binary model \(x=(Z^{(0)},Z^{(1)})\in\{0,1\}^2\) (\(\pbase(Z^{(0)}=0)=0.55\), \(\pbase(Z^{(1)}=1\mid Z^{(0)}=0)=1/11\), \(\pbase(Z^{(1)}=1\mid Z^{(0)}=1)=2/3\), \(r=Z^{(1)}\), \(e^{1/\lambda}=3\)). Stage~0 draws \(M\) candidate blocks with \(K\) completions each (\(B=MK\) Stage-0 completions) and commits the selected first block \(Z^{(0)}\); Stage~1 holds \(Z^{(0)}\) fixed, retains the selected reference suffix, and resamples the suffix alongside \(M-1\) fresh completions. (a) Exact final-output error \(\TV(Q_1,\target)\) across \((M,K)\) at fixed Stage-0 rollout budget \(B=MK\); (b) comparison at fixed \(M\) between \(K=1\) and the exact conditional-weight limit \(K=\infty\).}
  \label{fig:budget-two-blocks}
\end{figure}

Multi-stage error can be controlled via Dobrushin contraction coefficients (see~\cite{seneta1979coefficients} for the finite-state setting; the countable-state proof is self-contained in Appendix~\ref{app:sir-proofs}). For a distribution \(\mu\) and a Markov transition kernel \(\mathcal K\) on a countable state space, we write the left action of the kernel as \((\mu\mathcal K)(E):=\sum_h\mu(h)\mathcal K(E\mid h)\), and denote multi-step composition by \(\mathcal K_1\mathcal K_2\).

\vspace{-4pt}
\Needspace{5\baselineskip}
\begin{theorem}[Telescoping Upper Bound for Multi-Stage Total Variation Error]
\label{thm:tv-telescoping}
On a countable state space, consider a generative process consisting of \(S\) steps. Let \(\mathcal P_i(\cdot\mid h)\) denote the exact target transition kernel at step \(i\), and let \(\mathcal Q_i(\cdot\mid h)\) denote the average approximate transition kernel of the actual algorithm. Fix any shared initial distribution \(\mu\), and let \(\mu_{i-1}:=\mu \mathcal Q_1\cdots \mathcal Q_{i-1}\) denote the approximate state distribution prior to step \(i\) (with \(\mu_0:=\mu\)). Define the local error at state \(h\) as \(\varepsilon_i(h):=\TV\bigl(\mathcal Q_i(\cdot\mid h),\mathcal P_i(\cdot\mid h)\bigr)\), the worst-case step error as \(\bar\varepsilon_i:=\sup_h \varepsilon_i(h)\), and the Dobrushin contraction coefficient of \(\mathcal P_j\) as \(\beta_j := \sup_{h,h'} \TV\bigl(\mathcal P_j(\cdot\mid h),\mathcal P_j(\cdot\mid h')\bigr) \in [0,1]\). After \(S\) steps, the total variation distance between the approximate output distribution and the ideal target distribution satisfies (with empty products equal to \(1\))
\begin{equation}
  \TV(\mu \mathcal Q_1\cdots \mathcal Q_S,\,\mu \mathcal P_1\cdots \mathcal P_S)
  \le \sum_{i=1}^S \left(\prod_{j=i+1}^S \beta_j\right) \E_{H\sim\mu_{i-1}}[\varepsilon_i(H)]
  \le \sum_{i=1}^S \bar\varepsilon_i.
  \label{eq:tv-telescoping}
\end{equation}
\end{theorem}
\proofref{proof:tv-telescoping}{Proof of Theorem~\ref*{thm:tv-telescoping} in Appendix~\ref*{app:sir-proofs}}

When \(\beta_j\le 1\), the final expression in \eqref{eq:tv-telescoping} corresponds to the stage-by-stage TV error accumulation in Proposition~3 of \citet{li2026ets} (ETS) under controlled energy estimation error, while Proposition~\ref{prop:alt-noref} derives our explicit \(M,S,K\)-dependent rate and prefix-determined block-splitting analysis. If \(\beta_j\le\beta<1\), the contribution of step \(i\) is at most \(\beta^{S-i}\bar\varepsilon_i\).
\Needspace{5\baselineskip}
\subsection{Contraction Properties of the \AlgoEN{} Update Kernel}
\label{sec:csir}

For a fixed prefix \(h\), let \(P_h^{\mathrm{IS}}\) denote the \AlgoEN{} update kernel of Algorithm~\ref{alg:naive-sir} that retains a reference continuation, and let \(\pi_h\) be the conditional target distribution.

\vspace{-3pt}
\begin{proposition}[Contraction Bound and Cross-Stage Invariance of the \AlgoEN{} Update Kernel]
\label{prop:csir-refresh}
Suppose every group determines its completion count by the same per-block rule \(k_m=k(Z_m)\ge1\), where terminated blocks use \(k(Z_m)=1\) with a single empty completion.
\begin{enumerate}[itemsep=0pt, topsep=1pt]
  \item \label{item:csir-contract}\textbf{Fixed-prefix reversibility and contraction:} Fix a prefix \(h\), and suppose \(M\ge2\), \(0<w\le w_{\max}\), and \(G_h=\E_{\pbase}[w\mid h]>0\). Then \(P_h^{\mathrm{IS}}\) is reversible with respect to \(\pi_h\). Setting \(\vartheta:=(M-1)G_h/\bigl((M-2)G_h+2w_{\max}\bigr)\), for any initial distribution \(\mu\) and integer \(t\ge0\),
  \begin{equation}
    \TV\bigl(\mu(P_h^{\mathrm{IS}})^t,\pi_h\bigr)\le(1-\vartheta)^t\TV(\mu,\pi_h),\qquad
    \KL\bigl(\pi_h\Vert\mu(P_h^{\mathrm{IS}})^t\bigr)\le(1-\vartheta)^t\KL(\pi_h\Vert\mu).
    \label{eq:csir-contraction}
  \end{equation}
  Under bounded rewards with \(w_{\max}=\sup w\), we have \(\vartheta\ge(M-1)/(M-2+2e^{\Delta_r/\lambda})\). Reversibility still holds if completion counts are assigned by a permutation-equivariant rule over the entire pool of candidate blocks.
  \item \label{item:csir-monotone}\textbf{Cross-stage non-increasing error:} Suppose \(0<\E_{\pbase}[w]<\infty\), with fixed KL coefficient \(\lambda\), fixed base distribution \(\pbase\), and per-sequence reward \(r\). Suppose a deterministic prefix stopping rule defines block boundaries at each stage, and the stage index and committed prefix uniquely determine the sampling schedule. Then for every \(1\le s<S\), the marginal distribution of the complete trajectory satisfies
  \begin{equation}
    \TV(Q_s,\target)\le\TV(Q_{s-1},\target),\qquad
    \KL(\target\Vert Q_s)\le\KL(\target\Vert Q_{s-1}).
    \label{eq:csir-monotone}
  \end{equation}
  \item \label{item:csir-sym}\textbf{Comparison-process invariance under symmetric-statistic scheduling:} Assume per-block quotas. Suppose the sampling schedule also depends on statistics of unselected full groups from earlier stages, and these statistics are invariant to permuting those groups or permuting completions within any group. If the comparison process shares the same Stage-0 unselected-group distribution and initializes its reference trajectory from \(\target\) independently of those Stage-0 unselected groups and evolves under the same transition and scheduling rules, then the marginal distribution of the complete trajectory remains \(\target\) at every stage.
\end{enumerate}
\end{proposition}
\proofref{proof:csir-refresh}{Proof of Proposition~\ref*{prop:csir-refresh} in Appendix~\ref*{sec:csir-proof}}

Combining the comparison-process invariance in Item~\ref{item:csir-sym} with the Stage-0 single-pool KL error bound yields the uniform control over the maximum error across all stages in Theorem~\ref{thm:csir-main} of the main text.

\Needspace{5\baselineskip}
\subsection{Convergence Bounds and Theoretical Comparison of Target-Distribution Samplers}
\label{sec:sampler-comparison}
\begingroup
\setlength{\abovedisplayskip}{3.5pt plus 1pt minus 1pt}
\setlength{\belowdisplayskip}{3.5pt plus 1pt minus 1pt}
\setlength{\intextsep}{7pt plus 2pt minus 2pt}

Using the notation of Table~\ref{tab:notation}, we fix a bounded terminal reward with range \(\Delta_r:=\sup r-\inf r<\infty\) on the support of \(\pbase\) and a KL regularization coefficient \(\lambda>0\). We write \(w_{\min}:=e^{\inf r/\lambda}\), \(u:=e^{\Delta_r/\lambda}\), \(w_{\max}:=\sup w=u w_{\min}\), and \(G_\varnothing:=\E_{\pbase}[w]\). To support the unified comparison in Table~\ref{tab:sampler-theory-compare} of the main text, Table~\ref{tab:sampler-full-rates} first summarizes all explicit convergence bounds side by side against Theorem~\ref{thm:csir-main} and Proposition~\ref{prop:csir-refresh}; each baseline sampler family is then stated formally as an individual proposition below (original citations appear in Table~\ref{tab:sampler-theory-compare}, and all self-contained proofs are collected in Appendix~\ref{sec:alt-sampler-proofs}).

\begin{table}[!htp]
\centering
\caption{Full explicit TV convergence-rate comparison of inference-time samplers for \(\target\). Notation follows Table~\ref{tab:notation} and Appendices~\ref{sec:csir}--\ref{sec:sampler-comparison} (\(u:=e^{\Delta_r/\lambda}\), \(w_{\min}:=e^{\inf r/\lambda}\), \(w_{\max}:=u w_{\min}\), \(G_\varnothing:=\E_{\pbase}[w]\), \(u_{\mathrm{val}}:=u e^{2\delta_{\mathrm{val}}}\); \(M_{\mathrm{rej}},T_{\mathrm{MH}},p_0,L_{\max},\delta_{\mathrm{val}}\) are defined in Propositions~\ref{prop:alt-rej}--\ref{prop:alt-val} below, and full proofs appear in Appendices~\ref{app:sir-proofs}--\ref{sec:alt-sampler-proofs}).}
\label{tab:sampler-full-rates}
\renewcommand{\arraystretch}{1.24}
\setlength{\tabcolsep}{3.0pt}
\scriptsize
\begin{tabularx}{\linewidth}{@{}
  >{\raggedright\arraybackslash}p{2.75cm}
  >{\raggedright\arraybackslash}p{2.30cm}
  >{\raggedright\arraybackslash}p{5.65cm}
  >{\raggedright\arraybackslash}X@{}}
\toprule
\textbf{Sampler (Result)} & \textbf{Budget \& Execution} & \textbf{Explicit TV Error Upper Bound} & \textbf{Key Dependencies \& Rate Properties} \\
\midrule
Global SIR (Prop.~\ref{prop:alt-gsir}, Eq.~\eqref{eq:alt-gsir})
  & Single-stage parallel \(M\) full responses (\(S=1\))
  & \(\displaystyle \frac{1}{2M}\sqrt{\frac{u\,\Var_{\pbase}(w)}{w_{\min}G_\varnothing}} \le \frac{u-\sqrt{u}}{2M}\)
  & \(O(1/M)\); single-stage with no prefix reuse. With \(\CondWeight(\varnothing,Z^{(0)})=\E_{\pbase}[w\mid Z^{(0)}]\), the law of total variance gives\par
    \(\begin{aligned}[t]
      \Var_{\pbase}(w) &= \Var_{\pbase}(\CondWeight(\varnothing,Z^{(0)})) \\[-1pt]
                       &\quad + \E_{\pbase}[\Var_{\pbase}(w\mid Z^{(0)})].
    \end{aligned}\) \\
\addlinespace[2.5pt]
Rejection sampling (Prop.~\ref{prop:alt-rej}, Eq.~\eqref{eq:alt-rej})
  & Parallel up to \(M_{\mathrm{rej}}\) full proposals (known \(w_{\max}\))
  & \(\displaystyle \left(1-\frac{G_\varnothing}{w_{\max}}\right)^{M_{\mathrm{rej}}} \le \exp\!\left(-\frac{M_{\mathrm{rej}}G_\varnothing}{w_{\max}}\right)\)
  & Geometric decay in \(M_{\mathrm{rej}}\); exact when uncapped (mean proposals \(w_{\max}/G_\varnothing\le u\)); needs tight \(w_{\max}\). \\
\addlinespace[2.5pt]
Independent MH (Prop.~\ref{prop:alt-mh}, Eq.~\eqref{eq:alt-mh})
  & Serial \(T_{\mathrm{MH}}\)-step full proposals (\(p_0=1\))
  & \(\displaystyle \left(1-\frac{G_\varnothing}{w_{\max}}\right)^{T_{\mathrm{MH}}}\!\TV(\pbase,\target)\)
  & Geometric contraction but strictly serial across steps; full generation per step with contraction rate \(\ge 1/u\). \\
\addlinespace[2.5pt]
Random-suffix MH (Suffix MH; Prop.~\ref{prop:alt-mh}, Eq.~\eqref{eq:alt-mh})
  & Serial \(T_{\mathrm{MH}}\)-step suffix rewrites
  & \(\displaystyle \left(1-\frac{p_0 G_\varnothing}{w_{\max}}\right)^{T_{\mathrm{MH}}}\!\TV(\pbase,\target)\)
  & Reuses prefixes but remains serial; under uniform cuts \(p_0\ge 1/L_{\max}\), worst-case factor degrades to \((1-1/(u L_{\max}))^{T_{\mathrm{MH}}}\). \\
\addlinespace[2.5pt]
Uncorrected value guidance (Prop.~\ref{prop:alt-val}, Eq.~\eqref{eq:alt-val})
  & \(S\) parallel stages of \(M\) blocks scored by \(\widehat{\CondWeight}\) (no rollouts)
  & \(\begin{aligned}[t]
      &\min\Bigl\{1,\; (S-1)\tanh\!\bigl(\tfrac{\delta_{\mathrm{val}}}{2}\bigr) \\[-1pt]
      &\quad + \frac{(S-1)(u_{\mathrm{val}}-\sqrt{u_{\mathrm{val}}})+(u-\sqrt{u})}{2M}\Bigr\}
    \end{aligned}\)
  & Avoids lookahead rollouts but requires training \(\widehat{\CondWeight}\); without terminal correction, bias \((S-1)\tanh(\delta_{\mathrm{val}}/2)\) accumulates with \(S\). \\
\addlinespace[2.5pt]
Reference-free ETS (Prop.~\ref{prop:alt-noref}, Eq.~\eqref{eq:sir-uniform-bound})
  & \(S\) parallel stages of \(M\) blocks, \(K\) rollouts per unfinished block (no reference)
  & \(\displaystyle \min\!\left\{1,\;\frac{u-\sqrt{u}}{2M}\sqrt{1+\frac{S-1}{K}}\right\}\)
  & Training-free and stage-parallel; discarding scored responses each stage causes the bound to grow as \(\sqrt{1+(S-1)/K}\). \\
\addlinespace[2.5pt]
\rowcolor{softgreen}
\textbf{\AlgoEN{} (Ours, Thm.~\ref{thm:csir-main} Eq.~\eqref{eq:csir-main-bound}, Prop.~\ref{prop:csir-refresh} Eqs.~\eqref{eq:csir-contraction}--\eqref{eq:csir-monotone})}
  & \(S\) parallel stages, \(M\) Stage-0 blocks, reference retained with \(K\) rollouts per unfinished block
  & \(\begin{aligned}[t]
      &\max_{0\le s<S}\TV(Q_s,\target)
       \le \frac{1}{2M}\sqrt{\frac{u}{w_{\min}G_\varnothing}} \\[-1pt]
      &\quad\times \Bigl(\Var_{\pbase}(\CondWeight(\varnothing,Z^{(0)})) \\[-1pt]
      &\qquad + \tfrac{1}{K}\E_{\pbase}[\Var_{\pbase}(w\mid Z^{(0)})]\Bigr)^{1/2}
       \le \frac{u-\sqrt{u}}{2M}
    \end{aligned}\)
  & Training-free, stage-parallel, reuses prefix KV cache. Since \(K\ge 1\) and conditional variance is non-negative,\par
    \(\begin{aligned}[t]
      &\Var_{\pbase}(\CondWeight(\varnothing,Z^{(0)})) + \tfrac{1}{K}\E_{\pbase}[\Var_{\pbase}(w\mid Z^{(0)})] \\[-1pt]
      &\le \Var_{\pbase}(\CondWeight(\varnothing,Z^{(0)})) + \E_{\pbase}[\Var_{\pbase}(w\mid Z^{(0)})] \\[-1pt]
      &= \Var_{\pbase}(w)
    \end{aligned}\)\par
    (equal at \(K=1\); strict for \(K>1\) with positive suffix variance), so the bound is \(\le\) Global SIR for all \(S\); fixed-prefix contraction \(1-\vartheta\), non-increasing under prefix-determined schedules. \\
\bottomrule
\end{tabularx}
\end{table}

\begin{proposition}[Single-Stage Global SIR]
\label{prop:alt-gsir}
Draw \(M\ge 1\) complete responses \(X_1,\ldots,X_M\stackrel{\mathrm{i.i.d.}}{\sim}\pbase\) and resample one response with probabilities \(w(X_m)/\sum_{j=1}^M w(X_j)\). The resulting output distribution \(Q_M^{\mathrm{gSIR}}\) satisfies
\begin{equation}
  \TV(Q_M^{\mathrm{gSIR}},\target)
  \le \frac{1}{2M}\sqrt{\frac{u\,\Var_{\pbase}(w)}{w_{\min}G_\varnothing}}
  \le \frac{u-\sqrt{u}}{2M}.
  \label{eq:alt-gsir}
\end{equation}
\end{proposition}
\proofref{proof:alt-gsir}{Proof of Proposition~\ref*{prop:alt-gsir} in Appendix~\ref*{sec:alt-sampler-proofs}}

\begin{proposition}[Budget-Limited Rejection Sampling]
\label{prop:alt-rej}
Given a known upper bound \(w_{\max}=\sup w\), propose \(M_{\mathrm{rej}}\ge 1\) independent responses from \(\pbase\), accept each independently with probability \(w(X)/w_{\max}\), return the first accepted response in a predetermined order, and apply an arbitrary fallback rule if all proposals are rejected. The resulting output distribution \(Q_{M_{\mathrm{rej}}}^{\mathrm{Rej}}\) satisfies
\begin{equation}
  \TV(Q_{M_{\mathrm{rej}}}^{\mathrm{Rej}},\target)
  \le \left(1-\frac{G_\varnothing}{w_{\max}}\right)^{M_{\mathrm{rej}}}
  \le \exp\!\left(-\frac{M_{\mathrm{rej}} G_\varnothing}{w_{\max}}\right).
  \label{eq:alt-rej}
\end{equation}
Without a budget cap, rejection sampling outputs exact samples from \(\target\) with expected proposal count \(w_{\max}/G_\varnothing\le u\). Under a looser weight upper bound \(\bar w\ge w_{\max}\), \eqref{eq:alt-rej} holds with \(\bar w\) replacing \(w_{\max}\), acceptance rate \(G_\varnothing/\bar w\ge w_{\min}/\bar w\), and expected proposal count \(\bar w/G_\varnothing\le\bar w/w_{\min}\).
\end{proposition}
\proofref{proof:alt-rej}{Proof of Proposition~\ref*{prop:alt-rej} in Appendix~\ref*{sec:alt-sampler-proofs}}

\begin{proposition}[Sequence-Level Metropolis--Hastings: IMH and Random-Suffix MH (Suffix MH)]
\label{prop:alt-mh}
Initialize from \(\pbase\). Random-suffix MH (\(P_{\mathrm{SMH}}\)) selects a cut position \(0\le t<L(x)\) (for \(L(x)\ge 1\), with empty-prefix convention \(x_{1:0}=\varnothing\)) according to \(q_{\mathrm{cut}}(t\mid x)\), retains the prefix \(x_{1:t}\), resamples the suffix from \(\pbase(\cdot\mid x_{1:t})\) to form \(x'\), and accepts with probability \(\min\{1,\,w(x')q_{\mathrm{cut}}(t\mid x')/[w(x)q_{\mathrm{cut}}(t\mid x)]\}\). Let \(p_0:=\inf_{x\in\operatorname{supp}(\pbase)}q_{\mathrm{cut}}(0\mid x)>0\); independent-proposal MH (\(P_{\mathrm{IMH}}\)) is the special case \(q_{\mathrm{cut}}(0\mid x)\equiv 1\) (\(p_0=1\)). Both kernels are reversible with respect to \(\target\), and after \(T_{\mathrm{MH}}\ge 1\) steps satisfy
\begin{equation}
  \medmuskip=1.5mu\thickmuskip=3mu
  \TV(\pbase P_{\mathrm{IMH}}^{T_{\mathrm{MH}}},\target)
  \le \left(1-\frac{G_\varnothing}{w_{\max}}\right)^{T_{\mathrm{MH}}}\!\TV(\pbase,\target),\quad
  \TV(\pbase P_{\mathrm{SMH}}^{T_{\mathrm{MH}}},\target)
  \le \left(1-\frac{p_0 G_\varnothing}{w_{\max}}\right)^{T_{\mathrm{MH}}}\!\TV(\pbase,\target).
  \label{eq:alt-mh}
\end{equation}
When \(t\) is drawn uniformly over the \(L(x)\le L_{\max}\) positions of each response, the cut-probability ratio is \(L(x)/L(x')\) and \(p_0\ge 1/L_{\max}\), giving a \(T_{\mathrm{MH}}\)-step contraction factor of at most \((1-1/(u L_{\max}))^{T_{\mathrm{MH}}}\).
\end{proposition}
\proofref{proof:alt-mh}{Proof of Proposition~\ref*{prop:alt-mh} in Appendix~\ref*{sec:alt-sampler-proofs}}

\begin{proposition}[Staged Guidance with an Auxiliary Value Network Without Terminal Correction]
\label{prop:alt-val}
Consider a sampling procedure with at most \(S\ge 1\) stages. Each intermediate stage \(s\in\{0,\ldots,S-2\}\) independently draws \(M\ge 1\) candidate blocks from \(\pbase(\cdot\mid h)\) and resamples them using an auxiliary scorer \(\widehat{\CondWeight}(h,z)>0\) without final-stage importance-weight correction. The final stage \(s=S-1\) draws \(M\) independent continuations directly to termination and resamples them with exact terminal weights \(w\). With log-error \(\delta_{\mathrm{val}}:=\sup_{(h,z)\in\operatorname{supp}(\pbase)}\bigl|\log(\widehat{\CondWeight}(h,z)/\CondWeight(h,z))\bigr|<\infty\) and \(u_{\mathrm{val}}:=u e^{2\delta_{\mathrm{val}}}\), the output distribution \(Q^{\mathrm{val}}\) satisfies
\begin{equation}
  \TV(Q^{\mathrm{val}},\target)
  \le \min\!\left\{
    1,\;
    (S-1)\tanh\!\left(\frac{\delta_{\mathrm{val}}}{2}\right)
    + \frac{(S-1)\bigl(u_{\mathrm{val}}-\sqrt{u_{\mathrm{val}}}\bigr) + (u-\sqrt{u})}{2M}
  \right\}.
  \label{eq:alt-val}
\end{equation}
\end{proposition}
\proofref{proof:alt-val}{Proof of Proposition~\ref*{prop:alt-val} in Appendix~\ref*{sec:alt-sampler-proofs}}

In \eqref{eq:alt-val}, the \((S-1)\tanh(\delta_{\mathrm{val}}/2)\) term controls prefix value approximation error, while the term decaying with \(M\) controls finite-pool bias. Unlike this single-prefix uncorrected scheme, Twisted SMC with terminal correction~\cite{zhao2024twisted} recovers \(\target\) as the particle count grows under support coverage and integrability conditions (with scorer quality governing finite-particle weight variance), while REBASE~\cite{wu2024rebase} allocates expansion budgets across multiple nodes at the same depth.

\begin{proposition}[Reference-Free Staged Resampling (ETS) with Uniform Quotas]
\label{prop:alt-noref}
Apply Algorithm~1 of ETS~\cite{li2026ets} to autoregressive blockwise generation under our prefix-determined block-splitting formulation to obtain reference-free staged resampling (\(S,M,K\ge 1\)). A deterministic prefix stopping rule defines block boundaries. Each intermediate stage retains only the committed prefix \(h\), draws \(M\) fresh candidate blocks from \(\pbase(\cdot\mid h)\), and generates \(K\) independent base completions per unfinished block; the final stage \(s=S-1\) draws \(M\) independent continuations directly to termination and resamples with exact terminal weights \(w\). The output distribution \(Q\) after at most \(S\) stages satisfies
\begin{equation}
  \TV(Q,\target)
  \le \min\!\left\{
    1,\;
    \frac{e^{\Delta_r/\lambda}-e^{\Delta_r/(2\lambda)}}{2M}
    \sqrt{1+\frac{S-1}{K}}
  \right\}.
  \label{eq:sir-uniform-bound}
\end{equation}
More generally, under predetermined fixed completion quotas \(K_0,\ldots,K_{S-2}\) at intermediate stages, \eqref{eq:sir-uniform-bound} holds with \((S-1)/K\) replaced by \(\sum_{s=0}^{S-2} 1/K_s\).
\end{proposition}
\proofref{proof:alt-noref}{Proof of Proposition~\ref*{prop:alt-noref} in Appendix~\ref*{sec:alt-sampler-proofs}}

\paragraph{Theoretical Basis for Scheme Selection}
Combining Table~\ref{tab:sampler-theory-compare} of the main text with Table~\ref{tab:sampler-full-rates}, rejection sampling is particularly effective when a tight upper bound \(w_{\max}\) is known and the acceptance rate is high. For a binary verifier with \(0<p=\pbase(D)<1\) under the tight bound \(w_{\max}=e^{1/\lambda}\), the per-proposal acceptance probability is \(p+(1-p)e^{-1/\lambda}\). Auxiliary value guidance eliminates lookahead completions: when the auxiliary scorer equals the exact conditional weight \(\CondWeight(h,z)\) (\(\delta_{\mathrm{val}}=0\)), drawing blocks directly from \eqref{eq:target-transition} yields exact samples; if one still resamples among \(M\) candidates, the finite-pool error term in \eqref{eq:alt-val} remains.

For long responses, the inference budget is typically constrained jointly by parallel decoding capacity and per-stage latency. Both staged schemes evaluate prefixes in parallel while keeping the base model frozen. The reference-free scheme resamples independently in every stage, and \eqref{eq:sir-uniform-bound} separates the roles of the candidate count and the completion count in its error upper bound. \AlgoEN{} retains a scored reference trajectory whose suffix is reused in subsequent stages. For a fixed prefix, its conditional update preserves the target distribution and contracts geometrically. Under the schedules allowed by Theorem~\ref{thm:csir-main}, the Stage-0 group-weight variance controls the TV and KL error relative to \(\target\) across all stages \(0\le s<S\).
\FloatBarrier
\endgroup
\endgroup

\vspace{6pt}
\Needspace{6\baselineskip}
\begingroup
\linespread{0.965}\selectfont
\setlength{\floatsep}{3.0pt plus 1pt minus 1pt}
\setlength{\textfloatsep}{4.0pt plus 1pt minus 1pt}
\setlength{\intextsep}{4.0pt plus 1pt minus 1pt}

\section{Inference System Implementation Details and Deployment Measurements}
\label{app:sys-details}

This appendix extends the parallel execution and streaming control framework of Section~\ref{sec:parallel-exec}. It details batched scoring strategies, the interface between the algorithm layer and execution engine, distribution-preserving conditions, system evaluation metrics, and streaming deployment configurations and measurements. Appendices~\ref{sec:exec-equiv-proof}--\ref{sec:deployment-proof} provide complete proofs of concurrent execution equivalence and deployment distributional error.

\subsection{Chunked Batched Scoring and Streaming Execution Interface}
\label{sec:sys-batch-stream}
Candidates within the same stage share the input prompt and the committed prefix, and completions within the same group additionally share the candidate block. Denote the shared prefix by \(h'\), and partition a continuation \(c\) of token length \(L_c\) into \(N_{\mathrm{seg}}\) segments along \(0=t_0<t_1<\cdots<t_{N_{\mathrm{seg}}}=L_c\) (with the convention \(c_{1:0}=\varnothing\)). Whenever the prefix KV cache state matches a full forward pass, segmented incremental scoring is additive (see Appendix~\ref{sec:exec-equiv-proof} for the proof):
\begin{equation}
  \log \pbase(c\mid h')
  = \sum_{j=1}^{N_{\mathrm{seg}}} \log \pbase\!\left(c_{t_{j-1}+1:t_j} \,\middle|\, h', c_{1:t_{j-1}}\right).
  \label{eq:incremental-scoring}
\end{equation}
In stateless batched scoring, multiple ``prefix + continuation'' sequences of similar length can be packed into a tensor batch, with the vocabulary output projection computed only at continuation positions to reduce peak memory and computation. For long-sequence scoring, the continuation sequence can further be split into fixed-length chunks and advanced sequentially via the KV cache, so that full-vocabulary logits memory scales only with the chunk length rather than the total sequence length. To reuse the KV cache across continuations, the inference engine must index cached pages by ``model version + sampling configuration + prefix sequence'' and allocate new pages only for newly generated tokens. If the engine stores only raw token sequences and releases the cache, resuming a request still requires re-prefilling.

The streaming backend delivers streaming deltas and completion events in actual completion order. Single-completion mode (\(K=1\)) updates length statistics and checks soft-capping limits upon receiving each event, then scores the retained complete trajectories in a batch at the end of the stage. Multi-completion mode (\(K\ge 2\)) can score each completion as soon as it finishes. If \(N_{\mathrm u}\) independent task units (e.g., candidate trajectories) pass sequentially through generation, scoring, and verification, where each pipeline phase runs on dedicated resources with fixed per-unit times \(T_{\mathrm{gen}},T_{\mathrm{score}},T_{\mathrm{ver}}\), then the ideal pipelined latency is
\[
  T_{\mathrm{gen}}+T_{\mathrm{score}}+T_{\mathrm{ver}}
  +(N_{\mathrm u}-1)\max\{T_{\mathrm{gen}},T_{\mathrm{score}},T_{\mathrm{ver}}\}.
\]
The asynchronous callback experiment in Table~\ref{tab:sys-equiv-verify} separately measures the gain from overlapping verification with generation.

\subsection{Concurrent-Execution Equivalence Verification, Distribution-Preserving Conditions, and System Metrics}
\label{sec:sys-metrics}

Table~\ref{tab:sys-equiv-verify} and Figure~\ref{fig:exp-sys-ablation} summarize the concurrent execution ablations, equivalence verification, and completion-order hard-cutoff counterexample conducted in controlled serving benchmarks using Qwen3-1.7B on MATH-500 (hardware environment listed in Appendix~\ref{app:extra-exp}).

\begin{figure}[htp]
  \centering
  \includegraphics[width=\linewidth]{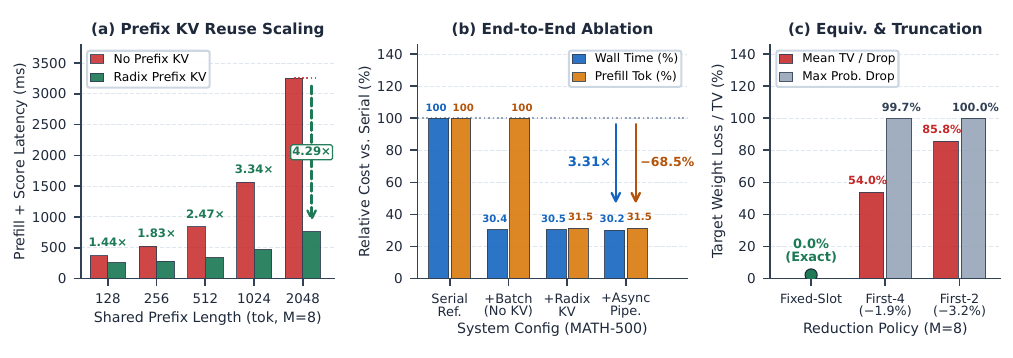}
  \vspace{-4pt}
  \caption{Controlled system ablation and concurrent distribution consistency experiments (Qwen3-1.7B, MATH-500). (a) Per-request latency speedup from Radix prefix KV cache reuse relative to uncached full prefill across shared prefix token lengths; (b) latency and prefill token overhead ablation across four cumulative system optimization levels (serial execution, batching, prefix KV reuse, and asynchronous pipelining); (c) resampling-distribution consistency relative to uncapped serial execution, comparing fixed logical-index reduction against completion-order hard cutoff.}
  \label{fig:exp-sys-ablation}
\end{figure}

\begin{table}[htp]
\centering
\vspace{-2pt}
\caption{Concurrent execution equivalence verification and completion-order cutoff counterexample for Qwen3-1.7B on MATH-500}
\label{tab:sys-equiv-verify}
\scriptsize
\setlength{\tabcolsep}{3.8pt}
\renewcommand{\arraystretch}{1.08}
\begin{tabularx}{\linewidth}{@{}>{\raggedright\arraybackslash}p{3.10cm}>{\raggedright\arraybackslash}X>{\raggedright\arraybackslash}p{5.15cm}c@{}}
\toprule
\textbf{Verification Item} & \textbf{Controlled Experimental Setup} & \textbf{Measured Deviation and Result} & \textbf{Conclusion} \\
\midrule
Incremental scoring numerical consistency & Segmented incremental scoring with shared-prefix KV cache reuse vs.\ full forward pass & Mean abs.\ per-token log-prob diff.: \(3.73\!\times\!10^{-6}\) (FP32), \(4.12\!\times\!10^{-3}\) (FP16) & \(100.0\%\) selected-index match \\
Synchronous vs.\ asynchronous pipeline consistency & Synchronous vs.\ asynchronous execution with no external verifier and with a \(500\,\mathrm{ms}\)/call external verifier & \(0\) output differences; hides \(34.6\%\) of verifier wait time and reduces end-to-end latency by \(7.9\%\) vs.\ synchronous execution at \(M=8\) & Exact character match \\
In-batch candidate order invariance & Fixed request-level RNG keys, comparing reversed vs.\ original candidate ordering within a batch & \(0\) per-token differences across all generated trajectories & Exact token match \\
Fixed logical-index reduction & \(1{,}600\) simulated random completion orders for an \(M=8\) pool, aggregated in fixed index order & \(0/1{,}600\) resampling index mismatches; total variation distance \(=0\) & Distribution preserved \\
\rowcolor{softred}
Counterexample: completion-order cutoff & Retaining only the first 4 or first 2 completed trajectories in an \(M=8\) pool & Mean TV vs.\ uncapped \(M=8\) pool \(=0.540\) (first-4) / \(0.858\) (first-2); up to \(100\%\) of pool weight discarded & Deviates from target \\
\bottomrule
\end{tabularx}
\end{table}

Two main factors govern concurrent execution equivalence.
\begin{itemize}[itemsep=0pt,topsep=1pt]
  \item \textbf{Fixed logical request keys and reduction order.} Under identical per-node computation, assigning random numbers by logical request key and reducing in fixed index order ensures that asynchronous execution reproduces serial results entry by entry (Table~\ref{tab:sys-equiv-verify}). If a shared random stream is used instead, completion order can alter sample assignments under the same seed.
  \item \textbf{Preservation of scheduling decisions.} If several streaming deltas of the same request are coalesced into a single terminal event, the system may receive the complete result before observing a cap violation. Event arrival order can also affect the moment at which the soft cap is fixed. Whenever the retained candidate set or subsequent schedule changes, its effect must be analyzed via Appendix~\ref{sec:deployment-proof}.
\end{itemize}

To evaluate both the efficiency and statistical consistency of an \AlgoEN{} engine, engineering benchmarks should track the following six categories of metrics:
\begin{enumerate}[itemsep=0pt,topsep=1pt]
  \item \textbf{Throughput and latency:} end-to-end wall-clock latency and steady-state throughput (converting forward tokens to wall-clock time is governed primarily by inference memory bandwidth during autoregressive decoding, while batched parallel candidates and prefix sharing amortize weight reads via higher arithmetic intensity);
  \item \textbf{Computational cost:} number of token positions and FLOPs processed by the base model separately across prefill, decode, and batched scoring;
  \item \textbf{Cache and memory efficiency:} token computation saved via shared prefixes, KV cache reuse ratio, KV cache swap-in/swap-out bytes, and peak memory footprint (if resuming an interrupted request requires re-prefilling, decode savings and recomputation overhead should be accounted for separately);
  \item \textbf{Trajectory utilization:} counts of rollouts initiated, completed, aborted by scheduling rules, and included in final weight aggregation;
  \item \textbf{Pipeline bottlenecks:} number of external verifier calls, per-pipeline-phase idle wait times, and critical-path pipeline latency;
  \item \textbf{Numerical consistency:} token match rate, maximum absolute log-probability deviation, and final selection match rate relative to a serial baseline implementation under fixed request-level RNG keys.
\end{enumerate}

\Needspace{6\baselineskip}
\subsection{Scheduling Rules and Ablation Experiments for Streaming Deployment}
\label{sec:prod-params-exp}

\paragraph{Per-Stage Decisions and Dispersion Definition in Single-Completion Mode}
Let the weights of the \(n\) trajectories surviving filtering in the current stage be \(W_m=e^{r(X_{m1})/\lambda}\) (including the retained reference trajectory). When \(n\ge2\), define the normalized weight dispersion
\[
  d=\frac{1-\ESS/n}{1-1/n},\qquad
  \ESS=\frac{(\sum_{m=1}^n W_m)^2}{\sum_{m=1}^n W_m^2},
\]
which equals \(0\) under uniform weights and approaches \(1\) as weight concentrates on a single trajectory. Denote by \(m_s^{\mathrm{new}}\) the number of newly sampled trajectories in stage \(s\), with \(m_0^{\mathrm{new}}=M\). Stage~0 retains one complete reference trajectory with zero committed prefix length. Before entering each stage \(s=1,\ldots,S-1\), let \(L_s^{\mathrm{rem}}\) be the remaining uncommitted length (in tokens) of the retained reference trajectory and \(d\) be the normalized weight dispersion over all valid trajectories surviving filtering in the previous stage. When search is restricted to the thinking segment, length statistics are measured up to the end of the thinking segment, and the final answer is generated afterward; under full-text scoring, lengths cover the complete generated sequence.

Let the effective token limit denote the maximum allowed token length of the searched segment (the thinking-segment cap when searching only the thinking segment). When this effective token limit is at least 2,048 tokens, entering stage \(s\) requires \(L_s^{\mathrm{rem}}\ge L_s^{\mathrm{thr}}=1{,}024\cdot2^{s-1}\). For limits below 2,048 tokens, the length threshold \(L_s^{\mathrm{thr}}\) is set to the maximum of 2 tokens and the preset initial block length. Execution stops if the remaining length is below \(L_s^{\mathrm{thr}}\), if the preset inter-stage timeout has elapsed, or if \(d\) is defined (\(n\ge 2\)) and \(d<d_{\min}\). When only a single valid trajectory is available, the dispersion check is skipped and \(d=1/2\) is used to compute the new sample count.

We take the median post-prefix token length of valid trajectories from the previous stage, rounded to the nearest integer (round-half-to-even). If this median is smaller than \(L_s^{\mathrm{thr}}\), we replace it with \(L_s^{\mathrm{rem}}\). We divide the resulting length by \(2^{S-s}\), round to the nearest integer (round-half-to-even), and round up to a multiple of the length unit (at least one unit) to obtain the incremental committed length for the current stage. For effective token limits of at least 64 tokens, one unit is 16 tokens. If committing this length leaves at most 64 tokens remaining (the tail-length threshold), we replace it with \(\lfloor L_s^{\mathrm{rem}}/2\rfloor\) rounded up to the unit grid. For effective token limits below 2,048 tokens, this tail-length threshold is replaced by \(\min(16,\max(1,\lfloor L_s^{\mathrm{rem}}/4\rfloor))\). When the effective token limit is below 64 tokens, both the length unit and the tail-length threshold are set to 1 token. Execution stops if no non-empty suffix can remain.

For \(M\ge2\), let \(m_{\max}^{\mathrm{new}}\) be the per-stage cap on newly sampled trajectories (with \(m_{\max}^{\mathrm{new}}=+\infty\) if unset). Given the newly committed prefix, sample
\[
  m_s^{\mathrm{new}}=\max\!\left\{1,\left\lceil d\min\!\left(m_{\max}^{\mathrm{new}},
    \left\lceil\frac{\lfloor M/2\rfloor}{2^{s-1}}\right\rceil\right)\right\rceil\right\}
\]
new suffixes, which together with the reference suffix form a pool of \(1+m_s^{\mathrm{new}}\) trajectories. For example, with \(M=8\) and \(S=4\), the pre-filtering pool width caps across the four stages are 8, 5, 3, and 2, respectively. Under an effective token limit of 4,096 tokens, entering the fourth stage (\(s=3\)) requires at least \(L_3^{\mathrm{thr}}=4{,}096\) remaining uncommitted tokens, so a trajectory with a non-empty committed prefix runs at most three stages.

\paragraph{Trigger Conditions for Soft Capping}
Let \(N_s=m_s^{\mathrm{new}}+\ind_{\{\text{a naturally finished reference trajectory exists in stage }s\}}\), and set \(q_s=\max(2,\lfloor N_s q_{\mathrm{frac}}\rfloor)\), with \(N_0=M\) in Stage~0. Soft capping is activated during streaming generation only when \(0<q_{\mathrm{frac}}<1\), \(m_s^{\mathrm{new}}\ge2\), \(q_s<N_s\), and the remaining per-stage token limit exceeds \(L_{\min}\). A naturally finished reference trajectory counts toward the quorum using its remaining uncommitted suffix length (in tokens), while any other reference trajectory still participates in termination-status filtering. Denoting the \(q_s\)-th shortest post-prefix token length among naturally finished trajectories in stage \(s\) by \(L_{(q_s)}\), once \(q_s\) natural completions are reached, the cap \(L_{\mathrm{soft}}=\max(L_{\min},\lceil\gamma L_{(q_s)}\rceil)\) is fixed (with distribution shift given by~\eqref{eq:softcap-tv}). Results from already-terminated requests are retained; the length check aborts only unfinished requests.

\begin{table}[!htp]
\centering
\vspace{-2pt}
\caption{Default configuration for streaming inference}
\label{tab:prod-is-params}
\setlength{\aboverulesep}{0.12ex}
\setlength{\belowrulesep}{0.12ex}
\renewcommand{\arraystretch}{0.78}
\scriptsize
\setlength{\tabcolsep}{3.0pt}
\begin{tabularx}{\linewidth}{@{}lcccX@{}}
\toprule
\textbf{Parameter / Mechanism} & \textbf{Category} & \textbf{Range} & \textbf{Default} & \textbf{Description} \\
\midrule
\texttt{candidate\_count} (\(M\)) & Sampling & Pos.\ int. & \texttt{4} & First-stage parallel candidate count; overridable per request (e.g., low-width \texttt{2} / high-width \texttt{8}). \\
\texttt{rollout\_count} (\(K\)) & Sampling & Pos.\ int. & \texttt{1} & Initial completion quota cap. Full trajectories when \(K=1\); stagewise per-group completion quotas when \(K\ge2\). \\
\texttt{stages} (\(S\)) & Sampling & Pos.\ int. & \texttt{2} & Maximum resampling stages; \texttt{1} denotes single-stage parallel sampling, and values \(\ge 2\) adaptively commit prefixes and reuse the reference trajectory. \\
\texttt{straggler\_quorum} (\(q_{\mathrm{frac}}\)) & Soft cap & \((0,1]\) or \texttt{null} & \texttt{0.75} & Computes quorum \(q_s\) from stage size \(N_s\). \texttt{null} or \texttt{1.0} disables soft capping while keeping termination-status filtering. \\
\texttt{straggler\_grace} (\(\gamma\)) & Soft cap & \(\ge 1.0\) & \texttt{1.15} & Grace multiplier relative to \(L_{(q_s)}\); trajectories finishing within \(L_{\mathrm{soft}}\) tokens are kept, while excess tail requests are aborted via streaming cancellation to free KV cache. \\
\texttt{straggler\_min\_tokens} (\(L_{\min}\)) & Soft cap & Pos.\ int. & \texttt{256} & Minimum effective token length for soft capping; answers shorter than \(L_{\min}\) tokens are unaffected. \\
\texttt{escalation\_min\_dispersion} & Early stop & \([0,1]\) & \texttt{0.25} & Weight dispersion early-stopping threshold \(d_{\min}\) (defined above). Setting \texttt{0.0} disables this criterion. \\
\midrule
Repetition abort & Default rule & Period \(\le 256\) tok.\ / 8-gram & Auto-on & Aborts on \(\ge 8\) consecutive repeats spanning \(\ge 512\) tokens, or when the final 2,048-token window after 6,144 generated tokens has \(<35\%\) unique 8-grams. \\
Termination filtering & Default rule & By stop reason & Auto-on & Prefers naturally finished completions; if none exist, falls back to length-capped and then repetition-aborted completions. \\
\texttt{scalar\_self\_certainty} & Scoring opt. & \texttt{true}/\texttt{false} & \texttt{true} & Returns per-token full-vocabulary KL scalars directly inside the vLLM sampler during generation, eliminating a second forward pass when the scoring temperature matches the sampling temperature. \\
\bottomrule
\end{tabularx}
\vspace{-4pt}
\end{table}

\paragraph{Multi-Completion Mode}
When the initial completion quota satisfies \(K\ge2\), each stage first samples candidate blocks. In non-final stages, we rank unfinished groups by prefix score (breaking ties uniformly at random) and select the top half, rounded upward. Each selected group receives \(\lceil K/2^s\rceil\) completions, and each remaining unfinished group receives one completion. If prefix scoring is unavailable, all unfinished groups receive the stage's maximum quota. The reference completion occupies one slot in its group. The final stage generates completions directly to termination, and soft capping is disabled in all stages under this mode. After termination-status filtering, filtered-out completions have their weights set to zero while the denominator of~\eqref{eq:mc-weight-est} retains the original quota.

In subsequent stages, we compute \(d\) from the weights of unselected valid groups. We estimate the block length from the median positive remaining length of valid completions in those groups, falling back to the reference suffix length if none exist. If \(d<d_{\min}\), execution stops only when the next stage is the final stage or when the remaining uncommitted token length of the reference trajectory does not exceed the planned next-block length; otherwise, one new group is sampled. In all other cases, the number of newly sampled groups follows the rounding rule of single-completion mode with the upper cap replaced by \(\min(m_{\max}^{\mathrm{new}},\max(1,M-1))\), and \(d=1/2\) when dispersion is undefined.

Under a fixed prefix, whole-pool ranking quotas are permutation-equivariant and therefore preserve reversibility (Proposition~\ref{prop:csir-refresh}). The remaining regimes have explicit error bounds: Theorem~\ref{thm:csir-main} covers per-block cross-stage convergence, Proposition~\ref{prop:sir-adaptive} covers reference-free adaptive quotas, and~\eqref{eq:deployment-tv} covers single-completion streaming deployment.

\Needspace{6\baselineskip}
\paragraph{Statistical Units of Offline Replay and Ablation Overview}
Table~\ref{tab:softcap-full-exp} (Parts I and III) and Figure~\ref{fig:exp-softcap-dispersion}(a)(b) use 16 trajectories generated per problem by Qwen3-8B: the 500 MATH-500 problems are partitioned into 2,000 pools of width \(M=4\) or 1,000 pools of width \(M=8\), and the 1,319 GSM8K problems into 2,638 pools of width \(M=8\). In Parts I and II, pool trigger rate and uncapped pool share are percentages of candidate pools; P95 and P99 reductions measure per-pool critical-path token length relative to the matched uncapped baseline; Token Saved is the relative reduction in generated output tokens; TV is the mean single-pool filtering shift under~\eqref{eq:softcap-tv}; Aborted Acc.\ is the ground-truth accuracy of the aborted trajectories themselves in offline replay; and \(\Delta\) (pp) compares expected resampling accuracy against each matched uncapped baseline (in Part II, uncapped baselines are 92.55\% for Regime 1 and 67.73\% for Regime 2; Hard First-\(k\) keeps the first \(k\) completed trajectories out of \(M\), and default soft cap uses \(q_{\mathrm{frac}}=0.75,\gamma=1.15,L_{\min}=256\) tokens).

Part III groups Stage-0 pools into low-\(d\) (\(d<0.25\)) and high-\(d\) (\(d\ge 0.25\)) subsets, where All-Correct (Low-\(d\)) is the fraction of low-\(d\) pools in which all \(M\) candidates are correct; the Self-Certainty row uses the original scaling factor \(c_{\mathrm{sc}}=1\), whereas our default deployment sets \(c_{\mathrm{sc}}=\tau_{\mathrm{score}}=0.7\) (Appendix~\ref{app:reward-logits}).

Part IV and Figure~\ref{fig:exp-softcap-dispersion}(c)(d) report end-to-end online measurements relative to each row's matched uncapped, no-early-stop \AlgoEN{} baseline (Figure~\ref{fig:exp-softcap-dispersion}(d) plots all nine combined soft-cap plus early-stop runs: the combined ablation row on DeepSeek-R1-Distill-Qwen-1.5B plus the eight cross-model rows; LiveCodeBench rows omit per-problem latency; AIME and HMMT+APEX refer to AIME 2024+2025 and HMMT+APEX 2025+2026, and medium (8K) denotes Qwen3 medium thinking effort with an 8K-token thinking cap). Mean Lat.\ and P95 Lat.\ measure per-problem latency, Gen.\ Tok./Prob.\ counts generated tokens per problem, \textbf{Batch Speedup} is the ratio of full-batch wall-clock runtime (baseline divided by streaming control), and \(\mathbf{W{\to}C / C{\to}W}\) counts wrong-to-correct and correct-to-wrong per-problem flips. Across the nine combined end-to-end online runs in Part~IV, streaming controls improve both accuracy and runtime in six runs (up to \(1.78\times\) batch speedup and \(29.4\%\) token savings on HMMT+APEX, and \(+4.00\)~pp on LiveCodeBench). In tasks where valid solutions concentrate in the longest tail (such as Qwen4-35B-A3B in off mode on AIME), disabling or relaxing the straggler cap (\texttt{straggler\_quorum=null}) preserves the full uncapped accuracy (76.67\%).

\begin{table}[!htp]
\centering
\caption{Offline replay, controlled simulation, and end-to-end online results for streaming inference}
\label{tab:softcap-full-exp}
\setlength{\aboverulesep}{0.18ex}
\setlength{\belowrulesep}{0.18ex}
\renewcommand{\arraystretch}{0.99}
\fontsize{7.0pt}{9.5pt}\selectfont
\setlength{\tabcolsep}{1.2pt}
\begin{tabularx}{\linewidth}{@{}Xrrrrrrrr@{}}
\toprule
\multicolumn{9}{@{}l}{\textbf{(I) Soft-cap sweep for Qwen3-8B on MATH-500 (8,000 trajectories) and GSM8K (21,104 trajectories) (soft cap: \(q_{\mathrm{frac}}=0.75,\;L_{\min}=256\) tokens)}} \\
\midrule
\textbf{Dataset / Width / Reward \& Control} & \shortstack{\textbf{Pool}\\\textbf{Trig.}} & \shortstack{\textbf{Uncapped}\\\textbf{Pool}} & \shortstack{\textbf{P95}\\\textbf{Red.}} & \shortstack{\textbf{P99}\\\textbf{Red.}} & \shortstack{\textbf{Token}\\\textbf{Saved}} & \textbf{TV} & \shortstack{\textbf{Aborted}\\\textbf{Acc.}} & \shortstack{\textbf{Exp.\ Acc.}\\\textbf{(\(\Delta\) pp)}} \\
\midrule
MATH-500, \(M=8\), Self-Cert., Uncapped baseline & 0.0\% & 100.0\% & 0.0\% & 0.0\% & 0.0\% & 0.000 & -- & 87.50\% (\(0.00\)) \\
\quad Hard First-4 (50\%) & 100.0\% & 0.0\% & 55.7\% & 65.6\% & 17.3\% & 0.293 & 84.4\% & 87.30\% (\(-0.21\)) \\
\quad Hard First-6 (75\%) & 100.0\% & 0.0\% & 40.5\% & 49.6\% & 9.1\% & 0.109 & 83.4\% & 87.54\% (\(+0.04\)) \\
\quad Soft cap (\(\gamma=1.05\)) & 79.2\% & 20.8\% & 37.5\% & 47.0\% & 7.9\% & 0.057 & 76.8\% & 87.58\% (\(+0.08\)) \\
\rowcolor{softgreen}
\quad Soft cap (\(\gamma=1.15\)) & 45.6\% & 54.4\% & \textbf{31.5\%} & \textbf{42.0\%} & 6.4\% & \textbf{0.023} & \textbf{65.1\%} & \textbf{87.53\% (\(+0.03\))} \\
\quad Soft cap (\(\gamma=1.30\)) & 26.6\% & 73.4\% & 24.4\% & 34.4\% & 5.0\% & 0.013 & 53.2\% & 87.56\% (\(+0.05\)) \\
\quad Soft cap (\(\gamma=1.50\)) & 15.9\% & 84.1\% & 18.3\% & 29.0\% & 3.8\% & 0.007 & 43.6\% & 87.52\% (\(+0.01\)) \\
\quad Soft cap (\(\gamma=2.00\)) & 5.3\% & 94.7\% & 11.3\% & 24.0\% & 2.5\% & 0.002 & 40.0\% & 87.50\% (\(0.00\)) \\
\addlinespace[0.5pt]
MATH-500, \(M=4\), Self-Cert., Hard First-2 (50\%) & 100.0\% & 0.0\% & 50.5\% & 54.5\% & 18.0\% & 0.321 & 84.7\% & 86.43\% (\(-0.76\)) \\
MATH-500, \(M=4\), Self-Cert., Hard First-3 (75\%) & 100.0\% & 0.0\% & 33.3\% & 31.4\% & 9.3\% & 0.133 & 83.6\% & 86.90\% (\(-0.29\)) \\
\rowcolor{softgreen}
MATH-500, \(M=4\), Self-Cert., Default soft cap & 33.8\% & \textbf{66.2\%} & \textbf{23.5\%} & \textbf{28.3\%} & 6.7\% & \textbf{0.032} & \textbf{67.9\%} & \textbf{87.10\% (\(-0.09\))} \\
\addlinespace[0.5pt]
MATH-500, \(M=8\), Qwen2.5-Math-PRM-7B, Hard First-6 & 100.0\% & 0.0\% & 40.5\% & 49.6\% & 9.1\% & 0.224 & 83.4\% & 88.81\% (\(+0.49\)) \\
\rowcolor{softgreen}
MATH-500, \(M=8\), Qwen2.5-Math-PRM-7B, Default soft cap & 45.6\% & 54.4\% & 31.5\% & 42.0\% & 6.4\% & \textbf{0.060} & 65.1\% & \textbf{88.83\% (\(+0.50\))} \\
MATH-500, \(M=8\), Consil., Hard First-6 & 100.0\% & 0.0\% & 40.5\% & 49.6\% & 9.1\% & 0.274 & 83.4\% & 85.86\% (\(+0.58\)) \\
\rowcolor{softgreen}
MATH-500, \(M=8\), Consil., Default soft cap & 45.6\% & 54.4\% & 31.5\% & 42.0\% & 6.4\% & \textbf{0.082} & 65.1\% & \textbf{85.84\% (\(+0.56\))} \\
\addlinespace[0.5pt]
GSM8K, \(M=8\), Self-Cert., Hard First-6 & 100.0\% & 0.0\% & 18.6\% & 41.1\% & 2.7\% & 0.126 & 92.3\% & 94.12\% (\(-0.13\)) \\
\rowcolor{softgreen}
GSM8K, \(M=8\), Self-Cert., Default soft cap & 18.5\% & \textbf{81.5\%} & 9.9\% & 32.5\% & 0.9\% & \textbf{0.008} & 79.0\% & \textbf{94.24\% (\(0.00\))} \\
\midrule
\multicolumn{9}{@{}l}{\textbf{(II) Controlled two-regime log-normal simulation (20,000 simulated pools of width \(M=8\), binary verifier \(\lambda=0.5\))}} \\
\midrule
\textbf{Simulation Regime \& Cap Control} & \shortstack{\textbf{Pool}\\\textbf{Trig.}} & \shortstack{\textbf{Uncapped}\\\textbf{Pool}} & \multicolumn{2}{r}{\textbf{P95 Red.}} & \multicolumn{2}{r}{\textbf{TV}} & \multicolumn{2}{r}{\textbf{Exp.\ Acc.\ (\(\Delta\) pp)}} \\
\midrule
Regime 1 (heavy-tailed errors, 15\% ultra-long errors), Hard First-4 & 100.0\% & 0.0\% & \multicolumn{2}{r}{88.8\%} & \multicolumn{2}{r}{0.445} & \multicolumn{2}{r}{93.84\% (\(+1.29\))} \\
\rowcolor{softgreen}
\quad Soft cap (\(\gamma=1.15\)) & 89.9\% & 10.1\% & \multicolumn{2}{r}{\textbf{50.0\%}} & \multicolumn{2}{r}{\textbf{0.105}} & \multicolumn{2}{r}{\textbf{94.34\% (\(+1.80\))}} \\
\quad Loose soft cap (\(\gamma=2.00\)) & 65.2\% & 34.8\% & \multicolumn{2}{r}{30.1\%} & \multicolumn{2}{r}{0.048} & \multicolumn{2}{r}{94.13\% (\(+1.59\))} \\
Regime 2 (long-chain required, 25\% ultra-long correct responses), Hard First-4 & 100.0\% & 0.0\% & \multicolumn{2}{r}{70.7\%} & \multicolumn{2}{r}{0.693} & \multicolumn{2}{r}{26.23\% (\(-41.50\))} \\
\quad Soft cap (\(\gamma=1.15\)) & 91.0\% & 9.0\% & \multicolumn{2}{r}{23.6\%} & \multicolumn{2}{r}{0.387} & \multicolumn{2}{r}{44.75\% (\(-22.98\))} \\
\quad Loose soft cap (\(\gamma=2.00\)) & 53.5\% & 46.5\% & \multicolumn{2}{r}{6.8\%} & \multicolumn{2}{r}{0.227} & \multicolumn{2}{r}{52.44\% (\(-15.29\))} \\
\midrule
\multicolumn{9}{@{}l}{\textbf{(III) Qwen3-8B Stage-0 pools grouped by weight dispersion (MATH-500; low dispersion denotes \(d<0.25\))}} \\
\midrule
\textbf{Reward Signal \& Pool Width} & \textbf{Avg.\ \(d\)} & \shortstack{\textbf{Low-\(d\)}\\\textbf{Pool}} & \multicolumn{2}{r}{\textbf{Low-\(d\) Acc.}} & \multicolumn{2}{r}{\textbf{All-Correct (Low-\(d\))}} & \multicolumn{2}{r}{\textbf{High-\(d\) Acc.}} \\
\midrule
Qwen2.5-Math-PRM-7B (\(\lambda=0.10\)), \(M=4\) & 0.308 & \textbf{53.3\%} & \multicolumn{2}{r}{\textbf{97.9\%}} & \multicolumn{2}{r}{95.8\%} & \multicolumn{2}{r}{76.1\%} \\
Qwen2.5-Math-PRM-7B (\(\lambda=0.10\)), \(M=8\) & 0.309 & \textbf{54.3\%} & \multicolumn{2}{r}{\textbf{98.8\%}} & \multicolumn{2}{r}{95.0\%} & \multicolumn{2}{r}{76.1\%} \\
Consilience (\(\lambda=2.00\)), \(M=4\) & 0.442 & \textbf{25.9\%} & \multicolumn{2}{r}{\textbf{91.6\%}} & \multicolumn{2}{r}{85.5\%} & \multicolumn{2}{r}{83.3\%} \\
Consilience (\(\lambda=2.00\)), \(M=8\) & 0.489 & \textbf{16.1\%} & \multicolumn{2}{r}{\textbf{94.2\%}} & \multicolumn{2}{r}{86.3\%} & \multicolumn{2}{r}{83.3\%} \\
Self-Certainty (\(\lambda=0.25,\;c_{\mathrm{sc}}=1\)), \(M=4\) & 0.760 & 2.5\% & \multicolumn{2}{r}{95.5\%} & \multicolumn{2}{r}{86.3\%} & \multicolumn{2}{r}{86.9\%} \\
\midrule
\multicolumn{9}{@{}l}{\textbf{(IV) End-to-end online measurements vs.\ matched uncapped, no-early-stop \AlgoEN{} baseline (top 4: ablation; bottom 8: both enabled)}} \\
\midrule
\textbf{Model, Benchmark \& Streaming Control} & \textbf{Acc.} & \shortstack{\textbf{\(\Delta\)}\\\textbf{(pp)}} & \shortstack{\textbf{Gen.\ Tok./}\\\textbf{Prob.}} & \shortstack{\textbf{Token}\\\textbf{Saved}} & \shortstack{\textbf{Mean}\\\textbf{Lat.(s)}} & \shortstack{\textbf{P95}\\\textbf{Lat.(s)}} & \shortstack{\textbf{Batch}\\\textbf{Speedup}} & \shortstack{\textbf{W\(\to\)C /}\\\textbf{C\(\to\)W}} \\
\midrule
DeepSeek-R1-Distill-Qwen-1.5B, MATH-500 (\(M\!=\!4\)), Baseline & 86.80\% & \(0.00\) & 24,007 & 0.0\% & 444.1 & 1,165 & \(1.00\times\) & -- \\
\quad Early stop only (\(d_{\min}=0.25\)) & 88.00\% & \(+1.20\) & 23,665 & 1.4\% & 437.3 & 1,205 & \(1.01\times\) & \(+24\)/\(-18\) \\
\quad Soft cap only (\(q_{\mathrm{frac}}=0.75,\;\gamma=1.15\)) & 88.60\% & \(+1.80\) & 22,315 & 7.0\% & 389.3 & 1,196 & \(1.12\times\) & \(+27\)/\(-18\) \\
\rowcolor{softgreen}
\quad Both (soft cap + early stop) & \textbf{89.60\%} & \textbf{\(+2.80\)} & \textbf{21,650} & \textbf{9.8\%} & \textbf{369.2} & \textbf{1,145} & \textbf{\(1.20\times\)} & \(+33\)/\(-19\) \\
\addlinespace[0.5pt]
Qwen4-35B-A3B low, HMMT+APEX (75 prob., \(M\!=\!4\)) & \textbf{42.67\%} & \textbf{\(+2.67\)} & 72,311 & \textbf{19.9\%} & 535.6 & 1,502 & \textbf{\(1.49\times\)} & \(+6\)/\(-4\) \\
\rowcolor{softgreen}
Qwen4-35B-A3B low, HMMT+APEX (75 prob., \(M\!=\!8\)) & \textbf{42.67\%} & \textbf{\(+2.67\)} & 156,571 & \textbf{29.4\%} & 933.5 & 2,478 & \textbf{\(1.78\times\)} & \(+6\)/\(-4\) \\
\rowcolor{softgreen}
Qwen3-8B, LiveCodeBench (100 prob., \(M\!=\!8\)) & \textbf{29.00\%} & \textbf{\(+4.00\)} & 4,230 & \textbf{7.6\%} & -- & -- & -- & \textbf{\(+4\)/\(0\)} \\
Qwen3-8B, LiveCodeBench (100 prob., \(M\!=\!16\)) & \textbf{28.00\%} & \(+1.00\) & 7,560 & 11.4\% & -- & -- & -- & \(+2\)/\(-1\) \\
Qwen3-1.7B medium (8K), AIME (60 prob., \(M\!=\!8\)) & \textbf{50.00\%} & \(+1.67\) & 163,269 & 1.3\% & 1,077.0 & 1,456 & \(1.01\times\) & \(+4\)/\(-3\) \\
\addlinespace[0.5pt]
Qwen4-35B-A3B high, HMMT+APEX (75 prob., \(M\!=\!8\)) & 38.67\% & \(-2.67\) & 161,944 & 27.4\% & 858.6 & 2,137 & \(1.58\times\) & \(+2\)/\(-4\) \\
Qwen4-35B-A3B low, AIME (60 prob., \(M\!=\!8\)) & 90.00\% & \(-5.00\) & 67,964 & 28.2\% & 385.2 & 1,289 & \(1.70\times\) & \(0\)/\(-3\) \\
Qwen4-35B-A3B off, AIME (60 prob., \(M\!=\!8\)) & 51.67\% & \(-25.00\) & 29,308 & 29.6\% & 191.0 & 663 & \(1.64\times\) & \(+4\)/\(-19\) \\
\bottomrule
\end{tabularx}
\end{table}

\begin{figure}[!htp]
  \centering
  \includegraphics[width=\linewidth]{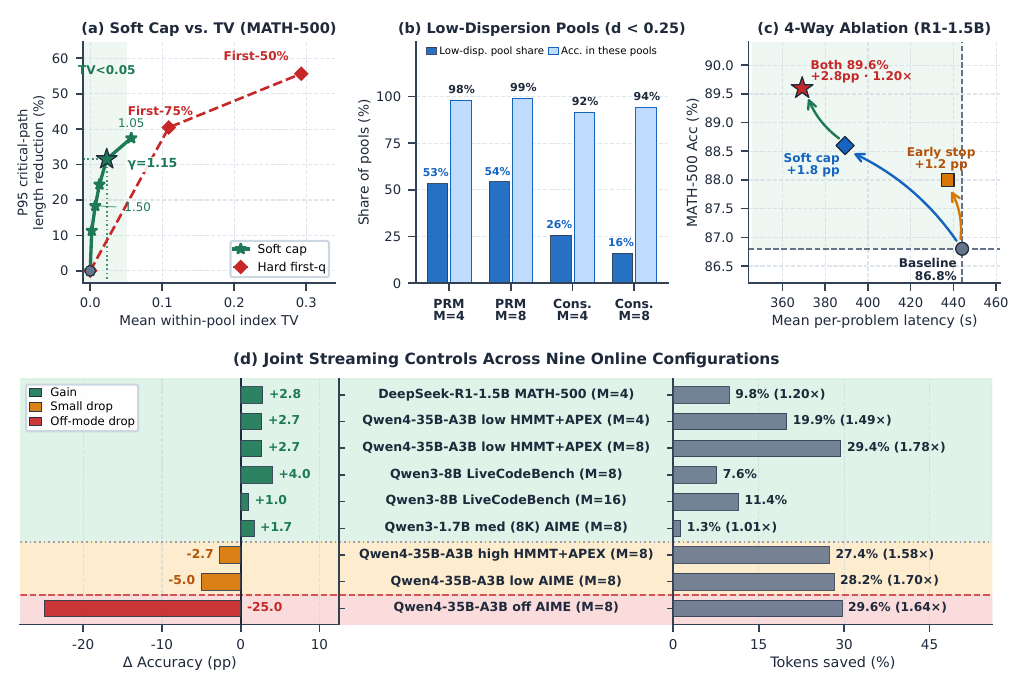}
  \vspace{-4pt}
  \caption{Ablation experiments for streaming inference. (a) P95 reduction in per-pool critical-path token length and mean per-pool TV distance relative to the uncapped baseline in MATH-500 offline replay; (b) share and expected accuracy of low-dispersion (\(d<0.25\)) Stage-0 pools on MATH-500 (Qwen3-8B); (c) four-way streaming-control ablation on DeepSeek-R1-Distill-Qwen-1.5B over MATH-500; (d) accuracy change (pp), generated-token savings, and full-batch wall-clock speedup relative to matched uncapped, no-early-stop \AlgoEN{} baselines across all nine combined (soft-cap plus early-stop) end-to-end online experiments.}
  \label{fig:exp-softcap-dispersion}
\end{figure}
\FloatBarrier
\endgroup

\vspace{6pt}
\Needspace{6\baselineskip}
\section{Full Experimental Setup and Additional Results}
\label{app:extra-exp}

This appendix supplements Section~\ref{sec:experiments} with the eight benchmark configurations (Table~\ref{tab:exp-benchmarks}), the complete list of open-weight models and repository links (Table~\ref{tab:exp-models}), full numerical tables for all comparisons, hyperparameter sensitivity ablations, per-subject radar plots, and cross-model scaling curves. A comprehensive comparison of related work and algorithm variants is provided in Appendix~\ref{sec:related-comparison}; Figures~\ref{fig:exp-multidomain-radar}, \ref{fig:exp-pareto-overhead}, \ref{fig:exp-rl-comparison}, and~\ref{fig:exp-reward-ceiling} from the main text are not repeated here.

\paragraph{Hardware Environment, Output Limits, and Evaluation Metrics}
All inference evaluations and system ablations are executed with the vLLM continuous-batching engine on NVIDIA A100-SXM4 (80\,GB), L4 (24\,GB), RTX PRO 6000 (96\,GB), and Tesla T4 (15\,GB) GPUs. Except in the length-sensitivity ablation, each model uses its native context limit or a preset maximum output-length limit (throughout, \(1\mathrm{K}=1{,}024\) tokens): 40K tokens (40,960 tokens) for the Qwen3 series, Qwen3.8-27B, and Qwen4-35B-A3B; 32K tokens for Qwen2.5-Coder-7B-Instruct, Qwen2.5-7B-Instruct, and Llama-3.1-Tulu-3-8B-SFT; a 16K-token maximum output limit for DeepSeek-R1-Distill-Qwen-1.5B; and 4K tokens for the Qwen2.5-Math-7B series. For the Qwen3 series, the medium thinking-effort level enforces an 8K-token thinking cap (denoted medium (8K)).

Evaluation metrics fall into three groups: (i) performance metrics, including per-benchmark accuracy or single-sample pass rate (\(\mathrm{pass@1}\)), the unweighted five-benchmark macro-average, and the length-truncation rate (fraction of problems whose selected final response reaches the output token limit); (ii) compute and wall-clock metrics, including per-problem forward tokens and forward-token multiplier (relative to base single-sample decoding of the same model and benchmark at \(1.00\times\)), wall-clock latency multiplier, parallel efficiency (the ratio of forward-token multiplier to latency multiplier), and mean/P50/P90/P95 per-problem wall-clock latency and output token-length statistics (because each autoregressive decode step streams model weights and the active KV cache from device memory, converting forward tokens into wall-clock time depends directly on inference memory bandwidth, arithmetic intensity, and concurrent batch size; accordingly, the main text reports hardware-agnostic forward tokens and this appendix reports measured wall-clock conversions under our evaluation setup); and (iii) discrimination and significance metrics, including global and within-problem ROC-AUC as well as two-sided exact McNemar tests. Here, ROC-AUC is the probability that a randomly chosen correct response scores higher than an incorrect one, plus half the tie probability; all-correct or all-incorrect problems contribute no within-problem pairs.

\begin{table}[!htp]
\centering
\caption{Overview of the eight evaluation benchmarks}
\label{tab:exp-benchmarks}
\renewcommand{\arraystretch}{1.06}
\footnotesize
\begin{tabularx}{\linewidth}{@{}
  >{\raggedright\arraybackslash}p{3.45cm}
  >{\centering\arraybackslash}p{1.25cm}
  >{\raggedright\arraybackslash}p{2.35cm}
  >{\raggedright\arraybackslash}p{3.15cm}
  >{\raggedright\arraybackslash}X@{}}
\toprule
\textbf{Benchmark} & \textbf{\# Prob.} & \textbf{Domain} & \textbf{Metric} & \textbf{Task Description} \\
\midrule
HumanEval+~\cite{chen2021evaluating,liu2023evalplus} & 164 & Code completion & Pass rate (extended unit tests) & Python synthesis (\texttt{evalplus/humanevalplus}, full test split) \\
LiveCodeBench~\cite{jain2025livecodebench} & 100 & Competitive coding & Pass rate (contest judge) & \texttt{livecodebench/\allowbreak code\_generation\_lite} (\texttt{test6.jsonl}, rev.\ \texttt{0fe84c39}; 25 easy / 30 medium / 45 hard, SHA-256 seed 20261104) \\
GPQA-Diamond~\cite{rein2024gpqa} & 198 & Science QA & Accuracy (4-way multiple-choice) & Graduate-level physics, chemistry, biology (\texttt{fingertap/GPQA-Diamond}, full) \\
MATH-500~\cite{lightman2024verify} & 500 & Competition math & Accuracy (symbolic equiv.) & Multi-step derivations (\texttt{HuggingFaceH4/MATH-500}, rev.\ \texttt{6e4ed1a2}, full) \\
GSM8K~\cite{cobbe2021verifiers} & 1,319 & Grade-school math & Accuracy (numerical equiv.) & Multi-step arithmetic (\texttt{openai/grade-school-math}, full official test split) \\
AIME 2024+2025 & 60 & Competition math & Accuracy (integer match) & Olympiad math (\texttt{HuggingFaceH4/aime\_2024} 30 + \texttt{MathArena/aime\_2025} 30) \\
HMMT+APEX 2025+2026 & 75 & Competition math & Accuracy (symbolic equiv.) & Full \texttt{MathArena/hmmt\_feb\_2026} (33) + \texttt{hmmt\_nov\_2025} (30) + \texttt{apex\_2025} (12) \\
HLE-Verified & 100 & Interdisciplinary MC & Accuracy (exact option) & \texttt{skylenage-ai/HLE-Verified} Gold text MC (100 category-stratified, seed 20261204; base ref.) \\
\bottomrule
\end{tabularx}
\end{table}

\begin{table}[!htp]
\centering
\caption{Summary of open-weight base models, RL comparison models, and external reward models}
\label{tab:exp-models}
\renewcommand{\arraystretch}{1.12}
\setlength{\tabcolsep}{3.0pt}
\scriptsize
\begin{tabularx}{\linewidth}{@{}
  >{\raggedright\arraybackslash}p{4.05cm}
  >{\raggedright\arraybackslash}p{2.45cm}
  >{\raggedright\arraybackslash}X
  >{\raggedright\arraybackslash}p{3.05cm}@{}}
\toprule
\textbf{Model Name} & \textbf{Experimental Role} & \textbf{Open-Weight Repository (Hugging Face)} & \textbf{Reference} \\
\midrule
\multicolumn{4}{@{}l}{\textbf{(I) Base and SFT Models}} \\
Qwen3-1.7B & 5 benchmarks, cross-scale, streaming & \href{https://huggingface.co/Qwen/Qwen3-1.7B}{\texttt{Qwen/Qwen3-1.7B}} & \cite{qwen2025qwen3} \\
Qwen3-4B & Cross-scale (4B) & \href{https://huggingface.co/Qwen/Qwen3-4B}{\texttt{Qwen/Qwen3-4B}} & \cite{qwen2025qwen3} \\
Qwen3-8B & 5 benchmarks, ablation, streaming & \href{https://huggingface.co/Qwen/Qwen3-8B}{\texttt{Qwen/Qwen3-8B}} & \cite{qwen2025qwen3} \\
Qwen3-14B & Cross-scale (14B) & \href{https://huggingface.co/Qwen/Qwen3-14B}{\texttt{Qwen/Qwen3-14B}} & \cite{qwen2025qwen3} \\
Qwen3-30B-A3B & Cross-scale (30B MoE) & \href{https://huggingface.co/Qwen/Qwen3-30B-A3B}{\texttt{Qwen/Qwen3-30B-A3B}} & \cite{qwen2025qwen3} \\
Qwen3.8-27B & Cross-scale (27B dense) & \href{https://huggingface.co/Qwen/Qwen3.8-27B}{\texttt{Qwen/Qwen3.8-27B}} & \cite{qwen2026qwen38} \\
Qwen4-35B-A3B & Cross-scale (35B MoE), streaming & \href{https://huggingface.co/Qwen/Qwen4-35B-A3B-FP8}{\texttt{Qwen/Qwen4-35B-A3B-FP8}} & \cite{qwen2026qwen4} \\
Qwen2.5-Coder-7B-Instruct & Code same-origin ref. & \href{https://huggingface.co/Qwen/Qwen2.5-Coder-7B-Instruct}{\texttt{Qwen/Qwen2.5-Coder-7B-Instruct}} & \cite{hui2024qwen25coder} \\
Qwen2.5-Math-7B-Instruct & Math same-pretraining ref. & \href{https://huggingface.co/Qwen/Qwen2.5-Math-7B-Instruct}{\texttt{Qwen/Qwen2.5-Math-7B-Instruct}} & \cite{yang2024qwen25math} \\
Qwen2.5-Math-7B (Raw) & Raw pretrained base ref. & \href{https://huggingface.co/Qwen/Qwen2.5-Math-7B}{\texttt{Qwen/Qwen2.5-Math-7B}} & \cite{yang2024qwen25math} \\
DeepSeek-R1-Distill-Qwen-1.5B & Same-origin (16K), length comp., streaming & \href{https://huggingface.co/deepseek-ai/DeepSeek-R1-Distill-Qwen-1.5B}{\texttt{deepseek-ai/DeepSeek-R1-Distill-Qwen-1.5B}} & \cite{deepseek2025r1} \\
Llama-3.1-Tulu-3-8B-SFT & Same-SFT-origin ref. & \href{https://huggingface.co/allenai/Llama-3.1-Tulu-3-8B-SFT}{\texttt{allenai/Llama-3.1-Tulu-3-8B-SFT}} & \cite{grattafiori2024llama3,lambert2024tulu3} \\
Qwen2.5-7B-Instruct & General same-pretraining ref. & \href{https://huggingface.co/Qwen/Qwen2.5-7B-Instruct}{\texttt{Qwen/Qwen2.5-7B-Instruct}} & \cite{qwen2024qwen25} \\
\midrule
\multicolumn{4}{@{}l}{\textbf{(II) RL Comparison Models (Direct SFT\(\to\)RL, Multi-Stage SFT\(\to\)DPO\(\to\)RLVR, and Same-Pretraining RL)}} \\
AceCoder-Qwen2.5-Coder-7B-Ins-RM & Direct same-origin code RL & \href{https://huggingface.co/TIGER-Lab/AceCoder-Qwen2.5-Coder-7B-Ins-RM}{\texttt{TIGER-Lab/AceCoder-Qwen2.5-Coder-7B-Ins-RM}} & \cite{zeng2025acecoder} \\
AceCoder-Qwen2.5-Coder-7B-Ins-Rule & Direct same-origin code RL & \href{https://huggingface.co/TIGER-Lab/AceCoder-Qwen2.5-Coder-7B-Ins-Rule}{\texttt{TIGER-Lab/AceCoder-Qwen2.5-Coder-7B-Ins-Rule}} & \cite{zeng2025acecoder} \\
DeepScaleR-1.5B-Preview & Direct same-origin RL (16K) & \href{https://huggingface.co/agentica-org/DeepScaleR-1.5B-Preview}{\texttt{agentica-org/DeepScaleR-1.5B-Preview}} & \cite{luo2025deepscaler} \\
Llama-3.1-Tulu-3-8B (RLVR) & SFT\(\to\)DPO\(\to\)RLVR general RL & \href{https://huggingface.co/allenai/Llama-3.1-Tulu-3-8B}{\texttt{allenai/Llama-3.1-Tulu-3-8B}} & \cite{lambert2024tulu3} \\
Qwen-2.5-Math-7B-SimpleRL-Zero & Direct raw-base-init math RL & \href{https://huggingface.co/hkust-nlp/Qwen-2.5-Math-7B-SimpleRL-Zero}{\texttt{hkust-nlp/Qwen-2.5-Math-7B-SimpleRL-Zero}} & \cite{zeng2025simplerl} \\
Eurus-2-7B-PRIME & SFT-init math RL (same pretrain) & \href{https://huggingface.co/PRIME-RL/Eurus-2-7B-PRIME}{\texttt{PRIME-RL/Eurus-2-7B-PRIME}} & \cite{cui2025prime} \\
General-Reasoner-Qwen2.5-7B & Direct raw-base-init general RL & \href{https://huggingface.co/TIGER-Lab/General-Reasoner-Qwen2.5-7B}{\texttt{TIGER-Lab/General-Reasoner-Qwen2.5-7B}} & \cite{ma2025generalreasoner} \\
\midrule
\multicolumn{4}{@{}l}{\textbf{(III) External Reward Models}} \\
AceCodeRM-7B & Code external RM & \href{https://huggingface.co/TIGER-Lab/AceCodeRM-7B}{\texttt{TIGER-Lab/AceCodeRM-7B}} & \cite{zeng2025acecoder} \\
Qwen2.5-Math-PRM-7B & Math external RM, streaming & \href{https://huggingface.co/Qwen/Qwen2.5-Math-PRM-7B}{\texttt{Qwen/Qwen2.5-Math-PRM-7B}} & \cite{zhang2025prm} \\
Skywork-Reward-V2-Qwen3-8B & General external RM & \href{https://huggingface.co/Skywork/Skywork-Reward-V2-Qwen3-8B}{\texttt{Skywork/Skywork-Reward-V2-Qwen3-8B}} & \cite{liu2025skyworkv2} \\
\bottomrule
\end{tabularx}
\end{table}
\Needspace{5\baselineskip}
\subsection{Five-Benchmark Results: Full Comparison on Qwen3-1.7B and Qwen3-8B}
\label{sec:exp-five-bench}

\begin{figure}[!htp]
  \centering
  \includegraphics[width=0.95\linewidth]{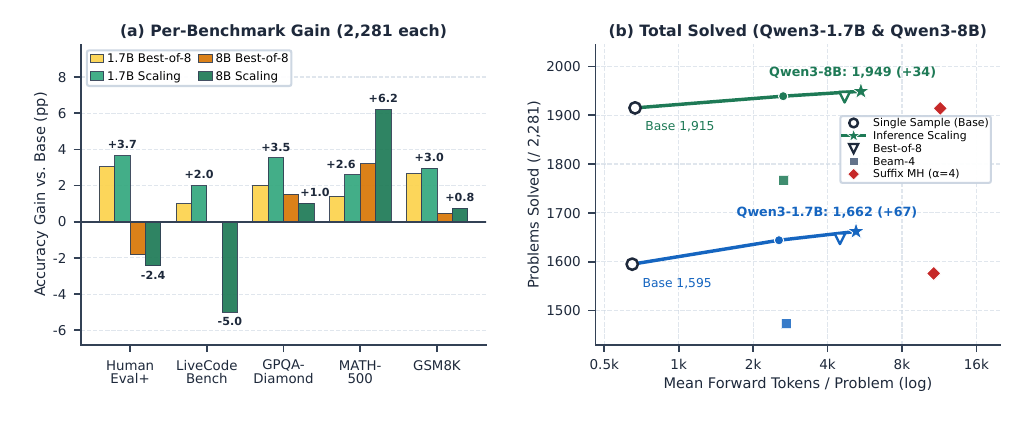}
  \vspace{-3pt}
  \caption{Systematic evaluation of Qwen3-1.7B and Qwen3-8B across five benchmarks. (a) Per-benchmark net accuracy or pass-rate gain (pp) over base single-sample decoding; (b) scaling curves of cumulative solved problems (out of 2,281) versus mean forward tokens per problem for both models.}
  \label{fig:exp-five-bench}
\end{figure}

This subsection evaluates 9 inference configurations across 5 benchmarks totaling 2,281 problems on two model scales from the same family (Qwen3-1.7B and Qwen3-8B, both with thinking effort set to off). Full numerical results are reported in Table~\ref{tab:exp1-five-bench} (where 5-Bench Avg.\ is the unweighted macro-average, and Fwd./Lat.\ multipliers are relative to base single-sample decoding at \(1.00\times\)), and per-benchmark net changes and cumulative solved counts are shown in Figure~\ref{fig:exp-five-bench}.

\begin{table}[!htp]
\centering
\caption{Cross-method performance and compute overview for Qwen3-1.7B and Qwen3-8B across five benchmarks (2,281 problems total; accuracy / pass rate, \%)}
\label{tab:exp1-five-bench}
\renewcommand{\arraystretch}{1.08}
\setlength{\tabcolsep}{2.0pt}
\scriptsize
\begin{tabularx}{\linewidth}{@{}
  >{\raggedright\arraybackslash}p{5.10cm}
  *{5}{>{\centering\arraybackslash}X}
  >{\centering\arraybackslash}p{0.94cm}
  >{\centering\arraybackslash}p{0.98cm}
  >{\centering\arraybackslash}p{0.92cm}
  >{\centering\arraybackslash}p{0.92cm}@{}}
\toprule
\textbf{Inference Method \& Proxy Reward} & \shortstack{\textbf{Human}\\\textbf{Eval+}} & \shortstack{\textbf{LiveCode}\\\textbf{Bench}} & \shortstack{\textbf{GPQA-}\\\textbf{Diamond}} & \shortstack{\textbf{MATH-}\\\textbf{500}} & \textbf{GSM8K} & \shortstack{\textbf{5-Bench}\\\textbf{Avg.}} & \shortstack{\textbf{Total}\\\textbf{Solved}} & \shortstack{\textbf{Fwd.}\\\textbf{Mult.}} & \shortstack{\textbf{Lat.}\\\textbf{Mult.}} \\
\midrule
\multicolumn{10}{@{}l}{\textbf{(I) Qwen3-1.7B (off mode, 2,281 problems total)}} \\
\addlinespace[1.5pt]
Base single sample & 51.22 & 13.00 & 32.32 & 74.60 & 80.44 & 50.32 & 1,595 & \(1.00\times\) & \(1.00\times\) \\
Beam Search (width=4) & \textbf{57.93} & 13.00 & 20.20 & 71.20 & 73.46 & 47.16 & 1,473 & \(4.19\times\) & \(15.87\times\) \\
Suffix MH (\(\alpha=4\)) & 53.05 & 14.00 & 25.25 & 72.80 & 80.44 & 49.11 & 1,576 & \(16.57\times\) & \(12.90\times\) \\
Best-of-8 (Consil.) & 42.68 & 14.00 & 31.82 & 75.00 & 82.71 & 49.24 & 1,613 & \(6.84\times\) & \(5.66\times\) \\
Best-of-8 (Self-Cert.) & 54.27 & 14.00 & 34.34 & 76.00 & 83.09 & 52.34 & 1,647 & \(6.92\times\) & \(5.34\times\) \\
\AlgoEN{} (\(M=4,S=2\), Consil.) & 48.78 & 13.00 & \textbf{35.86} & 76.40 & 82.41 & 51.29 & 1,633 & \(3.97\times\) & \(3.40\times\) \\
\AlgoEN{} (\(M=8,S=4\), Consil.) & 46.34 & 13.00 & 28.28 & 75.20 & \textbf{83.47} & 49.26 & 1,622 & \(8.04\times\) & \(7.36\times\) \\
\AlgoEN{} (\(M=4,S=2\), Self-Cert.) & 54.27 & 12.00 & \textbf{35.86} & 76.00 & 82.79 & 52.18 & 1,644 & \(3.92\times\) & \(3.18\times\) \\
\rowcolor{softgreen}
\AlgoEN{} (\(M=8,S=4\), Self-Cert.) & 54.88 & \textbf{15.00} & \textbf{35.86} & \textbf{77.20} & 83.40 & \textbf{53.27} & \textbf{1,662} & \(8.04\times\) & \(7.78\times\) \\
\midrule
\multicolumn{10}{@{}l}{\textbf{(II) Qwen3-8B (off mode, 2,281 problems total)}} \\
\addlinespace[1.5pt]
Base single sample & 79.88 & \textbf{30.00} & 51.52 & 83.40 & 93.63 & 67.68 & 1,915 & \(1.00\times\) & \(1.00\times\) \\
Beam Search (width=4) & 68.29 & 27.00 & 46.46 & 84.60 & 84.38 & 62.15 & 1,767 & \(3.99\times\) & \(18.51\times\) \\
Suffix MH (\(\alpha=4\)) & 78.66 & 29.00 & 46.97 & 84.00 & 94.24 & 66.57 & 1,914 & \(17.15\times\) & \(12.96\times\) \\
Best-of-8 (Consil.) & 79.27 & 26.00 & 49.49 & 87.00 & 93.86 & 67.12 & 1,927 & \(7.04\times\) & \(6.36\times\) \\
Best-of-8 (Self-Cert.) & 78.05 & \textbf{30.00} & \textbf{53.03} & 86.60 & 94.09 & \textbf{68.35} & 1,937 & \(7.04\times\) & \(6.81\times\) \\
\AlgoEN{} (\(M=4,S=2\), Consil.) & 79.88 & 25.00 & 51.52 & 86.00 & 94.24 & 67.33 & 1,931 & \(4.02\times\) & \(2.47\times\) \\
\AlgoEN{} (\(M=8,S=4\), Consil.) & \textbf{81.10} & 27.00 & 50.00 & 86.60 & 94.01 & 67.74 & 1,932 & \(8.59\times\) & \(10.13\times\) \\
\AlgoEN{} (\(M=4,S=2\), Self-Cert.) & 79.88 & 27.00 & \textbf{53.03} & 87.40 & 93.93 & 68.25 & 1,939 & \(3.97\times\) & \(2.55\times\) \\
\rowcolor{softgreen}
\AlgoEN{} (\(M=8,S=4\), Self-Cert.) & 77.44 & 25.00 & 52.53 & \textbf{89.60} & \textbf{94.39} & 67.79 & \textbf{1,949} & \(8.19\times\) & \(6.80\times\) \\
\bottomrule
\end{tabularx}
\end{table}

\Needspace{6\baselineskip}
Table~\ref{tab:exp1-five-bench} and Figure~\ref{fig:exp-five-bench} provide the complete comparison across both proxy rewards (Self-Certainty and Consilience) and both compute budgets, yielding two main findings:
\begin{enumerate}
  \item \textbf{Light budgets already surpass Best-of-8 in efficiency:} On both Qwen3-1.7B and Qwen3-8B under the same proxy reward, the 4-candidate, 2-stage configuration (\(M=4,S=2\)) approaches or exceeds Best-of-8 in five-benchmark average and cumulative solved count with substantially lower forward compute and wall-clock latency, showing that allocating compute to mid-generation resampling is more compute-efficient than single-stage terminal selection. Scaling to 8 candidates and 4 stages achieves the highest cumulative solved count at both model scales.
  \item \textbf{Reward alignment with task correctness determines resampling gain:} Consistent with~\eqref{eq:pass-rate-criterion}, resampling delivers positive gains whenever the reward separates correct from incorrect candidates within each problem. On Qwen3-8B (off mode) coding benchmarks, boilerplate syntax limits token-level Self-Certainty, whereas switching to Consilience lifts HumanEval+ to 81.10\%, and pairing \AlgoEN{} with a code reward model yields strong gains on both HumanEval+ and LiveCodeBench (Table~\ref{tab:exp2-vs-rl}). By contrast, Beam Search relies on local greedy pruning and per-token synchronization, incurring \(15.87\times\)--\(18.51\times\) base latency and lowering the five-benchmark macro-average below base single-sample decoding at both scales.
\end{enumerate}

\Needspace{5\baselineskip}
\subsection{Full Comparison with Reinforcement Learning Models}
\label{sec:exp-vs-rl}

\begin{figure}[!htp]
  \centering
  \includegraphics[width=\linewidth]{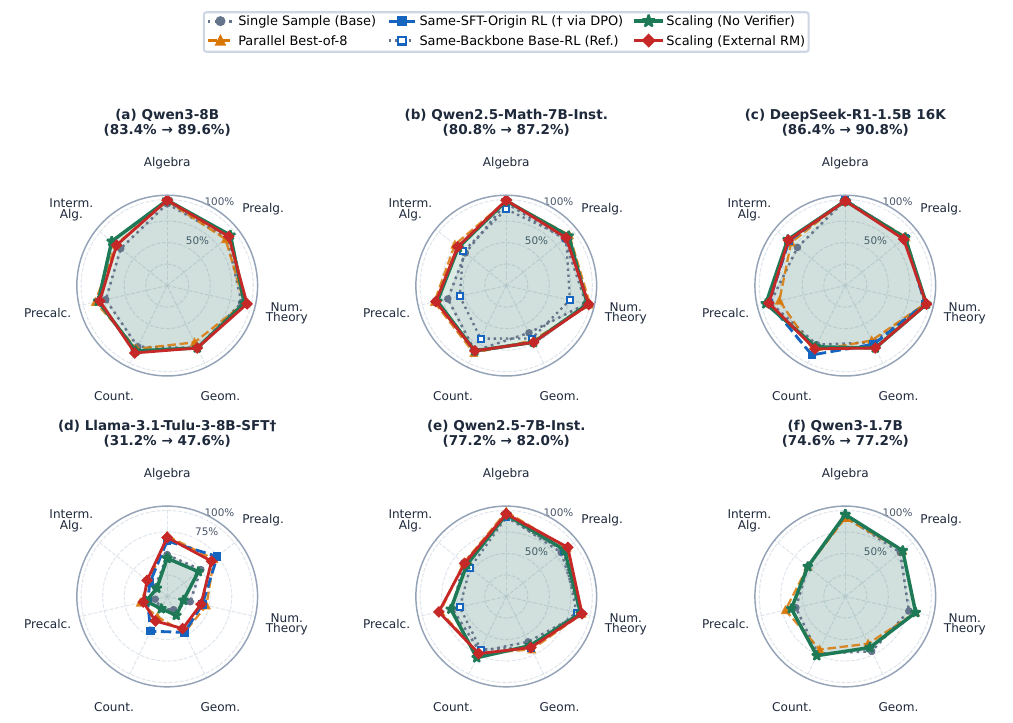}
  \vspace{-4pt}
  \caption{Fine-grained accuracy radar plots across the seven MATH-500 subjects for six base models: (a)--(f) correspond to Qwen3-8B, Qwen2.5-Math-7B-Instruct, DeepSeek-R1-Distill-Qwen-1.5B, Llama-3.1-Tulu-3-8B-SFT (\(\dagger\) indicates multi-stage SFT\(\to\)DPO\(\to\)RLVR), Qwen2.5-7B-Instruct, and Qwen3-1.7B, respectively.}
  \label{fig:exp-per-model-radars}
\end{figure}

To separate initialization effects cleanly, this subsection organizes five model comparison groups into three categories (checkpoint and reward model details are listed in Table~\ref{tab:exp-models}, full results in Table~\ref{tab:exp2-vs-rl}, and per-subject radar plots in Figure~\ref{fig:exp-per-model-radars}). \textbf{Category I comprises two strict direct same-origin SFT\(\to\)RL pairs (three evaluations)}: Qwen2.5-Coder-7B-Instruct against AceCoder-Qwen2.5-Coder-7B-Ins-RM / AceCoder-Qwen2.5-Coder-7B-Ins-Rule (external RM: AceCodeRM-7B) and DeepSeek-R1-Distill-Qwen-1.5B (16K-token output limit) against DeepScaleR-1.5B-Preview (external RM: Qwen2.5-Math-PRM-7B). \textbf{Category II comprises a same-SFT-origin multi-stage post-training pair (two evaluations)}: Llama-3.1-Tulu-3-8B-SFT against Llama-3.1-Tulu-3-8B (RLVR) (external RM: Skywork-Reward-V2-Qwen3-8B), where the official T\"ulu~3 pipeline runs DPO between SFT and RLVR~\cite{lambert2024tulu3}. \textbf{Category III comprises two same-pretraining-base reference groups}: Qwen2.5-Math-7B-Instruct and raw pretrained Qwen2.5-Math-7B (Raw) against Qwen-2.5-Math-7B-SimpleRL-Zero (direct raw-base init) and Eurus-2-7B-PRIME (initialized from an intermediate SFT checkpoint on the same pretraining base~\cite{cui2025prime}; external RM: Qwen2.5-Math-PRM-7B), and Qwen2.5-7B-Instruct against General-Reasoner-Qwen2.5-7B (direct raw-base init; external RM: Skywork-Reward-V2-Qwen3-8B). The last three columns of Table~\ref{tab:exp2-vs-rl} report \AlgoEN{} results.

\begin{table}[!htp]
\centering
\caption{Full comparison with reinforcement learning models (accuracy / pass rate, \%; slash-separated RL pairs follow the model order above)}
\label{tab:exp2-vs-rl}
\renewcommand{\arraystretch}{1.03}
\setlength{\tabcolsep}{2.4pt}
\scriptsize
\begin{tabularx}{\linewidth}{@{}
  >{\raggedright\arraybackslash}p{5.35cm}
  *{6}{>{\centering\arraybackslash}X}@{}}
\toprule
\textbf{Comparison Pair \& Benchmark (\# Prob.)} & \shortstack{\textbf{Base Single}\\\textbf{Sample}} & \shortstack{\textbf{RL}\\\textbf{Baseline}} & \shortstack{\textbf{Best-of-8}\\\textbf{(Ext.\ RM)}} & \shortstack{\textbf{\AlgoEN{}}\\\textbf{\(M\!=\!4,S\!=\!2\)}\\\textbf{(Consil.)}} & \shortstack{\textbf{\AlgoEN{}}\\\textbf{\(M\!=\!8,S\!=\!4\)}\\\textbf{(Consil.)}} & \shortstack{\textbf{\AlgoEN{}}\\\textbf{\(M\!=\!8,S\!=\!4\)}\\\textbf{(Ext.\ RM)}} \\
\midrule
\multicolumn{7}{@{}l}{\textbf{(I) Strict Direct Same-Origin Comparisons (RL initialized directly from the listed SFT base)}} \\
Qwen2.5-Coder-7B-Instruct, HumanEval+ (164) & 79.88 & 79.88 / 79.27 & 83.54 & 82.93 & 86.59 & \textbf{87.20} \\
Qwen2.5-Coder-7B-Instruct, LiveCodeBench (100) & 14.00 & 19.00 / 22.00 & \textbf{23.00} & 18.00 & 17.00 & 22.00 \\
DeepSeek-R1-Distill-Qwen-1.5B (16K limit), MATH-500 (500) & 86.40 & 90.40 & 87.80 & 88.20 & \textbf{90.80} & 90.00 \\
\midrule
\multicolumn{7}{@{}l}{\textbf{(II) Same-SFT-Origin Multi-Stage Post-Training (SFT\(\to\)DPO\(\to\)RLVR; comparison spans DPO and RLVR)}} \\
Llama-3.1-Tulu-3-8B-SFT, MATH-500 (500) & 31.20 & 48.20 & \textbf{49.20} & 30.00 & 29.00 & 47.60 \\
Llama-3.1-Tulu-3-8B-SFT, GPQA-Diamond (198) & 27.27 & 31.82 & \textbf{37.88} & 30.81 & 29.80 & 32.32 \\
\midrule
\multicolumn{7}{@{}l}{\textbf{(III) Same-Pretraining-Base References (Instruct / Raw Base vs.\ SimpleRL-Zero, General-Reasoner [raw-init] \& PRIME [SFT-init])}} \\
Qwen2.5-Math-7B-Instruct, MATH-500 (500) & 80.80 & 75.40 / 69.40 & \textbf{89.00} & 85.20 & 87.00 & 87.20 \\
Qwen2.5-Math-7B-Instruct, GSM8K (1,319) & 94.92 & 83.40 / 90.37 & \textbf{96.74} & 96.06 & 96.21 & 96.66 \\
Qwen2.5-7B-Instruct, MATH-500 (500) & 77.20 & 74.40 & \textbf{82.60} & 78.80 & 77.80 & 82.00 \\
Qwen2.5-7B-Instruct, GPQA-Diamond (198) & 32.83 & 32.83 & 43.43 & 36.87 & 38.38 & \textbf{45.45} \\
\midrule
\multicolumn{7}{@{}l}{\textit{Raw pretrained base origin (Qwen2.5-Math-7B (Raw): SimpleRL-Zero is direct raw-base init; PRIME uses intermediate SFT init)}} \\
Qwen2.5-Math-7B (Raw), MATH-500 (500) & 16.40 & \textbf{75.40} / 69.40 & 39.80 & 17.00 & 15.40 & 38.60 \\
Qwen2.5-Math-7B (Raw), GSM8K (1,319) & 65.58 & 83.40 / \textbf{90.37} & 86.58 & 73.84 & 78.24 & 84.08 \\
\bottomrule
\end{tabularx}
\end{table}

Table~\ref{tab:exp2-vs-rl} (with per-subject breakdowns across the seven MATH-500 subjects shown in Figure~\ref{fig:exp-per-model-radars}) supports three conclusions:
\begin{itemize}
  \item \textbf{Training-free gains under matched SFT origins.} Whenever the SFT checkpoint already supports valid reasoning paths, \AlgoEN{} alone matches or exceeds direct same-origin RL on all three Category~I evaluations without updating weights, while retaining the ability to switch rewards across tasks (e.g., on MATH-500, verifier-free Consilience \AlgoEN{} lifts DeepSeek-R1-Distill-Qwen-1.5B to 90.80\%, surpassing DeepScaleR-1.5B-Preview at 90.40\%). On the multi-stage SFT\(\to\)DPO\(\to\)RLVR T\"ulu~3 pair (Category~II), external-RM \AlgoEN{} approaches the final checkpoint on MATH-500 (47.60\% vs.\ 48.20\%, while Best-of-8 reaches 49.20\%) and surpasses it on GPQA-Diamond (32.32\% vs.\ 31.82\%).
  \item \textbf{Complementarity between test-time resampling and parametric RL across base coverage regimes.} On raw pretrained Qwen2.5-Math-7B (Raw), external-RM resampling more than doubles MATH-500 accuracy without updating weights (from 16.40\% to 38.60\%, \(+22.20\)~pp) and matches direct raw-base RL (SimpleRL-Zero, 83.40\%) on GSM8K (84.08\% from 65.58\% base), while SFT-initialized Eurus-2-7B-PRIME reaches 90.37\%. When initial base coverage is sparse (16.40\% on MATH-500), direct parametric RL reshapes the base support to 75.40\%, illustrating how post-training and frozen-weight resampling complement each other across coverage regimes.
  \item \textbf{Regime specialization across chain lengths.} Single-stage Best-of-\(N\) (with \(N=M\)) corresponds to the \(S=1\) greedy limit of \AlgoEN{}; on short responses paired with an external reward model where most trajectories finish within Stage~0, single-stage ranking already captures most of the available gain. On longer chains of thought or under verifier-free proxies, multi-stage intermediate pruning and suffix refinement provide clear additional advantages.
\end{itemize}

\Needspace{5\baselineskip}
\subsection{Pareto Frontier and Hyperparameter Sensitivity}
\label{sec:exp-pareto-ablation}

\begin{figure}[!htp]
  \centering
  \includegraphics[width=0.94\linewidth]{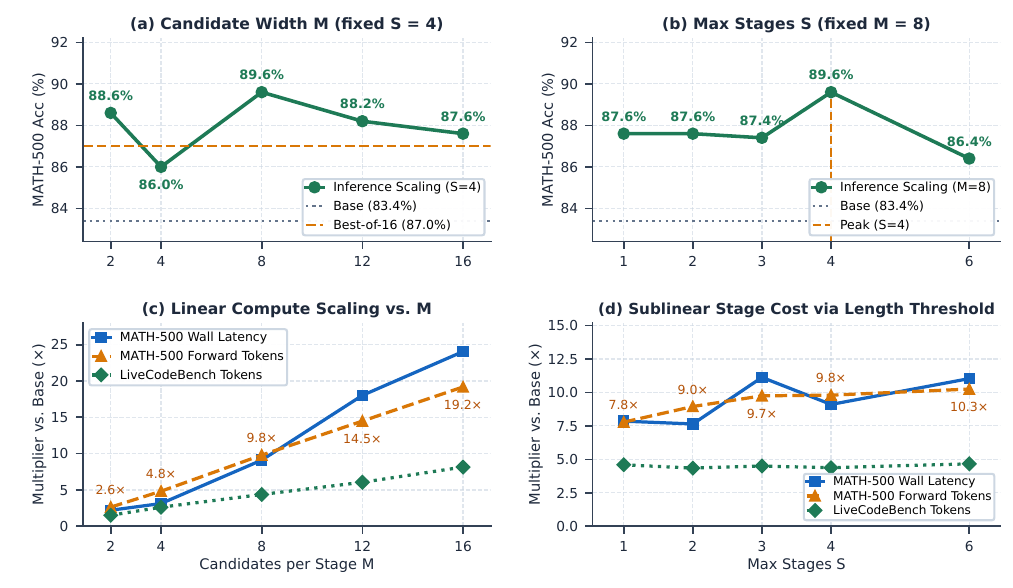}
  \vspace{-3pt}
  \caption{Hyperparameter sensitivity with respect to initial candidate width \(M\) and maximum stage count \(S\) (Qwen3-8B, off mode). (a) MATH-500 accuracy versus width \(M\) at fixed \(S=4\); (b) MATH-500 accuracy versus stage count \(S\) at fixed \(M=8\); (c) mean forward tokens per problem and per-problem latency versus width \(M\) (\(S=4\)) on MATH-500 and LiveCodeBench; (d) mean forward tokens per problem and per-problem latency versus stage count \(S\) (\(M=8\)) on MATH-500 and LiveCodeBench.}
  \label{fig:exp-width-stage}
\end{figure}

We evaluate how initial candidate width and maximum stage count affect accuracy and compute overhead on Qwen3-8B (thinking effort off) across MATH-500 (500 problems) and LiveCodeBench (100 problems). Specifically, we sweep \(M\in\{2,4,8,12,16\}\) and \(S\in\{1,2,3,4,6\}\), and map the compute-accuracy frontier of five inference methods. Core MATH-500 measurements are listed in Table~\ref{tab:exp5-pareto} (where Lat./Prob.\ reports mean per-problem request latency under concurrent serving, as distinct from total concurrent 500-problem wall-clock runtime in Table~\ref{tab:exp6-rewards}); the unified cross-benchmark Pareto frontier and latency breakdown appear in Figure~\ref{fig:exp-pareto-overhead} of the main text, and width and stage sensitivity curves appear in Figure~\ref{fig:exp-width-stage}.

\begin{table}[!htp]
\centering
\caption{Full comparison of accuracy, mean forward tokens, and mean per-problem request latency across five inference methods on MATH-500 (500 problems, Qwen3-8B, off mode; multipliers vs.\ base \(1.00\times\))}
\label{tab:exp5-pareto}
\renewcommand{\arraystretch}{1.15}
\setlength{\tabcolsep}{4pt}
\scriptsize
\begin{tabularx}{\linewidth}{@{}
  >{\raggedright\arraybackslash}p{5.20cm}
  >{\centering\arraybackslash}p{1.30cm}
  >{\centering\arraybackslash}p{1.35cm}
  >{\centering\arraybackslash}X
  >{\centering\arraybackslash}X
  >{\centering\arraybackslash}X
  >{\centering\arraybackslash}p{1.35cm}@{}}
\toprule
\textbf{Inference Method \& Hyperparameters} & \textbf{Acc.} & \textbf{Solved} & \shortstack{\textbf{Fwd.\ Tok./}\\\textbf{Prob.}} & \shortstack{\textbf{Fwd.}\\\textbf{Mult.}} & \shortstack{\textbf{Lat./Prob.}\\\textbf{(s)}} & \shortstack{\textbf{Lat.}\\\textbf{Mult.}} \\
\midrule
Base single sample & 83.40\% & 417/500 & 1,041 & \(1.00\times\) & 19.42 & \(1.00\times\) \\
\midrule
Beam Search (width=2) & 82.80\% & 414/500 & 2,162 & \(2.08\times\) & 185.82 & \(9.57\times\) \\
Beam Search (width=4) & 84.60\% & 423/500 & 4,256 & \(4.09\times\) & 337.49 & \(17.38\times\) \\
Suffix MH (\(\alpha=4\)) & 84.00\% & 420/500 & 24,133 & \(23.19\times\) & 274.46 & \(14.13\times\) \\
\midrule
Best-of-2 (Self-Cert.) & 86.60\% & 433/500 & 2,168 & \(2.08\times\) & 35.07 & \(1.81\times\) \\
Best-of-4 (Self-Cert.) & 87.00\% & 435/500 & 4,360 & \(4.19\times\) & 90.17 & \(4.64\times\) \\
Best-of-8 (Self-Cert.) & 86.60\% & 433/500 & 8,175 & \(7.86\times\) & 153.52 & \(7.90\times\) \\
Best-of-16 (Self-Cert.) & 87.00\% & 435/500 & 16,570 & \(15.92\times\) & 345.43 & \(17.78\times\) \\
\midrule
\rowcolor{softgreen}
\AlgoEN{} (\(M=2,S=4\), Self-Cert.) & 88.60\% & 443/500 & 2,740 & \(2.63\times\) & 42.82 & \(2.20\times\) \\
\AlgoEN{} (\(M=4,S=2\), Self-Cert.) & 87.40\% & 437/500 & 4,694 & \(4.51\times\) & 53.90 & \(2.77\times\) \\
\AlgoEN{} (\(M=4,S=4\), Self-Cert.) & 86.00\% & 430/500 & 5,017 & \(4.82\times\) & 60.77 & \(3.13\times\) \\
\AlgoEN{} (\(M=8,S=1\), Self-Cert.) & 87.60\% & 438/500 & 8,099 & \(7.78\times\) & 152.59 & \(7.86\times\) \\
\AlgoEN{} (\(M=8,S=2\), Self-Cert.) & 87.60\% & 438/500 & 9,314 & \(8.95\times\) & 148.52 & \(7.65\times\) \\
\AlgoEN{} (\(M=8,S=3\), Self-Cert.) & 87.40\% & 437/500 & 10,144 & \(9.75\times\) & 216.16 & \(11.13\times\) \\
\rowcolor{softgreen}
\AlgoEN{} (\(M=8,S=4\), Self-Cert.) & \textbf{89.60\%} & \textbf{448/500} & 10,196 & \(9.80\times\) & 176.86 & \(9.11\times\) \\
\AlgoEN{} (\(M=8,S=6\), Self-Cert.) & 86.40\% & 432/500 & 10,671 & \(10.26\times\) & 214.39 & \(11.04\times\) \\
\AlgoEN{} (\(M=12,S=4\), Self-Cert.) & 88.20\% & 441/500 & 15,072 & \(14.49\times\) & 350.03 & \(18.02\times\) \\
\AlgoEN{} (\(M=16,S=4\), Self-Cert.) & 87.60\% & 438/500 & 19,960 & \(19.18\times\) & 467.24 & \(24.06\times\) \\
\bottomrule
\end{tabularx}
\end{table}

Table~\ref{tab:exp5-pareto} and Figure~\ref{fig:exp-width-stage} highlight three patterns regarding hyperparameter configuration and overoptimization:
\begin{itemize}
  \item \textbf{Stage-0 width dominates total compute.} For a fixed \(S\), total forward compute scales roughly linearly with initial candidate width \(M\), because Stage~0 evaluates \(M\) candidates while subsequent stages shrink the pool on demand.
  \item \textbf{Marginal compute diminishes with stage count \(S\).} Only trajectories whose remaining uncommitted token length meets the per-stage threshold (Appendix~\ref{sec:prod-params-exp}) continue to later stages. At \(M=8\), increasing \(S\) from 2 to 4 raises mean per-problem forward tokens from 9,314 to 10,196, an increase of \(9.5\%\).
  \item \textbf{Moderate budgets capture peak accuracy under proxy rewards.} Under verifier-free Self-Certainty on MATH-500, lightweight \(M=2,S=4\) already reaches \(88.6\%\), and accuracy peaks at \(89.6\%\) for \(M=8,S=4\); pushing further to \(S=6\) (\(86.4\%\)) reflects proxy overoptimization under an imperfect internal scorer, favoring moderate staging (\(S\in\{2,4\}\)) in practice.
\end{itemize}

\begin{figure}[!htp]
  \centering
  \includegraphics[width=0.94\linewidth]{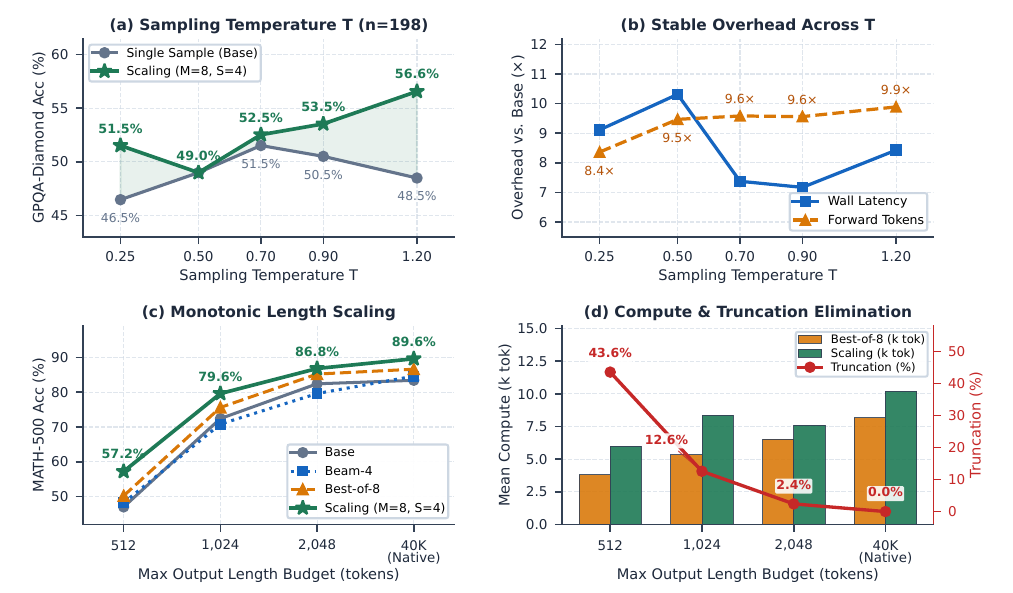}
  \vspace{-3pt}
  \caption{Sensitivity to sampling temperature \(T\) (GPQA-Diamond) and maximum output length (MATH-500) on Qwen3-8B. (a) Accuracy of the base model and \AlgoEN{} across sampling temperatures; (b) stability of latency and forward-token multipliers relative to the same-temperature base model; (c) accuracy of each method across maximum output-length caps; (d) mean forward tokens per problem and final-response length-truncation rate of \AlgoEN{} (\(M=8,S=4\)) across maximum output-length caps.}
  \label{fig:exp-temp-length}
\end{figure}

\Needspace{5\baselineskip}
\paragraph{Sensitivity to Sampling Temperature and Maximum Output Length}
Table~\ref{tab:exp78-temp-len} and Figure~\ref{fig:exp-temp-length} reveal two decoding patterns:
\begin{itemize}
  \item \textbf{Moderately elevated sampling temperature increases candidate diversity and resampling accuracy.} On GPQA-Diamond at \(T=1.20\), higher sampling randomness lowers base single-sample accuracy relative to \(T=0.70\) (from 51.52\% to 48.48\%). However, broader coverage brings lower-probability correct paths into the pool, and filtering out low-quality candidates yields the highest post-resampling accuracy.
  \item \textbf{Consistent gains across maximum output-length caps, reaching zero length truncation at the native limit.} From a tight 512-token cap to the native 40,960-token limit, \AlgoEN{} (\(M=8,S=4\)) consistently outperforms base single sampling, Beam Search (width=4), and Best-of-8, while its final-response length-truncation rate drops monotonically from 43.6\% to 0.0\%.
\end{itemize}

\begin{table}[!htp]
\centering
\caption{Sensitivity to sampling temperature \(T\) (GPQA-Diamond, 198 problems; Part I changes and multipliers are vs.\ same-temperature base) and maximum output length (MATH-500, 500 problems) on Qwen3-8B}
\label{tab:exp78-temp-len}
\renewcommand{\arraystretch}{1.15}
\setlength{\tabcolsep}{4pt}
\scriptsize
\begin{tabularx}{\linewidth}{@{}
  >{\raggedright\arraybackslash}p{3.50cm}
  *{5}{>{\centering\arraybackslash}X}@{}}
\toprule
\multicolumn{6}{@{}l}{\textbf{(I) Sampling temperature sweep (GPQA-Diamond, 198 problems; \AlgoEN{} \(M=8,S=4\), Self-Cert.)}} \\
\midrule
\textbf{Sampling Temp.\ \(T\)} & \shortstack{\textbf{Base Single}\\\textbf{Sample}} & \textbf{\AlgoEN{}} & \shortstack{\textbf{Net Change}\\\textbf{(pp)}} & \shortstack{\textbf{Rel.\ Fwd.}\\\textbf{Mult.}} & \shortstack{\textbf{Rel.\ Lat.}\\\textbf{Mult.}} \\
\midrule
\(T=0.25\) & 46.46\% (92/198) & 51.52\% (102/198) & \(+5.05\) & \(8.36\times\) & \(9.11\times\) \\
\(T=0.50\) & 48.99\% (97/198) & 48.99\% (97/198) & \(+0.00\) & \(9.47\times\) & \(10.31\times\) \\
\(T=0.70\) & \textbf{51.52\%} (102/198) & 52.53\% (104/198) & \(+1.01\) & \(9.58\times\) & \(7.38\times\) \\
\(T=0.90\) & 50.51\% (100/198) & 53.54\% (106/198) & \(+3.03\) & \(9.56\times\) & \(7.17\times\) \\
\rowcolor{softgreen}
\(T=1.20\) & 48.48\% (96/198) & \textbf{56.57\%} (112/198) & \textbf{\(+8.08\)} & \(9.89\times\) & \(8.43\times\) \\
\midrule
\multicolumn{6}{@{}l}{\textbf{(II) Maximum output length sweep (MATH-500, 500 problems; Best-of-8 and \AlgoEN{} use Self-Cert.)}} \\
\midrule
\textbf{Max Output Length} & \shortstack{\textbf{Base Single}\\\textbf{Sample}} & \shortstack{\textbf{Beam Search}\\\textbf{(width=4)}} & \textbf{Best-of-8} & \shortstack{\textbf{\AlgoEN{}}\\\textbf{\(M\!=\!8,S\!=\!4\)}\\\textbf{(Final Trunc.)}} & \shortstack{\textbf{\(M\!=\!8,S\!=\!4\)}\\\textbf{Fwd.\ Tok./Prob.}} \\
\midrule
512 tokens & 47.00\% & 48.20\% & 50.20\% & \textbf{57.20\%} (43.6\%) & 5,970 \\
1,024 tokens & 72.40\% & 70.80\% & 75.60\% & \textbf{79.60\%} (12.6\%) & 8,360 \\
2,048 tokens & 82.40\% & 79.60\% & 85.20\% & \textbf{86.80\%} (2.4\%) & 7,582 \\
\rowcolor{softgreen}
Native limit (40,960 tokens) & 83.40\% & 84.60\% & 86.60\% & \textbf{89.60\%} (0.0\%) & 10,196 \\
\bottomrule
\end{tabularx}
\end{table}

\Needspace{5\baselineskip}
\subsection{Discriminability of Different Reward Signals}
\label{sec:exp-reward-ceiling}

This subsection analyzes four reward signals on Qwen3-8B (thinking effort off) in terms of both discriminability and end-to-end gain (Table~\ref{tab:exp6-rewards} and Figure~\ref{fig:exp-reward-ceiling} of the main text). We first distinguish cross-problem global ROC-AUC from within-problem ROC-AUC over 29,104 sampled trajectories (16 per problem on MATH-500 and GSM8K), and then compare accuracy and total concurrent 500-problem wall-clock runtime under \AlgoEN{} (\(M=8,S=4\)), where Base Fwd.\ Tok./Prob.\ counts base-model forward tokens per problem (excluding external PRM scoring passes). The ground-truth verifier performs soft resampling with a binary reward: in a candidate pool containing \(n_{+}\) correct and \(n_{-}\) incorrect responses, the probability of selecting a correct response in one draw at KL coefficient \(\lambda\) is \(n_{+}e^{1/\lambda}/(n_{+}e^{1/\lambda}+n_{-})\). Relative accuracy in the table divides accuracy by this verifier configuration's measured accuracy (94.00\%).

\begin{table}[!htp]
\centering
\caption{Discriminability of four reward signals (29,104 trajectories) and MATH-500 \AlgoEN{} (\(M=8,S=4\)) accuracy and total concurrent 500-problem wall-clock runtime (Qwen3-8B, off mode)}
\label{tab:exp6-rewards}
\renewcommand{\arraystretch}{1.15}
\setlength{\tabcolsep}{3.2pt}
\scriptsize
\begin{tabularx}{\linewidth}{@{}
  >{\raggedright\arraybackslash}p{4.45cm}
  >{\centering\arraybackslash}p{2.25cm}
  >{\centering\arraybackslash}p{2.25cm}
  >{\centering\arraybackslash}p{2.05cm}
  *{3}{>{\centering\arraybackslash}X}@{}}
\toprule
\textbf{Configuration \& Reward Signal} & \shortstack{\textbf{MATH-500}\\\textbf{Global / Within-Prob.}} & \shortstack{\textbf{GSM8K}\\\textbf{Global / Within-Prob.}} & \shortstack{\textbf{MATH-500}\\\textbf{Acc.\ (Solved)}} & \shortstack{\textbf{Rel.}\\\textbf{Acc.}} & \shortstack{\textbf{Base Fwd.}\\\textbf{Tok./Prob.}} & \shortstack{\textbf{Total Runtime}\\\textbf{(500 prob.)}} \\
\midrule
Base single sample (ref.) & -- & -- & 83.40\% (417) & 88.7\% & 1,041 & 7.0 min \\
Consilience (verifier-free proxy) & 0.495 / 0.581 & 0.482 / 0.598 & 86.60\% (433) & 92.1\% & 10,779 & 100.2 min \\
Qwen2.5-Math-PRM-7B (ext.\ PRM) & 0.881 / 0.692 & 0.915 / 0.866 & 88.20\% (441) & 93.8\% & 9,912 & 120.2 min \\
\rowcolor{softgreen}
Self-Certainty (verifier-free proxy) & 0.881 / 0.645 & 0.820 / 0.637 & 89.60\% (448) & 95.3\% & 10,196 & 68.6 min \\
Majority Vote (verifier-free proxy) & 0.983 / 0.877 & 0.884 / 0.817 & \textbf{91.00\% (455)} & \textbf{96.8\%} & 17,956 & 155.5 min \\
Ground-truth verifier (ref.) & -- & -- & 94.00\% (470) & 100.0\% & 9,027 & 65.8 min \\
\bottomrule
\end{tabularx}
\end{table}

Table~\ref{tab:exp6-rewards} shows that within-problem ranking, resampling accuracy, and inference cost each influence reward selection.
\begin{itemize}
  \item \textbf{Consilience retains within-problem discriminability.} On both MATH-500 and GSM8K, its global ROC-AUC is near 0.5, while its within-problem ROC-AUC reaches 0.581 and 0.598, respectively.
  \item \textbf{Self-Certainty avoids extra scoring overhead.} Although Qwen2.5-Math-PRM-7B attains a higher within-problem ROC-AUC than Self-Certainty, its MATH-500 accuracy under \(M=8,S=4\) is 1.4 percentage points lower (88.20\% vs.\ 89.60\%). Self-Certainty reuses generation-time logits, reducing total 500-problem MATH-500 wall-clock runtime from 120.2 minutes (Qwen2.5-Math-PRM-7B) to 68.6 minutes.
  \item \textbf{Majority Vote trades higher compute for the highest proxy accuracy.} Multi-candidate answer consensus yields the strongest within-problem ranking, but increases mean base forward tokens per problem by \(1.76\times\) and total 500-problem wall-clock runtime by \(2.27\times\) relative to Self-Certainty, making it better suited to latency-insensitive, high-budget offline evaluation.
\end{itemize}

\Needspace{5\baselineskip}
\subsection{Multi-Stage Resampling, System Latency, Output-Length Compression, and Paired Per-Problem Statistics}
\label{sec:exp-deep-analysis}

\begin{figure}[!htp]
  \centering
  \includegraphics[width=0.94\linewidth]{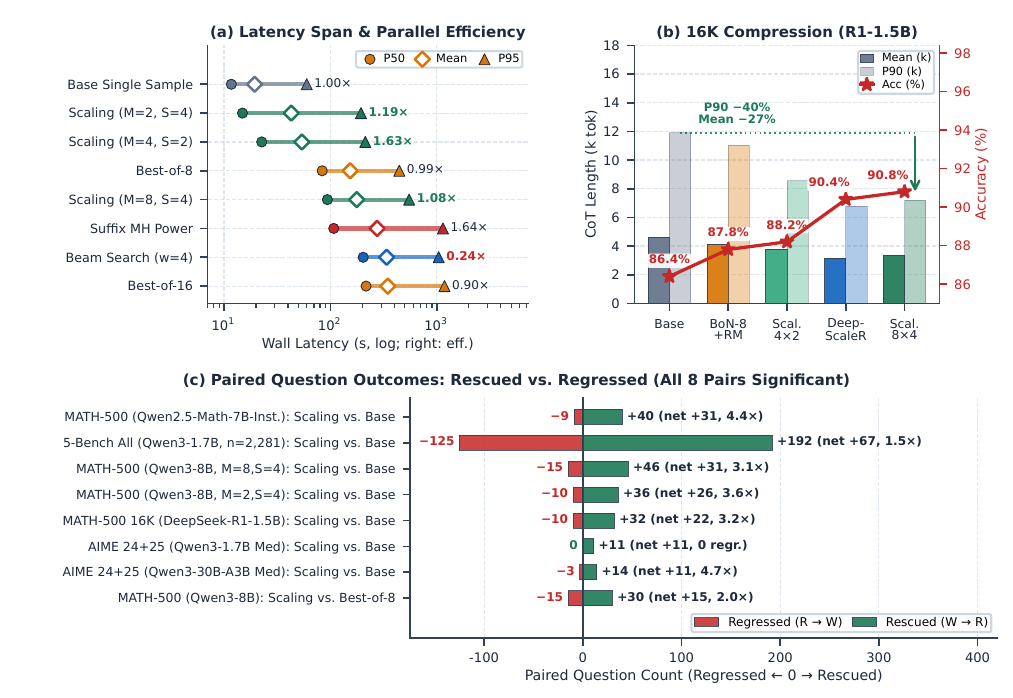}
  \vspace{-4pt}
  \caption{System latency, long-chain output-length compression, and paired per-problem statistics. (a) Per-problem latency and parallel efficiency for Qwen3-8B on MATH-500; (b) training-free output token-length compression of Consilience \AlgoEN{} relative to base single-sample decoding on DeepSeek-R1-Distill-Qwen-1.5B (16K-token output limit, MATH-500); (c) paired per-problem outcome flips (wrong-to-correct vs.\ correct-to-wrong) across eight verifier-free \AlgoEN{} comparisons (seven against base single-sample decoding and the last against Best-of-8; all significant under Holm-corrected two-sided exact McNemar tests, \(p_{\mathrm{adj}}<0.05\)).}
  \label{fig:exp-latency-compression}
\end{figure}

This subsection supplements Section~\ref{sec:experiments} with the multi-stage stratification analysis and Best-of-\(N\) saturation comparison (Figure~\ref{fig:exp-causal-subjects}), as well as system latency distributions, training-free output token-length compression on long chains of thought generated under a 16K-token limit (DeepSeek-R1-Distill-Qwen-1.5B on MATH-500), and paired per-problem statistics (Figure~\ref{fig:exp-latency-compression}):

\begin{figure}[!htp]
  \centering
  \includegraphics[width=0.94\linewidth]{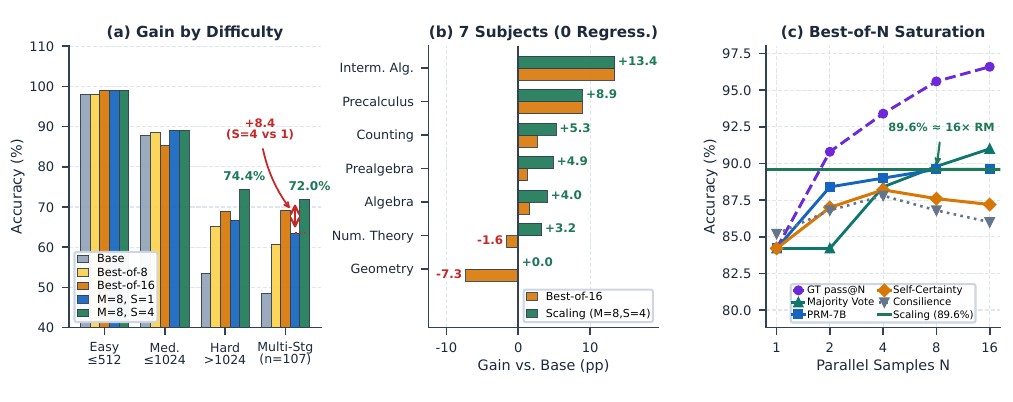}
  \vspace{-4pt}
  \caption{Mechanism of multi-stage resampling and Best-of-\(N\) saturation comparison (Qwen3-8B, MATH-500). (a) Accuracy of base single sampling, single-stage (\(M=8,S=1\)), and four-stage (\(M=8,S=4\)) \AlgoEN{} (Self-Certainty) stratified by base-solution token length (short/medium/long, labeled Easy/Med./Hard) and on the 107-problem subset triggering multi-stage continuation (Multi-Stg); (b) net accuracy gains (pp) of four-stage \AlgoEN{} over base single-sample decoding across the seven MATH-500 subjects; (c) saturation curve of Best-of-\(N\) (Self-Certainty) with increasing \(N\) versus four-stage \AlgoEN{} (\(M=8,S=4\)).}
  \label{fig:exp-causal-subjects}
\end{figure}

\begin{itemize}
  \item \textbf{Continuation-triggered problems account for most of the multi-stage gain (Figure~\ref{fig:exp-causal-subjects}):} Problems in the short and medium length strata typically finish in Stage~0. On Qwen3-8B MATH-500 (Self-Certainty), the 107 problems that actually trigger subsequent sampling stages contribute 9 of the 10 net additional solved problems of four-stage (\(M=8,S=4\)) over single-stage (\(M=8,S=1\)) resampling (\(+8.41\) pp on this subset). None of the seven mathematical subjects drops in accuracy relative to base single-sample decoding. Moreover, while single-stage Best-of-\(N\) saturates beyond \(N=4\), four-stage resampling adds \(2.00\) pp over single-stage resampling (87.60\%) to reach \(89.60\%\) (see Appendix~\ref{sec:exp-pareto-ablation} for broader stage-count sweeps).
  \item \textbf{Prefix sharing improves parallel efficiency, and long-chain Consilience resampling compresses output length (Figure~\ref{fig:exp-latency-compression}(a)(b)):} Shared prefixes across candidates enable KV cache reuse that achieves parallel efficiency above \(1\times\) and lowers per-problem latency (P50, mean, and P95) for \AlgoEN{} (\(M=8,S=4\)) relative to Best-of-16, Beam Search (\(\text{width}=4\)), and Suffix MH. On DeepSeek-R1-Distill-Qwen-1.5B under a 16K-token output limit, Consilience resampling favors shorter branches that reach stable conclusions earlier, substantially shortening mean and P90 output token lengths relative to base single-sample decoding without modifying parameters.
  \item \textbf{Paired per-problem outcomes (Figure~\ref{fig:exp-latency-compression}(c)):} Across eight verifier-free paired comparisons (seven against base single-sample decoding and the last on Qwen3-8B MATH-500 against Best-of-8, with 30 wrong-to-correct vs.\ 15 correct-to-wrong flips), in the seven comparisons with nonzero reverse flips, wrong-to-correct flips outnumber correct-to-wrong flips by a factor of \(1.5\times\) to \(4.7\times\). For Qwen3-1.7B at medium thinking effort (8K-token thinking cap) on AIME 2024+2025, 11 problems flip from wrong to correct with 0 flips in the reverse direction. Applying two-sided exact McNemar tests to the discordant pairs of each comparison with Holm correction across these eight comparisons yields \(p_{\mathrm{adj}}<0.05\) in all eight cases.
\end{itemize}

\Needspace{5\baselineskip}
\subsection{Cross-Scale, Thinking-Effort, and Proxy-Reward Comparisons}
\label{sec:exp-frontier}

This subsection tests how our findings scale across seven models spanning 1.7B to 35B total parameters (dense models and MoE models with 3B active parameters) with multi-level thinking effort: Qwen3-1.7B, Qwen3-4B, Qwen3-8B, Qwen3-14B, Qwen3-30B-A3B, Qwen3.8-27B, and Qwen4-35B-A3B. We evaluate combinations of model scale, thinking effort (off, low, native medium on Qwen3.8-27B, medium with an 8K-token thinking cap denoted medium (8K) on the Qwen3 series, and high), and \AlgoEN{} configurations on AIME 2024+2025, HMMT+APEX 2025+2026, and the HLE-Verified multiple-choice subset.

\begin{figure}[!htp]
  \centering
  \includegraphics[width=0.89\linewidth]{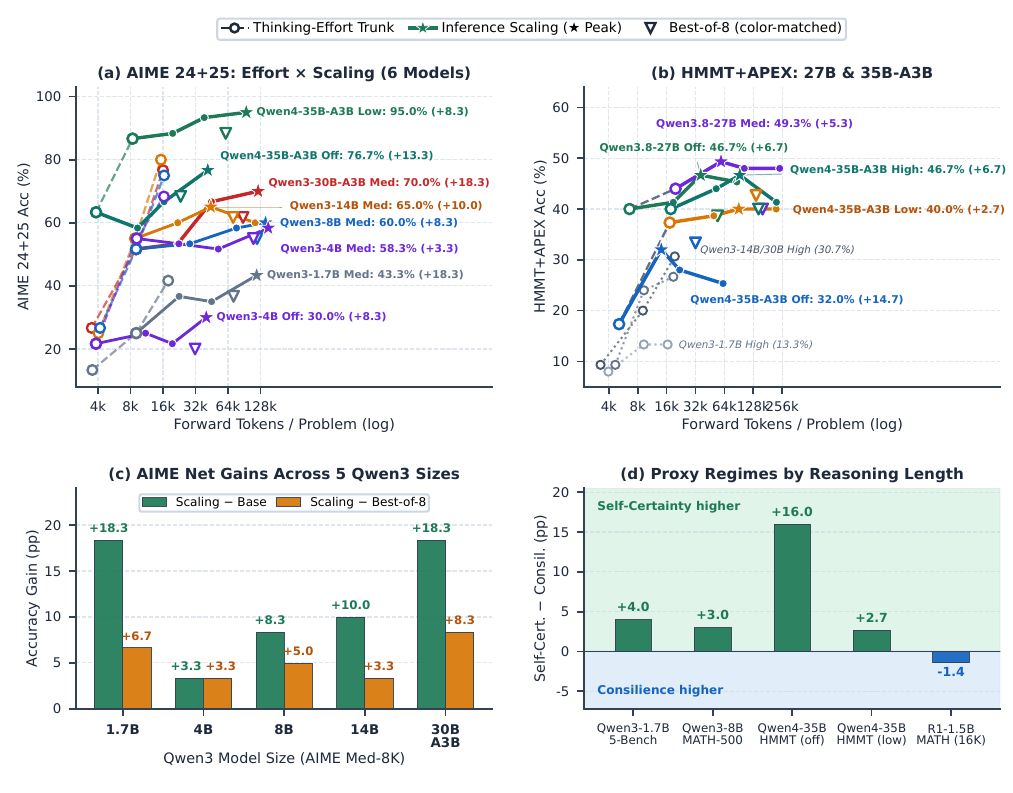}
  \vspace{-4pt}
  \caption{Unified scaling results across model scales (1.7B--35B total parameters) and thinking-effort levels. (a) Thinking-effort and \AlgoEN{} scaling curves for six models on AIME 2024+2025; (b) scaling curves for Qwen3.8-27B and Qwen4-35B-A3B on HMMT+APEX 2025+2026 alongside Qwen3 base references; (c) net accuracy gains (pp) of five Qwen3 models at medium thinking effort (8K-token thinking cap) on AIME 2024+2025 relative to base single-sample decoding and Best-of-8; (d) accuracy comparison of Self-Certainty versus Consilience under \AlgoEN{} across output token-length regimes.}
  \label{fig:exp-frontier-signals}
\end{figure}

\begin{figure}[!tp]
  \centering
  \includegraphics[width=0.87\linewidth]{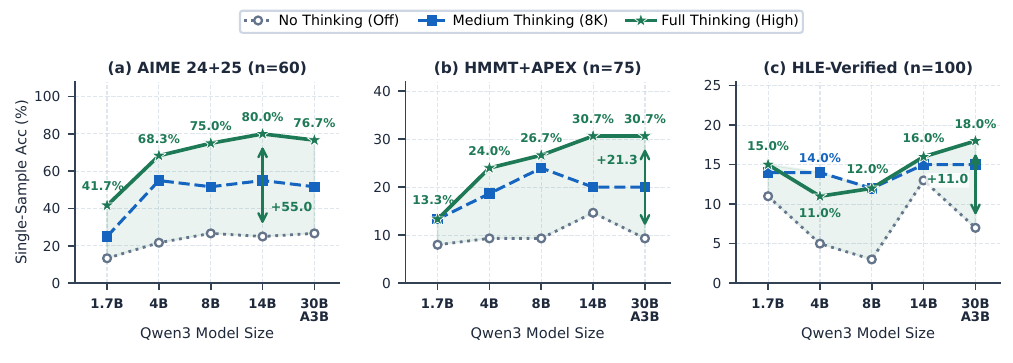}
  \vspace{-4pt}
  \caption{Single-sample base accuracy trends from Part II of Table~\ref{tab:exp10-frontier} across parameter scales and thinking-effort levels (Qwen3-1.7B to Qwen3-30B-A3B). (a) AIME 2024+2025; (b) HMMT+APEX 2025+2026; (c) HLE-Verified, with vertical arrows marking the largest single-sample base accuracy gain (pp) from off to high thinking effort across the five models on each benchmark.}
  \label{fig:exp-thinking-base-grid}
\end{figure}

\begin{figure}[!tp]
  \centering
  \includegraphics[width=0.87\linewidth]{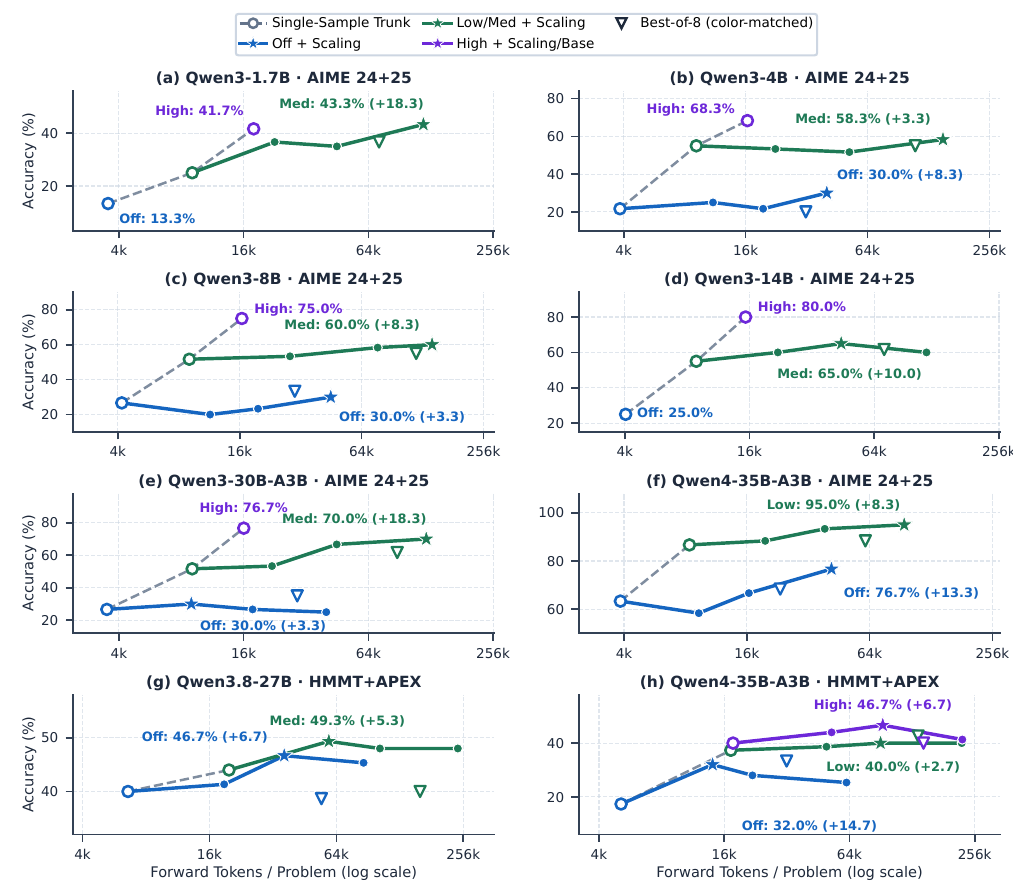}
  \vspace{-4pt}
  \caption{Per-model complete thinking-effort and \AlgoEN{} scaling curves. (a)--(f) All evaluated configurations for six models spanning 1.7B--35B total parameters (Qwen3 series and Qwen4-35B-A3B) on AIME 2024+2025; (g)--(h) all evaluated configurations for Qwen3.8-27B and Qwen4-35B-A3B on HMMT+APEX 2025+2026.}
  \label{fig:exp-per-model-scaling-grid}
\end{figure}

\begin{figure}[!t]
  \centering
  \includegraphics[width=0.92\linewidth]{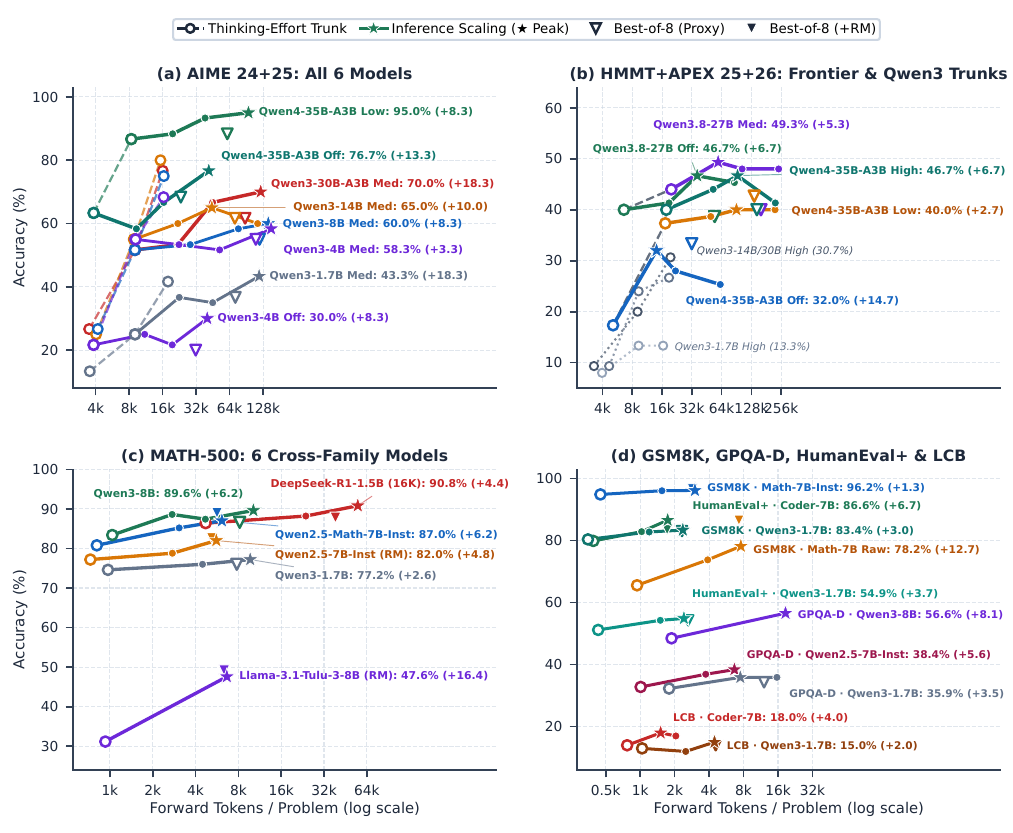}
  \vspace{-4pt}
  \caption{Unified compute-accuracy scaling curves (accuracy or pass rate vs.\ mean forward tokens per problem) across all seven multi-candidate benchmarks. (a) Full scaling curves for six models on AIME 2024+2025; (b) Qwen3.8-27B, Qwen4-35B-A3B, and Qwen3 base references on HMMT+APEX 2025+2026; (c) multi-model and long-chain (16K-token output limit) scaling curves on MATH-500; (d) scaling curves on GSM8K, GPQA-Diamond, HumanEval+, and LiveCodeBench.}
  \label{fig:exp-unified-scaling-atlas}
\end{figure}

We report these cross-scale and thinking-effort evaluations using a full numerical table and unified coordinate plots. Table~\ref{tab:exp10-frontier} lists exact accuracies across all configurations (Best-of-8 uses the same proxy reward as \AlgoEN{} in each row, and ``med'' in Part II denotes medium (8K) for all five Qwen3 models), and Figure~\ref{fig:exp-frontier-signals} summarizes cross-scale gains alongside the relative behavior of the two proxy rewards across reasoning lengths. Figures~\ref{fig:exp-thinking-base-grid} and~\ref{fig:exp-per-model-scaling-grid} display the 45 base-model reference evaluations (5 Qwen3 models \(\times\) 3 thinking-effort levels \(\times\) 3 benchmarks) and per-model scaling curves, respectively. Finally, Figure~\ref{fig:exp-unified-scaling-atlas} compares all seven benchmarks evaluated with multi-candidate inference (excluding HLE-Verified, which serves only as a single-sample base reference) on unified ``mean forward tokens per problem vs.\ accuracy (or pass rate)'' axes.

\begin{table}[!htp]
\centering
\caption{Multi-level thinking-effort results for Qwen models spanning 1.7B--35B total parameters on AIME 2024+2025, HMMT+APEX 2025+2026, and HLE-Verified (Self-Certainty is used by default unless another proxy reward is specified)}
\label{tab:exp10-frontier}
\renewcommand{\arraystretch}{1.05}
\setlength{\tabcolsep}{2.8pt}
\scriptsize
\begin{tabularx}{\linewidth}{@{}
  >{\raggedright\arraybackslash}p{5.65cm}
  *{5}{>{\centering\arraybackslash}X}@{}}
\toprule
\multicolumn{6}{@{}l}{\textbf{(I) Summary of Cross-Scale and Multi-Level Thinking-Effort \AlgoEN{} Results (Accuracy, \%)}} \\
\midrule
\textbf{Model, Thinking Effort \& Benchmark (\# Prob.)} & \shortstack{\textbf{Base Single}\\\textbf{Sample}} & \shortstack{\textbf{\AlgoEN{}}\\\textbf{\(M\!=\!2,S\!=\!2\)}} & \shortstack{\textbf{\AlgoEN{}}\\\textbf{\(M\!=\!4,S\!=\!2\)}} & \shortstack{\textbf{\AlgoEN{}}\\\textbf{\(M\!=\!8,S\!=\!4\)}} & \textbf{Best-of-8} \\
\midrule
Qwen3-1.7B, medium (8K), AIME (60) & 25.00 & 36.67 & 35.00 & \textbf{43.33} & 36.67 \\
Qwen3-4B, off, AIME (60) & 21.67 & 25.00 & 21.67 & \textbf{30.00} & 20.00 \\
Qwen3-4B, medium (8K), AIME (60) & 55.00 & 53.33 & 51.67 & \textbf{58.33} & 55.00 \\
Qwen3-8B, off, AIME (60) & 26.67 & 20.00 & 23.33 & 30.00 & \textbf{33.33} \\
Qwen3-8B, medium (8K), AIME (60) & 51.67 & 53.33 & 58.33 & \textbf{60.00} & 55.00 \\
Qwen3-14B, medium (8K), AIME (60) & 55.00 & 60.00 & \textbf{65.00} & 60.00 & 61.67 \\
Qwen3-30B-A3B, off, AIME (60) & 26.67 & 30.00 & 26.67 & 25.00 & \textbf{35.00} \\
\rowcolor{softgreen}
Qwen3-30B-A3B, medium (8K), AIME (60) & 51.67 & 53.33 & 66.67 & \textbf{70.00} & 61.67 \\
\rowcolor{softgreen}
Qwen4-35B-A3B, off, AIME (60) & 63.33 & 58.33 & 66.67 & \textbf{76.67} & 68.33 \\
\rowcolor{softgreen}
Qwen4-35B-A3B, low, AIME (60) & 86.67 & 88.33 & 93.33 & \textbf{95.00} & 88.33 \\
Qwen3.8-27B, off, HMMT+APEX (75) & 40.00 & 41.33 & \textbf{46.67} & 45.33 & 38.67 \\
Qwen3.8-27B, medium, HMMT+APEX (75) & 44.00 & \textbf{49.33} & 48.00 & 48.00 & 40.00 \\
Qwen4-35B-A3B, off, HMMT+APEX (75, Self-Cert.) & 17.33 & 32.00 & 28.00 & 25.33 & \textbf{33.33} \\
Qwen4-35B-A3B, off, HMMT+APEX (75, Consil.) & 17.33 & 16.00 & \textbf{25.33} & 22.67 & 20.00 \\
Qwen4-35B-A3B, low, HMMT+APEX (75, Self-Cert.) & 37.33 & 38.67 & 40.00 & 40.00 & \textbf{42.67} \\
Qwen4-35B-A3B, low, HMMT+APEX (75, Consil.) & 37.33 & 33.33 & 40.00 & 37.33 & \textbf{42.67} \\
\rowcolor{softgreen}
Qwen4-35B-A3B, high, HMMT+APEX (75) & 40.00 & 44.00 & \textbf{46.67} & 41.33 & 40.00 \\
\midrule
\multicolumn{6}{@{}l}{\textbf{(II) Same-Family Multi-Level Thinking-Effort Base References (Single-Sample Accuracy, \%)}} \\
\midrule
\textbf{Base Model} & \shortstack{\textbf{AIME}\\\textbf{off}} & \shortstack{\textbf{AIME}\\\textbf{med (8K)}} & \shortstack{\textbf{AIME}\\\textbf{high}} & \shortstack{\textbf{HMMT+APEX}\\\textbf{off/med/high}} & \shortstack{\textbf{HLE-Verified}\\\textbf{off/med/high}} \\
\midrule
Qwen3-1.7B & 13.33 & 25.00 & 41.67 & 8.00/13.33/13.33 & 11.00/14.00/15.00 \\
Qwen3-4B & 21.67 & 55.00 & 68.33 & 9.33/18.67/24.00 & 5.00/14.00/11.00 \\
Qwen3-8B & 26.67 & 51.67 & 75.00 & 9.33/24.00/26.67 & 3.00/12.00/12.00 \\
Qwen3-14B & 25.00 & 55.00 & 80.00 & 14.67/20.00/30.67 & 13.00/15.00/16.00 \\
Qwen3-30B-A3B & 26.67 & 51.67 & 76.67 & 9.33/20.00/30.67 & 7.00/15.00/18.00 \\
\bottomrule
\end{tabularx}
\end{table}

Table~\ref{tab:exp10-frontier} and Figures~\ref{fig:exp-frontier-signals}--\ref{fig:exp-unified-scaling-atlas} summarize the overall patterns across models spanning 1.7B--35B total parameters, thinking-effort levels, and all eight benchmarks, yielding three main conclusions:

\Needspace{4\baselineskip}
\paragraph{1. Stronger base models further amplify verifier-free resampling gains.}
Cross-scale base references (Figure~\ref{fig:exp-thinking-base-grid}) show that increasing parameter count and thinking effort generally raises base accuracy. On AIME 2024+2025 under medium thinking effort (8K-token thinking cap), the largest net accuracy gain of \AlgoEN{} over base single-sample decoding increases monotonically from Qwen3-4B (\(+3.33\) pp) through Qwen3-8B and Qwen3-14B to Qwen3-30B-A3B (\(+18.33\) pp; Figure~\ref{fig:exp-frontier-signals}(a)--(c)), because stronger base models provide both higher-quality candidate distributions and more accurate internal discriminative priors.

\paragraph{2. Moderate-budget staged resampling mitigates proxy overoptimization on larger models.}
Across all evaluated thinking-effort levels of Qwen3.8-27B and Qwen4-35B-A3B (Figure~\ref{fig:exp-per-model-scaling-grid}), \AlgoEN{} (in particular at the moderate budget \(M=4,S=2\)) outperforms base single-sample decoding and maintains positive accuracy gains in difficult settings where Best-of-8 stagnates or degrades (such as all HMMT+APEX 2025+2026 settings on Qwen3.8-27B and Qwen4-35B-A3B at high thinking effort on HMMT+APEX 2025+2026). Moderate budgets (such as \(M=4,S=2\)) frequently match or surpass larger budgets (\(M=8,S=4\) and Best-of-8) with less forward compute.

\paragraph{3. The two proxy rewards suit different reasoning-length regimes.}
In off mode and short-to-medium chains of thought, sequence-averaged confidence is representative and Self-Certainty is more stable (Figure~\ref{fig:exp-frontier-signals}(d)). For long chains of thought generated under a 16K-token output limit, extended trial-and-error dilutes sequence-averaged confidence, whereas Consilience (which tracks initial-to-final confidence change) achieves higher accuracy than Self-Certainty while also shortening output token length relative to base single-sample decoding. Figure~\ref{fig:exp-unified-scaling-atlas} compiles all seven multi-candidate benchmarks on unified compute-accuracy axes.

\Needspace{4\baselineskip}
\begin{takeawaybox}[Configuration Guidelines]
\small\linespread{1.00}\selectfont
Based on the experimental results and theoretical analysis, the following guidelines apply when deploying \AlgoEN{}:
\begin{enumerate}[itemsep=0pt,topsep=1pt]
  \item \textbf{Budget configuration:} Under tight latency constraints, prefer the 2-candidate, 4-stage (\(M=2,S=4\)) or 4-candidate, 2-stage (\(M=4,S=2\)) configuration to capture most of the accuracy gain of larger budgets (\(M=8,S=4\)) at roughly \(2.2\times\)--\(3.4\times\) the per-problem latency of base single-sample decoding. For higher accuracy, use 8 candidates, 4 stages; under proxy rewards, avoid excessively large width (\(M>8\)) or stage count (\(S>4\)).
  \item \textbf{Reward selection:} Default to \textbf{Self-Certainty} in off, low, and medium thinking-effort modes. Prefer \textbf{Consilience} on distilled long-chain models operating under output limits of 16K tokens or more. Use \textbf{Majority Vote} in latency-insensitive offline batch evaluations where higher runtime is acceptable and canonical answer extraction is available. When the base model provides a weak prior (for example, on unaligned pretrained models or tasks where internal confidence misaligns with correctness), supply an \textbf{external reward model} or execution verifier.
  \item \textbf{Sampling temperature and thinking effort:} Pairing a moderately elevated sampling temperature (\(T\in[0.8,1.2]\)) with medium thinking effort (native medium or medium (8K)) maintains candidate diversity while keeping per-problem tail latency controlled.
\end{enumerate}
\end{takeawaybox}
\FloatBarrier

\vspace{8pt}
\Needspace{5\baselineskip}

\section{Complete Mathematical Proofs of All Theorems and System Properties}
\label{app:core-proofs}
\begingroup\linespread{0.918}\selectfont
\setlength{\parskip}{1.2pt plus 0.4pt minus 0.2pt}
\setlength{\abovedisplayskip}{1.8pt plus 0.4pt minus 0.4pt}
\setlength{\belowdisplayskip}{1.8pt plus 0.4pt minus 0.4pt}

Following the order of the main text and the preceding appendices, this appendix collects the complete mathematical proofs of all core theorems and propositions from Sections~\ref{sec:unified-target}--\ref{sec:staged-sir} and Appendix~\ref{app:extra-theory}, together with the complete derivations of concurrent execution equivalence, chunked incremental scoring, and streaming deployment distribution error from Section~\ref{sec:parallel-exec} and Appendix~\ref{app:sys-details}.

\subsection{Complete Derivations of the Target Distribution, Reward Forms, and Policy Gradients}
\label{app:target-rl}

\subsubsection{Variational Optimality of the Terminal Target, Pass-Rate Criterion, and Power-Distribution Characterization}

\paragraph{Optimality of Exponential Reweighting}
\phantomsection\label{proof:reward-tilt}
Suppose the base distribution has finite support and \(r\) is real-valued. Then \(0<\E_{\pbase}[e^{r/\lambda}]<\infty\), and the target distribution has the same support as the base distribution. Taking logarithms on both sides of~\eqref{eq:kl-closed-form} gives
\[
  \log\frac{\target(x)}{\pbase(x)}
  = \frac{r(x)}{\lambda} - \log\E_{\pbase}\bigl[e^{r/\lambda}\bigr].
\]
Substituting \(\frac{r(x)}{\lambda} = \log\frac{\target(x)}{\pbase(x)} + \log\E_{\pbase}[e^{r/\lambda}]\) into the objective and rearranging yields the exact variational identity:
\begin{align*}
  \E_P[r] - \lambda\KL(P\Vert\pbase)
  &= \lambda\E_P\!\left[\log\frac{\target}{\pbase} - \log\frac{P}{\pbase}\right]
     + \lambda\log\E_{\pbase}\bigl[e^{r/\lambda}\bigr]\\
  &= \lambda\log\E_{\pbase}\bigl[e^{r/\lambda}\bigr] - \lambda\KL(P\Vert\target).
\end{align*}
Since the KL divergence is always nonnegative and equals zero if and only if \(P=\target\), \(\target\) is the unique optimizer of~\eqref{eq:kl-objective}. Restricting this identity to a parameterized policy family \(\{p_\theta\}\) shows that maximizing the regularized RL objective is equivalent to minimizing \(\KL(p_\theta\Vert\target)\). For a countably infinite support, one may take the feasible domain to be the set of distributions satisfying \(\KL(P\Vert\pbase)<\infty\) and \(\E_P|r|<\infty\). If \(\E_{\pbase}[w(1+|r|)]<\infty\), then \(\E_{\target}|r|<\infty\), and the log-density-ratio formula implies \(\KL(\target\Vert\pbase)<\infty\), so the proof remains valid.

\paragraph{Pass-Rate Improvement Criterion and Error for Bounded Functions}
\phantomsection\label{proof:pass-weights}
We adopt the notation of Table~\ref{tab:notation} (the following holds for any response event \(D\)). By~\eqref{eq:kl-closed-form},
\[
  \target(D) = \sum_{x\in D}\target(x) = \frac{\sum_{x\in D}\pbase(x)w(x)}{\E_{\pbase}[w]} = \frac{\E_{\pbase}[\ind_D w]}{\E_{\pbase}[w]}.
\]
In particular, for a binary verifier \(r=\ind_D\), we have \(w(x)=e^{1/\lambda}\) for \(x\in D\) and \(w(x)=1\) for \(x\in D^c\), so
\[
  \E_{\pbase}[\ind_D w] = e^{1/\lambda}\pbase(D),\qquad
  \E_{\pbase}[w] = \bigl(1-\pbase(D)\bigr) + e^{1/\lambda}\pbase(D),
\]
and dividing the two expressions yields~\eqref{eq:verifier-pass}.

For a general reward function \(r\), when \(0<\pbase(D)<1\), the law of total expectation gives \(\E_{\pbase}[\ind_D w]=\pbase(D)\E_{\pbase}[w\mid D]\) and \(\E_{\pbase}[w]=\pbase(D)\E_{\pbase}[w\mid D]+(1-\pbase(D))\E_{\pbase}[w\mid D^c]\). Direct calculation of the difference between the target and base pass rates yields
\begin{align}
  \target(D) - \pbase(D)
  &= \frac{\E_{\pbase}[\ind_D w] - \pbase(D)\E_{\pbase}[w]}{\E_{\pbase}[w]}
   = \frac{\Cov_{\pbase}(\ind_D,w)}{\E_{\pbase}[w]} \notag\\
  &= \frac{\pbase(D)\E_{\pbase}[w\mid D] - \pbase(D)\bigl[\pbase(D)\E_{\pbase}[w\mid D] + (1-\pbase(D))\E_{\pbase}[w\mid D^c]\bigr]}{\E_{\pbase}[w]} \notag\\
  &= \frac{\pbase(D)\bigl(1-\pbase(D)\bigr)}{\E_{\pbase}[w]}
     \Bigl(\E_{\pbase}[w\mid D] - \E_{\pbase}[w\mid D^c]\Bigr).
  \label{eq:pass-rate-criterion}
\end{align}
Because the leading factor in~\eqref{eq:pass-rate-criterion} is strictly positive, whether the pass rate increases is determined entirely by the difference between the mean terminal weights of correct and incorrect responses.

For any realized output distribution \(Q\) and any bounded function \(f\), let \(R_f:=\sup f-\inf f\) denote its range. When \(R_f=0\), the claim is immediate. When \(R_f>0\), define the normalized function \(\tilde f:=(f-\inf f)/R_f\in[0,1]\). Applying the tail-probability integral identity \(\E[\tilde f]=\int_0^1 \Pp(\tilde f>t)\,\dd t\) for random variables taking values in \([0,1]\) gives
\begin{align*}
  \bigl|\E_Q[f] - \E_{\target}[f]\bigr|
  &= R_f\bigl|\E_Q[\tilde f] - \E_{\target}[\tilde f]\bigr|
   = R_f\left|\int_0^1 \bigl[Q(\tilde f>t) - \target(\tilde f>t)\bigr]\,\dd t\right|\\
  &\le R_f\int_0^1 \bigl|Q(\tilde f>t) - \target(\tilde f>t)\bigr|\,\dd t
   \le (\sup f - \inf f)\,\TV(Q,\target).
\end{align*}
Taking \(f=\ind_D\) (for which \(R_f\le 1\)) shows that the absolute error in the single-sample pass rate satisfies \(|Q(D)-\target(D)|\le\TV(Q,\target)\).

\paragraph{Reward Characterization of Sequence Power Distributions}
\phantomsection\label{proof:reward-power}
\begin{proof}[Proof of Proposition~\ref{prop:power-reward}]
For any two responses \(x,x'\) in the support of \(\pbase\), taking probability ratios in~\eqref{eq:kl-closed-form} gives
\[
  \frac{\target(x)}{\target(x')} = \frac{\pbase(x)}{\pbase(x')}\exp\!\left(\frac{r(x)-r(x')}{\lambda}\right).
\]
If \(\target\propto \pbase^\alpha\), then the left-hand side equals \((\pbase(x)/\pbase(x'))^\alpha\). Taking logarithms on both sides yields
\[
  r(x)-r(x') = \lambda(\alpha-1)\log\frac{\pbase(x)}{\pbase(x')}.
\]
Fixing an arbitrary response \(x'\) and setting \(c_0:=r(x')-\lambda(\alpha-1)\log\pbase(x')\) establishes necessity. Conversely, if \(r(x)=\lambda(\alpha-1)\log\pbase(x)+c_0\), then every response weight carries the same common positive constant factor \(e^{c_0/\lambda}\), which cancels upon normalization, immediately yielding \(\target(x)=\pbase(x)^\alpha / \sum_{x':\pbase(x')>0}\pbase(x')^\alpha\).
\end{proof}

\Needspace{5\baselineskip}
\subsubsection{Trajectory Weights Induced by Model Predictive Distributions}
\label{app:reward-logits}

This subsection gives the exact expressions for the model-internal scores discussed in Section~\ref{sec:reward-design}. To distinguish the scoring temperature from the KL regularization coefficient \(\lambda\) and the decoding sampling temperature \(T\), we denote by \(\tau_{\mathrm{score}}>0\) the scoring temperature used to construct the top-\(k\)/top-\(p\) pre-truncation predictive distribution (typically \(\tau_{\mathrm{score}}=T\) or \(\tau_{\mathrm{score}}=1\)), and by \(\mathcal V\) the vocabulary.

\paragraph{Raw Logits and Pre-Truncation Log-Probabilities}
Let \(\ell_h(v)\) denote the raw logit of token \(v\in\mathcal V\) at prefix \(h\), and define the top-\(k\)/top-\(p\) pre-truncation Softmax partition function and predictive distribution as
\[
  \mathcal Z_h(\tau_{\mathrm{score}}) := \sum_{v\in\mathcal V} e^{\ell_h(v)/\tau_{\mathrm{score}}},
  \qquad
  \sigma_{\tau_{\mathrm{score}}}(v\mid h) := \frac{e^{\ell_h(v)/\tau_{\mathrm{score}}}}{\mathcal Z_h(\tau_{\mathrm{score}})}.
\]
Suppose the reward is directly the sum of raw logits, \(r(x)=\sum_{t=1}^{L(x)} \ell_{x_{<t}}(x_t)\). By definition, \(e^{\ell_{x_{<t}}(x_t)/\lambda}=[\sigma_{\tau_{\mathrm{score}}}(x_t\mid x_{<t})\mathcal Z_{x_{<t}}(\tau_{\mathrm{score}})]^{\tau_{\mathrm{score}}/\lambda}\). Substituting this identity into~\eqref{eq:kl-closed-form} gives
\[
  \target(x) \;\propto\; \pbase(x)
  \left[\prod_{t=1}^{L(x)} \sigma_{\tau_{\mathrm{score}}}(x_t\mid x_{<t})\,\mathcal Z_{x_{<t}}(\tau_{\mathrm{score}})\right]^{\tau_{\mathrm{score}}/\lambda}.
\]
Hence summing unnormalized logits folds the prefix-dependent partition functions \(\mathcal Z_{x_{<t}}(\tau_{\mathrm{score}})\) into the trajectory weight. If one instead uses the sum of pre-truncation log-probabilities \(r(x)=\sum_{t=1}^{L(x)} \log \sigma_{\tau_{\mathrm{score}}}(x_t\mid x_{<t})\), the weight multiplier becomes \([\prod_{t=1}^{L(x)} \sigma_{\tau_{\mathrm{score}}}(x_t\mid x_{<t})]^{1/\lambda}\), whereas the leading base factor remains the actual decoding distribution \(\pbase(x)\) incorporating top-\(k\)/top-\(p\) truncation and renormalization. By Proposition~\ref{prop:power-reward}, a sequence power distribution with exponent \(1+1/\lambda\) is obtained if and only if \(r(x)=\log\pbase(x)+c_0\) for a constant \(c_0\) independent of the response.

\paragraph{Exact Forms of Self-Certainty and Consilience}
Let \(\mathrm{Unif}(\mathcal V)\) denote the uniform distribution over the vocabulary \(\mathcal V\).
\begin{itemize}
  \item \textbf{Self-Certainty~\cite{kang2025selfcertainty}.} The local certainty at prefix \(h\) is defined by
  \[
    D_{\mathrm{sc}}(h) := \KL\bigl(\mathrm{Unif}(\mathcal V)\Vert \sigma_{\tau_{\mathrm{score}}}(\cdot\mid h)\bigr)
    = -\log|\mathcal V| - \frac{1}{|\mathcal V|}\sum_{v\in\mathcal V}\log \sigma_{\tau_{\mathrm{score}}}(v\mid h).
  \]
  Averaging over the scored position set \(J(x)\subseteq\{1,\ldots,L(x)\}\), multiplying by a fixed scaling factor \(c_{\mathrm{sc}}>0\), and subtracting an optional incomplete-thinking penalty \(\mathrm{pen}_{\mathrm{sc}}(x)\ge 0\) yields
  \[
    r_{\mathrm{sc}}(x) = \frac{c_{\mathrm{sc}}}{|J(x)|}\sum_{t\in J(x)} D_{\mathrm{sc}}(x_{<t}) - \mathrm{pen}_{\mathrm{sc}}(x),
  \]
  where the average term is set to \(0\) when \(|J(x)|=0\). Setting \(c_{\mathrm{sc}}=1\), scoring over the full response with \(\mathrm{pen}_{\mathrm{sc}}\equiv 0\), and using the same predictive distribution recovers standard Self-Certainty~\cite{kang2025selfcertainty}, while setting \(c_{\mathrm{sc}}=\tau_{\mathrm{score}}\) aligns the reward scale across sampling temperatures.
  \item \textbf{Consilience~\cite{kong2026consilience}.} Given \(1\le j\le|\mathcal V|\), let \(\mathcal V_j(h)\) be the set of the \(j\) tokens with highest probability under \(\sigma_{\tau_{\mathrm{score}}}(\cdot\mid h)\) at prefix \(h\) (breaking ties deterministically by vocabulary index), and define the mean negative log-probability at that position by
  \[
    D_{\mathrm{con},j}(h) := -\frac{1}{j}\sum_{v\in \mathcal V_j(h)}\log \sigma_{\tau_{\mathrm{score}}}(v\mid h).
  \]
  Denote the total probability mass of this top-\(j\) set by \(\Phi_j(h):=\sum_{v\in \mathcal V_j(h)} \sigma_{\tau_{\mathrm{score}}}(v\mid h)\), the renormalized distribution within \(\mathcal V_j(h)\) by \(\widetilde \sigma_{\tau_{\mathrm{score}}}(v\mid h):=\sigma_{\tau_{\mathrm{score}}}(v\mid h)/\Phi_j(h)\), and the uniform distribution on \(\mathcal V_j(h)\) by \(\mathrm{Unif}(\mathcal V_j(h))\). Direct expansion yields the exact decomposition
  \[
    D_{\mathrm{con},j}(h) = \log j - \log \Phi_j(h) + \KL\bigl(\mathrm{Unif}(\mathcal V_j(h)) \Vert \widetilde \sigma_{\tau_{\mathrm{score}}}(\cdot\mid h)\bigr),
  \]
  showing that \(D_{\mathrm{con},j}(h)\) depends jointly on the top-\(j\) mass and the within-set concentration, with no general monotonic relationship to the full-vocabulary Shannon entropy. Within the scored segment, let \(J_{\mathrm{init}}\) be an initial window taken after skipping a predetermined leading fraction, and let \(J_{\mathrm{fin}}\) be an equal-length window at the end of the scored segment. Writing \(\overline D_{\mathrm{con},j}(J'):=\frac{1}{|J'|}\sum_{t\in J'} D_{\mathrm{con},j}(x_{<t})\) for the window mean (taken to be \(0\) if \(J'\) is empty), \(\beta_{\mathrm{con}}>0\) for the initial-window coefficient, and \(\mathrm{pen}_{\mathrm{con}}(x)\ge 0\) for an implementation-specific format penalty added to the original window-difference score~\cite{kong2026consilience}, we obtain
  \[
    r_{\mathrm{con}}(x) = \overline D_{\mathrm{con},j}(J_{\mathrm{fin}}) - \beta_{\mathrm{con}}\,\overline D_{\mathrm{con},j}(J_{\mathrm{init}}) - \mathrm{pen}_{\mathrm{con}}(x).
  \]
\end{itemize}
Once the scoring interval, scoring temperature \(\tau_{\mathrm{score}}\), token windows, and penalty rules are fixed, each of these scores is a deterministic function of the complete trajectory, and substituting it into~\eqref{eq:kl-closed-form} gives the corresponding target distribution. For a nonempty voting pool \(V\) generated independently of the resampling candidates, write \(x\sim_{\mathrm{ans}}x'\) if both responses can be parsed and agree in their answers under the task rule; then \(r_V(x):=\frac{1}{|V|}\sum_{x'\in V}\ind_{\{x\sim_{\mathrm{ans}}x'\}}\in[0,1]\) is likewise fixed given \(V\) (with range \(\Delta_{r_V}\le 1\)), inducing the target \(\pi_V(x)\propto\pbase(x)e^{r_V(x)/\lambda}\). After averaging over the voting pool, the convexity of total variation distance implies that the distribution-free upper bound of Theorem~\ref{thm:csir-main} (with \(\Delta_r\le 1\)) applies directly to the mixture target \(\E_V[\pi_V]\), while the distribution-dependent bound applies after taking expectation over \(V\).

Suppose three conditions hold: (i) the thinking segment \(x_{\mathrm{th}}\) and final-answer segment \(x_{\mathrm{ans}}\) are separated by a deterministic stopping boundary, with the boundary-token probability included in \(\pbase(x_{\mathrm{th}})\); (ii) the reward depends only on the thinking segment, \(r(x_{\mathrm{th}},x_{\mathrm{ans}})=r(x_{\mathrm{th}})\); and (iii) the answer segment is continued from the same base conditional distribution \(\pbase(x_{\mathrm{ans}}\mid x_{\mathrm{th}})\). Summing over \(x_{\mathrm{ans}}\) gives \(\sum_{x_{\mathrm{ans}}} \pbase(x_{\mathrm{ans}}\mid x_{\mathrm{th}})=1\), so the full-sequence target factorizes exactly as
\[
  \target(x_{\mathrm{th}},x_{\mathrm{ans}})
  = \frac{\pbase(x_{\mathrm{th}})\,e^{r(x_{\mathrm{th}})/\lambda}}{\E_{\pbase}[e^{r/\lambda}]}\,\pbase(x_{\mathrm{ans}}\mid x_{\mathrm{th}})
  = \target(x_{\mathrm{th}})\,\pbase(x_{\mathrm{ans}}\mid x_{\mathrm{th}}).
\]
Consequently, performing reweighted sampling only on the thinking segment and then continuing the answer from the base conditional distribution preserves the full-sequence target exactly. When the answer segment instead uses a separate continuation kernel \(\mathcal K_{\mathrm{ans}}(x_{\mathrm{ans}}\mid x_{\mathrm{th}})\) (such as greedy decoding), the resulting full-sequence distribution is \(\target(x_{\mathrm{th}})\mathcal K_{\mathrm{ans}}(x_{\mathrm{ans}}\mid x_{\mathrm{th}})\); for the full-sequence power target \(\pbase(x_{\mathrm{th}},x_{\mathrm{ans}})^\alpha\), the exact thinking-segment marginal is proportional to \(\pbase(x_{\mathrm{th}})^\alpha\sum_{x_{\mathrm{ans}}}\pbase(x_{\mathrm{ans}}\mid x_{\mathrm{th}})^\alpha\), which carries the \(x_{\mathrm{th}}\)-dependent answer partition function.

\subsubsection{Policy Gradient Updates and First-Order Off-Policy Surrogate Error}
\label{app:rl-amortization}

\paragraph{First-Order Effect of a Single Update on the Single-Sample Pass Rate}
Fix the problem and score \(r\), and let \(p_\theta\) be a parameterized policy that is strictly positive on the finite support of \(\pbase\) and twice continuously differentiable in the real-valued parameter vector \(\theta\). Since \(\sum_x p_\theta(x)\equiv 1\), differentiation yields \(\sum_x \nabla_\theta p_\theta(x)=0\). Hence, for any constant baseline \(r_0\) independent of the response \(x\),
\[
  \nabla_\theta\E_{p_\theta}[r(X)]
  = \sum_x \bigl(r(x)-r_0\bigr)\nabla_\theta p_\theta(x)
  = \sum_x \bigl(r(x)-r_0\bigr)p_\theta(x)\nabla_\theta\log p_\theta(x).
\]
Setting \(r_0=\E_{p_\theta}[r(X)]\) gives~\eqref{eq:rollout-score-gradient}. When a sample-mean estimator is formed from independent rollouts \(X_1,\ldots,X_n\sim p_\theta\), it is conditionally unbiased given the current parameter \(\theta\) whenever \(r_0\) is independent of the current batch given \(\theta\) (in particular, any deterministic function of \(\theta\)); the variance analysis of such baselines as control variates is given by \citet{greensmith2004variance}.

Write \(\phi(\theta):=p_\theta(D)\) for the single-sample pass rate. Taking \(r=\ind_D\), a second-order Taylor expansion of an exact gradient ascent step with step size \(\eta>0\) gives
\[
  \phi\bigl(\theta+\eta\nabla_\theta \phi(\theta)\bigr)
  = \phi(\theta) + \eta\|\nabla_\theta \phi(\theta)\|^2 + O(\eta^2).
\]
Suppose instead that we use a bounded, unbiased stochastic gradient \(\widehat g\) satisfying \(\E[\widehat g\mid\theta]=\nabla_\theta\phi(\theta)\) and \(\|\widehat g\|\le B_g\) almost surely given \(\theta\). Define \(B_H:=\sup_{\|\tilde\theta-\theta\|\le\eta B_g}\|\nabla_\theta^2\phi(\tilde\theta)\|_2\), which uniformly bounds the Hessian spectral norm on the closed ball \(\{\tilde\theta:\|\tilde\theta-\theta\|\le\eta B_g\}\). Because \(B_H\) holds uniformly across all feasible update directions, it can be moved outside the conditional expectation. Applying the second-order Taylor expansion with integral remainder and taking conditional expectations given \(\theta\) yields
\begin{align*}
  \phi(\theta+\eta\widehat g) - \phi(\theta)
  &= \eta\,\nabla_\theta\phi(\theta)^\top\widehat g
     + \eta^2 \int_0^1 (1-v)\,\widehat g^\top \nabla_\theta^2\phi(\theta+v\eta\widehat g)\,\widehat g\,\dd v,\\
  \Bigl|\E\bigl[\phi(\theta+\eta\widehat g)\mid\theta\bigr] - \phi(\theta) - \eta\|\nabla_\theta\phi(\theta)\|^2\Bigr|
  &\le \frac{B_H}{2}\,\eta^2\,\E\bigl[\|\widehat g\|^2\mid\theta\bigr].
\end{align*}
For a general score \(r\), updating along \(\eta\nabla_\theta\E_{p_\theta}[r(X)]\) changes the single-sample pass rate to first order by \(\eta\,\nabla_\theta\phi(\theta)^\top\nabla_\theta\E_{p_\theta}[r(X)]\), whose sign is determined by the inner product of the two gradients. Moreover, at the initialization \(p_\theta=\pbase\), we have \(\log(p_\theta/\pbase)\equiv 0\), so direct differentiation gives
\[
  \nabla_\theta\KL(p_\theta\Vert\pbase)\Big|_{p_\theta=\pbase}
  = \sum_x \nabla_\theta p_\theta(x)\cdot\log\frac{p_\theta(x)}{\pbase(x)}
    + \sum_x p_\theta(x)\,\nabla_\theta\log p_\theta(x)
  = 0 + \sum_x \nabla_\theta p_\theta(x)
  = 0.
\]
Thus the initial regularized update starting from the base policy has the exact same first-order direction as the unregularized reward update.

\paragraph{Trajectory-Level Policy Gradient and First-Order Surrogate Approximation Error}
\phantomsection\label{app:seq-policy-grad}
We retain the notation \(L_{\max}\), \(\mathcal J(\theta)\), and \(\rho_t\) from Appendix~\ref{sec:policy-grad-surrogate}. Recall the autoregressive chain rule \(\nabla_\theta\log p_\theta(x)=\sum_{t=1}^{L_{\max}}\nabla_\theta\log p_\theta(x_t\mid x_{<t})\) and the score identity \(\E_{p_\theta}[\nabla_\theta\log p_\theta(X)]=0\). Differentiating the finite sum \(\mathcal J(\theta)=\sum_x p_\theta(x)\bigl[r(x)-\lambda\log\frac{p_\theta(x)}{\pbase(x)}\bigr]\) directly yields
\[
  \nabla_\theta\mathcal J(\theta)
  = \sum_x \nabla_\theta p_\theta(x)\left(r(x)-\lambda\log\frac{p_\theta(x)}{\pbase(x)}\right)
    - \lambda\sum_x p_\theta(x)\nabla_\theta\log p_\theta(x).
\]
The second sum vanishes identically, and rewriting the first sum as an expectation gives~\eqref{eq:kl-policy-grad}. When trajectories are drawn from a behavior distribution \(b\) that is independent of \(\theta\) and has finite support containing the support of \(p_\theta\), multiplying by the sequence density ratio \(p_\theta(x)/b(x)=\prod_{t=1}^{L_{\max}} \rho_t\) yields the change-of-measure formula~\eqref{eq:seq-ratio}.

Expanding the product \(\prod_{t=1}^{L_{\max}} \rho_t = \prod_{t=1}^{L_{\max}} [1+(\rho_t-1)]\) by order gives
\[
  \prod_{t=1}^{L_{\max}} \rho_t
  = 1 + \sum_{t=1}^{L_{\max}} (\rho_t-1)
    + \sum_{j=2}^{L_{\max}} \sum_{1\le i_1<\cdots<i_j\le L_{\max}}\prod_{l=1}^j (\rho_{i_l}-1).
\]
When \(|\rho_t-1|\le\varepsilon\) holds at every step, each \(j\)-th-order cross term has absolute value at most \(\varepsilon^j\), whence
\[
  \left|\prod_{t=1}^{L_{\max}} \rho_t - 1 - \sum_{t=1}^{L_{\max}} (\rho_t-1)\right|
  \le \sum_{j=2}^{L_{\max}} \binom{L_{\max}}{j}\varepsilon^j
  = (1+\varepsilon)^{L_{\max}} - 1 - L_{\max}\varepsilon,
\]
which is~\eqref{eq:surrogate-error} (of order \(O(\varepsilon^2)\) for fixed \(L_{\max}\ge 2\), with quadratic coefficient \(\binom{L_{\max}}{2}\)). Let \(g\) be a bounded function independent of \(\theta\), and assume additionally that \(\|\nabla_\theta \rho_t\|\le B_\nabla\). By the product rule, \(\nabla_\theta\bigl(\prod_{t=1}^{L_{\max}} \rho_t\bigr)=\sum_{t=1}^{L_{\max}}(\nabla_\theta \rho_t)\prod_{j\ne t} \rho_j\), whereas the first-order surrogate has gradient \(\nabla_\theta\bigl(1+\sum_{t=1}^{L_{\max}}(\rho_t-1)\bigr)=\sum_{t=1}^{L_{\max}}\nabla_\theta \rho_t\). Subtracting these two identities pathwise gives
\[
  \nabla_\theta\!\left(\prod_{t=1}^{L_{\max}} \rho_t\right) - \nabla_\theta\!\left(1+\sum_{t=1}^{L_{\max}}(\rho_t-1)\right)
  = \sum_{t=1}^{L_{\max}} (\nabla_\theta \rho_t)\!\left(\prod_{j\ne t} \rho_j - 1\right).
\]
Expanding each bracketed factor as \(\prod_{j\ne t}[1+(\rho_j-1)]-1\) and applying \(|\rho_j-1|\le\varepsilon\), we obtain
\[
  \left|\prod_{j\ne t} \rho_j - 1\right|
  = \left|\sum_{l=1}^{L_{\max}-1}\sum_{\substack{A\subset\{1,\ldots,L_{\max}\}\setminus\{t\}\\|A|=l}}\prod_{j\in A}(\rho_j-1)\right|
  \le \sum_{l=1}^{L_{\max}-1}\binom{L_{\max}-1}{l}\varepsilon^l
  = (1+\varepsilon)^{L_{\max}-1}-1.
\]
Since \(b\) does not depend on \(\theta\) and has finite support, the gradient can be interchanged with \(\E_b[\cdot]\). Combining the triangle inequality, \(\|\nabla_\theta \rho_t\|\le B_\nabla\), and the preceding display yields~\eqref{eq:surrogate-grad-error}:
\begin{align*}
  \left\|
    \nabla_\theta\E_b\!\left[g(X)\prod_{t=1}^{L_{\max}}\rho_t\right]
    - \nabla_\theta\E_b\!\left[g(X)\!\left(1+\sum_{t=1}^{L_{\max}}(\rho_t-1)\right)\right]
  \right\|
  &= \left\|\E_b\!\left[g(X)\sum_{t=1}^{L_{\max}}(\nabla_\theta\rho_t)\!\left(\prod_{j\ne t}\rho_j - 1\right)\right]\right\|\\
  &\le \E_b\!\left[|g(X)|\sum_{t=1}^{L_{\max}}\|\nabla_\theta\rho_t\|\cdot\left|\prod_{j\ne t}\rho_j - 1\right|\right]\\
  &\le \max_x |g(x)|\,L_{\max}B_\nabla\bigl[(1+\varepsilon)^{L_{\max}-1}-1\bigr].
\end{align*}

\Needspace{5\baselineskip}

\subsection{Complete Proofs of \AlgoEN{} Convergence Bounds, Optimal Completion Quota, and Multi-Step Error Propagation}
\label{app:sir-proofs}

\subsubsection{Proof of the Conditional Target Distribution over Candidate Blocks}
\label{proof:conditional-block}

\begin{proof}[Proof of Theorem~\ref{thm:conditional-block}]
Summing the full-trajectory target distribution \(\target(h,z,c)=\pbase(h)\pbase(z\mid h)\pbase(c\mid h,z)w(h,z,c)/\E_{\pbase}[w]\) successively over the remaining completion \(c\) and the candidate block \(z\) gives
\begin{align*}
  \target(h,z)
  &= \sum_c \target(h,z,c)
   = \frac{\pbase(h)\pbase(z\mid h)}{\E_{\pbase}[w]}\sum_c \pbase(c\mid h,z)\,w(h,z,c)
   = \frac{\pbase(h)\pbase(z\mid h)\,\CondWeight(h,z)}{\E_{\pbase}[w]},\\
  \target(h)
  &= \sum_z \target(h,z)
   = \frac{\pbase(h)}{\E_{\pbase}[w]}\sum_z \pbase(z\mid h)\,\E_{\pbase}[w\mid h,z]
   = \frac{\pbase(h)\,\E_{\pbase}[w\mid h]}{\E_{\pbase}[w]}.
\end{align*}
Dividing these two equalities yields the conditional transition probability~\eqref{eq:target-transition}:
\[
  \target(z\mid h)
  = \frac{\target(h,z)}{\target(h)}
  = \frac{\pbase(z\mid h)\,\CondWeight(h,z)}{\E_{\pbase}[w\mid h]}
  = \frac{\pbase(z\mid h)\,\CondWeight(h,z)}{\sum_{z'}\pbase(z'\mid h)\,\CondWeight(h,z')}.
\]
For a multi-stage path \(x=(z^{(0)},\ldots,z^{(S-1)})\), define prefixes \(h_0=\varnothing\) and \(h_{s+1}=(h_s,z^{(s)})\), so that \(h_S=x\), \(\CondWeight(h_{s},z^{(s)})=\E_{\pbase}[w\mid h_{s+1}]\), and at the final stage \(\CondWeight(h_{S-1},z^{(S-1)})=w(x)\). Multiplying the per-stage conditional transitions causes adjacent conditional expectations to telescope:
\[
  \prod_{s=0}^{S-1}\target(z^{(s)}\mid h_s)
  = \prod_{s=0}^{S-1}\left[\pbase(z^{(s)}\mid h_s)\,\frac{\E_{\pbase}[w\mid h_{s+1}]}{\E_{\pbase}[w\mid h_s]}\right]
  = \pbase(x)\,\frac{w(x)}{\E_{\pbase}[w]}
  = \target(x). \qedhere
\]
\end{proof}

\subsubsection{Single-Group Moment Decomposition and Single-Stage KL Divergence Bound}

Fix a prefix \(h\), adopt the notation \(\pi_h\), \(G_h=\E_{\pbase}[w\mid h]\), and \(W_m\) from Table~\ref{tab:notation} and~\eqref{eq:mc-weight-est}, and identify each continuation \((z,c)\) with the complete trajectory \((h,z,c)\) sharing prefix \(h\). The \(m\)-th candidate group first draws a block \(Z_m\sim\pbase(\cdot\mid h)\) and then draws \(k_m:=k(Z_m)\ge 1\) independent conditional completions (under a uniform quota, \(k_m=K\) for unfinished blocks and \(k_m=1\) with a single empty completion for terminated blocks), forming \(k_m\) trajectories \(X_{m1},\ldots,X_{mk_m}\) sharing the block \(Z_m\). For any continuation event \(E\), define the unnormalized mass assigned to \(E\) by this group as
\[
  U_m(E) := \frac{1}{k_m}\sum_{k=1}^{k_m} w(X_{mk})\ind_{\{X_{mk}\in E\}},
  \qquad
  W_m = \frac{1}{k_m}\sum_{k=1}^{k_m} w(X_{mk}).
\]

\begin{lemma}[Moment Estimates of Target Mass for a Single Candidate Group]
\label{lem:shared-slot}
Suppose the terminal weight \(w>0\) satisfies \(\E_{\pbase}[w^2\mid h]<\infty\). Let \(Z\sim\pbase(\cdot\mid h)\), and suppose every unfinished block receives quota \(K\ge 1\) while terminated blocks take \(k_m=1\). Then
\begin{align*}
  \E[U_m(E)\mid h] &= G_h\pi_h(E),\\
  \E[W_m^2\mid h]
  &= \E_{\pbase}\!\bigl[\CondWeight(h,Z)^2\mid h\bigr]
     + \frac{\E_{\pbase}[\Var_{\pbase}(w\mid h,Z)\mid h]}{K}.
\end{align*}
\end{lemma}
\begin{proof}
Conditioned on \((h,Z_m)\), the \(k_m=k(Z_m)\) completions within the group are i.i.d.\ from \(\pbase(\cdot\mid h,Z_m)\). Applying the tower property of conditional expectation gives \(\E[U_m(E)\mid h]\):
\begin{align*}
  \E[U_m(E)\mid h]
  &= \E\!\left[\E\!\left[\frac{1}{k_m}\sum_{k=1}^{k_m} w(X_{mk})\ind_{\{X_{mk}\in E\}}\,\middle|\,h,Z_m\right]\,\middle|\,h\right]\\
  &= \E\!\left[\frac{1}{k_m}\sum_{k=1}^{k_m}\E_{\pbase}[w\ind_E\mid h,Z_m]\,\middle|\,h\right]
   = \E_{\pbase}[w\ind_E\mid h]
   = G_h\pi_h(E).
\end{align*}
For the second moment, conditioned on \((h,Z_m)\), the sample mean \(W_m=\frac{1}{k_m}\sum_{k=1}^{k_m}w(X_{mk})\) satisfies
\[
  \E[W_m\mid h,Z_m] = \CondWeight(h,Z_m),\qquad
  \Var(W_m\mid h,Z_m) = \frac{\Var_{\pbase}(w\mid h,Z_m)}{k_m}.
\]
When \(Z_m\) is already terminated, the terminal trajectory is deterministic and hence \(\Var_{\pbase}(w\mid h,Z_m)=0\). Thus \(\Var_{\pbase}(w\mid h,Z_m)/k_m=\Var_{\pbase}(w\mid h,Z_m)/K\) holds regardless of whether \(Z_m\) is terminated. Taking expectation of the conditional second moment over \(Z_m\sim\pbase(\cdot\mid h)\) yields
\begin{align*}
  \E[W_m^2\mid h]
  &= \E\bigl[\E[W_m^2\mid h,Z_m]\mid h\bigr]
   = \E\Bigl[\bigl(\E[W_m\mid h,Z_m]\bigr)^2 + \Var(W_m\mid h,Z_m)\,\Big|\,h\Bigr]\\
  &= \E_{\pbase}\bigl[\CondWeight(h,Z)^2\mid h\bigr]
     + \frac{\E_{\pbase}[\Var_{\pbase}(w\mid h,Z)\mid h]}{K}. \qedhere
\end{align*}
\end{proof}

Suppose the quotas \(k_m\) are chosen in advance using only the committed prefix \(h\), the full pool of candidate blocks, and independent auxiliary randomness. Conditioned on all blocks and quotas, each completion still follows the same conditional base distribution. Consequently, the first identity remains unchanged, while the within-group variance term in the second identity becomes \(\E[\Var_{\pbase}(w\mid h,Z_m)/k_m\mid h]\).

\begin{lemma}[KL Divergence Upper Bound after Conditional Normalization of a Fresh Candidate Pool]
\label{lem:pool-kl}
Fix a prefix \(h\), and suppose the terminal weight satisfies \(w_{\min}\le w\le u w_{\min}\) with \(w_{\min}>0\) and \(u\ge 1\). Let \(\Gamma_h\) denote the base distribution of a single candidate group \(\xi=(Z,C_{1:k(Z)})\), and write \(k(\xi):=k(Z)\), \(w_l\) for the terminal weight of the \(l\)-th completion in the group, and \(W(\xi)\) for the group average weight. Draw \(M\ge 1\) candidate groups independently from \(\Gamma_h\), select a marked candidate group \((\xi_m,l)\) with probability \(w(X_{ml})/\bigl(k_m\sum_{j=1}^M W_j\bigr)\), and output its \(l\)-th complete continuation \(X_{ml}\). Let \(Q_h^{\mathrm{leaf}}\) be the marginal distribution of the selected continuation averaged over the random candidate pool. Further let \(\Xi_{-}\) denote the \(M-1\) unselected groups, let \(\nu_h(\dd\xi,l):=\Gamma_h(\dd\xi)\frac{w_l}{k(\xi)G_h}\) denote the target distribution over marked groups, and let \(\mu_{h,-}\) denote the conditional distribution of the selected marked group given \(\Xi_{-}\). Then
\[
  \KL\bigl(\pi_h\Vert Q_h^{\mathrm{leaf}}\bigr)
  \le \E_{\Xi_{-}}\bigl[\KL(\nu_h\Vert\mu_{h,-})\bigr]
  \le \frac{u\,\Var_{\Gamma_h}(W)}{2M^2 w_{\min} G_h},
\]
where \(\Var_{\Gamma_h}(W)=\Var(W_1\mid h)\). If the algorithm commits only the next block of the selected continuation, the KL divergence of the resulting block conditional distribution obeys the same upper bound.
\end{lemma}
\begin{proof}
We first check the two marginals of the target measure \(\nu_h(\dd\xi,l)=\Gamma_h(\dd\xi)\frac{w_l}{k(\xi)G_h}\). Summing over the index \(l\in\{1,\ldots,k(\xi)\}\) and using \(W(\xi)=\frac{1}{k(\xi)}\sum_{l=1}^{k(\xi)} w_l\) yields the group marginal
\[
  \sum_{l=1}^{k(\xi)}\nu_h(\dd\xi,l)
  = \Gamma_h(\dd\xi)\frac{1}{k(\xi)G_h}\sum_{l=1}^{k(\xi)} w_l
  = \frac{W(\xi)}{G_h}\,\Gamma_h(\dd\xi).
\]
For any continuation event \(E\), the first identity of Lemma~\ref{lem:shared-slot} gives the marginal distribution of the marked continuation \(X_{\xi,l}\) under \(\nu_h\):
\[
  \int \sum_{l=1}^{k(\xi)}\ind_{\{X_{\xi,l}\in E\}}\,\nu_h(\dd\xi,l)
  = \frac{1}{G_h}\,\E_{\Gamma_h}\!\left[\frac{1}{k(\xi)}\sum_{l=1}^{k(\xi)} w_l\ind_{\{X_{\xi,l}\in E\}}\right]
  = \frac{\E[U_1(E)\mid h]}{G_h}
  = \pi_h(E).
\]
Let \(\Sigma_{-}\) denote the sum of the group weights of the \(M-1\) unselected groups \(\Xi_{-}\) (with \(\Sigma_{-}=0\) when \(M=1\)). Since \(w\ge w_{\min}\), we have \(\Sigma_{-}\ge(M-1)w_{\min}\). By i.i.d.\ sampling and exchangeability across groups, the conditional distribution \(\mu_{h,-}\) of the selected marked group given \(\Xi_{-}\) satisfies
\[
  \mu_{h,-}(\dd\xi,l)\propto \Gamma_h(\dd\xi)\frac{w_l}{k(\xi)(\Sigma_{-}+W(\xi))}
  = \nu_h(\dd\xi,l)\,\frac{G_h}{\Sigma_{-}+W(\xi)}.
\]
Introducing the ratio \(\varphi(\xi):=\frac{\Sigma_{-}+G_h}{\Sigma_{-}+W(\xi)}>0\) (whose numerator \(\Sigma_{-}+G_h\) depends only on \(\Xi_{-}\)), the density ratio takes the form
\[
  \frac{\dd\mu_{h,-}}{\dd\nu_h}(\xi,l) = \frac{\varphi(\xi)}{\E_{\nu_h}[\varphi]}.
\]

To control the conditional KL divergence, we represent \(\varphi-1-\log \varphi\) as a definite integral for any \(\varphi>0\) and bound the two regimes separately:
\begin{align*}
  \varphi\ge 1:&\quad \varphi-1-\log \varphi = \int_1^\varphi \frac{v-1}{v}\,\dd v \le \int_1^\varphi (v-1)\,\dd v = \frac{(\varphi-1)^2}{2} = \frac{(\varphi-1)^2}{2\min\{1,\varphi\}},\\
  0<\varphi<1:&\quad \varphi-1-\log \varphi = \int_\varphi^1 \frac{1-v}{v}\,\dd v \le \frac{1}{\varphi}\int_\varphi^1 (1-v)\,\dd v = \frac{(\varphi-1)^2}{2\varphi} = \frac{(\varphi-1)^2}{2\min\{1,\varphi\}}.
\end{align*}
We first apply \(\log\E_{\nu_h}[\varphi]\le\E_{\nu_h}[\varphi]-1\) together with the integral bound above, and substitute \(\varphi-1=\frac{G_h-W}{\Sigma_{-}+W}\) and \(\min\{1,\varphi\}=\frac{\min\{\Sigma_{-}+W,\,\Sigma_{-}+G_h\}}{\Sigma_{-}+W}\). Next, we use \(\Sigma_{-}+W\ge M w_{\min}\) and \(\Sigma_{-}+G_h\ge M w_{\min}\), invoke the group marginal \(\sum_l\nu_h(\dd\xi,l)=\frac{W}{G_h}\Gamma_h(\dd\xi)\), and apply \(W\le u w_{\min}\) to obtain
\begin{align*}
  \KL(\nu_h\Vert\mu_{h,-})
  &= \E_{\nu_h}\!\left[\log\frac{\E_{\nu_h}[\varphi]}{\varphi}\right]
   = \log\E_{\nu_h}[\varphi] - \E_{\nu_h}[\log \varphi]
   \le \E_{\nu_h}\bigl[\varphi - 1 - \log \varphi\bigr]\\
  &\le \E_{\nu_h}\!\left[\frac{(\varphi-1)^2}{2\min\{1,\varphi\}}\right]
   = \E_{\nu_h}\!\left[\frac{(G_h-W)^2}{2(\Sigma_{-}+W)\min\{\Sigma_{-}+W,\,\Sigma_{-}+G_h\}}\right]\\
  &\le \frac{\E_{\nu_h}\bigl[(G_h-W)^2\bigr]}{2M^2 w_{\min}^2}
   = \frac{\E_{\Gamma_h}\bigl[W(G_h-W)^2\bigr]}{2M^2 w_{\min}^2 G_h}
   \le \frac{u\,\E_{\Gamma_h}\bigl[(G_h-W)^2\bigr]}{2M^2 w_{\min} G_h}
   = \frac{u\,\Var_{\Gamma_h}(W)}{2M^2 w_{\min} G_h}.
\end{align*}
Because the right-hand side does not depend on \(\Xi_{-}\), taking expectations yields the second inequality of the lemma.

Now denote by \(\mathsf P_h^{-}\) the marginal distribution of \(\Xi_{-}\) in the realized procedure and by \(\mathsf P_h^{(\Xi_{-},\xi,l)}\) the joint distribution of \((\Xi_{-},\xi,l)\). Under the product measure \(\mathsf P_h^{-}\otimes\nu_h\), projecting onto the marked continuation yields \(\pi_h\); under \(\mathsf P_h^{(\Xi_{-},\xi,l)}\), the same projection yields \(Q_h^{\mathrm{leaf}}\). Applying the data processing inequality and the chain rule for KL divergence successively gives
\begin{align*}
  \KL\bigl(\pi_h\Vert Q_h^{\mathrm{leaf}}\bigr)
  &\le \KL\bigl(\mathsf P_h^{-}\otimes\nu_h \;\big\Vert\; \mathsf P_h^{(\Xi_{-},\xi,l)}\bigr)\\
  &= \KL(\mathsf P_h^{-}\Vert \mathsf P_h^{-}) + \E_{\Xi_{-}\sim\mathsf P_h^{-}}\bigl[\KL(\nu_h\Vert\mu_{h,-})\bigr]
   = \E_{\Xi_{-}}\bigl[\KL(\nu_h\Vert\mu_{h,-})\bigr],
\end{align*}
which proves the first inequality. Committing only the next block of the selected continuation is a deterministic marginal projection of the complete continuation, so another application of the data processing inequality shows that the KL divergence of the block conditional distribution satisfies the same upper bound.
\end{proof}

\subsubsection{Proof of Theorem~\ref*{thm:csir-main} and Reference-Free Baseline Result}

\phantomsection\label{proof:csir-main}
\begin{proof}[Proof of Theorem~\ref{thm:csir-main}]
Let \(\Gamma_\varnothing\) denote the single-group base distribution in Stage~0 (\(h=\varnothing\)), with group average weight \(W\) and \(G_\varnothing=\E_{\pbase}[w]\). Since \(\E_{\Gamma_\varnothing}[W]=G_\varnothing=\E_{\pbase}[\CondWeight(\varnothing,Z^{(0)})]\), subtracting \(G_\varnothing^2\) from both sides of the second identity in Lemma~\ref{lem:shared-slot} yields the variance decomposition of the Stage-0 group weight:
\begin{align*}
  \Var_{\Gamma_\varnothing}(W)
  &= \E_{\Gamma_\varnothing}[W^2] - G_\varnothing^2
   = \Bigl(\E_{\pbase}\bigl[\CondWeight(\varnothing,Z^{(0)})^2\bigr] - G_\varnothing^2\Bigr)
     + \frac{\E_{\pbase}\bigl[\Var_{\pbase}(w\mid Z^{(0)})\bigr]}{K}\\
  &= \Var_{\pbase}\bigl(\CondWeight(\varnothing,Z^{(0)})\bigr)
     + \frac{\E_{\pbase}\bigl[\Var_{\pbase}(w\mid Z^{(0)})\bigr]}{K}.
\end{align*}
Since a terminated block has zero conditional variance, assigning a single empty completion to it does not alter this identity.

Next, denote by \(\Xi_{-}\) the \(M-1\) unselected groups in Stage~0. Applying Lemma~\ref{lem:pool-kl} at \(h=\varnothing\) gives
\[
  \E_{\Xi_{-}}\bigl[\KL(\nu_\varnothing\Vert\mu_{\varnothing,-})\bigr]
  \le \frac{u\,\Var_{\Gamma_\varnothing}(W)}{2M^2 w_{\min} G_\varnothing}.
\]
We construct a comparison process as follows. In Stage~0, \(\Xi_{-}\) has the same marginal distribution as in the actual algorithm, while the marked reference group is drawn independently from \(\nu_\varnothing\); hence the Stage-0 reference trajectory follows \(\target\) and is independent of \(\Xi_{-}\). In all subsequent stages, both processes retain only the complete trajectory and the scheduling history, evolving under identical transition kernels. At the end of stage \(s\), let \(\mathsf P_s^\star\) and \(\mathsf P_s\) denote the joint distributions of the complete trajectory and the scheduling history through stage \(s\) under the comparison and actual processes, respectively. By item~\ref{item:csir-sym} of Proposition~\ref{prop:csir-refresh} (proved in Appendix~\ref{sec:csir-proof}), the trajectory marginal of the comparison process at every stage is \(\target\). Applying the data processing inequality for marginal projection, the data processing inequality under identical transition kernels, and the chain rule in Stage~0 yields, for every \(0\le s<S\),
\begin{align*}
  \KL(\target\Vert Q_s)
  &\le \KL(\mathsf P_s^\star\Vert \mathsf P_s)
   \le \KL(\mathsf P_0^\star\Vert \mathsf P_0)\\
  &\le \KL\bigl(\mathsf P_\varnothing^{-}\otimes\nu_\varnothing \;\big\Vert\; \mathsf P_\varnothing^{(\Xi_{-},\xi,l)}\bigr)
   = \E_{\Xi_{-}}\bigl[\KL(\nu_\varnothing\Vert\mu_{\varnothing,-})\bigr]
   \le \frac{u\,\Var_{\Gamma_\varnothing}(W)}{2M^2 w_{\min} G_\varnothing}.
\end{align*}
Applying Pinsker's inequality \(\TV(Q_s,\target)\le\sqrt{\frac{1}{2}\KL(\target\Vert Q_s)}\)~\cite{fedotov2003pinsker} gives the first bound in~\eqref{eq:csir-main-bound}:
\[
  \TV(Q_s,\target)
  \le \frac{1}{2M}\sqrt{\frac{u\,\Var_{\Gamma_\varnothing}(W)}{w_{\min}G_\varnothing}}.
\]

To derive the distribution-free upper bound, observe from \(K\ge 1\) and the law of total variance that \(\Var_{\Gamma_\varnothing}(W)\le\Var_{\pbase}(\CondWeight(\varnothing,Z^{(0)}))+\E_{\pbase}[\Var_{\pbase}(w\mid Z^{(0)})]=\Var_{\pbase}(w)\). Because \(w_{\min}\le w\le u w_{\min}\) on the support of \(\pbase\), we have \((w-w_{\min})(u w_{\min}-w)\ge 0\). Expanding and taking expectations yields the Bhatia--Davis variance bound:
\[
  \E_{\pbase}[w^2] \le (u+1)w_{\min}G_\varnothing - u w_{\min}^2
  \implies
  \Var_{\pbase}(w) = \E_{\pbase}[w^2]-G_\varnothing^2 \le (G_\varnothing-w_{\min})(u w_{\min}-G_\varnothing).
\]
Setting the mean ratio \(\chi:=G_\varnothing/w_{\min}\in[1,u]\) and applying the arithmetic-geometric mean inequality \(\chi + u/\chi \ge 2\sqrt{u}\), we obtain
\[
  \frac{\Var_{\Gamma_\varnothing}(W)}{w_{\min}G_\varnothing}
  \le \frac{\Var_{\pbase}(w)}{w_{\min}G_\varnothing}
  \le \frac{(\chi-1)(u-\chi)}{\chi}
  = u + 1 - \left(\chi + \frac{u}{\chi}\right)
  \le u + 1 - 2\sqrt{u}
  = (\sqrt{u}-1)^2.
\]
Substituting this estimate into the first bound and noting that \(\sqrt{u}(\sqrt{u}-1)=u-\sqrt{u}=e^{\Delta_r/\lambda}-e^{\Delta_r/(2\lambda)}\) yields the second bound in~\eqref{eq:csir-main-bound}. Completion quotas in subsequent stages affect only the transition rule shared by the two processes and therefore do not increase the Stage-0 KL divergence.
\end{proof}

For comparison, reference-free staged resampling without retaining a reference trajectory is stated independently as Proposition~\ref{prop:alt-noref} in Appendix~\ref{sec:sampler-comparison} and proved alongside the other Table~\ref{tab:sampler-theory-compare} baselines in Appendix~\ref{sec:alt-sampler-proofs}.

\phantomsection\label{proof:sir-binary}
\begin{proof}[Derivation of Explicit Error Bounds in the Binary-Verifier Case]
Consider the binary reward \(r=\ind_D\) with base pass rate \(p=\pbase(D)\). Here \(\Delta_r\le 1\), and the target distribution is \(\target(x)=\pbase(x)e^{r(x)/\lambda}/(1-p+e^{1/\lambda}p)\). Denote by \(Q_{\mathrm{no\text{-}ref}}\) the output distribution of the reference-free baseline in Proposition~\ref{prop:alt-noref}. Because \(e^{\Delta_r/\lambda}-e^{\Delta_r/(2\lambda)}\) is monotonically increasing in \(\Delta_r\ge 0\), substituting \(\Delta_r\le 1\) into~\eqref{eq:csir-main-bound} (for \AlgoEN{}) and~\eqref{eq:sir-uniform-bound} (for the reference-free baseline) yields the explicit bounds
\begin{equation}
  \begin{aligned}
    \TV(Q_s,\target)
    &\le \min\!\left\{
      1,\;
      \frac{e^{1/\lambda}-e^{1/(2\lambda)}}{2M}
    \right\},\\
    \TV(Q_{\mathrm{no\text{-}ref}},\target)
    &\le \min\!\left\{
      1,\;
      \frac{e^{1/\lambda}-e^{1/(2\lambda)}}{2M}
      \sqrt{1+\frac{S-1}{K}}
    \right\}.
  \end{aligned}
  \label{eq:sir-binary-explicit}
\end{equation}
Total variation distance directly bounds the single-sample pass-rate error \(|Q(D)-\target(D)|\). Furthermore, when \(p>0\), every \(x\in D\) satisfies \(\target(x\mid D)=\frac{\pbase(x)e^{1/\lambda}}{\sum_{x'\in D}\pbase(x')e^{1/\lambda}}=\pbase(x\mid D)\), and therefore
\begin{align*}
  \TV\bigl(\target,\pbase(\cdot\mid D)\bigr)
  &= \frac{1}{2}\left(\sum_{x\in D}\bigl|\target(D)\pbase(x\mid D)-\pbase(x\mid D)\bigr| + \sum_{x\in D^c}\target(x)\right)\\
  &= \frac{1}{2}\Bigl((1-\target(D)) + \target(D^c)\Bigr)
   = \target(D^c)
   = \frac{1-p}{1-p+e^{1/\lambda}p},
\end{align*}
which equals the failure probability under the target distribution.
\end{proof}

\begin{example}[A \(1/M\) Bias Lower Bound from Two Terminated Trajectories]
\label{ex:sir-lower-bound}
The \(O(1/M)\) error order in Theorem~\ref{thm:csir-main} is already attained in a single stage. Consider two responses \(x^{(1)},x^{(2)}\) with \(\pbase(x^{(1)})=\pbase(x^{(2)})=1/2\) and terminal weights \(w(x^{(1)})=1\), \(w(x^{(2)})=3\); the target probability of \(x^{(1)}\) is \(\target(x^{(1)})=\frac{1/2\cdot 1}{1/2\cdot 1+1/2\cdot 3}=\frac{1}{4}\). Let \(\widehat p\) be the fraction of \(x^{(1)}\) among \(M\) independent draws, so \(M\widehat p\sim\mathrm{Bin}(M,1/2)\) with \(\E[\widehat p]=1/2\) and \(\Var(\widehat p)=\frac{1}{4M}\). The total weight of the pool is \(M\widehat p\cdot 1 + M(1-\widehat p)\cdot 3 = M(3-2\widehat p)\), so the conditional probability of selecting \(x^{(1)}\) upon resampling is \(\widehat p/(3-2\widehat p)\). Subtracting the zero-mean linear term \(\frac{3}{4}(\widehat p-1/2)\) and noting that \(3-2\widehat p\le 3\), we obtain
\begin{align*}
  Q_0(x^{(1)})-\target(x^{(1)})
  &= \E\!\left[\frac{\widehat p}{3-2\widehat p}-\frac{1}{4}\right]
   = \E\!\left[\frac{3(\widehat p-1/2)}{2(3-2\widehat p)}\right]
   = \E\!\left[\frac{3(\widehat p-1/2)}{2(3-2\widehat p)} - \frac{3}{4}(\widehat p-1/2)\right]\\
  &= \E\!\left[\frac{3(\widehat p-1/2)\bigl[2-(3-2\widehat p)\bigr]}{4(3-2\widehat p)}\right]
   = \E\!\left[\frac{3(\widehat p-1/2)^2}{2(3-2\widehat p)}\right]
   \ge \frac{1}{2}\Var(\widehat p)
   = \frac{1}{8M},
\end{align*}
and hence \(\TV(Q_0,\target)\ge|Q_0(x^{(1)})-\target(x^{(1)})|\ge\frac{1}{8M}\).
\end{example}

\subsubsection{Finite-Sample Error Proof for Non-Uniform Completion Schedules}
\label{proof:sir-adaptive}

\begin{proof}[Proof of Proposition~\ref{prop:sir-adaptive}]
Shifting the reward to \(r-\inf r\) multiplies all weights by a common positive constant and leaves both \(\target\) and all resampling probabilities unchanged, so we may assume without loss of generality that \(w_{\min}=1\) and \(1\le w\le u\). Fix the current history and prefix \(h\), let \(Z_1,\ldots,Z_M\) be the \(M\) candidate blocks drawn independently at the current stage, and denote their exact block weights by \(\bar W_i:=\CondWeight(h,Z_i)\). For any block function \(f\) taking values in \([0,1]\), write \(f_i:=f(Z_i)\).

We first bound the single-step finite-pool error under exact block weights. Conditioned on the candidate pool, define the weighted mean of \(f\) as
\[
  \bar f := \frac{\sum_{i=1}^M \bar W_i f_i}{\sum_{i=1}^M \bar W_i}.
\]
By i.i.d.\ sampling and symmetry, we may fix the first group. The sum of the remaining \(M-1\) weights has conditional expectation \((M-1)G_h\), so applying Jensen's inequality to the convex function \(v\mapsto 1/v\) yields a lower bound. Since \(\bar W_1\le u\) and \(G_h\ge 1\) imply \(\bar W_1+(M-1)G_h\le (M+u-1)G_h\), we obtain
\begin{align*}
  \E[\bar f\mid h]
  &= M\,\E\!\left[\frac{\bar W_1 f_1}{\bar W_1+\sum_{j=2}^M \bar W_j}\,\middle|\,h\right]
   \ge M\,\E\!\left[\frac{\bar W_1 f_1}{\bar W_1+(M-1)G_h}\,\middle|\,h\right]\\
  &\ge \frac{M}{M+u-1}\,\frac{\E[\bar W_1 f_1\mid h]}{G_h}
   = \frac{M}{M+u-1}\,\E_{\target(\cdot\mid h)}[f].
\end{align*}
Rearranging gives the one-sided bound \(\E_{\target(\cdot\mid h)}[f]-\E[\bar f\mid h]\le\frac{u-1}{M+u-1}\E_{\target(\cdot\mid h)}[f]\le\frac{u-1}{M+u-1}\). Applying the same inequality to \(1-f\in[0,1]\) yields
\[
  \E[\bar f\mid h] - \E_{\target(\cdot\mid h)}[f]
  = \E_{\target(\cdot\mid h)}[1-f] - \E[\overline{1-f}\mid h]
  \le \frac{u-1}{M+u-1},
\]
and combining both sides gives the exact-weight single-step error
\[
  \bigl|\E[\bar f\mid h]-\E_{\target(\cdot\mid h)}[f]\bigr|
  \le \frac{u-1}{M+u-1}.
\]

We next bound the conditional bias introduced by lookahead completions. Fix all candidate blocks at the current stage together with their pre-determined quotas \(k_1,\ldots,k_M\), and denote expectation and variance under this conditioning by \(\E_*\) and \(\Var_*\). Let \(W_i\) be the average weight of the \(k_i\) independent completions of candidate \(i\) (setting \(W_i=\bar W_i\) for terminated blocks), and let \(\widehat f:=\sum_{i=1}^M W_i f_i/\sum_{i=1}^M W_i\) be the estimated weighted mean. Define the exact denominator \(\Sigma_0:=\sum_{i=1}^M \bar W_i\), the estimated denominator \(\widehat\Sigma:=\sum_{i=1}^M W_i\), and the numerator residual \(\Lambda_f:=\sum_{i=1}^M (W_i-\bar W_i)(f_i-\bar f)\). By the definition of \(\bar f\), we have \(\sum_{i=1}^M \bar W_i(f_i-\bar f)=0\), so direct expansion gives
\[
  \widehat f - \bar f
  = \frac{\sum_{i=1}^M W_i(f_i-\bar f)}{\widehat\Sigma}
  = \frac{\sum_{i=1}^M (W_i-\bar W_i)(f_i-\bar f) + \sum_{i=1}^M \bar W_i(f_i-\bar f)}{\widehat\Sigma}
  = \frac{\Lambda_f}{\widehat\Sigma}.
\]
Conditioned on the candidate blocks and quotas, the estimators \(W_i\) are independent with \(\E_*[W_i]=\bar W_i\), so \(\E_*[\Lambda_f]=0\) and cross terms across distinct candidates have zero expectation. Since \(f_i,\bar f\in[0,1]\) implies \((f_i-\bar f)^2\le 1\), we obtain
\begin{align*}
  \E_*[\Lambda_f^2]
  &= \sum_{i=1}^M (f_i-\bar f)^2\,\Var_*(W_i)
   \le \sum_{i=1}^M \Var_*(W_i)
   = \Var_*(\widehat\Sigma)
   = \E_*\bigl[(\widehat\Sigma-\Sigma_0)^2\bigr].
\end{align*}
Since \(w\ge 1\) implies \(\Sigma_0,\widehat\Sigma\ge M\), subtracting the zero term \(\E_*[\Lambda_f/\Sigma_0]=0\) and applying the Cauchy--Schwarz inequality gives
\begin{align*}
  \bigl|\E_*[\widehat f-\bar f]\bigr|
  &= \left|\E_*\!\left[\Lambda_f\!\left(\frac{1}{\widehat\Sigma}-\frac{1}{\Sigma_0}\right)\right]\right|
   = \left|\E_*\!\left[\frac{\Lambda_f(\Sigma_0-\widehat\Sigma)}{\widehat\Sigma \Sigma_0}\right]\right|\\
  &\le \frac{\E_*[|\Lambda_f|\cdot|\widehat\Sigma-\Sigma_0|]}{M^2}
   \le \frac{\sqrt{\E_*[\Lambda_f^2]\,\E_*[(\widehat\Sigma-\Sigma_0)^2]}}{M^2}\\
  &\le \frac{1}{M^2}\sum_{i=1}^M \Var_*(W_i)
   = \frac{1}{M^2}\sum_{i:\,Z_i\text{ unfinished}} \frac{\Var_{\pbase}(w\mid h,Z_i)}{k_i}.
\end{align*}
Because \(w\in[1,u]\) satisfies \(|w-\frac{u+1}{2}|\le\frac{u-1}{2}\), the conditional variance of a single completion obeys Popoviciu's bound:
\[
  \Var_{\pbase}(w\mid h,Z_i)
  \le \E_{\pbase}\!\left[\left(w-\frac{u+1}{2}\right)^2\,\middle|\,h,Z_i\right]
  \le \frac{(u-1)^2}{4}.
\]

Finally, we accumulate the per-stage errors along the realized generation path. For any terminal event \(E\), using the stage prefixes \(H_s\) (\(H_0=\varnothing\), \(H_S=X\)), we have \(\target(E\mid H_S)=\ind_E(X)\) and \(\target(E\mid H_0)=\target(E)\). Telescoping and taking expectations gives
\[
  Q(E) - \target(E)
  = \E_Q\bigl[\target(E\mid H_S)-\target(E\mid H_0)\bigr]
  = \sum_{s=0}^{S-1}\E_Q\Bigl[\E_Q\bigl[\target(E\mid H_{s+1})\mid H_s\bigr] - \target(E\mid H_s)\Bigr].
\]
At stage \(s\), set the block function \(f(z):=\target(E\mid h,z)\in[0,1]\), so \(\E_{\target(\cdot\mid h)}[f]=\target(E\mid h)\). By the triangle inequality, the inner expectation difference satisfies
\[
  \bigl|\E_Q[f(Z)\mid h] - \target(E\mid h)\bigr|
  \le \bigl|\E[\bar f\mid h] - \E_{\target(\cdot\mid h)}[f]\bigr|
      + \E\Bigl[\bigl|\E_*[\widehat f-\bar f]\bigr|\,\Big|\,h\Bigr].
\]
Suppose intermediate stage \(s\le S-2\) has \(m_{\mathrm{unf}}\le M\) unfinished candidates, of which at least \(\lceil m_{\mathrm{unf}}/2\rceil\) receive \(K_s:=\lceil K/2^s\rceil\ge 1\) completions and the remaining \(\lfloor m_{\mathrm{unf}}/2\rfloor\) receive \(1\) completion. Since \(1/K_s\le 1\), regardless of the parity of \(m_{\mathrm{unf}}\),
\[
  \sum_{i:\,Z_i\text{ unfinished}} \frac{1}{k_i}
  \le \frac{\lceil m_{\mathrm{unf}}/2\rceil}{K_s} + \lfloor m_{\mathrm{unf}}/2\rfloor
  \le \frac{m_{\mathrm{unf}}}{2}\left(\frac{1}{K_s}+1\right)
  \le \frac{M}{2}\left(1+\frac{1}{K_s}\right).
\]
At the final stage \(s=S-1\), generation proceeds directly to termination and the completion variance is zero. Substituting Popoviciu's bound together with \(\sum_{s=0}^{S-2}1/K_s\le\min\{S-1,(2^{S-1}-1)/K\}\), summing over \(s=0,\ldots,S-1\), and taking the supremum over all events \(E\) yields~\eqref{eq:sir-adaptive-explicit}:
\begin{align*}
  \TV(Q,\target)
  &\le \sum_{s=0}^{S-1}\frac{u-1}{M+u-1}
       + \sum_{s=0}^{S-2}\frac{1}{M^2}\cdot\frac{(u-1)^2}{4}\cdot\frac{M}{2}\left(1+\frac{1}{K_s}\right)\\
  &\le \frac{S(u-1)}{M+u-1}
       + \frac{(u-1)^2}{8M}\left[S-1+\min\!\left\{S-1,\frac{2^{S-1}-1}{K}\right\}\right]. \qedhere
\end{align*}
\end{proof}

\paragraph{Binary Variance, Retained Old Candidate Groups, and Additional Error from Early Return}
We now give the explicit calculations for items~2--3 in Appendix~\ref{sec:sir-adaptive}:
\begin{itemize}[itemsep=1pt,topsep=2pt]
  \item \textbf{Conditional variance under a binary verifier.} For \(r=\ind_D\), the unshifted terminal weight is \(w = 1 + (e^{1/\lambda}-1)\ind_D\). Writing \(p_i:=\pbase(D\mid h,z_i)\) for the conditional pass rate and using \(\Var_{\pbase}(\ind_D\mid h,z_i)=p_i(1-p_i)\), we obtain
  \[
    \Var_{\pbase}(w\mid h,z_i)
    = (e^{1/\lambda}-1)^2\,\Var_{\pbase}(\ind_D\mid h,z_i)
    = (e^{1/\lambda}-1)^2\,p_i(1-p_i),
  \]
  which vanishes as \(p_i\to 0\) or \(p_i\to 1\).
  \item \textbf{Additional error from mixing in old candidate groups.} Shift the reward so that \(1\le w\le u\). Suppose \(m_{\mathrm{old}}\) old candidate groups (with total weight \(\Sigma_{\mathrm{old}}\)) are mixed at a prefix with \(m_{\mathrm{new}}>0\) independently drawn fresh candidate groups (with total weight \(\Sigma_{\mathrm{new}}\)). Then \(\Sigma_{\mathrm{old}}\le m_{\mathrm{old}}u\) and \(\Sigma_{\mathrm{new}}\ge m_{\mathrm{new}}\). Using the same batch of fresh candidates and within-group randomness, couple the single-step mixed output \(X_{\mathrm{mix}}\) with the fresh-only resampled output \(X_{\mathrm{new}}\). Conditioned on selecting a fresh group, \(X_{\mathrm{mix}}\) has the exact same distribution as \(X_{\mathrm{new}}\), so we set both outputs equal on that event. By the coupling inequality,
  \[
    \TV\bigl(\mathrm{Law}(X_{\mathrm{mix}}),\,\mathrm{Law}(X_{\mathrm{new}})\bigr)
    \le \Pp(X_{\mathrm{mix}}\ne X_{\mathrm{new}})
    \le \E\!\left[\frac{\Sigma_{\mathrm{old}}}{\Sigma_{\mathrm{old}}+\Sigma_{\mathrm{new}}}\right]
    \le \frac{m_{\mathrm{old}}u}{m_{\mathrm{old}}u+m_{\mathrm{new}}}.
  \]
  In contrast, retaining only the single reference trajectory selected in the previous stage under \AlgoEN{} preserves the conditional target distribution exactly (see Appendix~\ref{sec:csir-proof}).
  \item \textbf{Additional error from pre-sampling early return.} Let \(E_{\mathrm{trig}}\) denote the event that the early-return rule is triggered. Coupling the realized output \(X\) with the counterfactual output \(X_{\mathrm{no\text{-}early}}\) obtained without the early-return rule to follow the identical sample path on \(E_{\mathrm{trig}}^c\) gives, for every event \(A\), \(|\Pp(X\in A)-\Pp(X_{\mathrm{no\text{-}early}}\in A)|\le\Pp(X\ne X_{\mathrm{no\text{-}early}})\le\Pp(E_{\mathrm{trig}})\), so the additional total variation error is at most \(\Pp(E_{\mathrm{trig}})\).
\end{itemize}

\subsubsection{General Single-Stage Error, Optimal Completion Quota, and Multi-Step Telescoping Decomposition}

\phantomsection\label{proof:general-single-pool}
\begin{proof}[Proof of Theorem~\ref{thm:general-single-pool}]
We first treat the full-continuation case (\(\pi_{\mathrm{out}}=\pi_h\)). Using the notation of Lemma~\ref{lem:shared-slot}, define the normalized quantities \(\widetilde U_m(E):=U_m(E)/G_h\) and \(\widetilde W_m:=W_m/G_h\). By Lemma~\ref{lem:shared-slot}, the groups are i.i.d.\ with \(\E[\widetilde U_m(E)\mid h]=\pi_h(E)\) and \(\E[\widetilde W_m\mid h]=1\). The marginal distribution under the two-level selection (selecting a candidate group in proportion to \(W_m\) and then selecting a completion within the group in proportion to its terminal weight) satisfies
\[
  Q_{M,K}(E)
  = M\,\E\!\left[\frac{\widetilde U_1(E)}{\widetilde W_1+\sum_{j=2}^M \widetilde W_j}\,\middle|\,h\right]
  \ge \E\!\left[\frac{M \widetilde U_1(E)}{\widetilde W_1+M-1}\,\middle|\,h\right],
\]
where the inequality follows by conditioning on the first group and applying Jensen's inequality to the convex function \(v\mapsto 1/v\) (with equality when \(M=1\)). Let \((a)_+:=\max(a,0)\) denote the positive part. Since \(1-\frac{M}{\widetilde W_1+M-1}=\frac{\widetilde W_1-1}{\widetilde W_1+M-1}\le\frac{(\widetilde W_1-1)_+}{\widetilde W_1+M-1}\) and \(0\le \widetilde U_1(E)\le \widetilde W_1\), we obtain
\begin{align*}
  \pi_h(E) - Q_{M,K}(E)
  &\le \E\!\left[\widetilde U_1(E)\left(1-\frac{M}{\widetilde W_1+M-1}\right)\,\middle|\,h\right]
   = \E\!\left[\frac{\widetilde U_1(E)(\widetilde W_1-1)}{\widetilde W_1+M-1}\,\middle|\,h\right]\\
  &\le \E\!\left[\frac{\widetilde W_1(\widetilde W_1-1)_+}{\widetilde W_1+M-1}\,\middle|\,h\right]
   \le \frac{\E[\widetilde W_1(\widetilde W_1-1)_+\mid h]}{M}
   \le \frac{\E[\widetilde W_1^2\mid h]}{M},
\end{align*}
where the penultimate inequality uses the fact that the integrand is nonzero only when \(\widetilde W_1>1\), in which case \(\widetilde W_1+M-1>M\). Applying the same inequality to the complementary event \(E^c\) gives \(Q_{M,K}(E)-\pi_h(E)=\pi_h(E^c)-Q_{M,K}(E^c)\le\E[\widetilde W_1^2\mid h]/M\). Taking the supremum over \(E\) and substituting \(\E[\widetilde W_1^2\mid h]=\E[W_1^2\mid h]/G_h^2\) from Lemma~\ref{lem:shared-slot} establishes~\eqref{eq:general-single-pool} for full continuations. When only the first block is returned, both the output distribution and the target \(\pi_{\mathrm{out}}=\target(\cdot\mid h)\) are marginal projections of the full continuation, so the data processing inequality for total variation distance implies the same upper bound. Finally, since \(\{W_m\}_{m=1}^M\) are i.i.d.\ with \(\E[W_1^2\mid h]<\infty\), the weak law of large numbers and the continuous mapping theorem yield
\[
  \frac{\ESS}{M}
  = \frac{\bigl(\frac{1}{M}\sum_{m=1}^M W_m\bigr)^2}{\frac{1}{M}\sum_{m=1}^M W_m^2}
  \xrightarrow{\ \Pp\ }
  \frac{(\E[W_1\mid h])^2}{\E[W_1^2\mid h]},
\]
which proves~\eqref{eq:random-ess}.
\end{proof}

\paragraph{Derivation of the Optimal Completion Quota \(K^\star\) under a Fixed Generation Cost (Equation~\eqref{eq:optimal-k-star})}
\phantomsection\label{proof:optimal-k}
Set \(v_{\mathrm{blk}}:=\E_{\pbase}[\CondWeight(h,Z)^2\mid h]>0\) and \(v_{\mathrm{suf}}:=\E_{\pbase}[\Var_{\pbase}(w\mid h,Z)\mid h]\ge 0\). For a fixed single-stage budget \(\mathcal C=M(c_{\mathrm{blk}}+K c_{\mathrm{suf}})\), substituting \(M=\mathcal C/(c_{\mathrm{blk}}+K c_{\mathrm{suf}})\) into the second-moment bound in~\eqref{eq:general-single-pool} gives
\[
  \frac{\E[W_1^2\mid h]}{M G_h^2}
  = \frac{(c_{\mathrm{blk}}+K c_{\mathrm{suf}})(v_{\mathrm{blk}} + v_{\mathrm{suf}}/K)}{\mathcal C G_h^2}
  = \frac{1}{\mathcal C G_h^2}\!\left[(c_{\mathrm{blk}}v_{\mathrm{blk}} + c_{\mathrm{suf}}v_{\mathrm{suf}}) + c_{\mathrm{suf}}v_{\mathrm{blk}} K + \frac{c_{\mathrm{blk}}v_{\mathrm{suf}}}{K}\right].
\]
Dropping the positive factor and terms independent of \(K\), it suffices to minimize \(g(K):=c_{\mathrm{suf}}v_{\mathrm{blk}} K + c_{\mathrm{blk}}v_{\mathrm{suf}}/K\) over the feasible interval \(1\le K\le K_{\max}:=(\mathcal C-c_{\mathrm{blk}})/c_{\mathrm{suf}}\) (corresponding to \(M\ge 1\) and \(K\ge 1\)). Differentiating gives
\[
  g'(K) = c_{\mathrm{suf}}v_{\mathrm{blk}} - \frac{c_{\mathrm{blk}}v_{\mathrm{suf}}}{K^2},\qquad
  g''(K) = \frac{2c_{\mathrm{blk}}v_{\mathrm{suf}}}{K^3} \ge 0\quad (K>0).
\]
When \(v_{\mathrm{suf}}=0\), \(g'(K)=c_{\mathrm{suf}}v_{\mathrm{blk}}>0\) is a positive constant, so \(g(K)\) is strictly increasing and \(K^\star=1\). When \(v_{\mathrm{suf}}>0\), \(g(K)\) is strictly convex on \(K>0\) with unique stationary point \(K_{\mathrm{unc}}=\sqrt{c_{\mathrm{blk}}v_{\mathrm{suf}}/(c_{\mathrm{suf}}v_{\mathrm{blk}})}\); projecting \(K_{\mathrm{unc}}\) onto the closed interval \([1,K_{\max}]\) yields~\eqref{eq:optimal-k-star}:
\[
  K^\star = \min\!\left\{\frac{\mathcal C-c_{\mathrm{blk}}}{c_{\mathrm{suf}}},\;\max\!\left\{1,\;\sqrt{\frac{c_{\mathrm{blk}}v_{\mathrm{suf}}}{c_{\mathrm{suf}}v_{\mathrm{blk}}}}\right\}\right\}.
\]
Under integer budget allocation, one simply sets \(M=\lfloor\mathcal C/(c_{\mathrm{blk}}+K c_{\mathrm{suf}})\rfloor\) for each feasible integer \(K\in[1,K_{\max}]\) and compares the resulting values of the upper bound in~\eqref{eq:general-single-pool}.

\phantomsection\label{proof:tv-telescoping}
\begin{proof}[Proof of Theorem~\ref{thm:tv-telescoping}]
For arbitrary Markov kernels \(\mathcal K,\mathcal Q,\mathcal P\) on a countable state space (writing \(\mathcal K(h,\cdot):=\mathcal K(\cdot\mid h)\)) and the Dobrushin contraction coefficient \(\beta(\mathcal K):=\sup_{h,h'}\TV\bigl(\mathcal K(h,\cdot),\mathcal K(h',\cdot)\bigr)\in[0,1]\) (see~\cite{seneta1979coefficients} for the finite-state setting), we first verify two basic inequalities:
\begin{align}
  \TV(\nu \mathcal K,\,\nu' \mathcal K)
  &\le \beta(\mathcal K)\,\TV(\nu,\nu')
   \le \TV(\nu,\nu'),
  \label{eq:tv-contraction}\\
  \TV(\nu \mathcal Q,\,\nu \mathcal P)
  &\le \sum_h \nu(h)\,\TV\bigl(\mathcal Q(h,\cdot),\mathcal P(h,\cdot)\bigr).
  \label{eq:tv-mixture}
\end{align}
Let \(d_{\mathrm{tv}}:=\TV(\nu,\nu')\). If \(d_{\mathrm{tv}}=0\), then~\eqref{eq:tv-contraction} holds directly. If \(d_{\mathrm{tv}}>0\), define two probability distributions
\[
  \nu_+(h) := \frac{(\nu(h)-\nu'(h))_+}{d_{\mathrm{tv}}},\qquad
  \nu_-(h) := \frac{(\nu'(h)-\nu(h))_+}{d_{\mathrm{tv}}}.
\]
Since \(\sum_h(\nu(h)-\nu'(h))=0\) and \(\sum_h|\nu(h)-\nu'(h)|=2d_{\mathrm{tv}}\), we have \(\sum_h\nu_+(h)=\sum_h\nu_-(h)=1\) and \(\nu-\nu'=d_{\mathrm{tv}}(\nu_+-\nu_-)\). Expanding for any event \(E\) and using \(\sum_{h'}\nu_-(h')=1\) and \(\sum_h\nu_+(h)=1\) gives
\begin{align*}
  \bigl|(\nu\mathcal K)(E)-(\nu'\mathcal K)(E)\bigr|
  &= d_{\mathrm{tv}}\left|\sum_h \nu_+(h)\mathcal K(h,E) - \sum_{h'}\nu_-(h')\mathcal K(h',E)\right|\\
  &= d_{\mathrm{tv}}\left|\sum_{h,h'}\nu_+(h)\nu_-(h')\bigl[\mathcal K(h,E)-\mathcal K(h',E)\bigr]\right|\\
  &\le d_{\mathrm{tv}}\sum_{h,h'}\nu_+(h)\nu_-(h')\,\TV\bigl(\mathcal K(h,\cdot),\mathcal K(h',\cdot)\bigr)
   \le \beta(\mathcal K)\,d_{\mathrm{tv}}.
\end{align*}
Taking the supremum over \(E\) proves~\eqref{eq:tv-contraction}. Similarly, applying the triangle inequality for any event \(E\) yields
\[
  \bigl|(\nu\mathcal Q)(E)-(\nu\mathcal P)(E)\bigr|
  = \left|\sum_h \nu(h)\bigl[\mathcal Q(h,E)-\mathcal P(h,E)\bigr]\right|
  \le \sum_h \nu(h)\,\TV\bigl(\mathcal Q(h,\cdot),\mathcal P(h,\cdot)\bigr),
\]
and taking the supremum over \(E\) proves~\eqref{eq:tv-mixture}.

Returning to the \(S\)-step transition, write \(\mu_{i-1}:=\mu \mathcal Q_1\cdots \mathcal Q_{i-1}\) (with \(\mu_0:=\mu\) for \(i=1\)) and decompose the multi-step transition difference as an exact telescoping sum:
\[
  \mu \mathcal Q_1\cdots \mathcal Q_S - \mu \mathcal P_1\cdots \mathcal P_S
  = \sum_{i=1}^S \Bigl(\mu_{i-1}\mathcal Q_i \mathcal P_{i+1}\cdots \mathcal P_S
                       - \mu_{i-1}\mathcal P_i \mathcal P_{i+1}\cdots \mathcal P_S\Bigr).
\]
We first apply the triangle inequality for total variation distance. In the \(i\)-th summand, we then apply~\eqref{eq:tv-contraction} successively to eliminate the trailing kernels \(\mathcal P_S,\ldots,\mathcal P_{i+1}\), and finally bound the remaining single-step discrepancy via~\eqref{eq:tv-mixture}:
\begin{align*}
  \TV(\mu \mathcal Q_1\cdots \mathcal Q_S,\,\mu \mathcal P_1\cdots \mathcal P_S)
  &\le \sum_{i=1}^S \TV\bigl(\mu_{i-1}\mathcal Q_i \mathcal P_{i+1}\cdots \mathcal P_S,\;\mu_{i-1}\mathcal P_i \mathcal P_{i+1}\cdots \mathcal P_S\bigr)\\
  &\le \sum_{i=1}^S \left(\prod_{j=i+1}^S \beta_j\right)\TV(\mu_{i-1}\mathcal Q_i,\,\mu_{i-1}\mathcal P_i)\\
  &\le \sum_{i=1}^S \left(\prod_{j=i+1}^S \beta_j\right)\E_{H\sim\mu_{i-1}}[\varepsilon_i(H)]
   \le \sum_{i=1}^S \bar\varepsilon_i,
\end{align*}
where the last step uses \(\beta_j\le 1\) and \(\varepsilon_i(h)\le\bar\varepsilon_i\), completing the proof of~\eqref{eq:tv-telescoping}.
\end{proof}

\Needspace{5\baselineskip}

\subsection{Complete Proof of Reversibility and Contraction Bounds for the \AlgoEN{} Update Kernel}
\label{sec:csir-proof}

\phantomsection\label{proof:csir-refresh}
\begin{proof}[Proof of Proposition~\ref{prop:csir-refresh}]
\textbf{Part~\ref{item:csir-contract} (Reversibility and contraction on a fixed prefix).} Given a prefix \(h\), abbreviate a complete trajectory \((h,z,c)\) by its continuation \(x=(z,c)\) and write its terminal weight as \(w_h(x):=w(h,z,c)\). Let \(\Gamma_h\) denote the base distribution of a single independently generated group, so that the candidate pool \(\Xi=(\xi_1,\ldots,\xi_M)\) has distribution \(\Gamma_h^{\otimes M}\). For each \(m\in\{1,\ldots,M\}\), write the \(m\)-th group as \(\xi_m=(z_m,c_{m1},\ldots,c_{m k_m})\), and denote its \(l\)-th continuation by \(x_{ml}:=(z_m,c_{ml})\) for \(l\in\{1,\ldots,k_m\}\). Introducing a label \((m,l)\) for the \(l\)-th completion in the \(m\)-th group, define the extended joint measure and conditional resampling probabilities
\[
  \widetilde\pi(\dd\Xi,m,l)
  := \Gamma_h^{\otimes M}(\dd\Xi)\,\frac{w_h(x_{ml})}{M k_m G_h},
  \qquad
  p_{ml} := \frac{w_h(x_{ml})/k_m}{\sum_{j=1}^M W_j}.
\]

Denote the remaining variables in the pool outside the labeled slot \((m,l)\) by \(\Xi_{-(m,l)}:=(\{c_{mk}\}_{k\ne l},\{\xi_j\}_{j\ne m})\). We first verify the marginal distribution of the labeled continuation and the conditional pool distribution. Because \(\Gamma_h(\dd\xi_m)=\pbase(\dd z_m\mid h)\prod_{k=1}^{k_m}\pbase(\dd c_{mk}\mid h,z_m)\), integrating over \(\Xi_{-(m,l)}\) gives the marginal distribution of \((m,l,x_{ml})\):
\begin{align*}
  \widetilde\pi(m,l,\dd x_{ml})
  &= \int_{\Xi_{-(m,l)}} \Gamma_h^{\otimes M}(\dd\Xi)\,\frac{w_h(x_{ml})}{M k(z_m) G_h}\\
  &= \pbase(\dd z_m\mid h)\pbase(\dd c_{ml}\mid h,z_m)\,\frac{w_h(x_{ml})}{M k(z_m) G_h}
     \left(\prod_{k\ne l}\int\pbase(\dd c_{mk}\mid h,z_m)\right)
     \left(\prod_{j\ne m}\int\Gamma_h(\dd\xi_j)\right)\\
  &= \frac{1}{M k(z_m)}\,\pi_h(\dd x_{ml}).
\end{align*}
Summing over \(l=1,\ldots,k(z)\) and \(m=1,\ldots,M\) yields \(\sum_{m=1}^M\sum_{l=1}^{k(z)}\frac{1}{M k(z)}\pi_h(\dd x)=\pi_h(\dd x)\), so \(\widetilde\pi\) is a probability distribution and the marginal distribution of the labeled continuation is exactly \(\pi_h\). Dividing \(\widetilde\pi(\dd\Xi,m,l)\) by \(\widetilde\pi(m,l,\dd x_{ml})\) and canceling \(\pbase(\dd z\mid h)\pbase(\dd c\mid h,z)\frac{w_h(x)}{M k(z)G_h}\) immediately yields the conditional pool distribution
\begin{equation}
  \widetilde\pi(\dd\Xi_{-(m,l)}\mid m,l,x_{ml}=x)
  = \prod_{k\ne l}\pbase(\dd c_{mk}\mid h,z)\prod_{j\ne m}\Gamma_h(\dd\xi_j).
  \label{eq:csir-cond-pool}
\end{equation}
This is precisely the rule for completing the candidate pool while retaining one reference continuation. Moreover, by exchangeability across groups and across completions within each group, placing the reference continuation deterministically at \((m,l)=(1,1)\) in Algorithm~\ref{alg:naive-sir} induces the same transition kernel \(P_h^{\mathrm{IS}}\) as drawing the label from \(\widetilde\pi(m,l\mid x_{ml}=x)\). Conditioned on the reference continuation \(x=(z,c)\), only the remaining \(k(z)-1\) completions in group~1 are freshly and independently drawn, so the conditional expectation of its group-average weight is
\[
  \E[W_1\mid h,z,x]
  = \frac{1}{k(z)}\Bigl(w_h(x) + \bigl(k(z)-1\bigr)\CondWeight(h,z)\Bigr)
  = \CondWeight(h,z) + \frac{w_h(x)-\CondWeight(h,z)}{k(z)}.
\]

We next verify detailed balance of \(P_h^{\mathrm{IS}}\) with respect to \(\pi_h\). Summing \(\widetilde\pi(\dd\Xi,m,l)\) over all labels \((m,l)\) gives the marginal distribution of the pool and the conditional distribution of the label given the pool:
\[
  \widetilde\pi(\dd\Xi)
  = \Gamma_h^{\otimes M}(\dd\Xi)\,\frac{\sum_{j=1}^M W_j}{M G_h},
  \qquad
  \widetilde\pi(m,l\mid\Xi)
  = \frac{\widetilde\pi(\dd\Xi,m,l)}{\widetilde\pi(\dd\Xi)}
  = \frac{w_h(x_{ml})/k_m}{\sum_{j=1}^M W_j}
  = p_{ml}.
\]
Let \(A\) and \(B\) be any two measurable continuation events. We express the joint probability of drawing \(x\sim\pi_h\), completing the pool \(\Xi\) via \eqref{eq:csir-cond-pool}, and resampling a new label \((j,k)\) with probability \(p_{jk}\). Swapping the summation indices \((m,l)\leftrightarrow(j,k)\) then yields
\begin{align*}
  \int_A \pi_h(\dd x)\,P_h^{\mathrm{IS}}(x,B)
  &= \sum_{m,l}\sum_{j,k}\int \widetilde\pi(\dd\Xi)\,p_{ml}\,p_{jk}\,\ind_{\{x_{ml}\in A,\;x_{jk}\in B\}}\\
  &= \sum_{j,k}\sum_{m,l}\int \widetilde\pi(\dd\Xi)\,p_{jk}\,p_{ml}\,\ind_{\{x_{jk}\in B,\;x_{ml}\in A\}}
   = \int_B \pi_h(\dd x)\,P_h^{\mathrm{IS}}(x,A),
\end{align*}
which proves that \(P_h^{\mathrm{IS}}\) is reversible with respect to \(\pi_h\) (in particular, taking \(A\) to be the full space gives \(\pi_h P_h^{\mathrm{IS}}=\pi_h\)).

If all candidate blocks \(\mathbf z=(z_1,\ldots,z_M)\) are generated first and the completion quotas \(\mathbf k=(k_1,\ldots,k_M)\) are then assigned according to a permutation-equivariant distribution \(q_{\mathrm{eq}}(\dd\mathbf k\mid\mathbf z)\), we replace \(\Gamma_h^{\otimes M}(\dd\Xi)\) above with the joint distribution \(\bigl(\prod_{j=1}^M\pbase(\dd z_j\mid h)\bigr)q_{\mathrm{eq}}(\dd\mathbf k\mid\mathbf z)\bigl(\prod_{j=1}^M\prod_{l'=1}^{k_j}\pbase(\dd c_{jl'}\mid h,z_j)\bigr)\). Integrating over all completions other than \((m,l)\) and summing over \(l\in\{1,\ldots,k_m\}\) cancels the factor \(1/k_m\), yielding
\[
  \sum_{l=1}^{k_m}\int_{\{c_{jl'}:(j,l')\ne(m,l)\}}\widetilde\pi_{\mathrm{eq}}(\dd\Xi,m,l)
  = \frac{1}{M}\,\pi_h(\dd x_{ml})\left(\prod_{j\ne m}\pbase(\dd z_j\mid h)\right)q_{\mathrm{eq}}(\dd\mathbf k\mid\mathbf z).
\]
Hence, conditioned on the labeled group and the reference continuation, the remaining \(M-1\) blocks are still generated independently from \(\pbase(\cdot\mid h)\), after which quotas are assigned via \(q_{\mathrm{eq}}\), the remaining completions are drawn independently from \(\pbase(\cdot\mid h,z_j)\), and the label is placed uniformly within group \(m\). By permutation equivariance, the reference continuation may be placed as the first completion in group~1 (breaking ties in prefix-score rankings with an independent uniform random permutation to preserve permutation equivariance), and the preceding detailed-balance argument still holds.

Returning to per-block quotas \(k_m=k(Z_m)\), we now derive the uniform minorization (Doeblin) bound and single-step geometric contraction factor \(1-\vartheta\). For any continuation event \(E\), recall \(U_j(E):=k_j^{-1}\sum_{l=1}^{k_j}w_h(x_{jl})\ind_{\{x_{jl}\in E\}}\). We retain only the freshly drawn groups \(j=2,\ldots,M\) in the numerator and apply \(W_1\le w_{\max}\) and \(W_j\le w_{\max}\) in the denominator. Next, for each \(j\), we condition on group \(j\) and apply Jensen's inequality for \(v\mapsto 1/v\) to the sum of the remaining \(M-2\) freshly drawn group weights, whose expectation is \((M-2)G_h\). Substituting the first identity of Lemma~\ref{lem:shared-slot}, \(\E[U_j(E)]=G_h\pi_h(E)\), then gives
\begin{align*}
  P_h^{\mathrm{IS}}(x,E)
  &\ge \sum_{j=2}^M \E\!\left[\frac{U_j(E)}{W_1+W_j+\sum_{i\notin\{1,j\}}W_i}\right]
   \ge \sum_{j=2}^M \E\!\left[\frac{U_j(E)}{2w_{\max}+\sum_{i\notin\{1,j\}}W_i}\right]\\
  &\ge \sum_{j=2}^M \frac{\E[U_j(E)]}{2w_{\max}+(M-2)G_h}
   = \frac{(M-1)G_h}{(M-2)G_h+2w_{\max}}\,\pi_h(E)
   = \vartheta\,\pi_h(E).
\end{align*}
Let \(\Pi_h(x,E):=\pi_h(E)\) denote the constant kernel (which satisfies \(\mu\Pi_h=\pi_h\)). If \(\vartheta=1\), then \(P_h^{\mathrm{IS}}=\Pi_h\) and the contraction bound holds directly. If \(\vartheta\in(0,1)\), define the residual Markov kernel
\[
  R_h(x,E) := \frac{P_h^{\mathrm{IS}}(x,E) - \vartheta\pi_h(E)}{1-\vartheta}.
\]
Because \(P_h^{\mathrm{IS}}(x,E)\ge\vartheta\pi_h(E)\), we have \(R_h(x,E)\ge 0\); moreover, \(R_h\) normalizes to \(1\), satisfies \(\pi_h R_h=(\pi_h P_h^{\mathrm{IS}}-\vartheta\pi_h)/(1-\vartheta)=\pi_h\), and admits the decomposition \(P_h^{\mathrm{IS}}=\vartheta\Pi_h+(1-\vartheta)R_h\). For any initial distribution \(\mu\), write \(\mu P_h^{\mathrm{IS}}=\vartheta\pi_h+(1-\vartheta)\mu R_h\). Applying linearity and the data-processing inequality for TV distance, and joint convexity together with the data-processing inequality for KL divergence, gives
\begin{align*}
  \TV(\mu P_h^{\mathrm{IS}},\pi_h)
  &= \TV\bigl(\vartheta\pi_h+(1-\vartheta)\mu R_h,\;\vartheta\pi_h+(1-\vartheta)\pi_h R_h\bigr)\\
  &= (1-\vartheta)\,\TV(\mu R_h,\pi_h R_h)
   \le (1-\vartheta)\,\TV(\mu,\pi_h),\\
  \KL(\pi_h\Vert\mu P_h^{\mathrm{IS}})
  &\le \vartheta\,\KL(\pi_h\Vert\pi_h) + (1-\vartheta)\,\KL(\pi_h R_h\Vert\mu R_h)
   \le (1-\vartheta)\,\KL(\pi_h\Vert\mu).
\end{align*}
Iterating for \(t\) steps yields \eqref{eq:csir-contraction}. Under bounded rewards, taking \(w_{\max}=\sup w\) and substituting \(w_{\max}/G_h\le e^{\Delta_r/\lambda}\) gives \(\vartheta=\frac{M-1}{M-2+2w_{\max}/G_h}\ge\frac{M-1}{M-2+2e^{\Delta_r/\lambda}}\).

\textbf{Part~\ref{item:csir-monotone} (Monotonic non-increase across stages).} At each stage, block boundaries are determined by a deterministic prefix stopping rule. Thus, the committed prefix \(h=\mathrm{pref}_s(x)\) upon entering stage \(s\) is a deterministic function of the complete trajectory \(x\) and remains unchanged under subsequent suffix resampling. Consequently, the sets \(\mathcal X_h:=\{x:\mathrm{pref}_s(x)=h\}\) form a disjoint partition of the space of complete responses. Because the stage-\(s\) schedule depends only on \((s,h)\), the complete-trajectory kernel \(\widetilde P_s\) refreshes only the suffix within each cell \(\mathcal X_h\): it applies \(P_h^{\mathrm{IS}}\) to unterminated prefixes and the identity kernel to terminated prefixes, both of which leave \(\pi_h\) invariant. For any event \(A\), writing \(A_h:=\{\tilde c:(h,\tilde c)\in A\}\) (where \(\tilde c\) denotes the full continuation after \(h\), and \(P_h^{\mathrm{IS}}\) denotes the identity kernel on terminated prefixes), the law of total probability and \(\pi_h P_h^{\mathrm{IS}}=\pi_h\) verify that \(\target\widetilde P_s=\target\):
\begin{align*}
  (\target\widetilde P_s)(A)
  &= \sum_h \target(\mathcal X_h)\int \pi_h(\dd\tilde c)\,P_h^{\mathrm{IS}}(\tilde c,A_h)
   = \sum_h \target(\mathcal X_h)\,\pi_h(A_h)\\
  &= \sum_h \target(A\cap\mathcal X_h)
   = \target(A).
\end{align*}
Substituting \(Q_s=Q_{s-1}\widetilde P_s\) and \(\target=\target\widetilde P_s\) into the data-processing inequality for TV distance and KL divergence directly yields \eqref{eq:csir-monotone}:
\begin{align*}
  \TV(Q_s,\target) &= \TV(Q_{s-1}\widetilde P_s,\target\widetilde P_s) \le \TV(Q_{s-1},\target),\\
  \KL(\target\Vert Q_s) &= \KL(\target\widetilde P_s\Vert Q_{s-1}\widetilde P_s) \le \KL(\target\Vert Q_{s-1}).
\end{align*}

\textbf{Part~\ref{item:csir-sym} (Invariance of the comparison process under symmetric-statistic scheduling).} Consider the comparison process in the proof of Theorem~\ref{thm:csir-main}, and denote the scheduling history through stage \(s-1\) by \(\mathcal H_{s-1}\). The initial reference trajectory follows \(\target\) and is independent of the unselected groups in the initial stage. We proceed by induction on the stage \(s\ge 1\). Suppose that, conditioned on \(\mathcal H_{s-1}\) and the committed prefix \(h\), the current reference suffix follows \(\pi_h\), and let \(M_s\) be the candidate pool size at stage \(s\) determined by \((h,\mathcal H_{s-1})\). Complete the candidate pool according to \eqref{eq:csir-cond-pool}, and then apply an independent uniform random permutation to the ordering of the groups and to the ordering of completions within each group. By the marginal and conditional pool relations from Part~\ref{item:csir-contract}, the conditional joint distribution of the permuted pool and the reference label \((m,l)\) is exactly \(\widetilde\pi(\dd\Xi,m,l)\). After independently resampling a new label \((j,k)\) with probabilities \(p_{jk}\), the identity \(\widetilde\pi(\dd\Xi)p_{jk}=\widetilde\pi(\dd\Xi,j,k)\) ensures that the pool and the new label still follow \(\widetilde\pi\). Separating group \(j\) from the remaining \(M_s-1\) unselected groups \(\{\xi'_i\}_{i=1}^{M_s-1}\), integrating over the \(k(z_j)-1\) unselected completions within the selected group, and summing over the label \((j,k)\), we obtain
\begin{align*}
  \mathsf{P}_s^\star(\dd x,\dd\xi'_1,\ldots,\dd\xi'_{M_s-1}\mid h,\mathcal H_{s-1})
  &= \sum_{j=1}^{M_s}\sum_{k=1}^{k(z)}\int_{\{c_{jl}:l\ne k\}}
     \Gamma_h(\dd\xi_j)\,\frac{w_h(x)}{M_s k(z) G_h}\prod_{i=1}^{M_s-1}\Gamma_h(\dd\xi'_i)\\
  &= \pi_h(\dd x)\prod_{i=1}^{M_s-1}\Gamma_h(\dd\xi'_i).
\end{align*}
Because the scheduling statistics are invariant to both the ordering of unselected groups and the ordering of completions within each group, the random permutation leaves their values unchanged. By the product form above, the selected continuation \(x\) is conditionally independent of all unselected groups \(\{\xi'_i\}\). After updating the history with the new statistics to form \(\mathcal H_s\), the selected continuation still follows \(\pi_h\) conditioned on \((h,\mathcal H_s)\). Revealing the next committed prefix \(h^+\) via the prefix stopping rule therefore leaves the remaining suffix distributed as \(\pi_{h^+}\) given \((h^+,\mathcal H_s)\). This completes the induction and shows that the complete trajectory has marginal distribution \(\target\) at every stage. This product factorization relies on per-block quotas \(k_m=k(Z_m)\); if quotas were determined by a pool-wide ranking, the quota vector itself could carry information about the selected group.
\end{proof}

\Needspace{4\baselineskip}
\subsection{Complete Proofs of Convergence Bounds for Alternative Samplers (Table~\ref{tab:sampler-theory-compare})}
\label{sec:alt-sampler-proofs}

To keep the proofs of the baseline entries in Table~\ref{tab:sampler-theory-compare} uniform and self-contained, we prove Propositions~\ref{prop:alt-gsir}--\ref{prop:alt-noref} independently below under the shared bounded-reward setting (\(w_{\min}\le w(x)\le w_{\max}=u w_{\min}\), \(u=e^{\Delta_r/\lambda}\), \(G_\varnothing=\E_{\pbase}[w]\)).

\phantomsection\label{proof:alt-gsir}
\begin{proof}[Proof of Proposition~\ref{prop:alt-gsir} (Single-Stage Global SIR)]
Each candidate group consists of a single complete trajectory \(X_m\sim\pbase\), corresponding to Lemma~\ref{lem:pool-kl} with \(h=\varnothing\), \(k(\xi)\equiv 1\), and \(W=w(X)\), so \(\Var_{\Gamma_\varnothing}(W)=\Var_{\pbase}(w)\). Lemma~\ref{lem:pool-kl} therefore yields
\[
  \KL(\target\Vert Q_M^{\mathrm{gSIR}})
  \le \frac{u\,\Var_{\pbase}(w)}{2M^2 w_{\min} G_\varnothing}.
\]
Because \(w_{\min}\le w\le u w_{\min}\), the Bhatia--Davis inequality gives \(\Var_{\pbase}(w)\le (u w_{\min}-G_\varnothing)(G_\varnothing-w_{\min})\). Writing \(\chi:=G_\varnothing/w_{\min}\in[1,u]\) and applying the AM--GM inequality \(\chi+u/\chi\ge 2\sqrt{u}\), we obtain
\[
  \frac{\Var_{\pbase}(w)}{w_{\min}G_\varnothing}
  \le \frac{(u-\chi)(\chi-1)}{\chi}
   = u + 1 - \left(\chi+\frac{u}{\chi}\right)
  \le u + 1 - 2\sqrt{u}
   = (\sqrt{u}-1)^2.
\]
Combining this estimate with the KL bound above gives \(\KL(\target\Vert Q_M^{\mathrm{gSIR}})\le \frac{u(\sqrt{u}-1)^2}{2M^2}\), and applying Pinsker's inequality \(\TV(Q_M^{\mathrm{gSIR}},\target)\le\sqrt{\frac{1}{2}\KL(\target\Vert Q_M^{\mathrm{gSIR}})}\)~\cite{fedotov2003pinsker} (with \(\sqrt{u}(\sqrt{u}-1)=u-\sqrt{u}\)) establishes \eqref{eq:alt-gsir}.
\end{proof}

\phantomsection\label{proof:alt-rej}
\begin{proof}[Proof of Proposition~\ref{prop:alt-rej} (Budget-Limited Rejection Sampling)]
Each independent proposal \(X\sim\pbase\) is accepted with probability \(w(X)/w_{\max}\). The total acceptance probability and the conditional distribution given acceptance are
\[
  p_{\mathrm{acc}}
  = \sum_x \pbase(x)\,\frac{w(x)}{w_{\max}}
  = \frac{G_\varnothing}{w_{\max}} \ge \frac{1}{u},
  \qquad
  \Pp(X=x\mid\text{accept})
  = \frac{\pbase(x)\cdot w(x)/w_{\max}}{p_{\mathrm{acc}}}
  = \frac{\pbase(x)w(x)}{G_\varnothing}
  = \target(x).
\]
Without a budget cap, the number of proposals required until the first acceptance follows a geometric distribution with parameter \(p_{\mathrm{acc}}\) and expectation \(1/p_{\mathrm{acc}}=w_{\max}/G_\varnothing\le u\). Under a budget cap \(M_{\mathrm{rej}}\ge 1\), let \(E_{\mathrm{rej}}\) denote the event that all proposals are rejected; by independence across proposals, \(\Pp(E_{\mathrm{rej}})=(1-p_{\mathrm{acc}})^{M_{\mathrm{rej}}}\). On the complementary event \(E_{\mathrm{rej}}^c\), the first accepted proposal returned in a predetermined order follows \(\target\) exactly. Letting \(Q_{\mathrm{fb}}\) denote the fallback output distribution conditioned on \(E_{\mathrm{rej}}\), the overall output distribution is the mixture \(Q_{M_{\mathrm{rej}}}^{\mathrm{Rej}}=(1-\Pp(E_{\mathrm{rej}}))\target+\Pp(E_{\mathrm{rej}})Q_{\mathrm{fb}}\). For any event \(A\),
\[
  Q_{M_{\mathrm{rej}}}^{\mathrm{Rej}}(A) - \target(A)
  = \Pp(E_{\mathrm{rej}})\bigl(Q_{\mathrm{fb}}(A) - \target(A)\bigr).
\]
Taking absolute values and the supremum over \(A\), and combining \(\TV(Q_{\mathrm{fb}},\target)\le 1\) with \(1-t\le e^{-t}\), establishes \eqref{eq:alt-rej}:
\[
  \TV(Q_{M_{\mathrm{rej}}}^{\mathrm{Rej}},\target)
  = \Pp(E_{\mathrm{rej}})\,\TV(Q_{\mathrm{fb}},\target)
  \le (1-p_{\mathrm{acc}})^{M_{\mathrm{rej}}}
  = \left(1-\frac{G_\varnothing}{w_{\max}}\right)^{M_{\mathrm{rej}}}
  \le \exp\!\left(-\frac{M_{\mathrm{rej}}G_\varnothing}{w_{\max}}\right).
\]
If a looser weight upper bound \(\bar w\ge w_{\max}\) replaces \(w_{\max}\), the acceptance rate becomes \(p_{\mathrm{acc}}=G_\varnothing/\bar w\ge w_{\min}/\bar w\), the expected proposal count becomes \(1/p_{\mathrm{acc}}=\bar w/G_\varnothing\le\bar w/w_{\min}\), and the budget-capped failure bound takes the form \eqref{eq:alt-rej} with \(\bar w\) in place of \(w_{\max}\).
\end{proof}

\phantomsection\label{proof:alt-mh}
\begin{proof}[Proof of Proposition~\ref{prop:alt-mh} (Sequence-Level Metropolis--Hastings)]
Complete responses terminate under a shared deterministic prefix stopping rule (such as emitting EOS or reaching a stage length cap), so no two distinct responses in \(\operatorname{supp}(\pbase)\) are proper prefixes of each other. Suppose \(x=(h,c)\) and \(x'=(h,c')\) share a prefix \(h=x_{1:t}=x'_{1:t}\) of length \(t\). By the autoregressive factorization \(\pbase(x)=\pbase(h)\pbase(c\mid h)\), we have
\[
  \frac{\target(x')}{\target(x)}
  = \frac{\pbase(h)\pbase(c'\mid h)w(x')}{\pbase(h)\pbase(c\mid h)w(x)}
  = \frac{\pbase(c'\mid h)w(x')}{\pbase(c\mid h)w(x)},
\]
so substituting into the Metropolis--Hastings acceptance probability at cut point \(t\) cancels the conditional suffix factors:
\[
  a_{\mathrm{SMH}}(x,x';t)
  := \min\!\left\{1,\;\frac{\target(x')\,q_{\mathrm{cut}}(t\mid x')\,\pbase(c\mid h)}{\target(x)\,q_{\mathrm{cut}}(t\mid x)\,\pbase(c'\mid h)}\right\}
   = \min\!\left\{1,\;\frac{w(x')\,q_{\mathrm{cut}}(t\mid x')}{w(x)\,q_{\mathrm{cut}}(t\mid x)}\right\}.
\]
For \(x\ne x'\), let \(L_{\mathrm{lcp}}(x,x'):=\max\{t\ge 0:x_{1:t}=x'_{1:t}\}\) denote their longest common prefix length. For each common cut point \(t\in\{0,\ldots,L_{\mathrm{lcp}}(x,x')\}\) (with zero contribution whenever the forward cut probability is zero), the probability flow is
\begin{align*}
  \target(x)\,q_{\mathrm{cut}}(t\mid x)\,\pbase(c'\mid h)\,a_{\mathrm{SMH}}(x,x';t)
  &= \frac{\pbase(h)\pbase(c\mid h)w(x)}{G_\varnothing}\,q_{\mathrm{cut}}(t\mid x)\,\pbase(c'\mid h)
     \min\!\left\{1,\;\frac{w(x')q_{\mathrm{cut}}(t\mid x')}{w(x)q_{\mathrm{cut}}(t\mid x)}\right\}\\
  &= \frac{\pbase(h)\pbase(c\mid h)\pbase(c'\mid h)}{G_\varnothing}
     \min\!\bigl\{w(x)q_{\mathrm{cut}}(t\mid x),\;w(x')q_{\mathrm{cut}}(t\mid x')\bigr\}.
\end{align*}
The right-hand side is symmetric in \(x\) and \(x'\); summing over \(t=0,\ldots,L_{\mathrm{lcp}}(x,x')\) establishes detailed balance \(\target(x)P_{\mathrm{SMH}}(x,x')=\target(x')P_{\mathrm{SMH}}(x',x)\) and hence invariance \(\target P_{\mathrm{SMH}}=\target\).

To derive the geometric contraction bound, retain only the transition contribution at \(t=0\) (full redraw from \(h=\varnothing\)). Using \(q_{\mathrm{cut}}(0\mid\cdot)\ge p_0\) and \(w(x),w(x')\le w_{\max}\), both arguments of the minimum satisfy
\[
  q_{\mathrm{cut}}(0\mid x)\ge p_0\ge p_0\,\frac{w(x')}{w_{\max}},
  \qquad
  \frac{w(x')}{w(x)}\,q_{\mathrm{cut}}(0\mid x')\ge p_0\,\frac{w(x')}{w_{\max}},
\]
giving \(q_{\mathrm{cut}}(0\mid x)\,a_{\mathrm{SMH}}(x,x';0)\ge p_0 w(x')/w_{\max}\). Multiplying by \(\pbase(x')\) and summing over \(x'\in E\) (including the accepted self-transition when \(x'=x\)) yields the uniform minorization (Doeblin) bound:
\[
  P_{\mathrm{SMH}}(x,E)
  \ge \sum_{x'\in E}\pbase(x')\,q_{\mathrm{cut}}(0\mid x)\,a_{\mathrm{SMH}}(x,x';0)
  \ge \sum_{x'\in E}\pbase(x')\,p_0\frac{w(x')}{w_{\max}}
  = \frac{p_0 G_\varnothing}{w_{\max}}\,\target(E).
\]
Set \(\vartheta_{\mathrm{SMH}}:=p_0 G_\varnothing/w_{\max}\in(0,1]\) and define the constant kernel \(\Pi_\lambda(x,E):=\target(E)\) (so \(\mu\Pi_\lambda=\target\) for any distribution \(\mu\)). If \(\vartheta_{\mathrm{SMH}}=1\), then \(P_{\mathrm{SMH}}(x,E)\ge\target(E)\) for every event \(E\) together with total mass \(1\) implies \(P_{\mathrm{SMH}}(x,\cdot)=\target\), so \(\TV(\mu P_{\mathrm{SMH}},\target)=0=(1-\vartheta_{\mathrm{SMH}})\TV(\mu,\target)\). When \(\vartheta_{\mathrm{SMH}}\in(0,1)\), define the residual Markov kernel
\[
  R_{\mathrm{SMH}}(x,E) := \frac{P_{\mathrm{SMH}}(x,E)-\vartheta_{\mathrm{SMH}}\target(E)}{1-\vartheta_{\mathrm{SMH}}}.
\]
By the minorization bound above, \(R_{\mathrm{SMH}}(x,E)\ge 0\); moreover, \(R_{\mathrm{SMH}}\) normalizes to \(1\), satisfies \(\target R_{\mathrm{SMH}}=(\target P_{\mathrm{SMH}}-\vartheta_{\mathrm{SMH}}\target)/(1-\vartheta_{\mathrm{SMH}})=\target\), and yields the decomposition \(P_{\mathrm{SMH}}=\vartheta_{\mathrm{SMH}}\Pi_\lambda+(1-\vartheta_{\mathrm{SMH}})R_{\mathrm{SMH}}\). Writing \(\mu P_{\mathrm{SMH}}=\vartheta_{\mathrm{SMH}}\target+(1-\vartheta_{\mathrm{SMH}})\mu R_{\mathrm{SMH}}\) and applying linearity together with the data-processing inequality for TV distance yields one-step contraction:
\begin{align*}
  \TV(\mu P_{\mathrm{SMH}},\target)
  &= \TV\bigl(\vartheta_{\mathrm{SMH}}\target+(1-\vartheta_{\mathrm{SMH}})\mu R_{\mathrm{SMH}},\\
  &\qquad\qquad \vartheta_{\mathrm{SMH}}\target+(1-\vartheta_{\mathrm{SMH}})\target R_{\mathrm{SMH}}\bigr)\\
  &= (1-\vartheta_{\mathrm{SMH}})\,\TV(\mu R_{\mathrm{SMH}},\target R_{\mathrm{SMH}})
  \le (1-\vartheta_{\mathrm{SMH}})\,\TV(\mu,\target).
\end{align*}
Iterating for \(T_{\mathrm{MH}}\) steps from \(\mu=\pbase\) gives the right-hand bound in \eqref{eq:alt-mh}, and setting \(t=0\) deterministically (\(p_0=1\)) gives the left-hand bound for \(P_{\mathrm{IMH}}\). When \(t\) is drawn uniformly over the \(L(x)\le L_{\max}\) positions of each response, we have \(q_{\mathrm{cut}}(t\mid x)=1/L(x)\). Hence the cut-probability ratio equals \(L(x)/L(x')\) and \(p_0=\inf_x 1/L(x)\ge 1/L_{\max}\). Combining this lower bound with \(G_\varnothing/w_{\max}\ge 1/u\) shows that the contraction factor is at most \((1-1/(u L_{\max}))^{T_{\mathrm{MH}}}\).
\end{proof}

\phantomsection\label{proof:alt-val}
\begin{proof}[Proof of Proposition~\ref{prop:alt-val} (Auxiliary Value-Guided Staged Resampling)]
Fix an intermediate stage \(s\in\{0,\ldots,S-2\}\) and a prefix \(h\). Let \(\mathcal Q_s^{\mathrm{val}}(\cdot\mid h)\) denote the resampling kernel under the auxiliary scorer, and let \(\widehat\pi(z\mid h):=\pbase(z\mid h)\widehat{\CondWeight}(h,z)/\E_{\pbase}[\widehat{\CondWeight}(h,Z)\mid h]\) denote its \(M\to\infty\) reweighted limiting distribution. First, \(w_{\min}\le\CondWeight(h,z)\le u w_{\min}\) and \(e^{-\delta_{\mathrm{val}}}\le\widehat{\CondWeight}(h,z)/\CondWeight(h,z)\le e^{\delta_{\mathrm{val}}}\) imply
\[
  e^{-\delta_{\mathrm{val}}}w_{\min}
  \le \widehat{\CondWeight}(h,z)
  \le u e^{\delta_{\mathrm{val}}}w_{\min}
  = u_{\mathrm{val}}\cdot\bigl(e^{-\delta_{\mathrm{val}}}w_{\min}\bigr),
  \qquad u_{\mathrm{val}}:=u e^{2\delta_{\mathrm{val}}}.
\]
Applying the single-stage global SIR bound (Proposition~\ref{prop:alt-gsir}) to the \(M\) candidate blocks drawn from \(\pbase(\cdot\mid h)\) with weights \(\widehat{\CondWeight}(h,z)\) yields the finite-pool error
\[
  \TV\bigl(\mathcal Q_s^{\mathrm{val}}(\cdot\mid h),\,\widehat\pi(\cdot\mid h)\bigr)
  \le \frac{u_{\mathrm{val}}-\sqrt{u_{\mathrm{val}}}}{2M}.
\]
Second, define the weight ratio \(\zeta(z):=\widehat{\CondWeight}(h,z)/\CondWeight(h,z)\in[\zeta_{-},\zeta_{+}]\) with \(\zeta_{-}:=e^{-\delta_{\mathrm{val}}}\), \(\zeta_{+}:=e^{\delta_{\mathrm{val}}}\) (so \(\zeta_{-}\zeta_{+}=1\)), and let \(\bar\zeta:=\E_{\target(\cdot\mid h)}[\zeta]\). By \eqref{eq:target-transition}, \(\widehat\pi(z\mid h)=\target(z\mid h)\zeta(z)/\bar\zeta\). Since \(\E_{\target(\cdot\mid h)}[\zeta-\bar\zeta]=0\), its positive and negative parts have equal expectation, so \(\frac{1}{2}\E_{\target(\cdot\mid h)}[|\zeta-\bar\zeta|]=\E_{\target(\cdot\mid h)}[(\zeta-\bar\zeta)_+]\), giving
\[
  \TV\bigl(\widehat\pi(\cdot\mid h),\,\target(\cdot\mid h)\bigr)
  = \frac{1}{2}\sum_z \target(z\mid h)\left|\frac{\zeta(z)}{\bar\zeta}-1\right|
  = \frac{\E_{\target(\cdot\mid h)}[(\zeta-\bar\zeta)_+]}{\bar\zeta}.
\]
When \(\delta_{\mathrm{val}}=0\), \(\zeta\equiv 1\) and this distance vanishes. When \(\delta_{\mathrm{val}}>0\), convexity of \(t\mapsto(t-\bar\zeta)_+\) on \([\zeta_{-},\zeta_{+}]\) implies \((t-\bar\zeta)_+\le \frac{\zeta_{+}-\bar\zeta}{\zeta_{+}-\zeta_{-}}(t-\zeta_{-})\). Substituting \(t=\zeta\), taking expectation under \(\target(\cdot\mid h)\), and applying \(\zeta_{-}\zeta_{+}=1\) with the AM--GM inequality \(\bar\zeta+1/\bar\zeta\ge 2\), we obtain
\begin{align*}
  \TV\bigl(\widehat\pi(\cdot\mid h),\,\target(\cdot\mid h)\bigr)
  &\le \frac{(\zeta_{+}-\bar\zeta)(\bar\zeta-\zeta_{-})}{(\zeta_{+}-\zeta_{-})\bar\zeta}
   = \frac{\zeta_{+}+\zeta_{-}-(\bar\zeta+1/\bar\zeta)}{\zeta_{+}-\zeta_{-}}\\
  &\le \frac{e^{\delta_{\mathrm{val}}}+e^{-\delta_{\mathrm{val}}}-2}{e^{\delta_{\mathrm{val}}}-e^{-\delta_{\mathrm{val}}}}
   = \tanh\!\left(\frac{\delta_{\mathrm{val}}}{2}\right).
\end{align*}
By the triangle inequality, each intermediate stage \(s\in\{0,\ldots,S-2\}\) satisfies
\[
  \sup_h \TV\bigl(\mathcal Q_s^{\mathrm{val}}(\cdot\mid h),\,\target(\cdot\mid h)\bigr)
  \le \tanh\!\left(\frac{\delta_{\mathrm{val}}}{2}\right) + \frac{u_{\mathrm{val}}-\sqrt{u_{\mathrm{val}}}}{2M}.
\]
The final stage \(s=S-1\) evaluates exact terminal weights \(w\) (\(\delta_{\mathrm{val}}=0\)), so its worst-case error is at most \((u-\sqrt{u})/(2M)\). Applying the \(S\)-stage telescoping bound (Theorem~\ref{thm:tv-telescoping} with \(\beta_j\le 1\)) and noting that TV distance is at most \(1\) yields \eqref{eq:alt-val}.
\end{proof}

\phantomsection\label{proof:alt-noref}
\begin{proof}[Proof of Proposition~\ref{prop:alt-noref} (Reference-Free Staged Resampling)]
Shifting the reward to \(r-\inf r\) multiplies all weights by a common positive constant and leaves both \(\target\) and all resampling probabilities unchanged, so we may assume without loss of generality that \(\inf r=0\), i.e., \(w_{\min}=1\) and \(1\le w\le u\).

Adopt the stage-prefix notation \(H_s\) from Table~\ref{tab:notation} (\(H_0=\varnothing\), \(H_S=X\); if a response terminates early, subsequent prefixes remain unchanged), so that \(G_{H_0}=\E_{\pbase}[w]\) and \(G_{H_S}=w\). For predetermined intermediate quotas \(K_0,\ldots,K_{S-2}\), by the law of total variance and Lemma~\ref{lem:shared-slot}, the conditional variance of a single group weight at stage \(s\) satisfies
\[
  \Var(W_1\mid H_s)
  = \Var_{\pbase}(G_{H_{s+1}}\mid H_s)
    + \frac{\E_{\pbase}[\Var_{\pbase}(w\mid H_{s+1})\mid H_s]}{K_s},
\]
with the second term equal to zero at the final stage \(s=S-1\). Recall that \(\target(h)=\pbase(h)G_h/\E_{\pbase}[w]\). We apply the KL chain rule over the \(S\) stages and substitute Lemma~\ref{lem:pool-kl} (with \(w_{\min}=1\)) at each prefix \(h\); the factors \(G_h\) then cancel:
\begin{align*}
  \KL(\target\Vert Q)
  &= \sum_{s=0}^{S-1}\E_{H_s\sim\target}\!\bigl[\KL\bigl(\target(\cdot\mid H_s)\Vert Q(\cdot\mid H_s)\bigr)\bigr]
   = \sum_{s=0}^{S-1}\sum_h \pbase(h)\,\frac{G_h}{\E_{\pbase}[w]}\,\KL\bigl(\target(\cdot\mid h)\Vert Q(\cdot\mid h)\bigr)\\
  &\le \sum_{s=0}^{S-1}\sum_h \pbase(h)\,\frac{G_h}{\E_{\pbase}[w]}\cdot\frac{u}{2M^2 G_h}\Var(W_1\mid h)
   = \frac{u}{2M^2\E_{\pbase}[w]}\sum_{s=0}^{S-1}\E_{\pbase}\bigl[\Var(W_1\mid H_s)\bigr].
\end{align*}
By the tower property \(\E_{\pbase}[G_{H_{s+1}}\mid H_s]=G_{H_s}\), the first part of the sum telescopes exactly:
\begin{align*}
  \sum_{s=0}^{S-1}\E_{\pbase}\bigl[\Var_{\pbase}(G_{H_{s+1}}\mid H_s)\bigr]
  &= \sum_{s=0}^{S-1}\Bigl(\E_{\pbase}[G_{H_{s+1}}^2]-\E_{\pbase}[G_{H_s}^2]\Bigr)
   = \E_{\pbase}[w^2] - (\E_{\pbase}[w])^2
   = \Var_{\pbase}(w).
\end{align*}
For the second part, at every intermediate stage \(s\le S-2\), the law of total variance immediately implies \(\E_{\pbase}[\Var_{\pbase}(w\mid H_{s+1})]\le\Var_{\pbase}(w)\), so
\[
  \KL(\target\Vert Q)
  \le \frac{u}{2M^2}\,\frac{\Var_{\pbase}(w)}{\E_{\pbase}[w]}\left(1+\sum_{s=0}^{S-2}\frac{1}{K_s}\right).
\]
Since \(1\le w\le u\), the Bhatia--Davis inequality and AM--GM give \(\Var_{\pbase}(w)/\E_{\pbase}[w]\le (u-G_\varnothing)(G_\varnothing-1)/G_\varnothing = u+1-(G_\varnothing+u/G_\varnothing)\le(\sqrt{u}-1)^2\). Applying Pinsker's inequality \(\TV(Q,\target)\le\sqrt{\frac{1}{2}\KL(\target\Vert Q)}\)~\cite{fedotov2003pinsker} with \(\sqrt{u}(\sqrt{u}-1)=u-\sqrt{u}=e^{\Delta_r/\lambda}-e^{\Delta_r/(2\lambda)}\) and setting \(K_s\equiv K\) yields \eqref{eq:sir-uniform-bound}.

In particular, under stagewise halving quotas \(K_s=\lceil K/2^s\rceil\), we have \(1/K_s\le\min\{1,2^s/K\}\) and \(\sum_{s=0}^{S-2}1/K_s\le\min\{S-1,(2^{S-1}-1)/K\}\), yielding
\begin{equation}
  \TV(Q,\target)
  \le \min\!\left\{
    1,\;
    \frac{e^{\Delta_r/\lambda}-e^{\Delta_r/(2\lambda)}}{2M}
    \sqrt{1+\min\!\left\{S-1,\frac{2^{S-1}-1}{K}\right\}}
  \right\}.
  \label{eq:sir-decay-bound}
\end{equation}
\end{proof}
\Needspace{5\baselineskip}
\subsection{Proofs of Concurrent Execution Equivalence and Chunked Incremental Scoring}
\label{sec:exec-equiv-proof}

\phantomsection\label{proof:exec-equiv}
\paragraph{Concurrent execution equivalence under fixed request keys.}
Represent the inference procedure in Section~\ref{sec:exec-equiv} as a directed acyclic execution graph \(\mathcal{G}\), and bind each stochastic node to an independent counter-based RNG stream \(\mathsf{U}_\kappa\) indexed by its logical request key \(\kappa=(\text{op},s,m,k)\). Denote the output of each node \(v\in\mathcal{G}\) by \(Y_v\), expressed via the deterministic structural equation
\[
  Y_v = f_v\bigl((Y_{v'})_{v'\in\operatorname{pa}(v)},\,\mathsf{U}_{\kappa(v)}\bigr),
\]
where \(\operatorname{pa}(v)\) is the set of direct parent nodes of \(v\), \(f_v\) is the deterministic mapping at node \(v\), and \(\kappa(v)\) is its logical request key (for deterministic nodes, \(f_v\) does not depend on \(\mathsf{U}_{\kappa(v)}\)). Let \(\mathcal{A}\subseteq\mathcal{G}\) denote the set of all output nodes, scheduling-decision nodes, and their ancestors in \(\mathcal{G}\). With fixed model weights, decoding settings, reward function, and random streams \(\{\mathsf{U}_\kappa\}\), let \(\mathcal{T}_{\mathrm{ser}}\) and \(\mathcal{T}_{\mathrm{opt}}\) denote the tuples of node outputs on \(\mathcal{A}\) under the serial baseline execution and optimized concurrent execution, with corresponding output distributions \(Q_{\mathrm{ser}}\) and \(Q_{\mathrm{opt}}\). Ignoring floating-point rounding, we proceed by induction on \(v\in\mathcal{A}\) along a topological ordering of \(\mathcal{G}\). For any source node without parents (\(\operatorname{pa}(v)=\varnothing\)), both executions read the same fixed inputs and \(\mathsf{U}_{\kappa(v)}\), so \(Y_v^{\mathrm{opt}} = f_v(\mathsf{U}_{\kappa(v)}) = Y_v^{\mathrm{ser}}\). For a general node \(v\), assume the induction hypothesis \(Y_{v'}^{\mathrm{opt}}=Y_{v'}^{\mathrm{ser}}\) for all \(v'\in\operatorname{pa}(v)\). The optimized execution respects data dependencies and preserves both \(f_v\) and \(\kappa(v)\): node reordering and batch splitting or merging leave inputs and request keys unchanged; weight aggregation and sampling follow a fixed logical index order; chunked KV cache scoring matches full scoring by \eqref{eq:incremental-scoring}; and deterministic caching returns identical exact values. Therefore,
\[
  Y_v^{\mathrm{opt}}
  = f_v\bigl((Y_{v'}^{\mathrm{opt}})_{v'\in\operatorname{pa}(v)},\,\mathsf{U}_{\kappa(v)}\bigr)
  = f_v\bigl((Y_{v'}^{\mathrm{ser}})_{v'\in\operatorname{pa}(v)},\,\mathsf{U}_{\kappa(v)}\bigr)
  = Y_v^{\mathrm{ser}}.
\]
Pruning redundant nodes outside \(\mathcal{A}\) does not affect any node in \(\mathcal{A}\); hence for every fixed realization \(\{\mathsf{U}_\kappa\}\),
\begin{equation}
  \mathcal{T}_{\mathrm{opt}}(\{\mathsf{U}_\kappa\}) \equiv \mathcal{T}_{\mathrm{ser}}(\{\mathsf{U}_\kappa\})
  \;\Longrightarrow\;
  Q_{\mathrm{opt}} = Q_{\mathrm{ser}}.
  \label{eq:exec-equiv}
\end{equation}

\phantomsection\label{proof:incremental-scoring}
\paragraph{Additivity of chunked incremental scoring and prefix-reuse computation (Eq.~\eqref{eq:incremental-scoring}).}
By the autoregressive chain rule (with the convention \(c_{1:0}=\varnothing\)), grouping a continuation of token length \(L_c\) across the boundaries \(0=t_0<t_1<\cdots<t_{N_{\mathrm{seg}}}=L_c\) and taking logarithms (with both sides equal to \(-\infty\) whenever any factor has zero probability) yields
\[
  \log\pbase(c\mid h')
  = \log\prod_{j=1}^{N_{\mathrm{seg}}} \prod_{i=t_{j-1}+1}^{t_j}\pbase(c_i\mid h',c_{1:i-1})
  = \sum_{j=1}^{N_{\mathrm{seg}}} \log\pbase\!\left(c_{t_{j-1}+1:t_j}\,\middle|\,h',c_{1:t_{j-1}}\right),
\]
which establishes \eqref{eq:incremental-scoring}. In terms of computation, independently running prefill on \(M\) branches that share a prefix of length \(L_{\mathrm{pre}}\) requires \(M L_{\mathrm{pre}}\) token-position forward passes, whereas reusing the KV cache requires only a single prefix pass (\(L_{\mathrm{pre}}\) positions), saving \((M-1)L_{\mathrm{pre}}\) token-position evaluations; in a Radix tree, the token segment of each distinct non-root node is computed once.

\Needspace{5\baselineskip}
\subsection{Distribution Error of the Deployment Strategy}\label{sec:deployment-proof}

Under the bounded-reward and fixed KL-coefficient (\(\lambda\)) assumptions of Theorem~\ref{thm:csir-main}, consider the \(K=1\) schedule in Appendix~\ref{sec:prod-params-exp}. Let \(Q_0\) denote the output distribution obtained by directly resampling the \(M\) independent base trajectories in the initial stage without filtering, and let \(\widehat Q_s\) denote the actual distribution of the retained trajectory after stage \(s\), where the existing trajectory is carried forward unchanged in subsequent stages after early stopping. We first assume that continuations preserve the history state and remaining token limit required by the base stopping rule, so that filtering alters only candidate eligibility; we incorporate the restart state-reset error \(\varepsilon_s^{\mathrm{rst}}\) at the end of this subsection.

\paragraph{Error from candidate filtering.}
\phantomsection\label{par:cand-filter}
Conditioned on the complete unaborted trajectories of a candidate batch, let \(\omega=(\omega_i)\) denote the normalized resampling weights over the full pool at KL coefficient \(\lambda\), and let \(I\) be the nonempty index set of eligible candidates remaining after soft capping and termination-status filtering. Let \(\delta:=\sum_{i\notin I}\omega_i\in[0,1)\) be the total filtered weight, so that the retained set has total weight \(\sum_{i\in I}\omega_i=1-\delta\) and renormalized distribution \(\omega_i^I:=\ind_{\{i\in I\}}\omega_i/(1-\delta)\). Expanding the TV distance term by term gives
\begin{align}
  \TV(\omega^I,\omega)
  &= \frac{1}{2}\left(\sum_{i\notin I}|\omega_i - 0| + \sum_{i\in I}\left|\omega_i - \frac{\omega_i}{1-\delta}\right|\right) \notag\\
  &= \frac{1}{2}\left(\sum_{i\notin I}\omega_i + \frac{\delta}{1-\delta}\sum_{i\in I}\omega_i\right)
   = \frac{1}{2}(\delta + \delta) = \sum_{i\notin I}\omega_i.
  \label{eq:softcap-tv}
\end{align}
Mapping candidate indices to their corresponding response trajectories, the data-processing inequality implies that the TV distance between the conditional output distributions is at most \(\delta\). This bound holds deterministically for every realization of the retained set \(I\), allowing completion order to depend on candidate content.

When soft capping is disabled, termination-status filtering directs the large-sample distribution toward the conditional target \(\target(\cdot\mid E_{\mathrm{nat}})\) over naturally terminated responses. Consider single-stage independent sampling, let \(E_{\mathrm{nat}}\) denote the event that a trajectory terminates naturally, and assume \(p_{\mathrm{nat}}:=\pbase(E_{\mathrm{nat}})>0\). Direct calculation gives the TV distance between the conditional target \(\target(\cdot\mid E_{\mathrm{nat}})\) and \(\target\):
\begin{align*}
  \TV\bigl(\target(\cdot\mid E_{\mathrm{nat}}),\,\target\bigr)
  &= \frac{1}{2}\left(\sum_{x\in E_{\mathrm{nat}}}\target(x)\left(\frac{1}{\target(E_{\mathrm{nat}})}-1\right)
                     + \sum_{x\notin E_{\mathrm{nat}}}\target(x)\right)\\
  &= \frac{1}{2}\bigl(1-\target(E_{\mathrm{nat}}) + \target(E_{\mathrm{nat}}^c)\bigr)
   = \target(E_{\mathrm{nat}}^c).
\end{align*}
Let \(N_{\mathrm{nat}}:=\sum_{m=1}^M\ind_{\{X_m\in E_{\mathrm{nat}}\}}\sim\mathrm{Bin}(M,p_{\mathrm{nat}})\) count naturally terminated candidates (so \(\Pp(N_{\mathrm{nat}}=0)=(1-p_{\mathrm{nat}})^M\)). The fallback event \(\{N_{\mathrm{nat}}=0\}\) contributes at most \((1-p_{\mathrm{nat}})^M\) to the total variation distance. Conditioned on \(N_{\mathrm{nat}}=n\ge 1\), the \(n\) naturally terminated trajectories (in their original order) are i.i.d.\ draws from \(\pbase(\cdot\mid E_{\mathrm{nat}})\). By the single-stage global SIR bound (Proposition~\ref{prop:alt-gsir}, Eq.~\eqref{eq:alt-gsir}), self-normalized resampling among them satisfies \(\TV(\widehat Q_0(\cdot\mid N_{\mathrm{nat}}=n),\,\target(\cdot\mid E_{\mathrm{nat}}))\le (u-\sqrt{u})/(2n)\). Applying the reverse triangle inequality and convexity of TV, then using \(1/n\le 2/(n+1)\) and the binomial inverse-moment identity, yields the finite-sample convergence rate:
\begin{align*}
  \bigl|\TV(\widehat Q_0,\target)-\target(E_{\mathrm{nat}}^c)\bigr|
  &\le \TV\bigl(\widehat Q_0,\target(\cdot\mid E_{\mathrm{nat}})\bigr)\\
  &\le (1-p_{\mathrm{nat}})^M + \frac{u-\sqrt{u}}{2}\sum_{n=1}^M \frac{\Pp(N_{\mathrm{nat}}=n)}{n}\\
  &\le (1-p_{\mathrm{nat}})^M + (u-\sqrt{u})\frac{1-(1-p_{\mathrm{nat}})^{M+1}}{(M+1)p_{\mathrm{nat}}}.
\end{align*}
Letting \(M\to\infty\) immediately implies \(\lim_{M\to\infty}\TV(\widehat Q_0,\target(\cdot\mid E_{\mathrm{nat}}))=0\) and \(\lim_{M\to\infty}\TV(\widehat Q_0,\target)=\target(E_{\mathrm{nat}}^c)\); if only the final answer is observed, the projected limiting TV error is at most \(\target(E_{\mathrm{nat}}^c)\). This finite-sample rate characterizes Stage-0 i.i.d.\ sampling under termination-status filtering alone; when soft capping and multi-stage dynamic scheduling are active, the combined error is given by the stage-by-stage bound \eqref{eq:deployment-tv} below.

\paragraph{Bias from dynamic scheduling.}
Before each resampling stage, the scheduler selects a plan \(a\) based on the realized history, either issuing a stop instruction or specifying \(a=(\text{committed prefix length},\text{fresh-draw count})\). Let \(P_a\) denote the conditional resampling kernel under a fixed plan that retains the reference trajectory and uses the complete candidate pool; when a stop instruction is issued, when the prefix already covers the entire trajectory, or when the current trajectory lies outside the support of \(\pbase\), \(P_a\) leaves the state unchanged. Applying Part~\ref{item:csir-contract} of Proposition~\ref{prop:csir-refresh} to each fixed prefix and integrating with respect to the target prefix distribution shows that \(P_a\) is reversible with respect to \(\target\), satisfying detailed balance \(\target(\dd x)P_a(x,\dd x')=\target(\dd x')P_a(x',\dd x)\). Let \(\psi_s(a\mid x)\) denote the conditional probability of selecting plan \(a\) given the trajectory \(x\) chosen in the previous stage (with the convention of stopping on states of zero \(\widehat Q_{s-1}\)-probability), and define the plan-averaged transition kernel and one-step scheduling bias:
\[
  \bar P_s(x,\dd x') := \sum_a \psi_s(a\mid x)\,P_a(x,\dd x'),
  \qquad
  b_s := \TV(\target\bar P_s,\target).
\]
Fix any event \(E\). Because \(\sum_a\psi_s(a\mid x)=1\) and \(\int P_a(x,\dd x')=1\), we can write \(\target(E)=\sum_a\int\target(\dd x)\psi_s(a\mid x)P_a(x,\dd x')\ind_E(x)\). Applying detailed balance of \(P_a\) to swap \(x\leftrightarrow x'\) and averaging the two resulting expressions yields
\begin{align*}
  (\target\bar P_s - \target)(E)
  &= \sum_a\int \target(\dd x)\,P_a(x,\dd x')\,\psi_s(a\mid x)\bigl[\ind_E(x')-\ind_E(x)\bigr]\\
  &= \sum_a\int \target(\dd x)\,P_a(x,\dd x')\,\psi_s(a\mid x')\bigl[\ind_E(x)-\ind_E(x')\bigr]\\
  &= \frac{1}{2}\sum_a\int \target(\dd x)\,P_a(x,\dd x')\bigl[\psi_s(a\mid x)-\psi_s(a\mid x')\bigr]\bigl[\ind_E(x')-\ind_E(x)\bigr].
\end{align*}
Because \(|\ind_E(x')-\ind_E(x)|\le 1\), taking absolute values and the supremum over all events \(E\) gives
\[
  b_s \le \frac{1}{2}\sum_a\int \target(\dd x)\,P_a(x,\dd x')\,\bigl|\psi_s(a\mid x)-\psi_s(a\mid x')\bigr|.
\]
If the selection probability of every plan depends only on the committed prefix left unchanged by \(P_a\), then \(\psi_s(a\mid x)=\psi_s(a\mid x')\) holds everywhere on the support of \(P_a(x,\dd x')\), and the right-hand side vanishes. As a special case, suppose the scheduler applies a single reversible kernel \(P\) on an event \(F\), with \(\psi_s(\text{continue}\mid x)=\ind_F(x)\), and stops on \(F^c\), with \(\psi_s(\text{stop}\mid x)=\ind_{F^c}(x)\) (the identity kernel). Then the stop term contributes zero because \(x'=x\), while the continue term satisfies \(|\ind_F(x)-\ind_F(x')|=\ind_{F\times F^c}(x,x')+\ind_{F^c\times F}(x,x')\). By detailed balance \(\int_F\target(\dd x)P(x,F^c)=\int_{F^c}\target(\dd x)P(x,F)\), the upper bound reduces to \(\int_F\target(\dd x)P(x,F^c)\). On the other hand, evaluating directly at \(E=F^c\) gives
\[
  (\target\bar P_s - \target)(F^c)
  = \int_F \target(\dd x)\,P(x,F^c) + \int_{F^c}\target(\dd x) - \target(F^c)
  = \int_F \target(\dd x)\,P(x,F^c),
\]
so equality holds exactly: \(b_s = \int_F\target(\dd x)\,P(x,F^c)\). Thus, if the committed prefix length is fixed and the scheduler decides based only on remaining length whether to apply \(P\) (continuation region \(F\), e.g., remaining length at least the threshold) or stop (stopping region \(F^c\), e.g., remaining length below the threshold), then the one-step scheduling bias \(b_s\) equals the probability that a trajectory drawn from \(\target\) in \(F\) transitions under \(P\) into the stopping region \(F^c\). When the same trajectory can correspond to different committed lengths, or when multiple cut points and fresh-draw counts coexist, the mixture-kernel summation bound above applies instead.

\paragraph{Stage-by-stage error propagation.}
Let \(\mathcal H_{s-1}\) denote the realized history through stage \(s-1\), \(X^{(s-1)}\sim\widehat Q_{s-1}\) the trajectory retained at stage \(s-1\), and \(A_s\) the plan chosen at stage \(s\). Conditioned on \((\mathcal H_{s-1},X^{(s-1)}=x,A_s=a)\), the freshly drawn suffixes are sampled independently from the base conditional distribution given the committed prefix, so the unfiltered output trajectory \(X^{(s),\mathrm{unfilt}}\) has conditional distribution \(P_a(x,\cdot)\). Averaging first over the components of \(\mathcal H_{s-1}\) other than \(X^{(s-1)}\) and then over \(X^{(s-1)}\sim\widehat Q_{s-1}\) yields the exact marginal distribution of the unfiltered output:
\[
  \Pp(X^{(s),\mathrm{unfilt}}\in E)
  = \E\!\left[\sum_a \Pp(A_s=a\mid X^{(s-1)})\,P_a(X^{(s-1)},E)\right]
  = (\widehat Q_{s-1}\bar P_s)(E).
\]
Couple the filtered output \(X^{(s)}\sim\widehat Q_s\) and the unfiltered output \(X^{(s),\mathrm{unfilt}}\) on the same batch of unaborted complete trajectories, and let \(\delta_s\) denote the sum of filtered normalized weights (with \(\delta_s=0\) after stopping). By the \hyperref[par:cand-filter]{candidate filtering error bound} and convexity of TV distance, we have \(\TV(\widehat Q_0,Q_0)\le\E[\delta_0]\) in the initial stage and \(\TV(\widehat Q_s,\widehat Q_{s-1}\bar P_s)\le\E[\delta_s]\) for every \(s\ge 1\) (allowing filtering in earlier stages to influence subsequent plans). Combining the triangle inequality with the contraction property (data-processing inequality) of Markov kernels \eqref{eq:tv-contraction} gives the one-step recursion:
\begin{align*}
  \TV(\widehat Q_s,\target)
  &\le \TV(\widehat Q_s,\widehat Q_{s-1}\bar P_s)
       + \TV(\widehat Q_{s-1}\bar P_s,\target\bar P_s)
       + \TV(\target\bar P_s,\target)\\
  &\le \E[\delta_s] + \TV(\widehat Q_{s-1},\target) + b_s.
\end{align*}
We unroll this recursion from \(s=1\) to \(S-1\). For the initial stage, the triangle inequality gives \(\TV(\widehat Q_0,\target)\le\TV(\widehat Q_0,Q_0)+\TV(Q_0,\target)\le\E[\delta_0]+\TV(Q_0,\target)\). Setting \(K=1\) in \eqref{eq:csir-main-bound} (so that \(\Var_{\Gamma_\varnothing}(W)=\Var_{\pbase}(w)\), with \(M\) denoting the initial-stage candidate count) then establishes, for any event \(D\) (in particular, the set \(D\) of correct responses),
\begin{equation}
  \bigl|\widehat Q_{S-1}(D)-\target(D)\bigr|
  \le \TV(\widehat Q_{S-1},\target)
  \le \frac{1}{2M}\sqrt{\frac{u\,\Var_{\pbase}(w)}{w_{\min}\,\E_{\pbase}[w]}}
      + \sum_{s=0}^{S-1}\E[\delta_s] + \sum_{s=1}^{S-1} b_s.
  \label{eq:deployment-tv}
\end{equation}
If staged restarts reset decoding state such as the repetition-detection window, the actual unfiltered output kernel \(P_s^{\mathrm{rst}}(\cdot\mid\mathcal H_{s-1},X^{(s-1)},A_s)\) may also deviate from the ideal kernel \(P_{A_s}(X^{(s-1)},\cdot)\). Define the one-step restart deviation by
\[
  \varepsilon_s^{\mathrm{rst}} := \E\Bigl[\TV\bigl(P_s^{\mathrm{rst}}(\cdot\mid\mathcal H_{s-1},X^{(s-1)},A_s),\,P_{A_s}(X^{(s-1)},\cdot)\bigr)\Bigr],
\]
with \(\varepsilon_0^{\mathrm{rst}}:=\TV(\widetilde Q_0,Q_0)\) comparing the unfiltered output distribution \(\widetilde Q_0\) under initial-stage restarts with \(Q_0\) (and \(\varepsilon_0^{\mathrm{rst}}=0\) if no staged restart occurs in the initial stage). Inserting the actual unfiltered output into the one-step triangle inequality yields \(\TV(\widehat Q_s,\widehat Q_{s-1}\bar P_s)\le\E[\delta_s]+\varepsilon_s^{\mathrm{rst}}\), which adds \(\sum_{s=0}^{S-1}\varepsilon_s^{\mathrm{rst}}\) to the right-hand side of \eqref{eq:deployment-tv}.

When search is restricted to the thinking segment \(x_{\mathrm{th}}\) and the reward depends solely on \(x_{\mathrm{th}}\), let \(\widehat Q_{\mathrm{th}}\) denote the output distribution of the searched thinking segment. Under the factorization \(\target(x_{\mathrm{th}},x_{\mathrm{ans}})=\target(x_{\mathrm{th}})\pbase(x_{\mathrm{ans}}\mid x_{\mathrm{th}})\) from Appendix~\ref{app:reward-logits}, if the baseline model uses the same two-stage answer-continuation protocol (applying an identical answer-continuation kernel to both \(\widehat Q_{\mathrm{th}}\) and \(\target(x_{\mathrm{th}})\)), the full-response distribution satisfies the same error bound by the data-processing inequality. Suppose instead that the full-text target uses continuous decoding with ideal answer kernel \(\pbase(\cdot\mid x_{\mathrm{th}})\), while deployment generates the final answer using a distinct kernel \(\mathcal K_{\mathrm{ans}}(\cdot\mid x_{\mathrm{th}})\) (for example, under separate answer-decoding settings or a fresh request). Inserting the intermediate distribution \(\target(x_{\mathrm{th}})\mathcal K_{\mathrm{ans}}(x_{\mathrm{ans}}\mid x_{\mathrm{th}})\) and applying the triangle inequality together with the data-processing inequality adds the final-answer continuation term
\[
  \E_{x_{\mathrm{th}}\sim\target}\bigl[\TV\bigl(\mathcal K_{\mathrm{ans}}(\cdot\mid x_{\mathrm{th}}),\,\pbase(\cdot\mid x_{\mathrm{th}})\bigr)\bigr]
\]
on top of the within-search error bound.

\endgroup

\end{document}